\documentclass[svgnames]{article} 

\usepackage{microtype}
\usepackage{graphicx}
\usepackage{subcaption}
\usepackage{booktabs} 

\usepackage{hyperref}

\usepackage[preprint]{icml2027}

\usepackage{amsmath}
\usepackage{amsthm} 
\usepackage{amssymb}
\usepackage{mathtools}
\usepackage{graphicx}
\usepackage{booktabs}
\usepackage{caption}
\usepackage{subcaption}
\usepackage{array}
\usepackage{physics}
\usepackage{enumitem}
\usepackage{placeins}

\theoremstyle{plain}
\newtheorem{theorem}{Theorem}[section]
\newtheorem{proposition}[theorem]{Proposition}
\newtheorem{lemma}[theorem]{Lemma}
\newtheorem{corollary}[theorem]{Corollary}
\theoremstyle{definition}
\newtheorem{definition}[theorem]{Definition}

\theoremstyle{remark}

\usepackage{newtxtext}
\usepackage{newtxmath}

\usepackage{amsthm}
\usepackage{thmtools}
\usepackage{thm-restate}

\usepackage{etoolbox} 
\newbool{includeapp}
\setbool{includeapp}{true} 

\usepackage{siunitx}
\usepackage{longtable}                                    
\usepackage{tikz}\usetikzlibrary{decorations.pathmorphing} 

\usepackage[compat=1.1.0]{tikz-feynman}
\definecolor{rowc}{HTML}{2A78D6}   
\definecolor{colc}{HTML}{E8710A}   
\definecolor{mixc}{HTML}{98808E}   
\tikzset{
  fx/.style={draw, circle, fill=white, inner sep=0pt, minimum size=6mm, font=\scriptsize},
  rv/.style={draw, circle, fill=black!18, inner sep=0pt, minimum size=6mm, font=\scriptsize},
  ix/.style={font=\scriptsize, inner sep=1pt},
  fxs/.style={draw, circle, fill=white,    inner sep=0pt, minimum size=2mm},
  rvs/.style={draw, circle, fill=black!18, inner sep=0pt, minimum size=2mm},
  Vv/.style={draw, circle, fill=black, inner sep=0pt, minimum size=1mm},
  vlab/.style={font=\scriptsize, inner sep=1pt},
  Yarc/.style={draw=colc, line width=1.1pt},
  Aarc/.style={draw=rowc, line width=1.1pt},
  Ypair/.style={draw=colc, line width=0.9pt},
  Apair/.style={draw=rowc, line width=0.9pt},
Vdash/.style={draw=black!40, dashed, line width=1.4pt, line cap=round,
    dash pattern=on 0pt off 1.8pt},
  alab/.style={font=\scriptsize, inner sep=1pt},
  Vseg/.style={draw=black, line width=1.6pt},
  faint/.style={draw=black!18, line width=0.6pt},
  alab/.style={font=\scriptsize, inner sep=1pt},
}
\newcommand{\Fl}{plain}
\newcommand{\Ml}{photon}
\newcommand{\Tl}{scalar}
\newenvironment{fd}{\begin{tikzpicture}[baseline=(current bounding box.center)]\begin{feynman}}{\end{feynman}\end{tikzpicture}}
\newcommand{\Rr}{1.1}
\newcommand{\Yarcs}[1]{%
  \draw[#1] (82:\Rr) arc[start angle=82, end angle=38, radius=\Rr];
  \draw[#1] (-38:\Rr) arc[start angle=-38, end angle=-82, radius=\Rr];
  \draw[#1] (-158:\Rr) arc[start angle=-158, end angle=-202, radius=\Rr];}
\newcommand{\Aarcs}[1]{%
  \draw[#1] (22:\Rr) arc[start angle=22, end angle=-22, radius=\Rr];
  \draw[#1] (-98:\Rr) arc[start angle=-98, end angle=-142, radius=\Rr];
  \draw[#1] (142:\Rr) arc[start angle=142, end angle=98, radius=\Rr];}
\newcommand{\Pchords}[1]{%
  \draw[#1] (22:\Rr) to[bend right=55] (-22:\Rr);
  \draw[#1] (-98:\Rr) to[bend right=55] (-142:\Rr);
  \draw[#1] (142:\Rr) to[bend right=55] (98:\Rr);}
\newcommand{\Qchords}[1]{%
  \draw[#1] (82:\Rr) -- (-82:\Rr); \draw[#1] (38:\Rr) -- (-158:\Rr); \draw[#1] (-38:\Rr) -- (158:\Rr);}

\newcommand{\EndsEmphBlue}{%
  \foreach \a in {82,38,-38,-82,-158,158} \fill[colc] (\a:\Rr) circle (1.2pt);
  \foreach \a in {22,-22,-98,-142,142,98} \fill[rowc] (\a:\Rr) circle (1.5pt);}
\newcommand{\EndsEmphOrange}{%
  \foreach \a in {82,38,-38,-82,-158,158} \fill[colc] (\a:\Rr) circle (1.5pt);
  \foreach \a in {22,-22,-98,-142,142,98} \fill[rowc] (\a:\Rr) circle (1.2pt);}

\usepackage[
    textwidth=2cm, 
    ]{todonotes}
\usepackage{tikz}
\usetikzlibrary{external}
\usepackage{ifthen}
\newcounter{todocounter}

\colorlet{lhcolor}{green!40!white}

\newcommand{\lhinline}[2][]{\tikzexternaldisable
  \ifthenelse { \equal {#1} {} }
    { \def\temp {#2} }  
    { \def\temp {#1} }   
  \refstepcounter{todocounter}\todo[color=lhcolor,inline,caption={\textbf{\thetodocounter. LH} \temp}]{\textbf{\thetodocounter. LH:} #2}{}\tikzexternalenable}
\newcommand{\lhblock}[2][{}]{\tikzexternaldisable
  \ifthenelse { \equal {#1} {} }
  { \def\templist {\emph{block comment}}
    \def\tempheader {}}  
  { \def\templist {#1}
    \def\tempheader {#1}}   
  \refstepcounter{todocounter}\todo[color=lhcolor,inline,caption={\textbf{\thetodocounter. LH} \templist}]{\textbf{\thetodocounter. LH: \tempheader}\\\begin{minipage}{\textwidth}#2\end{minipage}}{}\tikzexternalenable}

\colorlet{mgcolor}{blue!20!white}

\newcommand{\mginline}[2][]{\tikzexternaldisable
  \ifthenelse { \equal {#1} {} }
    { \def\temp {#2} }  
    { \def\temp {#1} }   
  \refstepcounter{todocounter}\todo[color=mgcolor,inline,caption={\textbf{\thetodocounter. MG} \temp}]{\textbf{\thetodocounter. MG:} #2}{}\tikzexternalenable}
\newcommand{\mgblock}[2][{}]{\tikzexternaldisable
  \ifthenelse { \equal {#1} {} }
  { \def\templist {\emph{block comment}}
    \def\tempheader {}}  
  { \def\templist {#1}
    \def\tempheader {#1}}   
  \refstepcounter{todocounter}\todo[color=mgcolor,inline,caption={\textbf{\thetodocounter. MG} \templist}]{\textbf{\thetodocounter. MG: \tempheader}\\\begin{minipage}{\textwidth}#2\end{minipage}}{}\tikzexternalenable}

\colorlet{mdcolor}{yellow!40!white}

\newcommand{\mdinline}[2][]{\tikzexternaldisable
  \ifthenelse { \equal {#1} {} }
    { \def\temp {#2} }  
    { \def\temp {#1} }   
  \refstepcounter{todocounter}\todo[color=mdcolor,inline,caption={\textbf{\thetodocounter. MD} \temp}]{\textbf{\thetodocounter. MD:} #2}{}\tikzexternalenable}
\newcommand{\mdblock}[2][{}]{\tikzexternaldisable
  \ifthenelse { \equal {#1} {} }
  { \def\templist {\emph{block comment}}
    \def\tempheader {}}  
  { \def\templist {#1}
    \def\tempheader {#1}}   
  \refstepcounter{todocounter}\todo[color=mdcolor,inline,caption={\textbf{\thetodocounter. MD} \templist}]{\textbf{\thetodocounter. MD: \tempheader}\\\begin{minipage}{\textwidth}#2\end{minipage}}{}\tikzexternalenable}

\usepackage{thmtools,thm-restate}

\icmltitlerunning{Neural Scaling Laws in
Quadratic Neural Networks}

\begin{document}
\newpage
\twocolumn[
  \icmltitle{Neural Scaling Laws and Feature Learning in\\ 
Quadratic Neural Networks}

\author{%
  Max Guillen\\
  Department of Mathematical Sciences\\
  Chalmers University of Technology\\
  University of Gothenburg\\
  SE-412 96 Gothenburg, Sweden \\
  \texttt{maxgui@chalmers.se} \\
  \And
  Jan E.\ Gerken\\
  Department of Mathematical Sciences\\
  Chalmers University of Technology\\
  University of Gothenburg\\
  SE-412 96 Gothenburg, Sweden \\
  \texttt{gerken@chalmers.se}
}



  \icmlsetsymbol{equal}{*}

  \begin{icmlauthorlist}
    \icmlauthor{Miaowen Dong}{equal,yyy}
    \icmlauthor{Longde Huang}{equal,yyy}
    \icmlauthor{Max Guillen}{yyy}
  \end{icmlauthorlist}

  \icmlaffiliation{yyy}{Department of Mathematical Sciences, Chalmers University of Technology, University of Gothenburg, SE-412 96 Gothenburg, Sweden}

  \icmlcorrespondingauthor{Miaowen Dong}{miaowen@chalmers.se}
  \icmlcorrespondingauthor{Longde Huang}{longde@chalmers.se}
  \icmlcorrespondingauthor{Max Guillen}{maxgui@chalmers.se}
  \icmlkeywords{Quadratic Neural Networks, Feature Learning, Neural Scaling Laws}

  \vskip 0.3in
]



\printAffiliationsAndNotice{}  

\begin{abstract}
Solvable random-feature models reproduce the power-law scaling of the test loss with model size $N$ and dataset size $T$, but they are linear in their parameters, so their features cannot change during training. We study the simplest extension that learns features: a quadratic random-feature model, in which a random meta-feature adds a term quadratic in the parameters and lets the effective features adapt to the data. To compute its test loss we introduce a diagrammatic framework for random-matrix averages, complementary to that of Maloney, Roberts and Sully, and derive the leading feature-learning correction in closed form. For clean labels, feature learning changes the prefactor of the scaling law but not its exponents; whether it helps or hurts depends on the ratio $T/N$, the spectral decay of the data and the choice of meta-feature, and it can make parameters and data no longer interchangeable. Numerical experiments confirm these predictions, which carry over to real images: on MNIST and CIFAR-10, the correction matches that of Gaussian inputs with the same covariance.
\end{abstract}
\section{Introduction}
\label{sec:intro}

Across many domains of machine learning, the test loss of large neural networks decreases as a power law in the number of parameters, the amount of data and the compute spent on training~\citep{hestness2017deep,kaplan2020scaling,hoffmann2022training}. A body of work explains the exponents of these laws with solvable models in which a linear predictor is trained on random features of data whose covariance spectrum decays as a power law~\citep{bahri2024explaining,maloney2022solvable,paquette2024phases,lin2024scaling,atanasov2024scaling}. In the model of \citet{maloney2022solvable} (MRS), inputs $x\in\mathbb R^M$ with spectrum $\lambda_I\propto I^{-(1+\alpha)}$ are mapped to $N$ random features and a linear head is fit to $T$ samples,
\begin{equation}
  z(x;\theta) = \theta^\top \phi(x), \qquad \phi(x) = u\,x,
  \label{eq:intro-linear}
\end{equation}
with a random projection $u\in\mathbb R^{N\times M}$. For clean labels its test loss decays as $\min(N,T)^{-\alpha}$ and is symmetric under exchanging $N$ and $T$: parameters and data are interchangeable resources.

Because \eqref{eq:intro-linear} is linear in $\theta$, its features $\phi(x)$ are fixed. This is the lazy regime of wide networks~\citep{jacot2018neural,chizat2019lazy}, whereas trained networks learn features. Feature learning is often credited for the advantage of networks over kernels, but it is not obvious that it always helps, and empirical scaling laws assign different exponents to parameters and data~\citep{kaplan2020scaling,hoffmann2022training}, unlike \eqref{eq:intro-linear}. We therefore ask three questions about the leading effect of feature learning on the scaling law: \textbf{(Q1)}~does it change the exponents? \textbf{(Q2)}~when does it help, and when does it hurt? \textbf{(Q3)}~does it break the symmetry between $N$ and $T$?

We answer them in the simplest extension of \eqref{eq:intro-linear} that learns features, the quadratic random-feature model
\begin{equation}
  z(x;\theta) = \theta^{\top}\phi(x) + \frac{\kappa}{2}\,\theta^{\top}\psi(x)\,\theta ,
  \label{eq:intro-quadratic}
\end{equation}
where the \emph{meta-feature} $\psi(x)$ is a random symmetric $N\times N$ matrix, linear in $x$, that plays the role of the Hessian of the network output, as in the neural quadratic models of \citet{meltzer2025catapult}. The effective features $\partial z/\partial\theta = \phi(x)+\kappa\,\psi(x)\,\theta$ now depend on the trained parameters, so the model learns features. The coupling $\kappa\propto 1/s$ is set by the output scale $s$ that controls lazy training~\citep{chizat2019lazy}, and $\kappa=0$ recovers \eqref{eq:intro-linear}. We train the student on $T$ samples by minimizing the squared loss with a ridge penalty $\tfrac{\gamma}{2}\|\theta\|^2$. The expected test loss is even in $\kappa$,
\begin{equation}
  \langle L\rangle = \langle L_0\rangle\,\bigl(1+\kappa^2 F\bigr) + O(\kappa^4),
  \label{eq:intro-F}
\end{equation}
where $\langle\cdot\rangle$ averages over the data, the features, the meta-features and the label noise, $\langle L_0\rangle$ is the loss of the linear model, and $F$ is the relative correction: feature learning helps if $F<0$ and hurts if $F>0$. We compute $F$ for two meta-features. In the $\mathrm{Id}$-model, $\psi$ is Gaussian and independent of the features; in the $\Omega$-model, it is built from the same projection $u$ as the features and inherits their covariance. We also give the teacher a quadratic term of the same form, to ask how much of a nonlinear target the student can capture.

Computing $F$ requires averages of products of many random matrices, beyond the deterministic equivalents that suffice for the linear model. We introduce a diagrammatic framework for these averages: after Wick contraction of the Gaussian variables and a Weingarten expansion of the averages over random eigenvectors, every term is a graph whose order in $N$ is read off from its Euler characteristic. With it we obtain $F$ in closed form in the ridgeless limit $\gamma\to0^+$, at large $M$ and then at large $N$ and $T$ with $\tau=T/N$ fixed, both in the underparameterized regime ($\tau>1$), where the student is the least-squares fit, and in the overparameterized regime ($\tau<1$), where it is the minimum-norm interpolant. As an independent check, we rederive these results with the techniques of MRS (Appendix~\ref{L2:app}). In the experiments we also tune the ridge to its optimal value $\gamma^\star$, which minimizes the test loss of the linear model.

\begin{figure*}[t]
    \centering
    \includegraphics[width=\textwidth]{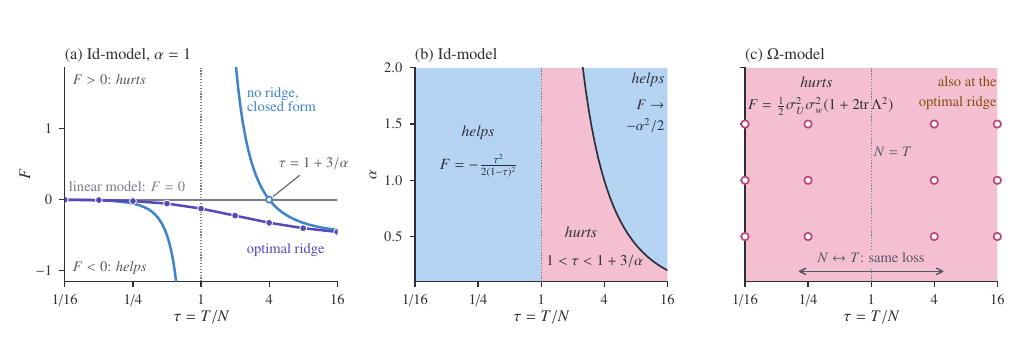}
   \caption{Feature learning changes the prefactor of the scaling law, not its exponents (clean labels). $F$ is the relative change of the test loss, Eq.~\eqref{eq:intro-F}: feature learning helps if $F<0$ and hurts if $F>0$. (a)~$\mathrm{Id}$-model at $\alpha=1$, against $\tau=T/N$: without ridge, $F$ changes sign at $\tau=1$ and at $\tau=1+3/\alpha$; with an optimally tuned ridge it is negative at every $\tau$. (b)~$\mathrm{Id}$-model without ridge, in the $(\tau,\alpha)$ plane: feature learning helps (blue) for $\tau<1$ and for $\tau>1+3/\alpha$ and hurts (rose) for $1<\tau<1+3/\alpha$, so $N$ and $T$ are no longer interchangeable. (c)~$\Omega$-model: feature learning hurts at every $\tau$ and $\alpha$, by an amount independent of $\tau$, and $N$ and $T$ remain interchangeable.}
    \label{fig:summary2}
\end{figure*}

\paragraph{Contributions.}
\begin{itemize}[leftmargin=*]
  \item \textbf{A diagrammatic method for feature-learning corrections.} A symbolic algorithm enumerates all diagrams and returns the leading coefficients in closed form. It is not specific to our model: it computes large-$N$ averages of products of Gaussian and Wishart matrices, to which the test loss of random-feature models reduces. At $\kappa=0$ it reproduces MRS.

  \item \textbf{Feature learning changes the prefactor, not the exponents (Q1).} For clean labels, $F$ depends on $N$ and $T$ only through $\tau$, in both models, so the scaling exponents are those of the linear model.

   \item \textbf{Whether it helps, and whether $N$ and $T$ remain interchangeable, depends on the meta-feature (Q2, Q3).} In the $\mathrm{Id}$-model, feature learning helps in the overparameterized regime ($\tau<1$) and for $\tau>1+3/\alpha$, and hurts in between, so the symmetry between $N$ and $T$ is broken (Figure~\ref{fig:summary2}). In the $\Omega$-model it raises the loss by a factor independent of $N$ and $T$, and the symmetry is preserved. When the teacher carries the same quadratic term with coupling $\bar\kappa$, the student helps whenever its coupling has the same sign as $\bar\kappa$ and is not too large, and for clean labels it does best at $\kappa=\bar\kappa$, where it recovers the teacher's quadratic term.
   
\item \textbf{Experiments.} Exact finite-size numerics and trained students confirm the answers to Q1--Q3: $F$ is independent of size for clean labels, it changes sign where the theory predicts, and the $N$--$T$ symmetry is broken in the $\mathrm{Id}$-model and preserved in the $\Omega$-model. The theory also carries over to real data. On MNIST~\citep{lecun1998gradient} and CIFAR-10~\citep{krizhevsky2009learningML}, the correction for real images matches that of Gaussian inputs with the same covariance, and real labels break the $N$--$T$ symmetry even in the $\Omega$-model, as Theorem~\ref{thm:correlated} predicts for noisy labels. Going beyond the theory, we find that with an optimally tuned ridge feature learning in the $\mathrm{Id}$-model helps at every $\tau$ and shifts the compute-optimal split toward more data.
\end{itemize}

\section{Related Work}
\paragraph{Solvable models of scaling laws.}
Our starting point is the linear random-feature model of \citet{maloney2022solvable}, who compute the test loss with diagrammatic random-matrix techniques and find a leading-order loss that is symmetric under $N\leftrightarrow T$. \citet{zhang2025neural} extends their solution to finite ridge, where the loss remains symmetric for clean labels. The same model and related linear settings have been analyzed with other techniques~\citep{bahri2024explaining,paquette2024phases,lin2024scaling,atanasov2024scaling}. In linear models, an asymmetry between $N$ and $T$ can arise from the implicit regularization of the optimizer~\citep{lin2024scaling}. All of these models are linear in the parameters. We add the minimal nonlinearity, a quadratic term built from meta-features, and ask whether it changes the exponents, the sign of the effect and the $N$--$T$ symmetry.

\paragraph{Beyond the lazy regime.}
In the infinite-width limit of the neural tangent kernel (NTK) parametrization, and more generally in the lazy-training regime, a network is linear in its parameters and training reduces to kernel regression~\citep{jacot2018neural,lee2019wide,chizat2019lazy}. At finite width the leading departure from this regime is governed by the differential of the NTK~\citep{dyer2020asymptotics,huang2020dynamics,roberts2022principles}, and quadratic models in the parameters capture it at the level of the Hessian of the network output~\citep{meltzer2025catapult}. We bring this leading correction into the solvable setting of scaling laws, with power-law data and random features.

\paragraph{Feature learning and scaling laws.}
\citet{bordelon2024feature} study a solvable model beyond the kernel limit, a network on power-law features whose hidden layer is trained in the mean-field (rich) parametrization, and derive the dynamics with dynamical mean-field theory. They find that feature learning leaves the exponents unchanged for targets in the reproducing kernel Hilbert space of the initial kernel, and improves the exponent in training time for harder targets. Our approach is complementary: we solve for the trained solution at finite $N$ and $T$, which gives not only the exponents but the prefactor, the sign of the correction and its dependence on $T/N$. 
\citet{defilippis2026scaling} derive scaling laws and spectra for shallow networks with quadratic activation in the feature-learning regime. Their network is quadratic in the input and linear in the matrix $W^\top W$, which maps learning onto matrix compressed sensing. Our model is the opposite: linear in the input and quadratic in the parameters, with the random-feature structure of \citet{maloney2022solvable} kept intact.

\section{Problem Setting}
\subsection{The linear random-feature model}\label{sec:teacher_student_setup}
We start from the linear random-feature model of \citet{maloney2022solvable}. Latent inputs are Gaussian, $x\sim\mathcal N(0,\Lambda)$ in $\mathbb R^M$, with power-law spectrum $\lambda_I=\lambda_+I^{-(1+\alpha)}$. For simplicity, we choose $\lambda_+$ such that $\operatorname{tr}\Lambda=1$. With $T$ training inputs $X\in\mathbb R^{M\times T}$, the features are random projections $\Phi=uX\in\mathbb R^{N\times T}$, $u_{jI}\sim\mathcal N(0,\sigma_u^2)$. Teacher and student are
\begin{equation}
    y=X^\top w,\qquad z=\Phi^\top\theta,\qquad w\sim\mathcal N(0,\sigma_w^2I_M),
\end{equation}
and the student minimizes $\mathcal L_{\rm train}=\tfrac12\|y+\epsilon-z\|^2+\tfrac\gamma2\|\theta\|^2$, $\epsilon\sim\mathcal N(0,\sigma_\epsilon^2I_T)$, with minimizer $\theta^\ast=q\Phi(y+\epsilon)$, $q=(\Phi\Phi^\top+\gamma I_N)^{-1}$. The test loss against the noiseless teacher is
\begin{equation}\label{generalization_error_linear}
    \langle\mathcal L_{\rm test}\rangle=\frac1{2\widehat T}\bigl\langle\|\widehat X^\top w-\widehat\Phi^\top\theta^\ast\|^2\bigr\rangle ,
\end{equation}
with test inputs $\widehat X$ and $\widehat\Phi=u\widehat X$. Here and throughout, the angular brackets $\langle\cdot\rangle$ denotes taking expectations over all random variables. In the ridgeless limit $\gamma\to0^+$ and for $1\ll N,T\ll M$, \citet{maloney2022solvable} obtain $\langle\mathcal L_{\rm test}\rangle=\mathcal L_w+\mathcal L_\epsilon$ with, as $M\to\infty$,
\begin{align}\label{eq:Linear_Minf}
    \mathcal L_w=\frac{\sigma_w^2\lambda_+k}{2|N-T|}\begin{cases}
       NT^{-\alpha}, & T<N,\\[4pt]
       TN^{-\alpha}, & T>N,
    \end{cases},
\end{align}
\begin{align}
    \mathcal L_\epsilon=\frac{\sigma_\epsilon^2}{2}
    \begin{cases}
        \alpha+\dfrac{T}{N-T}, & T<N,\\[4pt]
        \dfrac{N}{T-N}, & T>N,
    \end{cases}
\end{align}
where $k=\bigl[\frac{\pi/(1+\alpha)}{\sin(\pi/(1+\alpha))}\bigr]^{1+\alpha}$. For noiseless labels ($\sigma_\epsilon = 0$) the loss is symmetric under $N \leftrightarrow T$: parameters and data are interchangeable resources. With label noise, the term $\alpha$ in $\mathcal L_\epsilon$ breaks this symmetry.


Since $\frac{\partial z_\alpha}{\partial\theta_i} = \Phi_{i\alpha}$, the features of this linear model are fixed during training and therefore cannot capture effects from feature learning. We therefore introduce a quadratic model, the simplest extension in which the features evolve during training, and study how it modifies the scaling-law curves.

\subsection{The quadratic random-feature model}\label{sec:qnns}
To each sample we attach a symmetric \emph{meta-feature} matrix, linear in the input,
\begin{equation}\label{eq:qnn-meta-feature}
    \psi_\alpha=\sum_{K=1}^{M}X_{K\alpha}\,U^K\in\mathrm{Sym}(N),
\end{equation}
and add a quadratic term to the student,
\begin{equation}\label{eq:qnn-student}
    z=\Phi^\top\theta+\frac\kappa2\Psi(\theta,\theta),\qquad \Psi(\theta,\theta)_\alpha:=\theta^\top\psi_\alpha\theta ,
\end{equation}
with a small coupling $\kappa\ll1$ independent of $N,T$. The effective features $\partial z_\alpha/\partial\theta=\Phi_{\cdot\alpha}+\kappa\,\psi_\alpha\theta$ now evolve during training, representing the simplest form of feature learning. 

Depending on the conditional distribution of $U\mid u$, we consider two models. 
In both, the $U^K$ are centered Gaussian and independent of $w$ and $\epsilon$, with conditional covariance
\begin{equation}\label{eq:U-cov}
    \bigl\langle U^K_{ij}\,U^{K'}_{i'j'}\bigm| u\bigr\rangle=\sigma_U^2\,\delta^{KK'}\bigl(G_{ii'}G_{jj'}+G_{ij'}G_{ji'}\bigr).
\end{equation}
\begin{itemize}
    \item \emph{$\mathrm{Id}$-model}: $G=I_N$. The $U^K$ are independent of $u$, so the meta-feature is intrinsic to the student and carries no information about its features.
    \item \emph{$\Omega$-model}: $G=\Omega$, where $\Omega=u\Lambda u^\top$ is the covariance of the features. This is realized by
    \begin{equation}\label{eq:U-Omega}
        U^K=u\,\mathcal U^K u^\top,
    \end{equation}
    where $\mathcal U^K\in\mathrm{Sym}(M)$ is a symmetric Gaussian matrix independent of $u$, with covariance
    \begin{equation}
        \bigl\langle\mathcal U^K_{IJ}\,\mathcal U^{K'}_{I'J'}\bigr\rangle=\sigma_U^2\,\delta^{KK'}\bigl(\Lambda_{II'}\Lambda_{JJ'}+\Lambda_{IJ'}\Lambda_{JI'}\bigr).
    \end{equation}
    The meta-feature then shares the $u$ matrix with the features, which serves as a Gaussian projection from the latent space $\mathbb R^M$ to $\mathbb R^N$. 
\end{itemize}

We also consider a nonlinear teacher, with a quadratic term built from the latent tensor of the $\Omega$-model,
\begin{equation}
  y_\alpha = x_\alpha^\top w + \frac{\bar\kappa}{2}\, w^\top \bar{\mathcal U}(x_\alpha)\, w,
  \qquad \bar{\mathcal U}(x) = \textstyle\sum_K x_K\, \mathcal U^K ,
  \label{eq:teacher}
\end{equation}
where $\bar\kappa$ measures how far the target is from linear. The $\Omega$-model student's meta-feature is then the teacher's, projected with $u$ (Appendix~\ref{app:teacher-metafeature}).

\paragraph{Training and test loss.} The student minimizes the same $\mathcal L_{\rm train}$ and is evaluated on the test loss
\begin{equation}\label{generalization_error_quad}
    \langle\mathcal L_{\rm test}\rangle=\frac1{2\widehat T}\bigl\langle\|\widehat X^\top w-\widehat\Phi^\top\theta^\ast - \frac\kappa 2\widehat\Psi(\theta^\ast,\theta^\ast)\|^2\bigr\rangle .
\end{equation}
Expanding the minimizer as $\theta^\ast=\sum_n\kappa^n\theta^{(n)}$ and the stationarity condition $\nabla \mathcal L_{\mathrm{train}}=0$ as $\sum_n\kappa^n\mathcal G_n=0$, each order gives $\mathcal G_n=q^{-1}\theta^{(n)}-\mathcal S_n=0$, where $\mathcal S_n$ depends only on lower orders. Hence $\theta^{(0)}$ is the linear solution and $\theta^{(n)}=q\,\mathcal S_n$ follows recursively (Appendix~\ref{sssec:step1}). 

We substitute $\theta^\ast$ into Eq.~\eqref{generalization_error_quad}. Since odd moments of the meta-features vanish in either case, the test loss~\eqref{generalization_error_quad} expands as
\begin{equation}\label{eq:fl-expansion}
    \langle\mathcal L_{\rm test}\rangle=\langle L_0\rangle\bigl[1+\kappa^2F\bigr]+O(\kappa^4),\qquad F:=\frac{\langle L_2\rangle}{\langle L_0\rangle},
\end{equation}
with $\langle L_0\rangle$ the linear loss~\eqref{eq:Linear_Minf}. Our goal is to compute $\langle L_2\rangle $, or equivalently $F$, for $M\to\infty$ in the ridgeless limit.

\paragraph{Questions.} With $\tau=T/N$, we ask:
\begin{enumerate}
    \item[\textbf{Q1.}] \emph{Order.} When is $F(N,\tau N)=F(\tau)$, so that feature learning changes the prefactor but not the exponent of the scaling law?
    \item[\textbf{Q2.}] \emph{Sign.} When is $F<0$, i.e.\ when does feature learning lower the test loss?
    \item[\textbf{Q3.}] \emph{Symmetry.} When does feature learning break the $N\leftrightarrow T$ symmetry of the noiseless linear loss, i.e.\ when is $F(\tau)/F(1/\tau)\not\equiv1$?
\end{enumerate}
\section{Theoretical Framework and Results}\label{sec:theory}
We compute the expected test loss order by order in $\kappa$ in the ridgeless limit $\gamma\to0^+$. At order $\kappa^0$ we recover the linear loss $\langle L_0\rangle$ of~\citet{maloney2022solvable}; at order $\kappa^2$ we obtain $\langle L_2\rangle$ in closed form, and hence $F=\langle L_2\rangle/\langle L_0\rangle$, which answers Q1--Q3.

\subsection{Ridgeless limit and minimum-norm solution}\label{ssec:ridgeless}
\citet{maloney2022solvable} compute the test loss at finite $\gamma$ and then let $\gamma\to0^+$. We instead take the limit in the training problem. For $N<T$, $\Phi\Phi^\top$ is invertible and the limit is the least-squares solution. For $N>T$ the constraints $z=y+\epsilon$ can be met, and the limit is the minimum-norm interpolant
\begin{equation}\label{eq:minnorm}
    \min_\theta\ \tfrac12\|\theta\|^2\quad\text{s.t.}\quad z(\theta)=y+\epsilon .
\end{equation}
Order by order in $\kappa$, the ridge solution converges to these solutions, so the limits in $\gamma$ and $\kappa$ commute. Therefore, this is equivalent to the settings of~\citet{maloney2022solvable}, and gives the same result for order $\kappa^0$. We therefore set $\gamma=0$ from the start, which replaces the resolvents $(\Phi\Phi^\top+\gamma I_N)^{-1}$ and $(\Phi^\top\Phi+\gamma I_T)^{-1}$ by $q=(\Phi\Phi^\top)^{-1}$ and $Q=(\Phi^\top\Phi)^{-1}$.

\subsection{Three averages}\label{ssec:averages}
We focus on $N<T$; the case $N>T$ follows by a dual decomposition (Appendix~\ref{sec:overparam}). Conditionally on $u$, we decompose the input $x$ into a feature-determined part and an feature-independent residual,
\begin{equation*}
    x=C\phi+x_\perp,\ C=\Lambda u^\top\Omega^{-1},\ \phi\sim \mathcal N(0,\Omega),\  x_\perp\sim\mathcal N(0,\Lambda_\perp),
\end{equation*}
with $\Omega=u\Lambda u^\top$ and $\Lambda_\perp=\Lambda-\Lambda u^\top\Omega^{-1}u\Lambda$. On the training set $X=C\Phi+X_\perp$, so the labels become a linear function of the features plus the independent effective noise $X_\perp^\top w$. After this substitution, $L_2$ is a polynomial in (i) Gaussian variables that are independent of $\Phi$ given $u$ — the meta-feature tensor ($U$ or $\mathcal U$), $w$, $\epsilon$, $X_\perp$ — and (ii) $\Phi$ and $q$, with coefficients depending on $u$ through $\Omega$, $C$, $\Lambda_\perp$. Hence
\begin{equation}\label{eq:three-steps}
    \langle L_2\rangle=\langle\,\langle\,\underbrace{\langle L_2\mid u,\Phi\rangle_{U,\mathcal{U},w,\epsilon,X_\perp}}_{\rm Step\ I}\underbrace{\mid u\rangle_{\Phi}}_{\rm Step\ II}\underbrace{\rangle_u}_{\rm Step\ III}
\end{equation}
Step~I is a Gaussian (Wick) average (Appendix~\ref{sssec:step2}); Step~III replaces the $u$-dependent traces by deterministic equivalents (Appendix~\ref{sssec:step4}). Both are close to~\citet{maloney2022solvable}. The difficulty is Step~II: the linear loss involves only $\operatorname{tr}(\Omega q)$, whereas $L_2$ contains long products of $q$, $\Omega$, $C$ and $\Lambda_\perp$, whose naive expansion has tens of thousands of terms. We now describe a diagrammatic method that keeps only the few that survive as $N\to\infty$.

\subsection{A diagrammatic framework for Step~II}\label{ssec:diagrams}
\paragraph{Decomposing the resolvent.}
Given $u$, $\Phi=\Omega^{1/2}Y$, where $Y\in\mathbb R^{N\times T}$ has i.i.d.\ $\mathcal N(0,1)$ entries. Diagonalizing $YY^\top=V\Upsilon V^\top$,
\begin{equation*}
    q=\Omega^{-1/2}\,V\,\Upsilon^{-1}V^\top\,\Omega^{-1/2}.
\end{equation*}
Since the law of $Y$ is rotation invariant, $V$ is a uniformly random orthogonal matrix, independent of the eigenvalues $\Upsilon$. The average over $\Upsilon$ uses known results (Appendix~\ref{sssec:step3}); the nontrivial part is the average over $V$.

\paragraph{A graph language for random rotations.}
Each term produced by Step~I is a  product of matrix entries; in particular, it turns out to be a product of traces (Appendix~\ref{sssec:step2}). We draw each matrix as a node with one leg per index and join legs that carry the same summed index, so that a trace is a loop:
\begin{equation*}
    \operatorname{tr}(ABC)=\sum_{i,j,k}A_{ij}B_{jk}C_{ki}=\begin{fd}
  \vertex[fx] (q1) at (0,0) {$C$}; \vertex[fx] (O) at (0.6,0.6) {$A$}; \vertex[fx] (q2) at (1.2,0) {$B$};
  \vertex (i) at (0,0.5) {$i$}; \vertex (j) at (1.2,0.5) {$j$}; \vertex (k) at (0.6,-0.2) {$k$};
  \diagram*{ (q1) --[\Fl, bend left=30] (O) --[\Fl, bend left=30] (q2) --[\Fl] (q1) };
\end{fd}
\end{equation*}

After substituting $q$, every trace that depends on $\Phi$ takes the form
\begin{equation*}
 \operatorname{tr}\bigl(V\Upsilon^{k_1}V^\top A_1\cdots V\Upsilon^{k_n}V^\top A_n\bigr) =
 \begin{fd}
      \vertex[Vv] (v1) at ( 90:0.75) {};  \vertex[Vv] (w1) at ( 30:0.75) {};
      \vertex[Vv] (v2) at (-30:0.75) {};  \vertex[Vv] (w2) at (-90:0.75) {};
      \vertex[Vv] (vn) at (-150:0.75) {}; \vertex[Vv] (wn) at (150:0.75) {};
      \node[vlab] at ( 90:1) {$V$};  \node[vlab] at ( 30:1) {$V^{\top}$};
      \node[vlab] at (-30:1) {$V$};  \node[vlab] at (-90:1) {$V^{\top}$};
      \node[vlab] at (-150:1) {$V$}; \node[vlab] at (150:1) {$V^{\top}$};
      \diagram*{
        (v1) --[plain, Yarc, bend left=20, edge label=\scriptsize$\Upsilon^{k_1}$] (w1),
        (w1) --[plain, Aarc, bend left=20, edge label=\scriptsize$A_1$] (v2),
        (v2) --[plain, Yarc, bend left=20, edge label=\scriptsize$\Upsilon^{k_2}$] (w2),
        (w2) --[plain, Aarc, dashed, bend left=20, edge label=\scriptsize$\cdots$] (vn),
        (vn) --[plain, Yarc, bend left=20, edge label=\scriptsize$\Upsilon^{k_n}$] (wn),
        (wn) --[plain, Aarc, bend left=20, edge label=\scriptsize$A_n$] (v1),
      };
    \end{fd}
\end{equation*}
where $k_t\in\mathbb Z$ and the $A_t$ are $u$-dependent matrices. Black nodes are the entries of $V$ and $V^\top$; orange arcs are powers of $\Upsilon$ and blue arcs are the matrices $A_t$. Strictly speaking, each arc carries a node for its matrix; for readability we omit these nodes and draw each $V$-independent matrix as an arc.

The transformation rule of averaging over $V$ is as follows: each black node is broken into a blue end (attached to an $A$-arc) and an orange end (attached to a $\Upsilon$-arc). The blue ends are then paired among themselves and the orange ends among themselves, in all possible ways (Appendix~\ref{sssec:step3}). For $n=3$, a diagram transforms as follows:
\begin{equation*}
    \begin{fd}
        \vertex[Vv] (v1) at ( 90:0.5) {};  \vertex[Vv] (w1) at ( 30:0.5) {};
      \vertex[Vv] (v2) at (-30:0.5) {};  \vertex[Vv] (w2) at (-90:0.5) {};
      \vertex[Vv] (vn) at (-150:0.5) {}; \vertex[Vv] (wn) at (150:0.5) {};

      \diagram*{
        (v1) --[plain, Yarc, bend left=20] (w1),
        (w1) --[plain, Aarc, bend left=20] (v2),
        (v2) --[plain, Yarc, bend left=20] (w2),
        (w2) --[plain, Aarc, bend left=20] (vn),
        (vn) --[plain, Yarc, bend left=20] (wn),
        (wn) --[plain, Aarc, bend left=20] (v1),
      };
    \end{fd}\,\overset{\text{Break}}{\Longrightarrow}\,
    \begin{fd}
  \def\R{0.5}
  \draw[Yarc] (82:\R)   arc[start angle=82,   end angle=38,   radius=\R];
  \draw[Aarc] (22:\R)   arc[start angle=22,   end angle=-22,  radius=\R];
  \draw[Yarc] (-38:\R)  arc[start angle=-38,  end angle=-82,  radius=\R];
  \draw[Aarc] (-98:\R)  arc[start angle=-98,  end angle=-142, radius=\R];
  \draw[Yarc] (-158:\R) arc[start angle=-158, end angle=-202, radius=\R];
  \draw[Aarc] (142:\R)  arc[start angle=142,  end angle=98,   radius=\R];

  \foreach \a in {82,38,-38,-82,-158,158} \fill[colc] (\a:\R) circle (1.3pt);
  \foreach \a in {22,-22,-98,-142,142,98} \fill[rowc] (\a:\R) circle (1.3pt);
\end{fd}
\,\overset{\text{Pair}}{\Longrightarrow}\,
\begin{fd}
      \def\R{0.5}
  \draw[Yarc] (82:\R)   arc[start angle=82,   end angle=38,   radius=\R];
  \draw[Aarc] (22:\R)   arc[start angle=22,   end angle=-22,  radius=\R];
  \draw[Yarc] (-38:\R)  arc[start angle=-38,  end angle=-82,  radius=\R];
  \draw[Aarc] (-98:\R)  arc[start angle=-98,  end angle=-142, radius=\R];
  \draw[Yarc] (-158:\R) arc[start angle=-158, end angle=-202, radius=\R];
  \draw[Aarc] (142:\R)  arc[start angle=142,  end angle=98,   radius=\R];

  \draw[Apair] (22:\R)  to[bend right=55] (-22:\R);
  \draw[Apair] (-98:\R) to[bend right=55] (-142:\R);
  \draw[Apair] (142:\R) to[bend right=55] (98:\R);
  \draw[Ypair] (82:\R)  -- (-82:\R);
  \draw[Ypair] (38:\R)  -- (-158:\R);
  \draw[Ypair] (-38:\R) -- (158:\R);
  \foreach \a in {82,38,-38,-82,-158,158} \fill[colc] (\a:\R) circle (1.3pt);
  \foreach \a in {22,-22,-98,-142,142,98} \fill[rowc] (\a:\R) circle (1.3pt);
\end{fd} +
\begin{fd}
      \def\R{0.5}
  \draw[Yarc] (82:\R)   arc[start angle=82,   end angle=38,   radius=\R];
  \draw[Aarc] (22:\R)   arc[start angle=22,   end angle=-22,  radius=\R];
  \draw[Yarc] (-38:\R)  arc[start angle=-38,  end angle=-82,  radius=\R];
  \draw[Aarc] (-98:\R)  arc[start angle=-98,  end angle=-142, radius=\R];
  \draw[Yarc] (-158:\R) arc[start angle=-158, end angle=-202, radius=\R];
  \draw[Aarc] (142:\R)  arc[start angle=142,  end angle=98,   radius=\R];

  \draw[Apair] (22:\R)  to[bend left=55] (98:\R);
  \draw[Apair] (-98:\R) to[bend right=55] (-142:\R);
  \draw[Apair] (142:\R) to (-22:\R);
  \draw[Ypair] (38:\R)  to[bend left=55] (82:\R);
  \draw[Ypair] (-38:\R)  to[bend right=55] (-82:\R);
  \draw[Ypair] (158:\R) to[bend left=55] (-158:\R);
  \foreach \a in {82,38,-38,-82,-158,158} \fill[colc] (\a:\R) circle (1.3pt);
  \foreach \a in {22,-22,-98,-142,142,98} \fill[rowc] (\a:\R) circle (1.3pt);
\end{fd} +\cdots
\end{equation*}
We thus deduce from the diagram that every resulting loop contains either only $A$'s or only $\Upsilon$'s (Lemma~\ref{lem:separation}), but never a mixture of $A$'s and $\Upsilon$'s. More importantly, it turns out that the order in $N$ of each term is fixed by the topology of its graph: the leading terms are exactly the \emph{planar} pairings, those whose edges can be drawn inside the circle without crossings (Lemma~\ref{lem:saturation}). In the example, the first pairing is non-planar, since its orange lines cross, and is subleading; the second is planar and contributes at leading order. Step~II thus reduces to enumerating planar pairings, which ultimately leaves $10$--$30$ terms.

The framework applies to the expectation of any polynomial in Gaussian random variables whose coefficients are products of the ridgeless resolvent $q$ (or $Q$ for $N>T$) with deterministic or $u$-dependent matrices. This covers every quantity that arises in a perturbative expansion around linear random-feature regression: higher orders in $\kappa$, other meta-feature covariances, teachers with meta-features, multiple outputs, and other losses.
\begin{algorithm}[t]
  \caption{Leading-order computation of $\langle L_2\rangle$}
  \label{alg:main}
\begin{algorithmic}
  \STATE {\bfseries Input:} regime ($N<T$ or $N>T$), model ($\mathrm{Id}$ or $\Omega$)
  \STATE {\bfseries Output:} $\langle L_2\rangle$ at leading order in $N$
  \STATE Solve for $\theta^{(0)},\theta^{(1)},\theta^{(2)}$ and split $X=C\Phi+X_\perp$
  \STATE Expand $L_2$ into monomials in $(U\text{ or }\mathcal U,\,w,\,\epsilon,\,X_\perp)$ with coefficient matrices in $u$ and $\Phi$
  \FOR{each monomial}
    \STATE Step I: Wick-contract the Gaussian variables into products of traces \hfill (Alg.~\ref{alg:wick})
    \STATE Step II: average over $V$, keeping only planar pairings \hfill (Alg.~\ref{alg:nc})
  \ENDFOR
  \STATE Step III: replace the $u$-traces by deterministic equivalents \hfill (Table~\ref{tab:de})
\end{algorithmic}
\end{algorithm}
\subsection{Results}\label{ssec:theoretical_results}
We implement Algorithm~\ref{alg:main} in Python to calculate the leading order form of $\langle L_2\rangle$. At order $\kappa^0$ it reproduces~\eqref{eq:Linear_Minf}. At order $\kappa^2$, with
\begin{equation*}
    g=\tfrac14\sigma_U^2\sigma_w^4\,k\lambda_+,\qquad
    r=\frac{\sigma_\epsilon^2}{\sigma_w^2k\lambda_+}\,N^{\alpha},\qquad
    \iota=\alpha(\tau-1),
\end{equation*}
it gives the following results, at leading order as $N\to\infty$ with $\tau$ fixed.

\subsubsection{$\mathrm{Id}$-model}
\begin{theorem}\label{thm:uncorrelated}
For the $\mathrm{Id}$-model,
\begin{equation}\label{eq:L2-unc}
    \langle L_2\rangle=g\,N^{-\alpha}
    \begin{cases}
        \dfrac{\tau}{(\tau-1)^3}\,(3+3r-\iota)(1+r+\iota), & \tau>1,\\[3mm]
        -\dfrac{\tau^{2-\alpha}}{(1-\tau)^3}\,(1+r\,\tau^{\alpha})^2, & \tau<1.
    \end{cases}
\end{equation}
\end{theorem}

\begin{corollary}\label{cor:uncorrelated}
For the $\mathrm{Id}$-model with fixed $\sigma_\epsilon$:
\begin{enumerate}
    \item[(Q1)] $F=F(\tau)$ if and only if $\sigma_\epsilon=0$. For $\sigma_\epsilon>0$, $|F|=\Theta(N^{\alpha})$ grows with scale.
    \item[(Q2)] For $\tau<1$, $F<0$. For $\tau>1$, $F<0$ if and only if $\tau>1+3(1+r)/\alpha$, see Fig.~\ref{fig:summary2}.
    \item[(Q3)] For $\sigma_\epsilon=0$ and $\tau>1$, $F(\tau)/F(1/\tau)=(\iota-3)(1+\iota)$, which is never identically $1$: the $N\leftrightarrow T$ symmetry is broken.
\end{enumerate}
\end{corollary}

\subsubsection{$\Omega$-model}
\begin{theorem}\label{thm:correlated}
For the $\Omega$-model, $\langle L_2\rangle=A+B_\epsilon$ with
\begin{equation}\label{eq:L2-cor}
    A=g\,(1+2\operatorname{tr}\Lambda^2)\,N^{-\alpha}
    \begin{cases}
        \dfrac{\tau}{\tau-1}, & \tau>1,\\[3mm]
        \dfrac{\tau^{-\alpha}}{1-\tau}, & \tau<1,
    \end{cases}
\end{equation}
and $B_\epsilon=O(N^{-\alpha})$ is a noise term that vanishes at $\sigma_\epsilon=0$ (Appendix~\ref{app:coeffs}).
\end{theorem}

The noiseless part $A$ is proportional to the linear loss $\mathcal L_w$.

\begin{corollary}\label{cor:correlated}
For the $\Omega$-model with fixed $\sigma_\epsilon$:
\begin{enumerate}
    \item[(Q1)] $F=F(\tau)$ if and only if $\sigma_\epsilon=0$, and then $F=\tfrac12\sigma_U^2\sigma_w^2(1+2\operatorname{tr}\Lambda^2)$ is constant. For $\sigma_\epsilon>0$, $F=O(N^{-\alpha})\to0$.
    \item[(Q2)] For $\tau>1$, $F>0$. For $\tau<1$, $F<0$ if and only if $B_\epsilon<-A$, which is possible only if $\sigma_\epsilon>0$.
    \item[(Q3)] For $\sigma_\epsilon=0$, $F(\tau)/F(1/\tau)=1$: the $N\leftrightarrow T$ symmetry is preserved.
\end{enumerate}
\end{corollary}

For the teacher of Eq.~\eqref{eq:teacher}, the $\Omega$-model student benefits from feature learning when $\kappa$ has the same sign as $\bar\kappa$ and is not too large, optimally at $\kappa^\star=\bar\kappa$ for clean labels and at smaller $\kappa$ for noisy labels with $N<T$ (Appendix~\ref{app:teacher-metafeature}, Theorem~\ref{thm:teacher-mf}).


\section{Experiments}\label{sec:experiments}
We test Corollaries~\ref{cor:uncorrelated} and~\ref{cor:correlated} on synthetic and real data. We compute $F$ at finite size, compare it with the closed forms, and check with trained students that $\kappa^2F$ gives the change of their test loss at small $\kappa$.

\subsection{Synthetic dataset}
\begin{figure}[t]
    \centering
    \includegraphics[width=\linewidth]{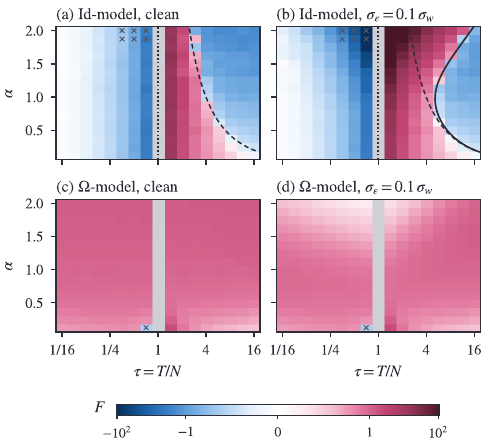}
    \caption{Finite-size numerics against Corollaries~\ref{cor:uncorrelated} and~\ref{cor:correlated} over the $(\tau,\alpha)$ plane without ridge, at $NT=2^{14}$ ($N=128/\sqrt\tau$), $M=2048$ and $\lambda_I\propto I^{-(1+\alpha)}$. Color: $F$ on a symmetric logarithmic scale (rose: feature learning raises the loss; blue: it lowers it); gray: $N=T$. Top: $\mathrm{Id}$-model, exact average over the meta-features, the teacher and the noise, 4 draws of the inputs and features per cell. Bottom: $\Omega$-model, exact average over the meta-features and Monte Carlo over 256 teachers and noise draws, 4 draws per cell. Left: clean labels; right: $\sigma_\epsilon=0.1\,\sigma_w$. Lines: Corollary~\ref{cor:uncorrelated}~(Q2); dotted: $\tau=1$; dashed: $\tau_c=1+3/\alpha$; solid: $\tau=1+3(1+r)/\alpha$ with noise. Crosses: unreliable cells (contour integral close to a pole for the $\mathrm{Id}$-model; draws of both signs for the $\Omega$-model).}
    \label{fig:heatmap}
\end{figure}

We compare the $\mathrm{Id}$-model and the $\Omega$-model for the linear teacher of Section~\ref{sec:teacher_student_setup} over the $(\tau,\alpha)$ plane (Fig.~\ref{fig:heatmap}), then add label noise and, for the $\Omega$-model, the teacher of Eq.~\eqref{eq:teacher}.

\paragraph{Setup.} We use the setting of Sections~\ref{sec:teacher_student_setup} and~\ref{sec:qnns} and train with $\mathcal L_{\rm train}$, either without ridge or at the ridge $\gamma^\star$ that minimizes $L_0$ for each draw of the inputs and features. We then compute $\langle L_0\rangle$ and $F$ of Eq.~\eqref{eq:fl-expansion} at finite $N$, $T$ and $M$ by solving the training problem to order $\kappa^2$, without the large-$N$ limit of the theorems; we call this the exact numerics. We average analytically over the meta-features and the test point, and over the teacher and the noise for the $\mathrm{Id}$-model (Monte Carlo for the $\Omega$-model; Appendix~\ref{app:exp2-methods}).

\paragraph{The closed forms.} Without ridge, the closed forms of Theorems~\ref{thm:uncorrelated} and~\ref{thm:correlated} match the exact numerics. For clean labels and the $\mathrm{Id}$-model they agree to within $7\%$ at the largest sizes; next to the threshold it reaches $15\%$ and shrinks with size (Appendix~\ref{app:exp2-validation}). For clean labels, $F$ changes sign where Corollary~\ref{cor:uncorrelated}~(Q2) predicts, at $\tau=1$ and $\tau_c$, to within $11\%$ in $\tau$ for $\alpha\ge0.5$ (Fig.~\ref{fig:heatmap}a). For smaller $\alpha$ the spectrum decays too slowly to be asymptotic at these sizes, and the sign change predicted at $\tau_c$ lies at $0.54$--$0.84\,\tau_c$. Label noise $\sigma_\epsilon=0.1\,\sigma_w$ moves it to $\tau=1+3(1+r)/\alpha$, and the numerics follow to the same accuracy (Fig.~\ref{fig:heatmap}b). For the $\Omega$-model, $F$ is positive over the whole plane, with and without noise, apart from one unreliable cell (Fig.~\ref{fig:heatmap}c,~d), as Corollary~\ref{cor:correlated}~(Q2) predicts: $F<0$ needs $\tau<1$ and $B_\epsilon<-A$, which at $\sigma_\epsilon=0.1\,\sigma_w$ holds only for $0.99<\tau<1$ (Appendix~\ref{app:exp2-correlated}). In short, the numerics confirm (Q2) of both corollaries.

\begin{figure}[t]
    \centering
    \includegraphics[width=\linewidth]{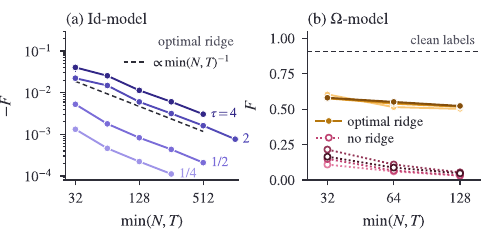}
    \caption{$F$ against $\min(N,T)$ with label noise $\sigma_\epsilon=\sigma_w$, $\alpha=1$, for $\tau=1/4$, $1/2$, $2$ and $4$ (light to dark). (a) $\mathrm{Id}$-model, optimal ridge: the gain $-F$ decays as $\min(N,T)^{-1}$ (dashed; $M=32\max(N,T)$, 8 draws). (b) $\Omega$-model: at the optimal ridge (filled) $F$ stays of order one; without ridge (open) it decays as $\min(N,T)^{-1}$; dashed: clean labels, optimal ridge ($M=8\max(N,T)$, 8 draws).}
    \label{fig:noise}
\end{figure}

\paragraph{Scaling with size.} Table~\ref{tab:cases} summarizes the four cases of label noise and ridge. The numerics confirm (Q1) of both corollaries. With label noise and no ridge, $|F|$ of the $\mathrm{Id}$-model grows with size, from $57$ at $N=32$ to $535$ at $N=256$ ($\alpha=1$, $\tau=2$, $\sigma_\epsilon=\sigma_w$), and that of the $\Omega$-model decays (Fig.~\ref{fig:noise}b). For clean labels at the optimal ridge, which the theorems do not cover, $F$ does not depend on size, so the scaling exponents are unchanged: a fit of $F\propto\min(N,T)^{\delta}$ over $\min(N,T)\ge128$ gives $\delta=0.009\pm0.015$ at $\alpha=1$ (Appendix~\ref{app:exp2-ridge}). Students trained to convergence reproduce $F$ to within $4\%$, up to $\min(N,T)=1024$. The leading order in $\kappa$ is accurate to $5\%$ for $\kappa\lesssim0.14$--$0.31$ at the optimal ridge, but without ridge, where $F$ can be large, only while $\kappa^2|F|\lesssim0.005$--$0.03$ (Appendix~\ref{app:exp2-validation}).

\begin{table}[t]
\caption{The correction $F$ for the linear teacher in the four combinations of label noise and ridge, from the numerics of this section; $s=\min(N,T)$. $F(\tau)$: $F$ depends on $N$ and $T$ only through $\tau=T/N$; symmetric: $F(\tau)=F(1/\tau)$.}
\label{tab:cases}
\centering\small
\setlength{\tabcolsep}{4pt}
\begin{tabular}{@{}>{\raggedright\arraybackslash}p{0.2\linewidth}>{\raggedright\arraybackslash}p{0.4\linewidth}>{\raggedright\arraybackslash}p{0.33\linewidth}@{}}
\toprule
 & $\mathrm{Id}$-model & $\Omega$-model\\
\midrule
clean, $\gamma^\star$ & $F<0$; $F(\tau)$; $F(\tau)/F(1/\tau)\approx\tau^{1+\alpha}$ & $F>0$; $F(\tau)$; symmetric\\ \addlinespace[3pt]
clean, $\gamma\to0^+$ & sign changes at $\tau=1$ and $\tau_c$; $F(\tau)$; asymmetric & $F>0$; $F(\tau)$; symmetric\\ \addlinespace[3pt]
noisy, $\gamma^\star$ & $F<0$; $|F|\propto s^{-1}$ at $\alpha=1$ & $F>0$; of order one\\ \addlinespace[3pt]
noisy, $\gamma\to0^+$ & $|F|\propto s^{\alpha}$ & $F\propto s^{-\alpha}$; $F>0$ except where $B_\epsilon<-A$\\
\bottomrule
\end{tabular}
\end{table}

\begin{figure}[t]
    \centering
    \includegraphics[width=\linewidth]{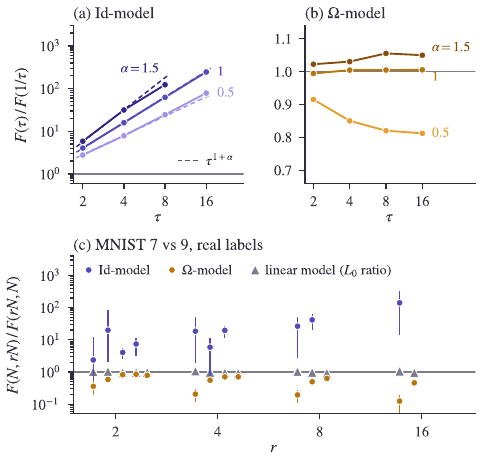}
    \caption{Exchanging $N$ and $T$ at the optimal ridge. (a), (b) Gaussian inputs, clean labels: $F(\tau)/F(1/\tau)$ at $\alpha=0.5$, $1$ and $1.5$ (exact numerics, 8 draws); gray line: the linear model. (a) $\mathrm{Id}$-model; dashed: $\tau^{1+\alpha}$. (b) $\Omega$-model at $\min(N,T)=64$. (c) MNIST 7 vs 9 with real labels (linear features, 32 seeds): $F(N,rN)/F(rN,N)$, and the same ratio of $L_0$ (triangles); points for $N$ or $T=16$ to $256$, offset horizontally by size.}
    \label{fig:swap2}
\end{figure}

\paragraph{Optimal ridge.} For clean labels and an optimally tuned ridge, feature learning always helps the $\mathrm{Id}$-model. We find $F<0$ at every $\tau$ we computed (Table~\ref{tab:exp2-F}), and at large $\tau$ the gain approaches its ridgeless value $-\alpha^2/2$. Since the quadratic student keeps the ridge $\gamma^\star$ of the linear one, retuning it could only lower its loss, so this gain is a lower bound. The ridge does not remove the $N\leftrightarrow T$ asymmetry of Corollary~\ref{cor:uncorrelated}~(Q3). The ratio $F(\tau)/F(1/\tau)$ still grows as a power of $\tau$, with an exponent close to $1+\alpha$ (Fig.~\ref{fig:swap2}a; Appendix~\ref{app:exp2-ridge}). As a result, at fixed compute $C=NT$ the optimal split tilts toward data, $T^\star/N^\star=1+c\,\kappa^2$ with $c=0.25$--$0.84$ for $\alpha=0.5$--$1.5$, while the exponents, $N^\star,T^\star\propto C^{1/2}$, stay the same; at $\kappa=0.3$ the optimum uses $2$--$8\%$ more samples per feature. The $\Omega$-model follows Corollary~\ref{cor:correlated} also at the optimal ridge: at $\alpha=1$ the exact numerics agree with its constant $F$ to within $1\%$ for $\tau$ from $1/16$ to $16$, without ridge and at $\gamma^\star$ (Figs.~\ref{fig:heatmap}c and~\ref{fig:swap2}b); at $\alpha=0.5$ and $1.5$ the finite-size deviations are larger and shrink with size (Appendix~\ref{app:exp2-correlated}). Its $F$ is symmetric, so the compute-optimal split stays at $T^\star=N^\star$.

\paragraph{Label noise.} At $\sigma_\epsilon=\sigma_w$ and $\alpha=1$, label noise removes the gain of the $\mathrm{Id}$-model at large size: at the optimal ridge $-F$ decays as $\min(N,T)^{-1}$ (Fig.~\ref{fig:noise}a; Appendix~\ref{app:exp2-ridge}). For the $\Omega$-model at the optimal ridge, $F$ stays of order one, $0.50$--$0.52$ at $\min(N,T)=128$ for $\tau=1/4$ to $4$ against $0.90$ for clean labels, and nearly symmetric, $F(\tau)/F(1/\tau)=1.00$--$1.04$. Without ridge it decays as $\min(N,T)^{-1}$, as Corollary~\ref{cor:correlated}~(Q1) states (Fig.~\ref{fig:noise}b), and it turns negative where $B_\epsilon<-A$, next to the threshold on the $N>T$ side and at $N\gg T$ for $\alpha\approx2$ (Appendix~\ref{app:exp2-kkbar}).

\paragraph{Teacher with a meta-feature.} For the teacher of Eq.~\eqref{eq:teacher}, feature learning can help the $\Omega$-model. Writing the loss as $L(0,\bar\kappa)\,(1+\kappa^2\bar F)$ (Eq.~\eqref{eq:Fbar-def}), with $L(0,\bar\kappa)$ that of the linear student and $\bar F=F$ at $\bar\kappa=0$, the student helps, $\bar F<0$, for $0<\kappa/\bar\kappa<2\kappa^\star/\bar\kappa$. The loss is smallest at $\kappa^\star$, where it is lower by $G\bar\kappa^2\langle L_0\rangle$ (Eq.~\eqref{eq:exp2-kkbar}). The exact numerics confirm Theorem~\ref{thm:teacher-mf} and answer Q1--Q3 for $G$ (Appendix~\ref{app:exp2-kkbar}). For clean labels at $\alpha=1$ the best student copies the teacher, $\kappa^\star/\bar\kappa=0.98$--$1.01$, and removes the whole cost of the teacher's quadratic term: $G$ matches the constant $F$ of Corollary~\ref{cor:correlated} to $0.2\%$ for $\min(N,T)=64$--$256$, and the gain keeps the $N\leftrightarrow T$ symmetry. Without ridge, label noise moves the optimum as the theorem predicts, makes $G$ decay as $\min(N,T)^{-1}$ and breaks the symmetry. At the optimal ridge the optimum stays at $\kappa^\star\approx\bar\kappa$. Overall, the best student recovers the fraction $\kappa^\star/\bar\kappa$ of the extra loss $\bar\kappa^2\langle L_{02}\rangle$ that a linear student pays; with label noise and no ridge this is only $29$--$36\%$ for $\tau\le1/2$ at $\alpha=1$.

\subsection{Real Datasets}
\label{sec:real_data}
To test the Gaussian assumptions of the theorems, we use CIFAR-10 \citep{krizhevsky2009learningML} and MNIST \citep{lecun1998gradient} images in three steps: real images with the synthetic linear teacher, real labels (MNIST 7 vs 9) with linear features, and real labels with random features $\operatorname{ReLU}(ux)$, whose spectrum differs from that of the images.

\begin{figure}[t]
    \centering
    \includegraphics[width=\linewidth]{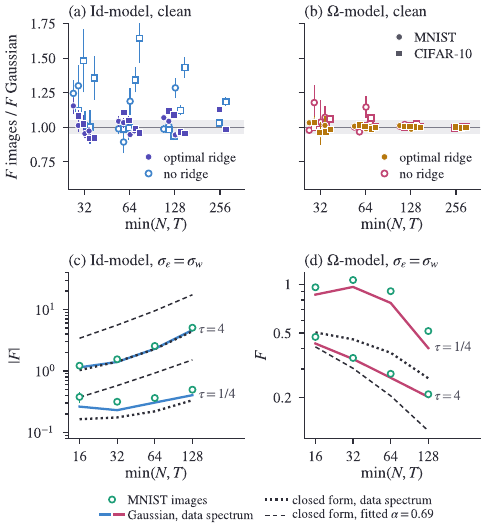}
    \caption{Real images with a synthetic linear teacher. (a), (b) Clean labels: $F$ of MNIST (circles) and CIFAR-10 (squares) images over $F$ of Gaussian inputs with the same covariance, at the optimal ridge (filled) and without ridge (open), for $\tau=1/4$, $1/2$, $2$ and $4$ (offset horizontally), 8--16 draws; band: $\pm5\%$. (a) $\mathrm{Id}$-model; (b) $\Omega$-model. (c), (d) MNIST, label noise $\sigma_\epsilon=\sigma_w$, no ridge: $F$ of the images (circles) and of Gaussian inputs with the data spectrum (solid), against the closed forms with the data spectrum (dotted) and with a fitted power law (dashed). (c) $\mathrm{Id}$-model, $|F|$, Theorem~\ref{thm:uncorrelated}; (d) $\Omega$-model, Theorem~\ref{thm:correlated} for $\tau=4$.}
    \label{fig:real-data2}
\end{figure}

\paragraph{Real inputs, synthetic targets.} With a synthetic linear teacher, images behave like Gaussian inputs with the same covariance. For the $\mathrm{Id}$-model at the optimal ridge, the ratio of $F$ for the images to $F$ for Gaussian inputs is $0.92$--$1.15$ on average over $16$ draws ($1.00$--$1.03$ for $L_0$); without ridge its median is $1.02$ for MNIST and $1.12$ for CIFAR-10 (Fig.~\ref{fig:real-data2}). The relevant quantity is the exact finite-size spectrum of the images. Closed forms evaluated with its local exponent $\alpha_N$ are within a factor $1.0$--$1.3$ of the exact Gaussian values and approach them with size, whereas a globally fitted $\alpha$ can be off by a factor of $4$, because the local exponent near $I\approx N,T$ differs from the fitted one. The $\Omega$-model behaves in the same way. For clean labels the ratio of images to Gaussian inputs is $0.95$--$1.04$ at the optimal ridge and $0.97$--$1.18$ without ridge, and label noise without ridge raises $F$ of the images by up to a factor of $1.43$ (Appendix~\ref{app:exp2-realdata}).

\paragraph{Real labels.} Real labels break the $N\leftrightarrow T$ symmetry even for the $\Omega$-model. On MNIST $7$ vs.\ $9$ (labels $\pm1$, linear features, optimal ridge, $32$ seeds) the linear loss stays nearly symmetric, $L_0(N,rN)/L_0(rN,N)=0.92$--$1.12$. For the $\mathrm{Id}$-model, $F$ is $4$--$42$ times larger when $T=rN$ than when $N=rT$ for most aspect ratios $r>1$, and the ratio grows as $r^p$ with $p=2.1\pm0.3$, against $1+\alpha=1.69$ for Gaussian inputs with the MNIST exponent. For the $\Omega$-model the ratio is below one for every pair, $0.12$--$0.85$, and still $0.71$--$0.85$ for $r=2$ and $4$ at $N\ge64$ (Fig.~\ref{fig:swap2}c; Appendix~\ref{app:exp2-realdata}). Theorem~\ref{thm:correlated} accounts for this: the residual of the real labels around their best linear fit acts as label noise, and the noise term is not symmetric, $B_\epsilon(N,T)\neq B_\epsilon(T,N)$ (Appendix~\ref{app:coeffs}).

\paragraph{Random ReLU features.} Following Fig.~14 of \citet{maloney2022solvable}, we evaluate $\phi=\mathrm{ReLU}(ux)$ on MNIST 7 vs.\ 9 alongside a Gaussian data model whose exponent $\alpha=0.59$ is fitted to the MNIST test loss of the linear student, not to the image spectrum ($\alpha=0.69$, Fig.~\ref{fig:real-data2}). At $\kappa=0.3$, the $\mathrm{Id}$-model student reduces the test loss in both settings, by 1.3--1.9 times more on MNIST at $T\ge1024$, and training realizes 71--88\% of the prediction $\kappa^2F$. The $\Omega$-model student instead raises the test loss, by 1.8\% on MNIST and 0.7\% on the Gaussian data model at $\kappa=0.1$, $N=256$, $T=12\,214$ (Fig.~\ref{fig:relu}). The Gaussian data model gets the sign and the slow decrease with $T$ right, but gives a $2.3$--$2.7$ times smaller change, as its $F$ is $2.6$ times smaller. Overall, the sign and trends of $F$ carry over to real data; its size depends on the exact spectrum, and real labels add label noise.

\section{Conclusion}
A quadratic extension of the MRS model shows that weak feature learning changes the prefactor of neural scaling laws, not their exponents, and that whether it helps, and whether parameters and data remain interchangeable, depends on the meta-feature. Our diagrammatic method computes this correction exactly at leading order; extending it to finite ridge, higher orders in $\kappa$ and training dynamics is left to future work.

\newpage 
\section*{Impact Statement}

This paper presents work whose goal is to advance the field of Machine Learning. There are many potential societal consequences of our work, none which we feel must be specifically highlighted here.
\FloatBarrier

\bibliography{references}
\bibliographystyle{icml2027}

\ifbool{includeapp}{

\newpage
\appendix
\onecolumn

\section{Proofs of the theoretical results}\label{app:derivation}
 
This appendix proves the results of Section~\ref{sec:theory}. It is organized as follows.
\begin{itemize}
    \item Appendix~\ref{app:coeffs}--\ref{sssec:step5} treats $N<T$, and Appendix~\ref{sec:overparam} treats $N>T$ by applying a duality of symbols.
    \item Appendix~\ref{app:coeffs} restates Theorems~\ref{thm:uncorrelated} and~\ref{thm:correlated}, along with the linear test loss obtained with our framework, which coincides with the results of~\citet{maloney2022solvable}.
    \item Appendices~\ref{sssec:step1}--\ref{sssec:step3} describe the stages of Algorithm~\ref{alg:main}: the decomposition into monomials, the diagrammatic Gaussian average and the diagrammatic average over the features.
    \item Appendix~\ref{app:planar} proves Lemma~\ref{lem:saturation}: (a) planar diagrams dominate once the relevant loops are saturated, and (b) these loops are saturated.
    \item Appendix~\ref{sssec:step4} proves Lemma~\ref{lem:de} (deterministic equivalents) and lists the Wishart factors.
    \item Appendix~\ref{sssec:step5} assembles the coefficients and lists the leading diagrams.
\end{itemize}
 
\subsection{Proofs of the main results}\label{app:coeffs}
We restate our main results, with all the coefficients explicitly written.
 
\paragraph{Notation.} We adopt the notation of Section~\ref{ssec:theoretical_results}:
\begin{equation*}
    g=\tfrac14\sigma_U^2\sigma_w^4\,k\lambda_+,\qquad
    r=\frac{\sigma_\epsilon^2}{\sigma_w^2\,k\lambda_+}N^{\alpha},
    \quad\bar\zeta_2:=\frac{\operatorname{tr}\Lambda^2}{(\operatorname{tr}\Lambda)^2}=\operatorname{tr}\Lambda^2,
\end{equation*}
and $\iota=\alpha(\tau-1)$, $\eta=\sigma_\epsilon^2/(\sigma_w^2k\lambda_+)$, so that $r=\eta N^{\alpha}$. As in the main text, $\operatorname{tr}\Lambda=1$. All statements hold at leading order as $N,T\to\infty$ with $\tau =T/N$ fixed and $M\gg N,T$.
 
\begin{proposition}[Linear test loss]\label{prop:L0}
\begin{equation}
    \langle L_0\rangle=\mathcal{L}_w + \mathcal L_\epsilon,
\end{equation}
where
\begin{equation}
    \mathcal L_w=\frac{\sigma_w^2\lambda_+k}{2|N-T|}\begin{cases}
       NT^{-\alpha}, & T<N,\\[4pt]
       TN^{-\alpha}, & T>N,
    \end{cases},\quad 
    \mathcal L_\epsilon=\frac{\sigma_\epsilon^2}{2}
    \begin{cases}
        \alpha+\dfrac{T}{N-T}, & T<N,\\[4pt]
        \dfrac{N}{T-N}, & T>N,
    \end{cases}
\end{equation}
\end{proposition}
 
\begin{theorem}[Theorem~\ref{thm:uncorrelated} with explicit coefficients]\label{thm:uncorrelated-full}
For the $\mathrm{Id}$-model,
\begin{equation}\label{eq:L2-unc}
    \langle L_2\rangle=g\,N^{-\alpha}
    \begin{cases}
        \dfrac{\tau}{(\tau-1)^3}\,(3+3r-\iota)(1+r+\iota), & \tau>1,\\[3mm]
        -\dfrac{\tau^{2-\alpha}}{(1-\tau)^3}\,(1+r\,\tau^{\alpha})^2, & \tau<1.
    \end{cases}
\end{equation}
Explicitly, when $N<T$,
\begin{equation}
\langle L_2\rangle=\frac{\sigma_U^2\,T\,N^{-\alpha}k\lambda_+}{4(T-N)^3}
\Bigl[\bigl(3N-\alpha(T-N)\bigr)\sigma_w^2+3\frac{\sigma_\epsilon^2N^{1+\alpha}}{k\lambda_+}\Bigr]
\Bigl[\bigl(N+\alpha(T-N)\bigr)\sigma_w^2+\frac{\sigma_\epsilon^2N^{1+\alpha}}{k\lambda_+}\Bigr].
\end{equation}
When $N>T$,
\begin{equation}
    \langle L_2\rangle=-\frac{\sigma_U^2k\lambda_+\,N\,T^{2-\alpha}}{4(N-T)^3}\bigl(\sigma_w^2+\frac{\sigma_\epsilon^2T^{\alpha}}{k\lambda_+}\bigr)^2,\qquad N>T.
\end{equation}
 
\end{theorem}
\begin{theorem}[Theorem~\ref{thm:correlated} with explicit coefficients]\label{thm:correlated-full}
For the $\Omega$-model, $\langle L_2\rangle=A+B_\epsilon$ with
\begin{equation*}
    A=g\,(1+2\bar\zeta_2)\,N^{-\alpha}
    \begin{cases}
        \dfrac{\tau}{\tau-1}, & \tau>1,\\[3mm]
        \dfrac{\tau^{-\alpha}}{1-\tau}, & \tau<1,
    \end{cases}
\end{equation*}
\begin{equation*}
    B_\epsilon=\frac{\sigma_U^2\sigma_\epsilon^2k\lambda_+N^{-\alpha}}{4}
    \begin{cases}
        3\sigma_\epsilon^2\,\dfrac{\tau}{(\tau-1)^3}, & \tau>1,\\[4mm]
        -\,\tau^{-\alpha}\Bigl[2\alpha(\alpha-1)\,\sigma_w^2+\sigma_\epsilon^2\,\dfrac{p(\tau)}{(1-\tau)^3}\Bigr], & \tau<1,
    \end{cases}
\end{equation*}
where $p(\tau)=\tau^2-2(\tau^2-\tau-1)\iota+(4\tau-3)\iota^2-2\iota^3$. Explicitly, when $N<T$,
\begin{equation}
    \langle L_2\rangle=\frac{\sigma_U^2k\lambda_+\,T\,N^{-\alpha}}{4(T-N)}
    \Bigl[(1+2\bar\zeta_2)\,\sigma_w^4+\frac{3\sigma_\epsilon^4N^2}{(T-N)^2}\Bigr].
\end{equation}
When $N>T$,
\begin{equation}
    \langle L_2\rangle=\frac{\sigma_U^2k\lambda_+\,T^{-\alpha}}{4}
    \Bigl[(1+2\bar\zeta_2)\,\sigma_w^4\,\frac{N}{N-T}-2\alpha(\alpha-1)\,\sigma_w^2\sigma_\epsilon^2-\frac{\sigma_\epsilon^4\,P(N,T)}{(N-T)^3}\Bigr],
\end{equation}
with $P(N,T)=NT^2-2\alpha(T^2-TN-N^2)(T-N)+\alpha^2(4T-3N)(T-N)^2-2\alpha^3(T-N)^3$.
\end{theorem}
The proofs of Propositions~\ref{prop:L0}, Theorem~\ref{thm:uncorrelated-full} and~\ref{thm:correlated-full} occupy Appendices~\ref{sssec:step1}--\ref{sec:overparam}; in particular, as a recovery of the result of \citet{maloney2022solvable} and a validation of our theoretical framework, Proposition~\ref{prop:L0} is proved in Appendices~\ref{sssec:step5} and~\ref{sec:overparam}.
 
\paragraph{The algorithm.} The calculation of coefficients is carried out by following Algorithm~\ref{alg:main}. Its stages correspond to the following appendices:
\begin{itemize}
    \item Expression of $L_2$ before averaging, Appendix~\ref{sssec:step1};
    \item the Gaussian average over $(U,\mathcal{U},w,\epsilon,X_\perp)$ given $(u,\Phi)$, Appendix~\ref{sssec:step2} (Algorithm~\ref{alg:wick});
    \item the average over $\Phi$ given $u$, with only planar diagrams kept, Appendix~\ref{sssec:step3} (Algorithm~\ref{alg:nc}), justified in Appendix~\ref{app:planar};
    \item the average over $u$ by deterministic equivalents, Appendix~\ref{sssec:step4};
    \item the assembly, Appendix~\ref{sssec:step5}.
\end{itemize}
Appendices~\ref{sssec:step1}--\ref{sssec:step5} treat $N<T$; Appendix~\ref{sec:overparam} treats $N>T$, which undergoes the same procedure as $N<T$, with a duality in notations.
 
\subsection{The expression of $L_2$ before averaging, $N<T$}\label{sssec:step1}
 
\paragraph{Training.}
Write $\Phi\in\mathbb R^{N\times T}$ and $X\in\mathbb R^{M\times T}$ for the training features and inputs. For $\tau=T/N>1$, $\Phi\Phi^\top$ is almost surely invertible, and we set
\begin{equation}
    q=(\Phi\Phi^\top)^{-1},\qquad \Pi_\perp=I_T-\Phi^\top q\,\Phi ,
\end{equation}
so that $\Phi\Pi_\perp=0$. With $\Psi(a,b)_\alpha=a^\top\psi_\alpha b=X^\top B(a,b)$ and $P(a)_{i\alpha}=\psi_{ij,\alpha}a_j$, the minimizer of $\frac12\sum_\alpha(z_\alpha-y_\alpha)^2$ satisfies $(\Phi+\kappa P(\theta))e=0$ with $e=\Phi^\top\theta+\frac\kappa2\Psi(\theta,\theta)-y$. Writing $\theta=\sum_n\kappa^n\theta^{(n)}$, $e=\sum_n\kappa^ne_n$ and $(\Phi+\kappa P(\theta))e = \sum_n\kappa^n \mathcal{G}_n$. When $\kappa\ll 1$, the solution satisfies
\begin{equation}
    \mathcal{G}_n=0,\quad \forall n \geq 0.
\end{equation}
Namely,
\begin{equation}\label{eq:recursion}
    \theta^{(0)}=q\Phi y,\qquad
    \theta^{(n)}=-q\bigl(\Phi S_n+\Xi_n\bigr),\qquad
    e_n=\Pi_\perp S_n-\Phi^\top q\,\Xi_n ,
\end{equation}
with $S_n=\frac12\sum_{m+l=n-1}\Psi(\theta^{(m)},\theta^{(l)})$ and $\Xi_n=\sum_{m+l=n-1}P(\theta^{(m)})e_l$. The coefficients $L_{2}$ follow by expanding $v=\beta(\theta)-w=\sum_n\kappa^nv_n$,
\begin{equation}
    L_{2}=v_0^\top\Lambda v_2+\tfrac12v_1^\top\Lambda v_1 .
\end{equation}
 
\paragraph{Decomposition of the input.}
Conditionally on $u$, $(x,\phi)$ is jointly Gaussian, and
\begin{equation}
    x=C\phi+x_\perp,\qquad C=\Lambda u^\top\Omega^{-1},\qquad
    x_\perp\sim\mathcal N(0,\Lambda_\perp),\quad \Lambda_\perp=\Lambda-\Lambda u^\top\Omega^{-1}u\Lambda ,
\end{equation}
with $x_\perp$ independent of $\phi$, $C^\top u^\top=I_N$ and $u\Lambda_\perp=0$. On the training set $X=C\Phi+X_\perp$, so the labels are $y=\Phi^\top C^\top w+X_\perp^\top w+\epsilon$: the best linear predictor in feature space plus an effective noise independent of $\Phi$. In the test loss, $\Lambda=\Lambda u^\top\Omega^{-1}u\Lambda+\Lambda_\perp$ splits every quadratic form as
\begin{equation}
    v^\top\Lambda v'=(C^\top v)^\top\,\Omega\,(C^\top v')+v^\top\Lambda_\perp v' .
\end{equation}
Substituting~\eqref{eq:recursion} and these identities into $L_2$ writes it as a polynomial in the random tensors $(U,\mathcal U,w,\epsilon,X_\perp)$ whose coefficients are words in the letters
\begin{equation}\label{eq:letters}
    \mathcal F=\{\,q,\ \Omega,\ C,\ \Lambda,\ \Lambda_\perp,\ \Phi,\ \Pi_\perp\,\},
\end{equation}
which depend only on either $ u$ and $\Phi$. In particular, this change of variable resolves the simultaneous dependence on $u$ and $x$, as in $q=(\Phi\Phi^\top)^{-1}=(uXX^\top u^\top)^{-1}$. This substitution is mechanical and is done by the program of Appendix~\ref{sssec:step2}. 
 
\subsection{Diagrammatic Gaussian average over $U$, $\mathcal U$, $w$, $\epsilon$ and $X_\perp$}\label{sssec:step2}
 
Given $u$ and $\Phi$, the remaining random variables are the meta-feature tensors $U$ ($\mathrm{Id}$-model) and $\mathcal U$ ($\Omega$-model), the teacher $w$, the label noise $\epsilon$ and the unobserved part of the inputs $X_\perp$. Conditionally on $u$, they are Gaussian, mutually independent and independent of $\Phi$, and $L_{2}$ is a polynomial in them whose coefficients are words in the letters~\eqref{eq:letters}. Hence $\left\langle L_{2}\mid u,\Phi\right\rangle$ is a finite Gaussian (Wick) computation. 
 
\paragraph{Wick contraction.}
Conditionally on $(u,\Phi)$ the random factors have the propagators
\begin{equation}
\begin{gathered}
    \langle U^I_{ij}U^J_{kl}\rangle=\sigma_U^2\,\delta^{IJ}\bigl(\delta_{ik}\delta_{jl}+\delta_{il}\delta_{jk}\bigr),\qquad
    \langle w_Iw_J\rangle=\sigma_w^2\delta_{IJ},\\
    \langle \epsilon_\alpha\epsilon_\beta\rangle=\sigma^2_\epsilon\delta_{\alpha\beta},\qquad
    \langle (X_\perp)_{I\alpha}(X_\perp)_{J\beta} \rangle=(\Lambda_\perp)_{IJ}\,\delta_{\alpha\beta},\qquad
    \langle\mathcal U^K_{IJ}\mathcal U^{K'}_{I'J'}\rangle=\sigma_U^2\,\delta^{KK'}(\Lambda_{II'}\Lambda_{JJ'}+\Lambda_{IJ'}\Lambda_{JI'}),
\end{gathered}
\end{equation}
and all mixed propagators vanish. The expectation of a monomial is then computed by Wick's theorem.
 
\begin{theorem}[Isserlis--Wick; \citealp{isserlis1918formula,wick1950evaluation}]\label{thm:wick}
Let $(\xi_1,\dots,\xi_n)$ be a centred Gaussian vector. If $n$ is odd, $\langle\xi_1\cdots\xi_n\rangle=0$. If $n=2k$,
\begin{equation}\label{eq:wick}
    \langle\,\xi_1\cdots\xi_{2k}\rangle=\sum_{\pi\in\mathcal M_{2k}}\ \prod_{\{a,b\}\in\pi}\langle\xi_a\xi_b\rangle ,
\end{equation}
where $\mathcal M_{2k}$ is the set of the $(2k-1)!!$ pairings of $\{1,\dots,2k\}$.
\end{theorem}
For example, for $u_{i_1j_1}u_{i_2j_2}u_{i_3j_3}u_{i_4j_4}$, taking the expectation over $u$ gives
\begin{equation}
    \mathbb \langle u_{i_1j_1}u_{i_2j_2}u_{i_3j_3}u_{i_4j_4}\rangle_u = \underbrace{\langle u_{i_1j_1}u_{i_2j_2}\rangle_u\langle u_{i_3j_3}u_{i_4j_4}\rangle_u}_{\text{Pairing $u_{1}$ with $u_2$, $u_3$ with $u_4$}} +\underbrace{\langle u_{i_1j_1}u_{i_3j_3}\rangle_u\langle u_{i_2j_2}u_{i_4j_4}\rangle_u }_{\text{Pairing $u_{1}$ with $u_3$, $u_2$ with $u_4$}}+\underbrace{\langle u_{i_1j_1}u_{i_4j_4}\rangle_u \langle u_{i_2j_2}u_{i_3j_3}\rangle_u}_{\text{Pairing $u_{1}$ with $u_4$, $u_2$ with $u_3$}}
\end{equation}
We convert this to rules of diagram transformations. In diagrams, it is easy to see that after the contraction only traces of three kinds remain, as shown below.
\paragraph{Diagrams.}
We draw each tensor as a \emph{vertex} and each index as an \emph{edge} attached to it, so the degree of a vertex is the order of the tensor. Solid edges carry feature indices, wavy edges latent indices and dashed edges sample indices. Fixed tensors, which depend only on $(u,\Phi)$, are white vertices; the random tensors $U,\mathcal U,w,\epsilon,X_\perp$ are grey. The fixed matrices are
\begin{gather*}
q_{ij}=
\begin{fd}
  \vertex[ix] (a) at (0,0) {$i$}; \vertex[fx] (v) at (1,0) {$q$}; \vertex[ix] (b) at (2,0) {$j$};
  \diagram*{ (a) --[\Fl] (v) --[\Fl] (b) };
\end{fd},\qquad
\Omega_{ij}=
\begin{fd}
  \vertex[ix] (a) at (0,0) {$i$}; \vertex[fx] (v) at (1,0) {$\Omega$}; \vertex[ix] (b) at (2,0) {$j$};
  \diagram*{ (a) --[\Fl] (v) --[\Fl] (b) };
\end{fd},\qquad
\Phi_{i\alpha}=
\begin{fd}
  \vertex[ix] (a) at (0,0) {$i$}; \vertex[fxs] (v) at (1,0) {}; \vertex[ix] (b) at (2,0) {$\alpha$};
  \diagram*{ (a) --[\Fl] (v) --[\Tl] (b) };
\end{fd}\\
C_{Ii}=
\begin{fd}
  \vertex[ix] (a) at (0,0) {$I$}; \vertex[fxs] (v) at (1,0) {}; \vertex[ix] (b) at (2,0) {$i$};
  \diagram*{ (a) --[\Ml] (v) --[\Fl] (b) };
\end{fd},\qquad
(\Lambda_\perp)_{IJ}=
\begin{fd}
  \vertex[ix] (a) at (0,0) {$I$}; \vertex[fxs] (v) at (1,0) {}; \vertex[ix] (b) at (2,0) {$J$};
  \diagram*{ (a) --[\Ml] (v) --[\Ml] (b) };
\end{fd},\qquad
(\Pi_\perp)_{\alpha\beta}=
\begin{fd}
  \vertex[ix] (a) at (0,0) {$\alpha$}; \vertex[fxs] (v) at (1,0) {}; \vertex[ix] (b) at (2,0) {$\beta$};
  \diagram*{ (a) --[\Tl] (v) --[\Tl] (b) };
\end{fd},
\end{gather*}
and the random tensors are
\begin{gather*}
w_I=
\begin{fd}
  \vertex[rvs] (v) at (0,0) {}; \vertex[ix] (b) at (1,0) {$I$};
  \diagram*{ (v) --[\Ml] (b) };
\end{fd},\quad
\epsilon_\alpha=
\begin{fd}
  \vertex[rvs] (v) at (0,0) {}; \vertex[ix] (b) at (1,0) {$\alpha$};
  \diagram*{ (v) --[\Tl] (b) };
\end{fd},\quad
(X_\perp)_{I\alpha}=
\begin{fd}
  \vertex[ix] (a) at (0,0) {$I$}; \vertex[rvs] (v) at (1,0) {}; \vertex[ix] (b) at (2,0) {$\alpha$};
  \diagram*{ (a) --[\Ml] (v) --[\Tl] (b) };
\end{fd},\quad
U^I_{ij}=
\begin{fd}
  \vertex[ix] (a) at (-0.8,0.55) {$i$}; \vertex[ix] (b) at (-0.8,-0.55) {$j$}; \vertex[rvs] (v) at (0,0) {}; \vertex[ix] (c) at (1,0) {$I$};
  \diagram*{ (a) --[\Fl] (v), (b) --[\Fl] (v), (v) --[\Ml] (c) };
\end{fd},\quad 
\mathcal U^K_{IJ} = 
\begin{fd}
  \vertex[ix] (a) at (-0.8,0.55) {$I$}; \vertex[ix] (b) at (-0.8,-0.55) {$J$}; \vertex[rvs] (v) at (0,0) {}; \vertex[ix] (c) at (1,0) {$K$};
  \diagram*{ (a) --[\Ml] (v), (b) --[\Ml] (v), (v) --[\Ml] (c) };
\end{fd}.
\end{gather*}
 
\paragraph{Products and loops.}
A summed index joins two edges; open edges are the free indices of the result. For example,
\begin{equation*}
(q\,\Omega\,\Phi)_{i\alpha}=
\begin{fd}
  \vertex[ix] (a) at (0,0) {$i$}; \vertex[fx] (v1) at (0.9,0) {$q$}; \vertex[fx] (v2) at (1.8,0) {$\Omega$}; \vertex[fxs] (v3) at (2.7,0) {}; \vertex[ix] (b) at (3.6,0) {$\alpha$};
  \diagram*{ (a) --[\Fl] (v1) --[\Fl] (v2) --[\Fl] (v3) --[\Tl] (b) };
\end{fd},
\quad
y_\alpha=
\begin{fd}
  \vertex[rvs] (w) at (0,0) {}; \vertex[fxs] (c) at (0.9,0) {}; \vertex[fxs] (p) at (1.8,0) {}; \vertex[ix] (b) at (2.7,0) {$\alpha$};
  \diagram*{ (w) --[\Ml] (c) --[\Fl] (p) --[\Tl] (b) };
\end{fd}
+
\begin{fd}
  \vertex[rvs] (w) at (0,0) {}; \vertex[rvs] (x) at (0.9,0) {}; \vertex[ix] (b) at (1.8,0) {$\alpha$};
  \diagram*{ (w) --[\Ml] (x) --[\Tl] (b) };
\end{fd}
+
\begin{fd}
  \vertex[rvs] (e) at (0,0) {}; \vertex[ix] (b) at (0.9,0) {$\alpha$};
  \diagram*{ (e) --[\Tl] (b) };
\end{fd}.
\end{equation*}
A loop is the trace of its vertices read around it. For instance,
\begin{equation*}
\begin{fd}
  \vertex[fx] (q1) at (0,0) {$q$}; \vertex[fx] (O) at (1,1) {$\Omega$}; \vertex[fx] (q2) at (2,0) {$q$};
  \vertex[fxs] (p2) at (01.33,0) {}; \vertex[fxs] (p1) at (0.66,0) {};
  \diagram*{ (q1) --[\Fl, bend left=30] (O) --[\Fl,bend left=30] (q2) --[\Fl] (p2) --[\Tl] (p1) --[\Fl] (q1) };
\end{fd}
=\operatorname{tr}\bigl(q\,\Omega\,q\,\Phi\Phi^\top\bigr)=\operatorname{tr}(q\,\Omega),
\qquad
\begin{fd}
  \vertex[fxs] (L) at (0,0) {}; \vertex (t) at (0,1.1);
  \diagram*{ (L) --[\Ml, half left, looseness=1.4] (t) --[\Ml, half left, looseness=1.4] (L) };
\end{fd}
=\operatorname{tr}\Lambda_\perp=:\lambda_\perp .
\end{equation*}
 
\paragraph{Expectation in diagrams.}
Conditionally on $(u,\Phi)$ the random tensors are centred Gaussians. Taking the Gaussian expectation of a diagram amounts to the so-called Wick contraction: summing over all pairings of its random vertices of the same type and replacing each pair by its propagator:
\begin{gather*}
\left\langle
\begin{fd}
  \vertex[ix] (a) at (0,0) {$I$}; \vertex[rvs] (v1) at (0.8,0) {}; \vertex[rvs] (v2) at (1.6,0) {}; \vertex[ix] (b) at (2.4,0) {$J$};
  \diagram*{ (a) --[\Ml] (v1), (v2) --[\Ml] (b) };
\end{fd}\right\rangle
=\sigma_w^2
\begin{fd}
  \vertex[ix] (a) at (0,0) {$I$}; \vertex[ix] (b) at (1.4,0) {$J$};
  \diagram*{ (a) --[\Ml] (b) };
\end{fd},
\qquad
\left\langle
\begin{fd}
  \vertex[ix] (a) at (0,0) {$\alpha$}; \vertex[rvs] (v1) at (0.8,0) {}; \vertex[rvs] (v2) at (1.6,0) {}; \vertex[ix] (b) at (2.4,0) {$\beta$};
  \diagram*{ (a) --[\Tl] (v1), (v2) --[\Tl] (b) };
\end{fd}\right\rangle
=\sigma_\epsilon^2
\begin{fd}
  \vertex[ix] (a) at (0,0) {$\alpha$}; \vertex[ix] (b) at (1.4,0) {$\beta$};
  \diagram*{ (a) --[\Tl] (b) };
\end{fd},
\\[2mm]
\left\langle
\begin{fd}
  \vertex[ix] (a1) at (0,0.45) {$I$}; \vertex[ix] (b1) at (0,-0.45) {$\alpha$}; \vertex[rvs] (v1) at (0.5,0) {};
  \vertex[rvs] (v2) at (1.3,0) {}; \vertex[ix] (a2) at (1.8,0.45) {$J$}; \vertex[ix] (b2) at (1.8,-0.45) {$\beta$};
  \diagram*{ (a1) --[\Ml] (v1), (b1) --[\Tl] (v1), (v2) --[\Ml] (a2), (v2) --[\Tl] (b2) };
\end{fd}\right\rangle
=
\begin{fd}
  \vertex[ix] (a1) at (0,0.45) {$I$}; \vertex[fxs] (L) at (0.9,0.45) {}; \vertex[ix] (a2) at (1.8,0.45) {$J$};
  \vertex[ix] (b1) at (0,-0.45) {$\alpha$}; \vertex[ix] (b2) at (1.8,-0.45) {$\beta$};
  \diagram*{ (a1) --[\Ml] (L) --[\Ml] (a2), (b1) --[\Tl] (b2) };
\end{fd},
\\[2mm]
\left\langle
\begin{fd}
  \vertex[ix] (i) at (0,0.5) {$i$}; \vertex[ix] (j) at (0,-0.5) {$j$}; \vertex[rvs] (v1) at (0.8,0) {}; \vertex[ix] (I) at (1.6,0) {$I$};
  \vertex[ix] (J) at (2.1,0) {$J$}; \vertex[rvs] (v2) at (2.9,0) {}; \vertex[ix] (k) at (3.7,0.5) {$k$}; \vertex[ix] (l) at (3.7,-0.5) {$l$};
  \diagram*{ (i) --[\Fl] (v1), (j) --[\Fl] (v1), (v1) --[\Ml] (I), (J) --[\Ml] (v2), (v2) --[\Fl] (k), (v2) --[\Fl] (l) };
\end{fd}\right\rangle
=\sigma_U^2
\begin{fd}
  \vertex[ix] (i) at (0,0.5) {$i$}; \vertex[ix] (k) at (1.6,0.5) {$k$}; \vertex[ix] (I) at (0.2,0) {$I$}; \vertex[ix] (J) at (1.4,0) {$J$};
  \vertex[ix] (j) at (0,-0.5) {$j$}; \vertex[ix] (l) at (1.6,-0.5) {$l$};
  \diagram*{ (i) --[\Fl] (k), (I) --[\Ml] (J), (j) --[\Fl] (l) };
\end{fd}
+\sigma_U^2
\begin{fd}
  \vertex[ix] (i) at (0,0.5) {$i$}; \vertex[ix] (k) at (1.6,0.5) {$k$}; \vertex[ix] (I) at (0.2,0) {$I$}; \vertex[ix] (J) at (1.4,0) {$J$};
  \vertex[ix] (j) at (0,-0.5) {$j$}; \vertex[ix] (l) at (1.6,-0.5) {$l$};
  \diagram*{ (i) --[\Fl] (l), (I) --[\Ml] (J), (j) --[\Fl] (k) };
\end{fd}.
\end{gather*}
In words: the pairs $(w,w)$ and $(\epsilon,\epsilon)$ join two edges into one, with weights $\sigma_w^2$ and $\sigma_\epsilon^2$; $(X_\perp,X_\perp)$ inserts a vertex $\Lambda_\perp$ between the latent edges and joins the sample edges; $(U,U)$ joins the latent edges, and the feature edges in the two possible ways. After all random vertices are paired, only white vertices of degree two remain, and the diagram is a product of traces. To see this, notice that after taking expectations, only vertices with degree $2$ remains, and the diagram is a triangulation of a $1$-dimensional closed manifold. It is therefore a disjoint union of $S^1$, namely loops.
 
\paragraph{Example.}
The term $\tfrac18\,B(\theta^{(0)},\theta^{(0)})^\top\Lambda_\perp B(\theta^{(0)},\theta^{(0)})$ of $L_2$ contains, among others, the monomial in which each of the four copies of $\theta^{(0)}$ is replaced by its signal part $\beta^*=C^\top w$,
\begin{equation*}
\frac18\,(C_{I_1i}w_{I_1})(C_{I_2j}w_{I_2})\,U^K_{ij}\,(\Lambda_\perp)_{KL}\,U^L_{kl}\,(C_{I_3k}w_{I_3})(C_{I_4l}w_{I_4}),
\end{equation*}
with diagram
\begin{equation*}
\frac18\;
\begin{fd}
  \vertex[rvs] (w1) at (-1.8,0.4) {}; \vertex[fxs] (c1) at (-1,0.4) {};
  \vertex[rvs] (w2) at (-1.8,-0.4) {}; \vertex[fxs] (c2) at (-1,-0.4) {};
  \vertex[rvs] (u1) at (-0.4,0) {}; \vertex[fxs] (L) at (0.8,0) {}; \vertex[rvs] (u2) at (2.0,0) {};
  \vertex[fxs] (c3) at (2.6,0.4) {}; \vertex[rvs] (w3) at (3.4,0.4) {};
  \vertex[fxs] (c4) at (2.6,-0.4) {}; \vertex[rvs] (w4) at (3.4,-0.4) {};
  \diagram*{ (w1) --[\Ml] (c1) --[\Fl] (u1), (w2) --[\Ml] (c2) --[\Fl] (u1), (u1) --[\Ml] (L) --[\Ml] (u2),
             (u2) --[\Fl] (c3) --[\Ml] (w3), (u2) --[\Fl] (c4) --[\Ml] (w4) };
\end{fd}.
\end{equation*}
It has two $U$ vertices and four $w$ vertices. Take the pairing $\{w_{I_1},w_{I_2}\}$, $\{w_{I_3},w_{I_4}\}$ and, for $(U,U)$, the branch joining $i$ with $k$ and $j$ with $l$. The propagators remove all grey vertices and leave
\begin{equation*}
\frac{\sigma_w^4\sigma_U^2}8\;
\begin{fd}
  \vertex[fxs] (c1) at (0,0.4) {}; \vertex[fxs] (c3) at (1,0.4) {};
  \vertex[fxs] (c2) at (0,-0.4) {}; \vertex[fxs] (c4) at (1,-0.4) {};
  \diagram*{ (c1) --[\Fl] (c3), (c3) --[\Ml] (c4), (c4) --[\Fl] (c2), (c2) --[\Ml] (c1) };
\end{fd}
\quad
\begin{fd}
  \vertex[fxs] (L) at (0,0) {}; \vertex (t) at (0,1.1);
  \diagram*{ (L) --[\Ml, half left, looseness=1.4] (t) --[\Ml, half left, looseness=1.4] (L) };
\end{fd}
=\frac{\sigma_w^4\sigma_U^2}8\,\operatorname{tr}\bigl((C^\top C)^2\bigr)\,\lambda_\perp .
\end{equation*}
The left loop alternates latent edges (from the $w$ pairs) and feature edges (from the $U$ pair); the right loop is the latent edge of the $U$ pair closed through $\Lambda_\perp$. The other $(U,U)$ branch, joining $i$ with $l$ and $j$ with $k$, gives the same two loops because $C^\top C$ is symmetric. Of the two other pairings of the four $w$'s, $\{w_{I_1},w_{I_4}\},\{w_{I_2},w_{I_3}\}$ gives the same loops, while $\{w_{I_1},w_{I_3}\},\{w_{I_2},w_{I_4}\}$ splits the feature loop into two, giving $\bigl(\operatorname{tr}C^\top C\bigr)^2\lambda_\perp$.
 
\paragraph{Output.}
The contraction is carried out by a program (Algorithm~\ref{alg:wick}).
 
\begin{algorithm}[tb]
  \caption{Wick contraction with Feynman Diagrams}
  \label{alg:wick}
  \begin{algorithmic}
    \STATE {\bfseries Input:} diagrams $\{(c_D,D)\}$ of the monomials of $L_2$ ($c_D$: coefficients, $D$: diagrams)
    \STATE {\bfseries Output:} $\left\langle L_2\mid u,\Phi\right\rangle$ as a sum of products of traces
    \FOR{each diagram $(c_D,D)$}
    \IF{$D$ has an odd number of grey vertices of some type}
    \STATE \textbf{continue}
    \ENDIF
    \FOR{each pairing $\pi$ of the grey vertices of $D$}
    \FOR{each diagram $(c,D')$ obtained by contraction over $\pi$}
    \STATE Initialize $\xi = 1$.
    \WHILE{$D'$ has an unvisited vertex}
    \STATE Start at an unvisited vertex and walk around its loop.
    \STATE $\chi \gets$ the vertices on the loop; mark them visited; $\xi \gets \xi\cdot\operatorname{tr}\chi$
    \ENDWHILE
    \IF{some $\chi$ contains $\Phi\,\Pi_\perp$}
    \STATE \textbf{continue} \COMMENT{$\Phi\Pi_\perp=0$}
    \ENDIF
    \STATE Simplify $q\,\Phi\Phi^\top=I_N$ and add $c_D\,c\,\xi$ to the output.
    \ENDFOR
    \ENDFOR
    \ENDFOR
    \STATE Collect equal products of traces.
  \end{algorithmic}
\end{algorithm}
 
The result is
\begin{equation}
    \left\langle L_2\mid u,\Phi\right\rangle=\sum_{\Gamma}\xi_{\Gamma}\prod_{\chi\in\Gamma}\operatorname{tr}(\chi),
\end{equation}
where each $\chi$ is a cyclic word in the letters of $\mathcal F$, read along an index loop. Every latent index is carried by $C$, $\Lambda_\perp$ or $\Lambda$: the latent index of $U$ and of $w$ is always contracted with $C$, with $X_\perp$ (hence $\Lambda_\perp$) or with $\Lambda_\perp$, and every latent leg of $\mathcal U$ carries a weight $\Lambda$. Therefore no free latent loop, and hence no factor of $M$, appears; the latent loops built from $\Lambda$ alone are the finite constants $\zeta_k=\operatorname{tr}\Lambda^k$. By index type the loops are of three kinds:
\begin{enumerate}
    \item \emph{sample loops}, containing only $\Pi_\perp$: $\operatorname{tr}\Pi_\perp^k=\operatorname{tr}\Pi_\perp=T-N$;
    \item \emph{latent loops}, products of combinations of $\Lambda_\perp$ and $\Lambda$: $\operatorname{tr}\Lambda_\perp^k$ and, for the $\Omega$-model, $\zeta_k$ and mixed words;
    \item \emph{feature loops}, i.e.\ traces over $\mathbb R^N$, products of combinations of
    \begin{equation}
        q,\qquad \Omega,\qquad \Phi\Phi^\top,\qquad K_k=C^\top\Lambda_\perp^kC\quad(k\ge0).
    \end{equation}
    Note that all edges of the latent space comes from $\Lambda_\perp$ and connects with $C$, therefore are absorbed into $K_k$; similarly, all edges of the sample space comes from $\Pi_\perp$ and connects with $\Phi$, therefore are absorbed into $\Phi\Phi^\top$. 
\end{enumerate}
The letters $q$ and $\Phi\Phi^\top$ depend only on $\Phi$; $\Omega$ and $K_k$ depend only on $u$.
 
\subsection{Diagrammatic average over $\Phi$ given $u$}\label{sssec:step3}
 
\paragraph{Reduction to a Wishart matrix.}
Conditionally on $u$, $\Phi$ has i.i.d.\ $\mathcal N(0,\Omega)$ columns with $\Omega\succ0$ almost surely, so $\Phi=\Omega^{1/2}Y$ with $Y_{i\alpha}$ i.i.d.\ $\mathcal N(0,1)$ and independent of $u$. Then
\begin{equation}
    q = \Omega^{-1/2}W^{-1} \Omega^{-1/2},\qquad \Phi\Phi^\top = \Omega^{1/2}W\, \Omega^{1/2},\qquad W=YY^\top\sim W_N(I_N,T),
\end{equation}
and $W$ is almost surely positive definite since $T>N$. By cyclicity, every feature loop takes the form
\begin{equation}
    \operatorname{tr}\omega=\operatorname{tr}\bigl(W^{k_1}A_1W^{k_2}A_2\cdots W^{k_n}A_n\bigr),\qquad k_t=\pm1,\label{eq:wishart_word_trace}
\end{equation}
where each $A_t$ is a $u$-dependent matrix, composed of $I_N$, $\Omega^{\pm1/2}$ and $K_k$.
 
\paragraph{Diagonalization.}
To resolve the inverses of $W$, we perform diagonalizations on $W$ by writing $W=V\Upsilon V^\top$ with $V\in O(N)$ and $\Upsilon=\operatorname{diag}(\upsilon_1,\dots,\upsilon_N)$. We study the distribution of $V$ and $\Upsilon$.
\begin{proposition}\label{prop:haar}
    $V$ is Haar distributed on $O(N)$ and independent of $\Upsilon$.
\end{proposition}
\begin{proof}
    For every fixed $O\in O(N)$ we have $OY\overset{d}{=}Y$, hence $OWO^\top\overset{d}{=}W$. The spectral decomposition of $OWO^\top$ is $(OV)\Upsilon(OV)^\top$, with the same eigenvalues and the same randomized choice of ordering and signs. Therefore $(OV,\Upsilon)\overset{d}{=}(V,\Upsilon)$ for all $O\in O(N)$. Conditionally on $\Upsilon$, the law of $V$ is thus left invariant under $O(N)$, hence $V$ is Haar distributed and independent of $\Upsilon$.
\end{proof}
 
\begin{theorem}[Marchenko--Pastur; \citealp{marchenko1967distribution,yin1988largest,bai1993smallest}]\label{thm:mp}
    Let $N,T\to\infty$ with $T/N=\tau\in(1,\infty)$, and let $\hat\mu_N=\frac1N\sum_{k=1}^N\delta_{\upsilon_k/T}$ be the empirical spectral distribution of $W/T$. Then, almost surely, $\hat\mu_N$ converges weakly to
    \begin{equation}
        \mu_{\mathrm{MP}}(dx)=\frac{\sqrt{(b-x)(x-a)}}{2\pi \tau^{-1}\,x}\,\mathbf 1_{[a,b]}(x)\,dx,\qquad a=(1-\sqrt{\tau^{-1}})^2,\quad b=(1+\sqrt{\tau^{-1}})^2 ,
    \end{equation}
    and the extreme eigenvalues converge almost surely to the edges: $\upsilon_{\min}/T\to a$, $\upsilon_{\max}/T\to b$.
\end{theorem}
 
\begin{corollary}[Normalized traces]\label{cor:moments}
    Under the assumptions of Theorem~\ref{thm:mp}, for every fixed $k\in\mathbb Z$,
    \begin{equation}
        \frac1N\,\left\langle\operatorname{tr}\Bigl(\frac{W}{T}\Bigr)^{k}\right\rangle
        \;\longrightarrow\; m_k=\int x^k\,\mu_{\mathrm{MP}}(dx),
    \end{equation}
    with rate $O(1/T)$, where for $k\ge1$
    \begin{equation}
        m_k=\sum_{j=0}^{k-1}\frac{1}{j+1}\binom{k}{j}\binom{k-1}{j}\,\tau^{-j} ,\qquad m_{-k} = \frac{m_{k-1}}{(1-\tau^{-1})^{2k-1}} .
    \end{equation}
    In particular
    \begin{gather}
        \langle\operatorname{tr}W\rangle=NT,\qquad \langle\operatorname{tr}W^2\rangle=NT(N+T+1),\\
        \langle\operatorname{tr}W^{-1}\rangle=\frac{N}{T-N-1},\qquad
        \langle\operatorname{tr}W^{-2}\rangle=\frac{N(T-1)}{(T-N)(T-N-1)(T-N-3)},
    \end{gather}
    valid for $T>N+1$ and $T>N+3$ respectively.
\end{corollary}
\begin{proof}
\emph{Positive moments.} For $k\ge1$, $m_k$ is the $k$-th Narayana polynomial in $\tau^{-1}$; see Lemma~3.1 of~\citet{bai2010spectral}.
 
\emph{Negative moments.} Since $\tau^{-1}<1$, the left edge is $a>0$, and $ab=(1-\tau^{-1})^2$. The map $x\mapsto y=ab/x$ maps $[a,b]$ onto itself. With $(b-x)(x-a)=ab\,(y-a)(b-y)/y^2$ and $dx=-ab\,dy/y^2$,
\begin{equation*}
    \mu_{\mathrm{MP}}(dx)=\frac{\sqrt{ab}\,\sqrt{(b-y)(y-a)}}{2\pi \tau^{-1}\,y^2}\,dy=\frac{1-\tau^{-1}}{y}\,\mu_{\mathrm{MP}}(dy).
\end{equation*}
Hence, for $k\ge1$,
\begin{equation*}
    m_{-k}=\int\Bigl(\frac{y}{ab}\Bigr)^{k}\frac{1-\tau^{-1}}{y}\,\mu_{\mathrm{MP}}(dy)=\frac{m_{k-1}}{(1-\tau^{-1})^{2k-1}} .
\end{equation*}
 
\emph{Rate.} We refer to Theorem~1.1 of~\citet{bai2004clt} for the proof.
 
\emph{Exact moments.} We refer to~\citet{matsumoto2012inverse} for the proof.
\end{proof}
 
Substituting $W=V\Upsilon V^\top$, a single feature loop~\eqref{eq:wishart_word_trace} reads
\begin{equation}
    \operatorname{tr}\bigl(V\Upsilon^{k_1}V^\top A_1 V\Upsilon^{k_2}V^\top A_2\cdots V\Upsilon^{k_n}V^\top A_n\bigr).\label{eq:word}
\end{equation}
The average over $V$ is done with the orthogonal Weingarten diagrams, which follows similar ideas. For $n\ge1$ let $\mathcal M_{2n}$ be the set of pairings of $\{1,\dots,2n\}$; for $p\in\mathcal M_{2n}$ and a multi-index $\mathbf i=(i_1,\dots,i_{2n})$, write $\delta_p(\mathbf i)=\prod_{\{s,t\}\in p}\delta_{i_si_t}$, and define
\begin{equation}
    d(p,q) = n-\#\{\text{loops in }p\cup q\}.
\end{equation}
 
\begin{theorem}[Orthogonal Weingarten formula; \citealp{collins2006integration,collins2009some}]\label{thm:wg}
Let $V$ be Haar distributed on $O(N)$. The expectation of a product of an odd number of entries of $V$ vanishes, and
\begin{equation}
    \langle V_{i_1j_1}V_{i_2j_2}\cdots V_{i_{2n}j_{2n}}\rangle
    =\sum_{p,q\in\mathcal M_{2n}}\delta_p(\mathbf i)\,\delta_q(\mathbf j)\,\mathrm{Wg}^O_N(p,q),
\end{equation}
where $\mathrm{Wg}^O_N(p,q)=\mu(p,q)\,N^{-n - d(p,q)}\bigl(1+o(1)\bigr)$ with
\begin{equation}
  \mu(p,q)=\prod_{B\in p\vee q}\frac{(-1)^{|B|/2-1}}{|B|/2}\binom{|B|-2}{|B|/2 - 1}=O(1).
\end{equation}
\end{theorem}
 
We draw the row index of $V$ as an orange end and the column index as a blue end; each $A_t$ becomes an orange arc and each $\Upsilon^{k_t}$ a blue arc. A loop then has the form
\begin{equation*}
    \operatorname{tr}\bigl(V\Upsilon^{k_1}V^\top A_1\,V\Upsilon^{k_2}V^\top A_2\cdots V\Upsilon^{k_n}V^\top A_n\bigr)
    =
    \begin{fd}
      \vertex[Vv] (v1) at ( 90:0.9) {};  \vertex[Vv] (w1) at ( 30:0.9) {};
      \vertex[Vv] (v2) at (-30:0.9) {};  \vertex[Vv] (w2) at (-90:0.9) {};
      \vertex[Vv] (vn) at (-150:0.9) {}; \vertex[Vv] (wn) at (150:0.9) {};
      \node[vlab] at ( 90:1.25) {$V$};  \node[vlab] at ( 30:1.25) {$V^{\top}$};
      \node[vlab] at (-30:1.25) {$V$};  \node[vlab] at (-90:1.25) {$V^{\top}$};
      \node[vlab] at (-150:1.25) {$V$}; \node[vlab] at (150:1.25) {$V^{\top}$};
      \diagram*{
        (v1) --[plain, Yarc, bend left=20, edge label=\scriptsize$\Upsilon^{k_1}$] (w1),
        (w1) --[plain, Aarc, bend left=20, edge label=\scriptsize$A_1$] (v2),
        (v2) --[plain, Yarc, bend left=20, edge label=\scriptsize$\Upsilon^{k_2}$] (w2),
        (w2) --[plain, Aarc, dashed, bend left=20, edge label=\scriptsize$\cdots$] (vn),
        (vn) --[plain, Yarc, bend left=20, edge label=\scriptsize$\Upsilon^{k_n}$] (wn),
        (wn) --[plain, Aarc, bend left=20, edge label=\scriptsize$A_n$] (v1),
      };
    \end{fd}
\end{equation*}
By Theorem~\ref{thm:wg}, the average over $V$ pairs the ends of arcs of the same colour, with weight $\mathrm{Wg}^O_N(p,q)$. For $n=3$, one such term is
\begin{equation*}
\begin{fd}
  \def\R{1.1}
  \draw[Yarc] (82:\R)   arc[start angle=82,   end angle=38,   radius=\R];
  \draw[Aarc] (22:\R)   arc[start angle=22,   end angle=-22,  radius=\R];
  \draw[Yarc] (-38:\R)  arc[start angle=-38,  end angle=-82,  radius=\R];
  \draw[Aarc] (-98:\R)  arc[start angle=-98,  end angle=-142, radius=\R];
  \draw[Yarc] (-158:\R) arc[start angle=-158, end angle=-202, radius=\R];
  \draw[Aarc] (142:\R)  arc[start angle=142,  end angle=98,   radius=\R];
  \node[alab] at (60:1.42)   {$\Upsilon^{k_1}$}; \node[alab] at (0:1.35)    {$A_1$};
  \node[alab] at (-60:1.42)  {$\Upsilon^{k_2}$}; \node[alab] at (-120:1.35) {$A_2$};
  \node[alab] at (180:1.45)  {$\Upsilon^{k_3}$}; \node[alab] at (120:1.35)  {$A_3$};
  \draw[Apair] (22:\R)  to[bend right=55] (-22:\R);
  \draw[Apair] (-98:\R) to[bend right=55] (-142:\R);
  \draw[Apair] (142:\R) to[bend right=55] (98:\R);
  \draw[Ypair] (82:\R)  -- (-82:\R);
  \draw[Ypair] (38:\R)  -- (-158:\R);
  \draw[Ypair] (-38:\R) -- (158:\R);
  \foreach \a in {82,38,-38,-82,-158,158} \fill[colc] (\a:\R) circle (1.3pt);
  \foreach \a in {22,-22,-98,-142,142,98} \fill[rowc] (\a:\R) circle (1.3pt);
\end{fd}
\;=\;\mathrm{Wg}^O_N(p,q)\,\operatorname{tr}A_1\operatorname{tr}A_2\operatorname{tr}A_3\,\operatorname{tr}\Upsilon^{k_1+k_2+k_3}.
\end{equation*}
Since only nodes of the same colors are joint together, $A$-arcs and $\Upsilon$-arcs are never connected after taking expectations over $V$. Therefore we have the following lemma.
\begin{lemma}[Separation of loops]\label{lem:separation}
For every pair $(p,q)$,
\begin{equation*}
    \mathrm{term}(p,q)=\mathrm{Wg}^O_N(p,q)\prod_{\text{$A$-loops}}\operatorname{tr}\Bigl(\prod_{t}A_{i_t}\Bigr)\prod_{\text{$\Upsilon$-loops}}\operatorname{tr}\Upsilon^{\sum_t k_{i_t}} .
\end{equation*}
Every loop consists either of $A$-arcs only or of $\Upsilon$-arcs only. The $A$-loops are the cycles of $\rho_A\vee p$, and the $\Upsilon$-loops are the cycles of $\rho_\Upsilon\vee q$.
\end{lemma}
 
\paragraph{Planar pairs.}
A pair $(p,q)$ is \emph{planar} if the surface obtained by gluing discs along its loops (Appendix~\ref{app:planar}) is a disk. Equivalently, the edges do not cross. We show in Lemma~\ref{lem:saturation} that only planar pairs contribute at leading order, so Algorithm~\ref{alg:main} enumerates only planar pairs.
 
\paragraph{Enumeration of the planar pairs.}
Label the $2n$ entries of $V$ in~\eqref{eq:word} cyclically, so that $W^{k_t}=V\Upsilon^{k_t}V^\top$ carries the entries $2t-1$ (in $V$) and $2t$ (in $V^\top$). Then $\rho_\Upsilon=\{(2t-1,2t)\}_{t}$ joins the two column indices of the same $\Upsilon^{k_t}$, and $\rho_A=\{(2t,2t+1)\}_t$ (indices mod $2n$) joins the two row indices adjacent to $A_t$. 
 
Planar pairs are thus enumerated in two stages. First choose a non-crossing pairing $p$ of the row indices; its $A$-loops are the cycles of $\rho_A\cup p$ , and the boundary splits into the connected branches of $p\cup\rho_\Upsilon$. Then choose a non-crossing pairing $q$ of the column indices inside each connected branch; its $\Upsilon$-loops are the cycles of $q\cup\rho_\Upsilon$. Algorithm~\ref{alg:nc} computes the leading order of a word.
 
\begin{algorithm}[tb]
  \caption{Leading-order $\langle\cdot\rangle_V$ of a word}
  \label{alg:nc}
  \begin{algorithmic}
    \STATE {\bfseries Input:} cyclic word $\omega=\operatorname{tr}(W^{k_1}A_1\cdots W^{k_n}A_n)$
    \STATE {\bfseries Output:} leading-order value $S$ of $\langle\operatorname{tr}\omega\rangle_V$
    \STATE Initialize $S = 0$.
    \FOR{$p$ non-crossing pairing}
    \STATE $\mathcal A \gets$ cycles of $\rho_A\cup p$ \COMMENT{$A$-loops}
    \STATE $\mathcal R \gets$ components of $p\cup\rho_\Upsilon$
    \FOR{$R \in\mathcal{R}$}
    \FOR{$q$ non-crossing pairing in $R$}
    \STATE $\mathcal Y \gets$ cycles of $q\cup\rho_\Upsilon$ \COMMENT{$\Upsilon$-loops}
    \STATE $S \gets S+\mu(p,q)\,N^{-n-d(p,q)}\prod_{c\in\mathcal A}\operatorname{tr}A_c\prod_{c\in\mathcal Y}N\,T^{K_c}\,m_{K_c}$
    
    \ENDFOR
    \ENDFOR
    \ENDFOR
    \STATE {\bfseries Return:} $S$
  \end{algorithmic}
\end{algorithm}
 
\paragraph{Output.}
After the average over $\Phi$, every term of $\langle L_2\mid u\rangle $ for the $\mathrm{Id}$-model is, at leading order, a product of Wishart moments and of $u$-traces of two kinds: the $A$-loops, which take one of the six forms
\begin{equation}
    \operatorname{tr} I,\quad\operatorname{tr} \Omega^{-1},\quad \operatorname{tr}\Omega^{-2},\quad \operatorname{tr}(K_0\Omega^{-1}),\quad \operatorname{tr}(K_1\Omega^{-1}),\quad \operatorname{tr}(K_2\Omega^{-1}),\label{eq:Aloops}
\end{equation}
and the $\Phi$-independent feature loops $\operatorname{tr}G$, which take one of the five forms
\begin{equation}
    \operatorname{tr}K_0,\quad \operatorname{tr}K_0^2,\quad\operatorname{tr}K_1,\quad\operatorname{tr}(K_1K_0),\quad\operatorname{tr}K_2,\label{eq:Gloops}
\end{equation}
together with the latent loops $\operatorname{tr}\Lambda_\perp^k$ and the sample loop $T-N$.
For the $\Omega$-model the $U$-propagator is replaced by the $\mathcal U$-propagator, and every feature loop is either a power of $W$ in which $V$ cancels, or of the form $\operatorname{tr}(W^kB)$ with a single block $B$; see Appendix~\ref{app:planar}.
\subsection{Planar dominance: proof of Lemma~\ref{lem:saturation}}\label{app:planar}
 
Consider a feature loop~\eqref{eq:word}, and let $\mathrm{term}(p,q)$ be the contribution of a pair of pairings $(p,q)$ in Theorem~\ref{thm:wg}. Its \emph{$A$-loops} are the traces of products of the blocks $A_t$ formed by $p$, and its \emph{$\Upsilon$-loops} are the traces of powers of $\Upsilon$ formed by $q$. Define
\begin{equation}
    \sigma_A=\log_N\prod_{t=1}^n\|A_t\| ,
\end{equation}
which depends on the blocks but not on the pairing.
 
\begin{definition}
    An $A$-loop $\operatorname{tr}(\prod_t A_{i_t})$ is \emph{saturated} if there is a constant $c>0$ such that $\operatorname{tr}(\prod_t A_{i_t})\geq c N\prod_t\|A_{i_t}\|$ with high probability.
\end{definition}
 
\begin{lemma}[Planar dominance]\label{lem:saturation}
\begin{enumerate}
    \item[(a)] If some planar pair has all its $A$-loops saturated, then
    \begin{equation}\label{eq:planar}
        \langle\operatorname{tr}\omega\rangle_V=\sum_{(p,q)\in\mathcal L}\mathrm{term}(p,q)+o\big(N^{1+\sigma_A}\big),
    \end{equation}
    where $\mathcal L\neq\emptyset$ is the set of planar pairs all of whose $A$-loops are saturated, and every term in $\mathcal L$ is of order $N^{1+\sigma_A}$. Moreover, expectations of products of such loops factorize up to a factor $1+O(N^{-2})$.
    \item[(b)] With high probability, every $A$-loop produced by planar pairs is saturated.
\end{enumerate}
Hence, at leading order, the average over $\Phi$ of every term of $L_2$ is given by planar diagrams.
\end{lemma}

\paragraph{Proof of part (a).}
The proof has three steps:
\begin{enumerate}
    \item[(i)] the $\Upsilon$-loops contribute a power of $N$ equal to their number, times a pairing-independent factor;
    \item[(ii)] the $A$-loops contribute at most a power of $N$ equal to their number, times a pairing-independent factor $N^{\sigma_A}$;
    \item[(iii)] combined with the Weingarten weight, the order of a term is governed by the Euler characteristic of an associated surface, so only planar terms can be leading, and the leading order is attained by the saturated planar pairs.
\end{enumerate}
 
\emph{(i) $\Upsilon$-loops.} Replacing $\Upsilon$ by $W$ and applying the planar argument for isotropic Gaussian matrices, the expectation of a product of $\Upsilon$-loops factorizes at leading order. By Corollary~\ref{cor:moments},
\begin{equation}
    \langle\Bigl[\prod_c\operatorname{tr}\Upsilon^{K_c}\Bigr]\asymp\prod_c N\,T^{K_c}\rangle_\Upsilon= N^{\#\{\Upsilon\text{-loops}\}}\,T^{\sum_tk_t},
\end{equation}
since the exponents $K_c$ of the loops add up to $\sum_tk_t$.
 
\emph{(ii) $A$-loops.} Let $\mathcal A(q)$ denote the product of the $A$-loops of a pairing $q$.
 
\begin{lemma}[$A$-loops]\label{lem:Aorder}
For every $q\in\mathcal M_{2n}$, including twisted pairings,
\begin{equation}
    |\mathcal A(q)|\le N^{\#\{A\text{-loops}\}+\sigma_A}.
\end{equation}
\end{lemma}
\begin{proof}
For each loop $F$, $|\operatorname{tr}X|\le N\|X\|$. Consequently, $|\operatorname{tr}\prod_{t\in F}A_t^{(\top)}|\le N\prod_{t\in F}\|A_t\|$. Every $t$ belongs to exactly one loop, so the product over the $A$-loops is at most $N^{\#\{A\text{-loops}\}}\prod_{t=1}^n\|A_t\|=N^{\#\{A\text{-loops}\}+\sigma_A}$.
\end{proof}
 
\emph{(iii) Non-planar pairings are subleading.} By (i), (ii) and Theorem~\ref{thm:wg}, the pairing-dependent part of the order of $\mathrm{term}(p,q)$ is
\begin{equation*}
\#\{A\text{-loops}\}+\#\{\Upsilon\text{-loops}\}+\#\{\text{loops in }p\cup q\}-2n .
\end{equation*}
Since the numbers of vertices and edges are fixed, this is, up to a constant, the Euler characteristic of the surface obtained by filling the $A$-loops, the $\Upsilon$-loops and the loops of $p\cup q$ with discs:
\begin{equation*}
\begin{fd}
  \def\R{1.1}
  \draw[Yarc] (82:\R)   arc[start angle=82,   end angle=38,   radius=\R];
  \draw[Aarc] (22:\R)   arc[start angle=22,   end angle=-22,  radius=\R];
  \draw[Yarc] (-38:\R)  arc[start angle=-38,  end angle=-82,  radius=\R];
  \draw[Aarc] (-98:\R)  arc[start angle=-98,  end angle=-142, radius=\R];
  \draw[Yarc] (-158:\R) arc[start angle=-158, end angle=-202, radius=\R];
  \draw[Aarc] (142:\R)  arc[start angle=142,  end angle=98,   radius=\R];
  \node[alab] at (60:1.42)   {$\Upsilon^{k_1}$}; \node[alab] at (0:1.35)    {$A_1$};
  \node[alab] at (-60:1.42)  {$\Upsilon^{k_2}$}; \node[alab] at (-120:1.35) {$A_2$};
  \node[alab] at (180:1.45)  {$\Upsilon^{k_3}$}; \node[alab] at (120:1.35)  {$A_3$};
  \draw[Apair] (22:\R)  to[bend right=55] (-22:\R);
  \draw[Apair] (-98:\R) to[bend right=55] (-142:\R);
  \draw[Apair] (142:\R) to[bend right=55] (98:\R);
  \draw[Ypair] (82:\R)  -- (-82:\R);
  \draw[Ypair] (38:\R)  -- (-158:\R);
  \draw[Ypair] (-38:\R) -- (158:\R);
  \foreach \a in {82,38,-38,-82,-158,158} \fill[colc] (\a:\R) circle (1.3pt);
  \foreach \a in {22,-22,-98,-142,142,98} \fill[rowc] (\a:\R) circle (1.3pt);
\end{fd}\Longrightarrow
\underbrace{\begin{fd}
  \foreach \a/\b in {22/-22, -98/-142, 142/98}
    \fill[rowc!18] (\a:\Rr) arc[start angle=\a, end angle=\b, radius=\Rr] to[bend left=55] (\a:\Rr);
  \Yarcs{faint}\Qchords{faint}\Aarcs{Aarc}\Pchords{Apair}\EndsEmphBlue
\end{fd}}_{A\text{-loops: 3 faces}}
\qquad
\underbrace{\begin{fd}
  \fill[colc!20] (82:\Rr) arc[start angle=82, end angle=38, radius=\Rr] -- (-158:\Rr)
                 arc[start angle=-158, end angle=-202, radius=\Rr] -- (-38:\Rr)
                 arc[start angle=-38, end angle=-82, radius=\Rr] -- cycle;
  \Aarcs{faint}\Pchords{faint}\Yarcs{Yarc}\Qchords{Ypair}\EndsEmphOrange
\end{fd}}_{\Upsilon\text{-loop: 1 face}}
\qquad
\underbrace{\begin{fd}
  \def\r{0.98}
  \def\rr{1.}
  \fill[mixc!30] (82:\rr) 
  arc[start angle=82, end angle=98, radius=\rr] 
  to[bend left=50] (142:\rr) 
  arc[start angle=142, end angle=158, radius=\rr] -- (-38:\rr) 
  arc[start angle=-38, end angle=-22, radius=\rr] to[bend left=50] (22:\rr)
  arc[start angle=22, end angle=38, radius=\rr] -- (-158:\rr)
  arc[start angle=-158, end angle=-142, radius=\rr] to[bend left=50] (-98:\rr) 
  arc[start angle=-98, end angle=-82, radius=\rr] -- (82:\rr);
  \draw[Apair] (98:\r) to[bend left=50] (142:\r);  \draw[Apair] (-22:\r) to[bend left=50] (22:\r);
  \draw[Apair] (-142:\r) to[bend left=50] (-98:\r);
  \draw[Ypair] (158:\r) -- (-38:\r); \draw[Ypair] (38:\r) -- (-158:\r); \draw[Ypair] (-82:\r) -- (82:\r);
  \draw[Vdash] (82:\rr) arc[start angle=82, end angle=98, radius=\rr];
  \draw[Vdash] (142:\rr) arc[start angle=142, end angle=158, radius=\r];
  \draw[Vdash] (-158:\rr) arc[start angle=-158, end angle=-142, radius=\r];
  \draw[Vdash] (-98:\rr) arc[start angle=-98, end angle=-82, radius=\r];
  \draw[Vdash] (-38:\rr) arc[start angle=-38, end angle=-22, radius=\r];
  \draw[Vdash] (22:\rr) arc[start angle=22, end angle=38, radius=\r];
  \foreach \a in {82,38,-38,-82,-158,158} \fill[colc] (\a:\r) circle (1.2pt);
  \foreach \a in {22,-22,-98,-142,142,98} \fill[rowc] (\a:\r) circle (1.2pt);
  \path (0,-\Rr) (0,\Rr);
\end{fd}}_{p\cup q\text{-loop: 1 face}}
\end{equation*}
This is a surface ($2D$ manifold with boundary), since each pairing edge is the intersection of exactly two disks. The Euler characteristic of a connected surface is maximal, equal to $2$, exactly for planar (spherical) gluings. By Lemma~\ref{lem:Aorder} every non-planar pair is therefore of order $o(N^{1+\sigma_A})$, while by assumption the saturated planar pairs attain $N^{1+\sigma_A}$. This proves~\eqref{eq:planar}.
 
\emph{Factorization.}
The same argument gives the asymptotic factorization of products of loops,
\begin{equation}
  \langle\operatorname{tr}\omega_1\operatorname{tr}\omega_2\rangle_V
  =\langle\operatorname{tr}\omega_1\rangle_V\,\langle\operatorname{tr}\omega_2\rangle_V\,
  \big(1+O(N^{-2})\big).
\end{equation}
Indeed, expanding the $V$-entries of both words simultaneously and gluing as before, a term whose surface has $K$ connected components is of order $N^{\chi-2+\sigma}$ with $\chi\le2K$. Pairings that connect the two words reduce $K$ from $2$ to $1$, hence lower $\chi$ by at least $2$.
 
\paragraph{Proof of part (b).}
Inspection of the output of Appendix~\ref{sssec:step3} shows that the $A$-loops produced are~\eqref{eq:Aloops}. It remains to show that they are saturated.
Without loss of generality, we take $\sigma_u=1$, thus the columns $u_I\in\mathbb R^N$ of $u$ are i.i.d.\ $\mathcal N(0,I_N)$. Write
\begin{equation}
  \Omega_{>m}=\sum_{I>m}\lambda_Iu_Iu_I^\top,\qquad
  \mathcal W_k=u\Lambda\Lambda_\perp^k\Lambda u^\top ,
\end{equation}
so that $K_k=\Omega^{-1}\mathcal W_k\Omega^{-1}$. ``W.h.p.''\ means with probability at least $1-C_0e^{-C_1N}$ for constants $C_0,C_1>0$. We use two facts about Gaussian matrices~\cite{DavidsonSzarek2001,Vershynin2018}:
\begin{itemize}
    \item for $G\in\mathbb R^{a\times b}$ with i.i.d.\ $\mathcal N(0,1)$ entries and $a\ge b$, $\sqrt a-\sqrt b-t\le s_{\min}(G)\le s_{\max}(G)\le\sqrt a+\sqrt b+t$ with probability at least $1-2e^{-t^2/2}$;
    \item for an index band $B$ and $X=u\Lambda_B^{1/2}$, whose rows are i.i.d.\ $\mathcal N(0,\Lambda_B)$, $\|X\|\le\sqrt{N\|\Lambda_B \|}+\sqrt{\operatorname{tr}\Lambda_B}+t\sqrt{\|\Lambda_B\|}$ with probability at least $1-e^{-t^2/2}$.
\end{itemize}
We take $t\asymp\sqrt{N}$. For a band $B=[m,(1+\varepsilon)m)$ with $\varepsilon m= C'N$, $C'>4$, the first fact applied to $u_B^\top\in\mathbb R^{|B|\times N}$ gives, w.h.p.,
\begin{equation}\label{eq:band}
  (\sqrt{C'}-2)^2N\,\|v\|^2\le\|u_B^\top v\|^2\le (\sqrt{C'}+2)^2N\,\|v\|^2
  \qquad\forall v\in\mathbb R^N .
\end{equation}
 
\begin{lemma}[Spectrum of $\Omega$]\label{lem:omega}
W.h.p.:
\begin{enumerate}
\item[(a)] $\lambda_{\min}(\Omega)\ge cN^{-\alpha}$, i.e.\ $\|\Omega^{-1}\|\le c^{-1}N^{\alpha}$;
\item[(b)] at least $N/2$ eigenvalues of $\Omega$ are at most $C'N^{-\alpha}$; hence $\operatorname{tr}\Omega^{-j}\ge cN^{1+j\alpha}$ and $\Omega^{-j}$ is saturated for $j=1,2,3$.
\end{enumerate}
\end{lemma}
\begin{proof}
(a) Take the band $B=[m,2m)$ with $m=9N$. By~\eqref{eq:band}, $v^\top\Omega v\ge\lambda_{2m}\|u_B^\top v\|^2\ge \lambda_{2m}N\|v\|^2\asymp N^{-\alpha}\|v\|^2$.
(b) For $B=\{I>N/2\}$, $\|\Omega_{>N/2}\|\le (2\sqrt{N} + c)^2\lambda_{N/2}\asymp N^{-\alpha}$. Since $\operatorname{rank}(\Omega-\Omega_{>N/2})\le N/2$, Weyl's inequality gives $\lambda_{N/2+1}(\Omega)\le\|\Omega_{>N/2}\|$.
\end{proof}
 
\begin{lemma}[Norm bounds]\label{lem:norms}
W.h.p.\ $\|C\|^2\le c_1N^{-1}$ and $\|\Lambda_\perp\|\le c_2 N^{-1-\alpha}$. Consequently
\begin{equation}
  \|K_k\Omega^{-1}\|\le\|\Omega^{-1}\|\,\|C\|^2\,\|\Lambda_\perp\|^k
  \le C''\,N^{\alpha-1-k(1+\alpha)},\qquad k=0,1,2 .
\end{equation}
\end{lemma}
\begin{proof}
Split the latent indices into the head band $\textrm{h.}=\{I\le N/4\}$ and the tail band $\textrm{t.}=\{I> N/4\}$. W.h.p.\ $s_{\min}(u_{\mathrm{h}})^2\ge cN$, and by Lemma~\ref{lem:omega}(a), $\hat cN^{-\alpha}\le\lambda_{\min}(\Omega_{\mathrm{t}})\le\|\Omega_{\mathrm{t}}\|\le \hat C N^{-\alpha}$. For the tail rows of $C$,
\begin{equation}
\|\Lambda_{\mathrm{t}}u_{\mathrm{t}}^\top\Omega^{-1}\|\le\|\Lambda_{\mathrm{t}}^{1/2}\|\,
\|\Lambda_{\mathrm{t}}^{1/2}u_{\mathrm{t}}^\top\Omega^{-1/2}\|\,\|\Omega^{-1/2}\|
\le \lambda_{N/4}^{1/2}\cdot 1\cdot C'N^{\alpha/2}\asymp N^{-1/2}.
\end{equation}
For the head rows, $\Omega=u_{\mathrm{h}}\Lambda_{\mathrm{h}}u_{\mathrm{h}}^\top+\Omega_{\mathrm{t}}$ gives $u_{\mathrm{h}}\Lambda_{\mathrm{h}}u_{\mathrm{h}}^\top\Omega^{-1}=I-\Omega_{\mathrm{t}}\Omega^{-1}$. Multiplying from the left by $u_{\mathrm{h}}^+=(u_{\mathrm{h}}^\top u_{\mathrm{h}})^{-1}u_{\mathrm{h}}^\top$, which satisfies $u_{\mathrm{h}}^+u_{\mathrm{h}}=I$ and $\|u_{\mathrm{h}}^+\|=s_{\min}(u_{\mathrm{h}})^{-1}$,
\begin{equation}
  \Lambda_{\mathrm{h}}u_{\mathrm{h}}^\top\Omega^{-1}=u_{\mathrm{h}}^+\big(I-\Omega_{\mathrm{t}}\Omega^{-1}\big),
  \qquad
  \|\Lambda_{\mathrm{h}}u_{\mathrm{h}}^\top\Omega^{-1}\|
  \le\frac{1+\|\Omega_{\mathrm{t}}\|\,\|\Omega^{-1}\|}{s_{\min}(u_{\mathrm{h}})}\le C'' N^{-1/2}.
\end{equation}
For $\Lambda_\perp$, $v^\top\Lambda_\perp v=\min_{z}\|\Lambda^{1/2}(v-u^\top z)\|^2$. Choosing $z=u_{\mathrm{h}}(u_{\mathrm{h}}^\top u_{\mathrm{h}})^{-1}v_{\mathrm{h}}$, the head coordinates vanish and $\|z\|^2\le\|v\|^2/s_{\min}(u_{\mathrm{h}})^2$, so
\begin{equation}
  v^\top\Lambda_\perp v\le2\lambda_{N/4}\|v_{\mathrm t}\|^2
  +2\|\Omega_{\mathrm{t}}\|\,\|z\|^2\le C\big(N^{-1-\alpha}+N^{-\alpha}N^{-1}\big)\|v\|^2 .
\end{equation}
\end{proof}
 
\begin{lemma}[Lower spectrum of $\mathcal W_k$]\label{lem:wk}
For $k=0,\, 1,\, 2$, w.h.p.\ $\lambda_{\min}(\mathcal W_k)\ge c_k\,N^{-1-2\alpha-k(1+\alpha)}$.
\end{lemma}
\begin{proof}
Fix $\varepsilon>0$, to be chosen small depending only on $\alpha$, and let $m:=C'N/\varepsilon$ with $C'>4$. Define the disjoint bands $B_i:=[2^im,2^i(1+\varepsilon)m)$ for $i=0,1$, so that $|B_i|\ge C'N$. Let $\bar\lambda_i:=\lambda_{2^im}\asymp N^{-1-\alpha}$. Then $\bar\lambda_1=2^{-1-\alpha}\bar\lambda_0$, and on $B_i$ we have $(1-\delta)\bar\lambda_i\le\lambda_I\le\bar\lambda_i$ with $\delta:=1-(1+\varepsilon)^{-1-\alpha}$. By~\eqref{eq:band}, w.h.p.\ for $i=0,1$ and all $w\in\mathbb R^N$,
\begin{equation}\label{eq:band2}
    c\,N\|w\|^2\le\|u_{B_i}^\top w\|^2\le C\,N\|w\|^2 .
\end{equation}
 
\emph{$k=0$.} $v^\top\mathcal W_0v=\sum_I\lambda_I^2(u_I^\top v)^2\ge(1-\delta)^2\bar\lambda_0^2\|u_{B_0}^\top v\|^2\ge c\,N\bar\lambda_0^2\|v\|^2\asymp N^{-1-2\alpha}\|v\|^2$.
 
\emph{$k=1,2$.} Let $\xi:=\Lambda u^\top v$, so that $\xi_I=\lambda_Iu_I^\top v$. Recall $\xi^\top\Lambda_\perp\xi=\min_{z}(\xi-u^\top z)^\top\Lambda(\xi-u^\top z)$ and $\Lambda_\perp\xi=\Lambda(\xi-u^\top z_\star)$ with $z_\star=\Omega^{-1}u\Lambda\xi$. Hence
\begin{equation*}
    v^\top\mathcal W_1v=\xi^\top\Lambda_\perp\xi=F_1(v),\qquad
    v^\top\mathcal W_2v=\|\Lambda_\perp\xi\|^2=\sum_I\lambda_I^2\bigl(u_I^\top(\lambda_Iv-z_\star)\bigr)^2\ge F_2(v),
\end{equation*}
where
\begin{equation*}
    F_\beta(v):=\min_{z\in\mathbb R^N}\sum_I\lambda_I^\beta\bigl(u_I^\top(\lambda_Iv-z)\bigr)^2 .
\end{equation*}
 
\emph{Two bands.} Fix $z\in\mathbb R^N$. On $B_i$, $u_I^\top(\lambda_Iv-z)=u_I^\top(\bar\lambda_i v-z)+(\lambda_I-\bar\lambda_i)\,u_I^\top v$ with $|\lambda_I-\bar\lambda_i|\le\delta\bar\lambda_0$. By~\eqref{eq:band2},
\begin{equation*}
    \Bigl(\sum_{I\in B_i}\bigl(u_I^\top(\lambda_Iv-z)\bigr)^2\Bigr)^{1/2}
    \ge\sqrt{cN}\,\|\bar\lambda_i v-z\|-\sqrt{CN}\,\delta\bar\lambda_0\|v\| .
\end{equation*}
Since $(\bar\lambda_0 v-z)-(\bar\lambda_1 v-z)=(\bar\lambda_0-\bar\lambda_1)v$, some $i\in\{0,1\}$ satisfies $\|\bar\lambda_i v-z\|\ge\frac12(\bar\lambda_0-\bar\lambda_1)\|v\|=\frac12(1-2^{-1-\alpha})\bar\lambda_0\|v\|$. Choosing $\varepsilon$ so small that $\sqrt C\,\delta\le\frac14\sqrt c\,(1-2^{-1-\alpha})$, for this $i$
\begin{equation*}
    \sum_{I\in B_i}\bigl(u_I^\top(\lambda_Iv-z)\bigr)^2\ \ge\ c'\,N\bar\lambda_0^2\|v\|^2 .
\end{equation*}
Since $\lambda_I^\beta\ge(1-\delta)^\beta\bar\lambda_1^\beta$ on $B_0\cup B_1$, and $z$ was arbitrary,
\begin{equation*}
    F_\beta(v)\ \ge\ c''\,N\bar\lambda_0^{2+\beta}\|v\|^2\ \asymp\ N^{1-(2+\beta)(1+\alpha)}\|v\|^2 .
\end{equation*}
For $k=\beta\in\{1,2\}$ the exponent is $1-(2+k)(1+\alpha)=-1-2\alpha-k(1+\alpha)$.
\end{proof}
 
\begin{proposition}[Saturation]\label{prop:saturation}
W.h.p.\ each of the $A$-loops~\eqref{eq:Aloops} is saturated:
\begin{equation*}
  \operatorname{tr}I=N\|I\|,\qquad
  \operatorname{tr}\Omega^{-1}\ge cN\|\Omega^{-1}\|,\qquad
  \operatorname{tr}\Omega^{-2}\ge cN\|\Omega^{-1}\|^2,\qquad
  \operatorname{tr}(K_k\Omega^{-1})\ge cN\|K_k\Omega^{-1}\|\quad(k=0,1,2).
\end{equation*}
\end{proposition}
\begin{proof}
The first three follow from Lemma~\ref{lem:omega}. For the last, since $\operatorname{tr}(XY)\ge\lambda_{\min}(Y)\operatorname{tr}X$ for $X,Y\succeq0$,
\begin{equation}
  \operatorname{tr}(K_k\Omega^{-1})=\operatorname{tr}(\Omega^{-3}\mathcal W_k)
  \ge\lambda_{\min}(\mathcal W_k)\operatorname{tr}\Omega^{-3}
  \ge c\,N^{-1-2\alpha-k(1+\alpha)+1+3\alpha}
  =c\,N^{\alpha-k(1+\alpha)},
\end{equation}
by Lemmas~\ref{lem:omega}(b) and~\ref{lem:wk}, which matches $N\|K_k\Omega^{-1}\|$ by Lemma~\ref{lem:norms}.
\end{proof}
 
This proves part (b), and hence Lemma~\ref{lem:saturation}. Consequently, the expectation of each term $\mathcal T$ of Appendix~\ref{sssec:step2} is
\begin{equation}
  \langle\,\mathcal T\rangle=\left\langle \Big[\prod_{i=1}^m\Big(\sum_{(p,q)\ \mathrm{planar}}
  \mu(p,q)N^{-n_i-d(p,q)}\prod_{c}\operatorname{tr}A_c
  \prod_{c'}\langle\operatorname{tr}W^{K_{c'}}\rangle\cdot
  \prod_{j=1}^{m'} \operatorname{tr}G_j\right\rangle_u\bigl(1+o(1)\bigr),
\end{equation}
where the $G_j$ are the feature loops~\eqref{eq:Gloops}.
 
\subsection{Average over $u$: deterministic equivalents}\label{sssec:step4}
 
We first claim that each $u$-trace $G$ concentrates around a deterministic value on its natural scale $S_G=N^{1+\sigma_G}$ in probability, with $\operatorname{Var}G=O(S_G^2N^{-2})$. This is the law of large numbers for traces of random matrices, proved by the Nash--Poincar\'e inequality as in \citet{pasturscherbina2011} \citep[see also][]{CouilletLiao2022}. Hence $\langle\cdot\rangle_u$ of a product of $u$-traces equals the product of their expectations at leading order, and it remains to evaluate single loops. We apply a generalization of the arguments in~\citet{maloney2022solvable} to obtain the results.
 
\paragraph{Deterministic equivalents.}
We take $\sigma_u=1$; for general $\sigma_u$, $\operatorname{tr}\Omega^{-k}$ acquires a factor $\sigma_u^{-2k}$ and $K_k$ a factor $\sigma_u^{-2}$, while $\Lambda_\perp$ is unchanged. We use the notation of~\citet{maloney2022solvable}: let $\Delta>0$ be the unique solution of the self-consistent equation
\begin{equation}\label{eq:kappa}
    \sum_{I}\frac{\lambda_I}{N\lambda_I+\Delta}=1,
\end{equation}
and write
\begin{equation}
    \pi_I:=\frac{N\lambda_I}{N\lambda_I+\Delta},\qquad
    \varpi_k:=\sum_I\pi_I^k ,
\end{equation}
so that $\varpi_1=N$ by~\eqref{eq:kappa}. Here $\pi_I\in(0,1)$ is the fraction of the latent direction $I$ learned by the linear model, and $\Delta$ is the quantity that controls the linear test loss of~\citet{maloney2022solvable}; we show below that $\Delta=\operatorname{tr}\Lambda_\perp=\lambda_\perp$ (Proposition~\ref{prop:L0}). The linear model requires only $\operatorname{tr}\Lambda_\perp=\Delta$; the second-order coefficients also require the traces in Lemma~\ref{lem:de}, which follow by a generalization of the methods of~\citet{maloney2022solvable}.
 
\begin{lemma}[Deterministic equivalents]\label{lem:de}
As $N\to\infty$ with $M/N\to\infty$, the following hold up to a factor $1+o(1)$ in probability:
\begin{equation}
\begin{aligned}
    \operatorname{tr}\Omega^{-1}&=\frac N\Delta, &
    \operatorname{tr}\Omega^{-2}&=\frac{N^2}{\Delta^2\,(N-\varpi_2)}, &
    \operatorname{tr}K_0&=\frac{\varpi_2}{N-\varpi_2},\\
    \operatorname{tr}\Lambda_\perp&=\Delta, &
    \operatorname{tr}\Lambda_\perp^2&=\frac{\Delta^2\,\varpi_2}{N(N-\varpi_2)}, &
    \operatorname{tr}\Lambda_\perp^3&=\frac{\Delta^3\bigl(N^2\varpi_3-\varpi_2^3\bigr)}{N^2(N-\varpi_2)^3}.
\end{aligned}
\end{equation}
\end{lemma}
 
\begin{proof}
 
\emph{(i).} For $z\ge0$ let $\Omega(z):=\Omega+zI_N$ and $t(z):=\operatorname{tr}\Omega(z)^{-1}$. By~\citet{maloney2022solvable}, who use $\gamma$ for $z$, $\Delta(z):=N/t(z)$ satisfies
\begin{equation}\label{eq:kappaz}
    1=\sum_I\frac{\lambda_I}{N\lambda_I+\Delta(z)}+\frac{z}{\Delta(z)} .
\end{equation}
At $z=0$ it reduces to~\eqref{eq:kappa} and gives $\operatorname{tr}\Omega^{-1}=N/\Delta$. It also shows $\lambda_Iu_I^\top\Omega^{-1}u_I=\pi_I$.
 
\emph{(ii).} Differentiating~\eqref{eq:kappaz} at $z=0$ and using $\sum_I\lambda_I/(N\lambda_I+\Delta)^2=(N-\varpi_2)/(N\Delta)$ gives $\Delta'(0)=N/(N-\varpi_2)$, hence $\operatorname{tr}\Omega^{-2}=-t'(0)=N\Delta'(0)/\Delta^2=N^2/\bigl(\Delta^2(N-\varpi_2)\bigr)$.
 
\emph{(iii).} Let $\Lambda_\perp(z):=\Lambda-\Lambda u^\top\Omega(z)^{-1}u\Lambda$. By the push-through identity,
\begin{equation}
    \Lambda_\perp(z)=z\,\Lambda^{1/2}\bigl(\Lambda^{1/2}u^\top u\,\Lambda^{1/2}+z\bigr)^{-1}\Lambda^{1/2},
\end{equation}
and $\partial_z\Lambda_\perp(z)|_{z=0}=\Lambda u^\top\Omega^{-2}u\Lambda=CC^\top$. Hence $\operatorname{tr}K_0=\operatorname{tr}(CC^\top)=\partial_z\operatorname{tr}\Lambda_\perp(z)|_{z=0}$. By (i), $\operatorname{tr}\Lambda_\perp(z)=\sum_I\lambda_I\Delta(z)/(N\lambda_I+\Delta(z))=\Delta(z)-z$. This gives $\operatorname{tr}\Lambda_\perp=\Delta$, and $\operatorname{tr}K_0=\Delta'(0)-1=\varpi_2/(N-\varpi_2)$.
 
\emph{(iv).} Let $\hat\Omega:=\Lambda^{1/2}u^\top u\Lambda^{1/2}$, $R_s:=(\hat\Omega+z+s\Lambda)^{-1}$ and $f(s):=\operatorname{tr}(\Lambda R_s)$. Since $\partial_sR_s=-R_s\Lambda R_s$,
\begin{equation}
    \operatorname{tr}\Lambda_\perp(z)^k=z^k\operatorname{tr}\bigl((\Lambda R_0)^k\bigr)=\frac{(-1)^{k-1}z^k}{(k-1)!}\,\partial_s^{k-1}f(s)\big|_{s=0}.
\end{equation}
To evaluate $f$, write $D_s:=z+s\Lambda$ and $\lambda^{(s)}_I:=\lambda_I/(z+s\lambda_I)$. The Woodbury identity gives
\begin{equation}
    R_s=D_s^{-1}-D_s^{-1}\Lambda^{1/2}u^\top\bigl(I_N+\Omega^{(s)}\bigr)^{-1}u\Lambda^{1/2}D_s^{-1},\qquad
    \Omega^{(s)}:=u\operatorname{diag}\bigl(\lambda^{(s)}\bigr)u^\top ,
\end{equation}
so that
\begin{equation}
    f(s)=\sum_I\lambda^{(s)}_I-\sum_I\bigl(\lambda^{(s)}_I\bigr)^2\,u_I^\top\bigl(\Omega^{(s)}+I_N\bigr)^{-1}u_I .
\end{equation}
This is the setting of (i) with the spectrum $\{\lambda^{(s)}_I\}$ in place of $\{\lambda_I\}$ and spectral parameter $1$. Analogous to (i), $\lambda^{(s)}_Iu_I^\top(\Omega^{(s)}+I_N)^{-1}u_I=N\lambda^{(s)}_I/(N\lambda^{(s)}_I+\hat\Delta)$, where $\sum_I\lambda^{(s)}_I/(N\lambda^{(s)}_I+\hat\Delta)+1/\hat\Delta=1$. Hence $f(s)=\hat\Delta\sum_I\lambda^{(s)}_I/(N\lambda^{(s)}_I+\hat\Delta)=\hat\Delta(s)-1$, where $\hat\Delta(s)$ solves
\begin{equation}\label{eq:kappas}
    \sum_I\frac{\lambda_I}{N\lambda_I+\hat\Delta\,(z+s\lambda_I)}+\frac1{\hat\Delta}=1 .
\end{equation}
At $s=0$, comparison with~\eqref{eq:kappaz} gives $z\hat\Delta(0)=\Delta(z)$. Differentiating~\eqref{eq:kappas} once and twice in $s$ at $s=0$, and then letting $z\to0$, gives $\operatorname{tr}\Lambda_\perp^2$ and $\operatorname{tr}\Lambda_\perp^3$. For instance,
\begin{equation*}
    \operatorname{tr}\Lambda_\perp(z)^2=-z^2\hat\Delta'(0)=\frac{\Delta\,\varpi_2/N^2}{(N-\varpi_2)/(N\Delta)+z/\Delta^2}\;\xrightarrow{z\to0}\;\frac{\Delta^2\varpi_2}{N(N-\varpi_2)} ,
\end{equation*}
with $\Delta=\Delta(z)$ and $\varpi_2$ evaluated at $\Delta(z)$.
\end{proof}
 
\paragraph{Analytic expression.}
For $\lambda_I=I^{-1-\alpha}/Z$ with $Z=\zeta(1+\alpha)$ (so that $\operatorname{tr}\Lambda=1$) and $M\gg N$, sums over $I$ become Beta integrals. With $\nu:=1/(1+\alpha)$ and
\begin{equation}
    J_n:=\int_0^\infty\frac{dt}{(1+t^{1+\alpha})^n}=\frac{\Gamma(1+\nu)\,\Gamma(n-\nu)}{\Gamma(n)},\qquad
    J_1=\frac{\pi\nu}{\sin\pi\nu},\quad J_2=(1-\nu)J_1,\quad J_3=\tfrac12(1-\nu)(2-\nu)J_1,
\end{equation}
one has $\sum_If(N\lambda_I/\Delta)\simeq(Z\Delta/N)^{-\nu}\int_0^\infty f(t^{-1-\alpha})\,dt$. Equation~\eqref{eq:kappa} gives $(Z\Delta/N)^{-\nu}J_1=N$, i.e.\
\begin{equation}
    \lambda_\perp=\Delta\simeq\frac{J_1^{1+\alpha}}{Z}\,N^{-\alpha},
\end{equation}
which is the power-law asymptotics of $\Delta$ in~\citet{maloney2022solvable}, with $J_1^{1+\alpha}=[\Gamma(1+\nu)\Gamma(1-\nu)]^{1+\alpha}$. The remaining sums are
\begin{equation}
    N-\varpi_2=\sum_I\pi_I(1-\pi_I)\simeq\nu N,\qquad \varpi_2\simeq(1-\nu)N,\qquad \varpi_3\simeq\tfrac12(1-\nu)(2-\nu)N .
\end{equation}
Inserting these into Lemma~\ref{lem:de} gives Table~\ref{tab:de}.
\begin{table}[!ht]
\centering\small
\caption{Deterministic equivalents of the $u$-traces for $\lambda_I=I^{-1-\alpha}/\zeta(1+\alpha)$, $\sigma_u=1$, $M\gg N$. Here $\Delta=\lambda_\perp\simeq J_1^{1+\alpha}N^{-\alpha}/\zeta(1+\alpha)$ solves~\eqref{eq:kappa}. The last column is the order in $N$.}
\label{tab:de}
\renewcommand{\arraystretch}{1.35}
\begin{tabular}{>{$}l<{$}>{$}l<{$}>{$}l<{$}>{$}l<{$}}
\toprule
\text{trace} & \text{general spectrum} & \text{power law} & \text{order}\\
\midrule
\operatorname{tr}\Omega^{-1} & N/\Delta & N/\Delta & N^{1+\alpha}\\
\operatorname{tr}\Omega^{-2} & N^2/\bigl(\Delta^2(N-\varpi_2)\bigr) & (1+\alpha)N/\Delta^2 & N^{1+2\alpha}\\
\operatorname{tr}K_0=\operatorname{tr}(C^\top C) & \varpi_2/(N-\varpi_2) & \alpha & N^{0}\\
\operatorname{tr}\Lambda_\perp=\lambda_\perp & \Delta & \Delta & N^{-\alpha}\\
\operatorname{tr}\Lambda_\perp^2 & \Delta^2\varpi_2/\bigl(N(N-\varpi_2)\bigr) & \alpha\,\Delta^2/N & N^{-1-2\alpha}\\
\operatorname{tr}\Lambda_\perp^3 & \Delta^3(N^2\varpi_3-\varpi_2^3)/\bigl(N^2(N-\varpi_2)^3\bigr) & \tfrac12\alpha(1+3\alpha)\,\Delta^3/N^2 & N^{-2-3\alpha}\\
\bottomrule
\end{tabular}
\end{table}
\paragraph{Results for the $\Omega$-model.}
The $\Omega$-model terms also produce traces of $\Omega K_0=\Omega C^\top C$. Since $C\Omega C^\top=\Lambda u^\top\Omega^{-1}u\Lambda=\Lambda-\Lambda_\perp$,
\begin{equation}
    \operatorname{tr}(\Omega K_0)=\operatorname{tr}\Lambda-\lambda_\perp=1-\lambda_\perp,\qquad
    \operatorname{tr}\bigl((\Omega K_0)^2\bigr)=\operatorname{tr}\bigl((\Lambda-\Lambda_\perp)^2\bigr)=\zeta_2+O(\Delta/N),
\end{equation}
so at leading order they are constants $1$ and $\zeta_2$.
 
After the average over $V$, the feature loops of the leading terms reduce to the components in Table~\ref{tab:factors}. For example,
\begin{equation*}
    \operatorname{tr}q=\operatorname{tr}(W^{-1}\Omega^{-1})\simeq\tfrac1N\operatorname{tr}W^{-1}\operatorname{tr}\Omega^{-1}.
\end{equation*}
Of the loops~\eqref{eq:Aloops}--\eqref{eq:Gloops}, only $\operatorname{tr}\Omega^{-1}$ and $\operatorname{tr}K_0$ survive in the leading terms of $L_2$ for the $\mathrm{Id}$-model, together with $\operatorname{tr}\Lambda_\perp$, $\operatorname{tr}\Lambda_\perp^2$ and $\operatorname{tr}\Pi_\perp=T-N$ (Table~\ref{tab:lead-under}).
\begin{table}[!ht]
\centering\small
\caption{Components at leading order. Left: $N<T$, with $W\sim W_N(I,T)$. Right: $N>T$, with $G^\top G\sim W_T(I,N)$ (Appendix~\ref{sec:overparam}).}
\label{tab:factors}
\renewcommand{\arraystretch}{1.3}
\begin{tabular}{@{}>{$}l<{$}>{$}l<{$}@{\qquad}>{$}l<{$}>{$}l<{$}@{}}
\toprule
\multicolumn{2}{c}{$N<T$} & \multicolumn{2}{c}{$N>T$}\\
\midrule
\operatorname{tr}(\Omega q) & \dfrac1{\tau-1} & \operatorname{tr}(Q\Sigma) & \dfrac{\tau}{1-\tau}\\
\operatorname{tr}q & \dfrac{1}{(\tau-1)\Delta} & \operatorname{tr}Q & \dfrac{\tau}{(1-\tau)\tilde\Delta}\\
\operatorname{tr}(\Omega q^2) & \dfrac{\tau}{N(\tau-1)^3\Delta} & \operatorname{tr}(Q^2\Sigma) & \dfrac{\tau^2}{T(1-\tau)^3\tilde\Delta}\\
 & & \operatorname{tr}\bigl((Q\Sigma)^2\bigr) & \dfrac{\tau^2}{T(1-\tau)^3}\\
\operatorname{tr}\Pi_\perp=\operatorname{tr}\Pi_\perp^2 & T-N & \operatorname{tr}\Pi_{\ker} & N-T\\
\bottomrule
\end{tabular}
\end{table}
\subsection{Assembly of the coefficients}\label{sssec:step5}
 
Let $\mathcal P=I_M-u^\top q\,\Phi X^\top$ be the latent residual operator of least squares. Then
\begin{equation*}
    \operatorname{tr}(\mathcal P^\top\Lambda\mathcal P)=\lambda_\perp+\operatorname{tr}(\Phi^\top q\,\Omega\,q\,\Phi\,X_\perp^\top X_\perp)\simeq\lambda_\perp\,\frac{\tau}{\tau-1}.
\end{equation*}
 
\paragraph{Linear test loss (Proposition~\ref{prop:L0}, $N<T$).}
At $\kappa=0$, $\theta^{(0)}=q\Phi y$ with $y=\Phi^\top C^\top w+X_\perp^\top w+\epsilon$, so $v_0=u^\top\theta^{(0)}-w=-\mathcal P w+u^\top q\Phi\epsilon$. By the decomposition of the test loss,
\begin{equation*}
    2L_0=\left \langle w^\top\Lambda_\perp w\right\rangle + \left\langle (w^\top X_\perp+\epsilon^\top)\,\Phi^\top q\,\Omega\,q\,\Phi\,(X_\perp^\top w+\epsilon)\right\rangle
    =\sigma_w^2\lambda_\perp+(\sigma_w^2\lambda_\perp+\sigma_\epsilon^2)\operatorname{tr}(\Omega q).
\end{equation*}
With $\operatorname{tr}(\Omega q)\to1/(\tau-1)$ (Table~\ref{tab:factors}), this gives $L_0=\frac12(\sigma_w^2\lambda_\perp\tau+\sigma_\epsilon^2)/(\tau-1)$, i.e.\ Proposition~\ref{prop:L0} for $N<T$.
 
\paragraph{Leading diagrams of $L_2$ for the $\mathrm{Id}$-model.}
Table~\ref{tab:lead-under} lists the $31$ leading diagrams of $L_2$ for the $\mathrm{Id}$-model, out of the $262$ distinct diagrams produced by Appendix~\ref{sssec:step2}. Substituting Tables~\ref{tab:de} and~\ref{tab:factors}, the $\sigma_\epsilon^0$, $\sigma_\epsilon^2$ and $\sigma_\epsilon^4$ groups sum to
\begin{equation*}
    \frac{\sigma_U^2\tau}{4(\tau-1)^3}\,(3-\iota)(1+\iota)\,\sigma_w^4\lambda_\perp,\qquad
    \frac{\sigma_U^2\tau}{4(\tau-1)^3}\,2(3+\iota)\,\sigma_w^2\sigma_\epsilon^2,\qquad
    \frac{\sigma_U^2\tau}{4(\tau-1)^3}\,\frac{3\sigma_\epsilon^4}{\lambda_\perp},
\end{equation*}
which is the $\tau>1$ case of~\eqref{eq:L2-unc}. The $\Omega$-model, and the coefficients of the teacher meta-feature in Appendix~\ref{app:teacher-metafeature}, follow by the same method.
 
\begin{table}[!ht]\centering\small
\caption{Leading diagrams of $L_2$ for the $\mathrm{Id}$-model, $N<T$. The term of order $\sigma_\epsilon^{2j}$ carries the factor $\sigma_U^2\sigma_w^{4-2j}\sigma_\epsilon^{2j}$.}\label{tab:lead-under}
\renewcommand{\arraystretch}{1.15}\begin{tabular}{@{}c>{$}r<{$}>{$}l<{$}@{}}\toprule
order & \text{coeff.} & \text{product of traces}\\\midrule
$\sigma_\epsilon^{0}$ & -1 & \operatorname{tr}K_0\,\operatorname{tr}\Lambda_\perp^2\,\operatorname{tr}\Pi_\perp\,\operatorname{tr}q\\
 & +\tfrac{1}{4} & (\operatorname{tr}K_0)^{2}\,\lambda_\perp\,\operatorname{tr}(\Omega q)\\
 & +\tfrac{1}{2} & \operatorname{tr}K_0\,\lambda_\perp^{2}\,\operatorname{tr}q\,\operatorname{tr}(\Omega q)\\
 & +\tfrac{1}{4} & \lambda_\perp^{3}\,(\operatorname{tr}q)^{2}\,\operatorname{tr}(\Omega q)\\
 & -1 & \lambda_\perp\,\operatorname{tr}\Lambda_\perp^2\,\operatorname{tr}\Pi_\perp\,(\operatorname{tr}q)^{2}\,\operatorname{tr}(\Omega q)\\
 & -1 & \operatorname{tr}K_0\,\lambda_\perp^{2}\,\operatorname{tr}\Pi_\perp\,\operatorname{tr}(\Omega q^2)\\
 & -1 & \lambda_\perp^{3}\,\operatorname{tr}\Pi_\perp\,\operatorname{tr}q\,\operatorname{tr}(\Omega q^2)\\
 & +\tfrac{1}{2} & \operatorname{tr}K_0\,\lambda_\perp^{2}\,\operatorname{tr}q\\
 & -1 & \lambda_\perp\,\operatorname{tr}\Lambda_\perp^2\,\operatorname{tr}\Pi_\perp\,(\operatorname{tr}q)^{2}\\
 & +\tfrac{1}{2} & \operatorname{tr}K_0\,\operatorname{tr}\Lambda_\perp^2\,(\operatorname{tr}\Pi_\perp)^{2}\,\operatorname{tr}(\Omega q^2)\\
 & +\tfrac{1}{2} & \operatorname{tr}K_0\,\lambda_\perp^{2}\,\operatorname{tr}\Pi_\perp^2\,\operatorname{tr}(\Omega q^2)\\
 & -1 & \operatorname{tr}K_0\,\operatorname{tr}\Lambda_\perp^2\,\operatorname{tr}\Pi_\perp\,\operatorname{tr}q\,\operatorname{tr}(\Omega q)\\
 & +\tfrac{3}{2} & \lambda_\perp\,\operatorname{tr}\Lambda_\perp^2\,(\operatorname{tr}\Pi_\perp)^{2}\,\operatorname{tr}q\,\operatorname{tr}(\Omega q^2)\\
 & +\tfrac{3}{2} & \lambda_\perp^{3}\,\operatorname{tr}\Pi_\perp^2\,\operatorname{tr}q\,\operatorname{tr}(\Omega q^2)\\
 & +\tfrac{1}{4} & (\operatorname{tr}K_0)^{2}\,\lambda_\perp\\
 & +\tfrac{1}{4} & \lambda_\perp^{3}\,(\operatorname{tr}q)^{2}\\
\midrule
$\sigma_\epsilon^{2}$ & +\tfrac{1}{2} & \operatorname{tr}K_0\,\lambda_\perp\,\operatorname{tr}q\,\operatorname{tr}(\Omega q)\\
 & +\tfrac{1}{2} & \lambda_\perp^{2}\,(\operatorname{tr}q)^{2}\,\operatorname{tr}(\Omega q)\\
 & +3 & \lambda_\perp^{2}\,\operatorname{tr}\Pi_\perp^2\,\operatorname{tr}q\,\operatorname{tr}(\Omega q^2)\\
 & -2 & \lambda_\perp^{2}\,\operatorname{tr}\Pi_\perp\,\operatorname{tr}q\,\operatorname{tr}(\Omega q^2)\\
 & -1 & \operatorname{tr}K_0\,\lambda_\perp\,\operatorname{tr}\Pi_\perp\,\operatorname{tr}(\Omega q^2)\\
 & +\tfrac{1}{2} & \lambda_\perp^{2}\,(\operatorname{tr}q)^{2}\\
 & +\tfrac{3}{2} & \operatorname{tr}\Lambda_\perp^2\,(\operatorname{tr}\Pi_\perp)^{2}\,\operatorname{tr}q\,\operatorname{tr}(\Omega q^2)\\
 & -1 & \operatorname{tr}\Lambda_\perp^2\,\operatorname{tr}\Pi_\perp\,(\operatorname{tr}q)^{2}\\
 & +\tfrac{1}{2} & \operatorname{tr}K_0\,\lambda_\perp\,\operatorname{tr}\Pi_\perp^2\,\operatorname{tr}(\Omega q^2)\\
 & +\tfrac{1}{2} & \operatorname{tr}K_0\,\lambda_\perp\,\operatorname{tr}q\\
 & -1 & \operatorname{tr}\Lambda_\perp^2\,\operatorname{tr}\Pi_\perp\,(\operatorname{tr}q)^{2}\,\operatorname{tr}(\Omega q)\\
\midrule
$\sigma_\epsilon^{4}$ & +\tfrac{1}{4} & \lambda_\perp\,(\operatorname{tr}q)^{2}\,\operatorname{tr}(\Omega q)\\
 & -1 & \lambda_\perp\,\operatorname{tr}\Pi_\perp\,\operatorname{tr}q\,\operatorname{tr}(\Omega q^2)\\
 & +\tfrac{3}{2} & \lambda_\perp\,\operatorname{tr}\Pi_\perp^2\,\operatorname{tr}q\,\operatorname{tr}(\Omega q^2)\\
 & +\tfrac{1}{4} & \lambda_\perp\,(\operatorname{tr}q)^{2}\\
\bottomrule\end{tabular}\end{table}
 
\subsection{Overparameterized regime ($N>T$)}\label{sec:overparam}
 
For $N>T$ the feature Gram matrix $\Phi\Phi^\top\in\mathbb R^{N\times N}$ has rank $T<N$, so $q=(\Phi\Phi^\top)^{-1}$ of Appendix~\ref{sssec:step1} does not exist. Two changes are needed. First, the training problem has a manifold of interpolating solutions, and the ridgeless limit selects the minimum-norm one. Second, the invertible Gram matrix is now $\Phi^\top\Phi\in\mathbb R^{T\times T}$, so we condition on the inputs $X$ instead of the projection $u$. The second change is the duality $N\leftrightarrow T$ of~\citet{maloney2022solvable}; under it, every average of Appendices~\ref{sssec:step2}--\ref{sssec:step4} carries over.
 
\subsubsection{The minimum-norm optimizer}\label{sssec:over-solve}
 
\paragraph{Lagrange conditions.}
The optimizer $\theta$ solves
\begin{equation}
    \min_\theta\ \tfrac12\|\theta\|^2\quad\text{s.t.}\quad \Phi^\top\theta+\tfrac\kappa2\Psi(\theta,\theta)=y ,
\end{equation}
with the $T$ constraints $z(x_\alpha;\theta)=y_\alpha$. With multipliers $\ell\in\mathbb R^T$, the Lagrangian is $\frac12\|\theta\|^2-\ell^\top\bigl(\Phi^\top\theta+\frac\kappa2\Psi(\theta,\theta)-y\bigr)$. Since $\partial_\theta\,\ell^\top\Psi(\theta,\theta)=2P(\theta)\ell$, stationarity and feasibility read
\begin{equation}\label{eq:kkt}
  \theta=\big(\Phi+\kappa P(\theta)\big)\ell,\qquad
  \Phi^\top\theta+\tfrac\kappa2\Psi(\theta,\theta)=y .
\end{equation}
At $\kappa=0$ this is the linear minimum-norm optimizer $\theta^{(0)}=\Phi(\Phi^\top\Phi)^{-1}y$. The Hessian of the Lagrangian is $I_N-\kappa\sum_\alpha\ell_\alpha\psi_\alpha$, which is positive definite for small $\kappa$. The solution branch through $\theta^{(0)}$ is therefore a strict local minimizer and is analytic in $\kappa$.
 
\paragraph{Order-by-order solution.}
Let
\begin{equation}
    Q:=(\Phi^\top\Phi)^{-1}\in\mathbb R^{T\times T},\qquad \Pi_{\ker}:=I_N-\Phi Q\Phi^\top ,
\end{equation}
so that $\Pi_{\ker}$ projects onto $\ker\Phi^\top$, the directions in parameter space that the linear model cannot see on the training set. Insert $\theta=\sum_n\kappa^n\theta^{(n)}$ and $\mu=\sum_n\kappa^n\ell^{(n)}$ into~\eqref{eq:kkt}, and write
\begin{equation}
    R_n:=\sum_{m+l=n-1}P(\theta^{(m)})\ell^{(l)}\in\mathbb R^N,\qquad s_n:=\tfrac12\sum_{m+l=n-1}\Psi(\theta^{(m)},\theta^{(l)})\in\mathbb R^T
\end{equation}
for the terms generated at lower orders.
\begin{itemize}
    \item \emph{Order $0$.} $\theta^{(0)}=\Phi\ell^{(0)}$ and $\Phi^\top\theta^{(0)}=y$ give $\ell^{(0)}=Qy$ and $\theta^{(0)}=\Phi Qy$.
    \item \emph{Order $n\ge1$.} Stationarity gives $\theta^{(n)}=\Phi\ell^{(n)}+R_n$, and feasibility gives $\Phi^\top\theta^{(n)}+s_n=0$. Substituting the first into the second, $\Phi^\top\Phi\,\ell^{(n)}=-(s_n+\Phi^\top R_n)$.
\end{itemize}
Hence
\begin{equation}\label{eq:over-recursion}
  \ell^{(0)}=Qy,\quad \theta^{(0)}=\Phi Qy,\qquad
  \ell^{(n)}=-Q\big(s_n+\Phi^\top R_n\big),\quad
  \theta^{(n)}=\Pi_{\ker}R_n-\Phi Q\,s_n .
\end{equation}
The two terms of $\theta^{(n)}$ have a direct interpretation. $-\Phi Q\,s_n$ is the minimum-norm correction that restores the constraints violated by the meta-feature term. $\Pi_{\ker}R_n$ is the component of the stationarity force $P(\theta)\ell$ invisible to the constraints. The second term has no analogue for $N<T$: there $\ker\Phi^\top=\{0\}$, and the role of $\Pi_{\ker}$ is played by the residual projection $\Pi_\perp$ in sample space.
 
\paragraph{The interpolation identity.}
Since $z(x;\theta)=x^\top\beta(\theta)$, feasibility states $X^\top\beta=y=X^\top w+\epsilon$, i.e.\ exactly
\begin{equation}\label{eq:interp}
    X^\top v=\epsilon,\qquad v=\beta(\theta)-w .
\end{equation}
Let $\Sigma:=X^\top X$ and $\Pi_X^\perp:=I_M-X\Sigma^{-1}X^\top$, the projection onto the latent directions not spanned by the training inputs. By~\eqref{eq:interp}, the component of $v$ along $\operatorname{col}X$ is the interpolated noise $X\Sigma^{-1}\epsilon$, to all orders in $\kappa$. The test loss is therefore controlled by the component $\Pi_X^\perp v$, which we compute next.
 
\subsubsection{Duality}\label{sssec:duality}
 
\paragraph{Transpose symmetry.}
Write $X=\Lambda^{1/2}Z$ and $\tilde u:=u\Lambda^{1/2}$, where $Z\in\mathbb R^{M\times T}$ and $u\in\mathbb R^{N\times M}$ have i.i.d.\ $\mathcal N(0,1)$ entries. Then
\begin{equation}
    \Phi=uX=\tilde u\,Z,\qquad \Phi^\top=Z^\top\Lambda^{1/2}u^\top .
\end{equation}
Exchanging $u\leftrightarrow Z^\top$ maps $\Phi$ to $\Phi^\top$ and exchanges the two Gram matrices,
\begin{equation}
    \Omega=u\Lambda u^\top\in\mathbb R^{N\times N}\quad\longleftrightarrow\quad \Sigma=Z^\top\Lambda Z\in\mathbb R^{T\times T},
\end{equation}
which have the same law with $N\leftrightarrow T$. This is the origin of the $N\leftrightarrow T$ duality of the linear model.
 
\paragraph{Dual decomposition.}
For $N<T$ we regressed the inputs on the features given $u$: $X=C\Phi+X_\perp$ with $C=\Lambda u^\top\Omega^{-1}$. For $N>T$ we regress the projection on the features given $X$. Since $\Phi=uX$, $uX\Sigma^{-1}X^\top=\Phi\Sigma^{-1}X^\top$, and
\begin{equation}\label{eq:dualdec}
  u=\Phi\Sigma^{-1}X^\top+u_\perp,\qquad u_\perp:=u\,\Pi_X^\perp .
\end{equation}
Given $X$, the rows of $u$ are i.i.d.\ $\mathcal N(0,I_M)$, so:
\begin{itemize}
    \item $\Phi=G\Sigma^{1/2}$, with $G\in\mathbb R^{N\times T}$ standard Gaussian;
    \item $u_\perp$ is Gaussian with propagator $\langle (u_\perp)_{iI}(u_\perp)_{jJ}\mid X\rangle=\delta_{ij}(\Pi_X^\perp)_{IJ}$;
    \item $u_\perp$ is independent of $\Phi$, because $uX$ and $u\Pi_X^\perp$ are projections of a Gaussian matrix onto orthogonal subspaces.
\end{itemize}
Consequently $Q=\Sigma^{-1/2}(G^\top G)^{-1}\Sigma^{-1/2}$ and $\Pi_{\ker}=I_N-G(G^\top G)^{-1}G^\top$, with $G^\top G\sim W_T(I,N)$.
 
\paragraph{The expression of $L_2$ before averaging, $N>T$}
Since $u^\top=X\Sigma^{-1}\Phi^\top+u_\perp^\top$ and $\Pi_X^\perp X=0$, we have $\Pi_X^\perp u^\top\theta=u_\perp^\top\theta$. Together with~\eqref{eq:interp},
\begin{equation}\label{eq:edual}
  v=X\Sigma^{-1}\epsilon-\Pi_X^\perp w+u_\perp^\top\theta+\tfrac\kappa2\,\Pi_X^\perp B(\theta,\theta).
\end{equation}
Expanding in $\kappa$ with~\eqref{eq:over-recursion},
\begin{equation}
  v_0=X\Sigma^{-1}\epsilon-\Pi_X^\perp w+u_\perp^\top\theta^{(0)},\qquad
  v_n=u_\perp^\top\theta^{(n)}+\Pi_X^\perp\mathcal B_n\quad(n\ge1),\qquad
  \mathcal B_n:=\tfrac12\!\!\sum_{m+l=n-1}\!\!B(\theta^{(m)},\theta^{(l)}).
\end{equation}
This is the exact dual of Appendix~\ref{sssec:step1}:
\begin{itemize}
    \item $L_2$ is a polynomial in the Gaussian tensors $(U,\mathcal U,w,\epsilon,u_\perp)$;
    \item its coefficients are words in $Q$, $\Sigma$, $X$, $\Lambda$, $\Pi_X^\perp$, $\Phi$ and $\Pi_{\ker}$, which depend only on $(X,G)$;
    \item the residual variable $u_\perp$ replaces $X_\perp$, and $\Pi_{\ker}$ replaces $\Pi_\perp$.
\end{itemize}
The pathwise coefficients were checked against a Newton solution of~\eqref{eq:kkt}.
 
\paragraph{Dictionary.}
The averages of Appendices~\ref{sssec:step2}--\ref{sssec:step4} apply verbatim under the following correspondence.
\begin{center}
\renewcommand{\arraystretch}{1.2}
\begin{tabular}{@{}lll@{}}
\toprule
& $N<T$ (condition on $u$) & $N>T$ (condition on $X$)\\
\midrule
training solution & least squares & minimum-norm optimizer\\
regression & $X=C\Phi+X_\perp$ & $u=\Phi\Sigma^{-1}X^\top+u_\perp$\\
Gaussian factor & $\Phi=\Omega^{1/2}Y$, $YY^\top\sim W_N(I,T)$ & $\Phi=G\Sigma^{1/2}$, $G^\top G\sim W_T(I,N)$\\
Gram matrix & $\Omega=u\Lambda u^\top$ & $\Sigma=Z^\top\Lambda Z$\\
inverse & $q=\Omega^{-1/2}(YY^\top)^{-1}\Omega^{-1/2}$ & $Q=\Sigma^{-1/2}(G^\top G)^{-1}\Sigma^{-1/2}$\\
complementary projection & $\Pi_\perp=I_T-\Phi^\top q\Phi$ & $\Pi_{\ker}=I_N-\Phi Q\Phi^\top$\\
residual variable & $X_\perp$, propagator $\Lambda_\perp\delta_{\alpha\beta}$ & $u_\perp$, propagator $\Pi_X^\perp\delta_{ij}$\\
residual operator & $\Lambda_\perp=\Lambda-\Lambda u^\top\Omega^{-1}u\Lambda$ & $\Lambda^{1/2}\Pi_X^\perp\Lambda^{1/2}=\Lambda-\Lambda Z\Sigma^{-1}Z^\top\Lambda$\\
label noise & enters the residual, $\Pi_\perp\epsilon$ & is interpolated, $X\Sigma^{-1}\epsilon$\\
Haar group & $O(N)$ & $O(T)$\\
ratio & $\tau>1$ & $\tau<1$\\
\bottomrule
\end{tabular}
\end{center}
Under $u\leftrightarrow Z^\top$ the two residual operators are exchanged. Hence the deterministic equivalents are those of Lemma~\ref{lem:de} with $N\to T$, $\Omega\to\Sigma$ and $\Lambda_\perp\to\Lambda^{1/2}\Pi_X^\perp\Lambda^{1/2}$. With $\tilde\Delta$ solving $\sum_I\lambda_I/(T\lambda_I+\tilde\Delta)=1$,
\begin{equation}
\begin{gathered}
    \operatorname{tr}\Sigma^{-1}\simeq\frac T{\tilde\Delta},\qquad
    \tilde\lambda_\perp=\operatorname{tr}(\Pi_X^\perp\Lambda)\simeq\tilde\Delta,\\
    \operatorname{tr}\bigl((\Pi_X^\perp\Lambda)^2\bigr)\simeq\alpha\tilde\Delta^2/T,\qquad
    \operatorname{tr}\bigl(\Sigma^{-2}Z^\top\Lambda^2Z\bigr)\simeq\alpha ,
\end{gathered}
\end{equation}
where the last trace is the dual of $\operatorname{tr}K_0=\operatorname{tr}(\Omega^{-2}u\Lambda^2u^\top)$. The Wishart factors are $\operatorname{tr}(G^\top G)^{-1}\to\tau/(1-\tau)$ and $\operatorname{tr}(G^\top G)^{-2}\simeq\tau^2/\bigl(T(1-\tau)^3\bigr)$ (Table~\ref{tab:factors}). Lemma~\ref{lem:saturation} holds under the same dictionary, with $O(T)$ in place of $O(N)$ and the dual loops in place of~\eqref{eq:Aloops}.
 
The duality is exact for the linear part of the problem but not for the meta-feature terms. The recursions~\eqref{eq:recursion} and~\eqref{eq:over-recursion} differ: $\Pi_{\ker}$ acts on the stationarity force $R_n$ in parameter space, whereas $\Pi_\perp$ acts on the constraint residual $S_n$ in sample space. So the words, and hence $B_\epsilon$ and $L_2$ of the $\mathrm{Id}$-model, are not the images of their $N<T$ counterparts.
 
\subsubsection{Linear test loss (Proposition~\ref{prop:L0}, $N>T$)}
At $\kappa=0$, \eqref{eq:edual} gives $v_0=X\Sigma^{-1}\epsilon-\Pi_X^\perp w+u_\perp^\top\Phi Qy$. The three terms are uncorrelated given $X$, the last because $u_\perp$ is centred and independent of $(\Phi,\epsilon,w)$. Using $\langle u_\perp\Lambda u_\perp^\top\mid X\rangle =\tilde\lambda_\perp I_N$ and ${\theta^{(0)}}^\top\theta^{(0)}=y^\top Qy$,
\begin{equation*}
    2L_0=\sigma_\epsilon^2\operatorname{tr}\bigl(\Sigma^{-2}X^\top\Lambda X\bigr)+\sigma_w^2\tilde\lambda_\perp+\tilde\lambda_\perp\,\langle y^\top Q\,y\bigr\rangle.
\end{equation*}
Here $\langle y^\top Qy\rangle =\sigma_w^2\operatorname{tr}(Q\Sigma)+\sigma_\epsilon^2\operatorname{tr}Q$, and by Table~\ref{tab:factors} the two parts contribute $\sigma_w^2\tilde\lambda_\perp\,\tau/(1-\tau)$ and $\sigma_\epsilon^2\tau/(1-\tau)$. Since $X^\top\Lambda X=Z^\top\Lambda^2Z$, the first trace tends to $\alpha$. Altogether,
\begin{equation*}
    2L_0=\frac{\sigma_w^2\tilde\lambda_\perp}{1-\tau}+\sigma_\epsilon^2\Bigl(\alpha+\frac{\tau}{1-\tau}\Bigr)
    =\frac{\sigma_w^2\tilde\lambda_\perp+(\tau-\iota)\,\sigma_\epsilon^2}{1-\tau},
\end{equation*}
which is Proposition~\ref{prop:L0} for $N>T$. The two noise terms correspond to the two components of $v_0$: $\alpha\sigma_\epsilon^2$ is the cost of the interpolated noise $X\Sigma^{-1}\epsilon$, and it survives as $\tau\to0$, the tempered-overfitting cost of interpolating with a power-law kernel. The term $\sigma_\epsilon^2\tau/(1-\tau)$ is the noise transported into the unseen directions through $u_\perp$.
 
\subsubsection{Assembly}
The latent residual operator of the optimizer is
\begin{equation*}
    \tilde{\mathcal P}:=I_M-u^\top\Phi QX^\top=\Pi_X^\perp-u_\perp^\top\Phi QX^\top,\qquad
    \operatorname{tr}(\tilde{\mathcal P}^\top\Lambda\tilde{\mathcal P})\simeq\tilde\lambda_\perp\bigl(1+\operatorname{tr}(Q\Sigma)\bigr)=\frac{\tilde\lambda_\perp}{1-\tau}.
\end{equation*}
For the $\Omega$-model the derivation parallels the case $N<T$ with $\tilde{\mathcal P}$ in place of $\mathcal P$. The leading term is again proportional to $\operatorname{tr}(\tilde{\mathcal P}^\top\Lambda\tilde{\mathcal P})$, which gives the $\tau<1$ case of $A$ in Theorem~\ref{thm:correlated-full} and the symmetry $A(N,T)=A(T,N)$. For the $\mathrm{Id}$-model, the $10$ leading diagrams, out of $73$, are listed in Table~\ref{tab:lead-over}. Their $\sigma_\epsilon^0$, $\sigma_\epsilon^2$ and $\sigma_\epsilon^4$ groups sum to $-\sigma_U^2\tau^2/\bigl(4(1-\tau)^3\bigr)$ times $\sigma_w^4\tilde\lambda_\perp$, $2\sigma_w^2\sigma_\epsilon^2$ and $\sigma_\epsilon^4/\tilde\lambda_\perp$, respectively, which is the $\tau<1$ case of~\eqref{eq:L2-unc}. In contrast with $N<T$, $L_2$ of the $\mathrm{Id}$-model is negative for all $\alpha$, $\tau$ and $\sigma_\epsilon$, and the noise part $B_\epsilon$ of the $\Omega$-model has a $\sigma_w^2\sigma_\epsilon^2$ term of either sign.
 
\begin{table}[!ht]\centering\small
\caption{Leading diagrams of $L_2$ for the $\mathrm{Id}$-model, $N>T$, with the same convention as Table~\ref{tab:lead-under}.}\label{tab:lead-over}
\renewcommand{\arraystretch}{1.15}\begin{tabular}{@{}c>{$}r<{$}>{$}l<{$}@{}}\toprule
order & \text{coeff.} & \text{product of traces}\\\midrule
$\sigma_\epsilon^{0}$ & -\tfrac{1}{2} & \tilde\lambda_\perp\,\operatorname{tr}\Pi_{\ker}\,\operatorname{tr}(Q\Sigma)\,\operatorname{tr}\bigl((Q\Sigma)^2\bigr)\\
 & +\tfrac{1}{4} & \tilde\lambda_\perp\,(\operatorname{tr}(Q\Sigma))^{2}\\
 & +\tfrac{1}{4} & \tilde\lambda_\perp\,(\operatorname{tr}(Q\Sigma))^{3}\\
\midrule
$\sigma_\epsilon^{2}$ & -\tfrac{1}{2} & \tilde\lambda_\perp\,\operatorname{tr}\Pi_{\ker}\,\operatorname{tr}(Q\Sigma)\,\operatorname{tr}(Q^2\Sigma)\\
 & +\tfrac{1}{2} & \tilde\lambda_\perp\,\operatorname{tr}(Q\Sigma)\,\operatorname{tr}Q\\
 & +\tfrac{1}{2} & \tilde\lambda_\perp\,(\operatorname{tr}(Q\Sigma))^{2}\,\operatorname{tr}Q\\
 & -\tfrac{1}{2} & \tilde\lambda_\perp\,\operatorname{tr}\Pi_{\ker}\,\operatorname{tr}\bigl((Q\Sigma)^2\bigr)\,\operatorname{tr}Q\\
\midrule
$\sigma_\epsilon^{4}$ & -\tfrac{1}{2} & \tilde\lambda_\perp\,\operatorname{tr}\Pi_{\ker}\,\operatorname{tr}Q\,\operatorname{tr}(Q^2\Sigma)\\
 & +\tfrac{1}{4} & \tilde\lambda_\perp\,(\operatorname{tr}Q)^{2}\\
 & +\tfrac{1}{4} & \tilde\lambda_\perp\,\operatorname{tr}(Q\Sigma)\,(\operatorname{tr}Q)^{2}\\
\bottomrule\end{tabular}
\end{table}

\providecommand{\checkme}[1]{\textcolor{red}{[#1]}}
\section{The $\kappa^2$ correction at large $N$: residual makers, planar diagrams and closed forms}
\label{L2:app}
 
This appendix rederives the leading correction $\langle L_2\rangle$ for the $\mathrm{Id}$- and $\Omega$-models of Section~\ref{sec:qnns} with the methods of \citet{maloney2022solvable} (henceforth MRS). It is meant to be read alongside their paper: we follow their steps, reuse their objects wherever possible, and point out what is new.
 
\paragraph{The idea in brief.} In MRS the test loss of the linear model reduces to a few traces of resolvents, each averaged with planar diagrams. The quadratic term changes one thing: the trained weights acquire a correction that is linear in the meta-feature $U$. The loss at order $\kappa^2$ is therefore quadratic in $U$, and averaging over $U$, the teacher and the noise turns it again into products of traces. Three observations make the rest of the calculation look like MRS's.
\begin{enumerate}
\item \emph{The traces involve what the linear model has not fitted.} The meta-feature lets the features move, and they move to fit what the linear model left over. The new traces are therefore built from the resolvent $q$ and from two \emph{residual makers}, which project onto the unfitted part of the labels and of the teacher.
\item \emph{More traces win.} Each trace is a closed index loop, a \emph{face}, which carries a free sum over $N$ directions. As in the 't~Hooft counting of MRS, the terms with the most faces dominate, and only a handful of the roughly hundred terms survive at large $N$.
\item \emph{The survivors are MRS objects.} The leading traces are derivatives, with respect to the ridge and to a source, of the traces $\Delta_F$ and $\Delta_L$ of MRS, so their values follow from MRS's self-consistent equations.
\end{enumerate}
The $\Omega$-model adds one twist. Its meta-feature probes the directions that the linear model has already learned, which are dominated by a few top modes and do not self-average. This is the origin of the different behaviour of the two models (Appendix~\ref{L2:aniso}).
 
\paragraph{Roadmap.} Appendix~\ref{L2:setup} fixes the notation and Appendix~\ref{L2:makers} introduces the residual makers. Appendix~\ref{L2:exact} writes $L_2$ exactly in terms of them, and Appendices~\ref{L2:diagrams} and~\ref{L2:same} select the leading terms. Appendix~\ref{L2:final} evaluates these for $N<T$, Appendix~\ref{L2:over} for $N>T$, and Appendix~\ref{L2:F} forms the relative correction $F$. Appendix~\ref{L2:aniso} treats the $\Omega$-model, Appendix~\ref{L2:recipe} states the counting as a single rule, Appendix~\ref{L2:compare} compares the two models, and Appendix~\ref{L2:lists} lists the leading terms. Appendix~\ref{app:derivation} obtains the same closed forms by different methods, so the two derivations check each other.
 
\subsection{Setup and notation}
\label{L2:setup}
 
\paragraph{Model.} We use the model of Sections~\ref{sec:teacher_student_setup} and~\ref{sec:qnns}, with the variance conventions of MRS, in which every random weight carries a factor $1/M$. The latent inputs are $x\sim\mathcal N(0,\Lambda)$ in $\mathbb R^M$, with $\Lambda = \mathrm{diag}(\lambda_I)$, and we keep $\mathrm{tr}\,\Lambda$ general. The $T$ training inputs form $X\in\mathbb R^{M\times T}$, and the features are $\Phi = uX\in\mathbb R^{N\times T}$ with $u_{jI}\sim\mathcal N(0,\sigma_u^2/M)$. Sample indices are $\alpha,\beta$, feature indices $i,j,k,l$ and latent indices $I,J,K$. The student is
\begin{equation}
z = \Phi^\top\theta + \frac{\kappa}{2}\,\Psi(\theta,\theta),
\qquad
\Psi(a,b)_\alpha = a^\top\psi_\alpha\,b,
\qquad
\psi_\alpha = \sum_{K=1}^M X_{K\alpha}\,U^K\in\mathrm{Sym}(N),
\label{L2:eq:student}
\end{equation}
and the two models differ only in the covariance of the meta-feature tensor:
\begin{align}
\text{$\mathrm{Id}$-model:}&\qquad
\bigl\langle U^K_{ij}U^{K'}_{kl}\bigr\rangle = \frac{\sigma_U^2}{M}\,\delta^{KK'}\bigl(\delta_{ik}\delta_{jl}+\delta_{il}\delta_{jk}\bigr),
\nonumber\\
\text{$\Omega$-model:}&\qquad
U^K = u\,\mathcal U^K u^\top,
\qquad
\bigl\langle U^K_{ij}U^{K'}_{kl}\bigr\rangle = \frac{\sigma_U^2}{M}\,\delta^{KK'}\bigl(\Omega_{ik}\Omega_{jl}+\Omega_{il}\Omega_{jk}\bigr),
\label{L2:eq:models}
\end{align}
where $\Omega = u\Lambda u^\top$ is the feature covariance and $\langle\mathcal U^K_{IJ}\mathcal U^{K'}_{I'J'}\rangle = \frac{\sigma_U^2}{M}\,\delta^{KK'}(\Lambda_{II'}\Lambda_{JJ'}+\Lambda_{IJ'}\Lambda_{JI'})$. In the $\mathrm{Id}$-model the meta-feature can move the features in any direction; in the $\Omega$-model it moves them along the directions the features already carry. Appendices~\ref{L2:setup}--\ref{L2:F} treat the $\mathrm{Id}$-model and Appendix~\ref{L2:aniso} the $\Omega$-model. The teacher is linear, $w\sim\mathcal N(0,\tfrac{\sigma_w^2}{M}I_M)$, and the training labels carry noise $\epsilon\sim\mathcal N(0,\sigma_\epsilon^2I_T)$.
 
\emph{Relation to the main text.} Sections~\ref{sec:qnns} and~\ref{sec:theory} and Appendix~\ref{app:derivation} use unit-free variances: their $\sigma_u^2$, $\sigma_w^2$ and $\sigma_U^2$ are $\sigma_u^2/M$, $\sigma_w^2/M$ and $\sigma_U^2/M$ here (for the $\Omega$-model, $\sigma_U^2$ sets the covariance of $\mathcal U^K$). This is only a relabelling: every explicit $M$ below sits in one of these combinations (or in $r$ and $\bar\eta$), and with it the closed forms below reduce to those of Section~\ref{sec:theory} and Appendix~\ref{app:derivation}.
 
\paragraph{Labels and loss.} We write
\begin{equation}
\bar y = X^\top w + \epsilon = y + \epsilon
\end{equation}
for the \emph{noisy} training labels, where $y = X^\top w$ are the noiseless labels of Section~\ref{sec:teacher_student_setup}. The student minimizes $\tfrac12\|\bar y-z\|^2 + \tfrac\gamma2\|\theta\|^2$. Since the model is linear in the latent inputs, the test loss~\eqref{generalization_error_quad} on noiseless test labels is a quadratic form in latent space,
\begin{equation}
L = \tfrac12\,v^\top\Lambda\,v,
\qquad
v = \beta(\theta^*) - w,
\qquad
\beta(\theta) = u^\top\theta + \tfrac\kappa2\,B(\theta,\theta),
\qquad
B(a,b)_K = a^\top U^K b,
\end{equation}
where $\beta$ are the effective latent weights of the student and $\Psi(a,b) = X^\top B(a,b)$, as in Appendix~\ref{sssec:step1}. We expand $\langle L\rangle = \langle L_0\rangle + \kappa^2\langle L_2\rangle + O(\kappa^4)$, where $\langle L_0\rangle$ is the linear loss of MRS, and write $L_0$, $L_2$ for the averaged coefficients.
 
\paragraph{Sectors.} The labels enter $L_2$ twice, each time through the noise or through the teacher, so $L_2$ splits into three sectors:
\begin{equation}
L_2 = \frac{\sigma_U^2\sigma_\epsilon^4}{M}\,\mathcal L^{(1)} + \frac{\sigma_U^2\sigma_\epsilon^2\sigma_w^2}{M^2}\,\mathcal L^{(2)} + \frac{\sigma_U^2\sigma_w^4}{M^3}\,\mathcal L^{(3)} .
\label{L2:eq:sectors}
\end{equation}
We call them the noise, mixed and label sectors; they are the $\sigma_\epsilon^4$, $\sigma_\epsilon^2$ and $\sigma_\epsilon^0$ groups of Table~\ref{tab:lead-under}.
 
\paragraph{Resolvents.} As MRS, we keep the ridge $\gamma$ finite throughout and let $\gamma\to0$ only at the end. The resolvents in feature, sample and latent space are
\begin{equation}
q = (\gamma+\Phi\Phi^\top)^{-1}\ (N\times N),
\qquad
Q = (\gamma+\Phi^\top\Phi)^{-1}\ (T\times T),
\qquad
Q_M = (\gamma + \Sigma_M\,u^\top u)^{-1}\ (M\times M),
\end{equation}
with the Gram matrices $\Sigma = X^\top X$ (as in Appendix~\ref{sec:overparam}) and $\Sigma_M = XX^\top$. At $\gamma=0$, $q$ and $Q$ are those of Section~\ref{ssec:ridgeless}.
 
\paragraph{Spectral quantities.} As in MRS, everything is organized by a \emph{learning edge}: with $N$ features, latent modes with $\lambda_I$ well above a scale $\mu_N$ are learned, and those well below it are not. We use the notation of Section~\ref{ssec:theoretical_results} and Appendix~\ref{sssec:step4}, writing the scale $\Delta$ of MRS (Eq.~\eqref{eq:kappa}) as $\mu_N = \Delta/N$, because below $\Delta$, $\Delta_F$ and $\Delta_L$ denote MRS's planar self-energies at finite ridge.
\begin{itemize}
\item $\mu_N$ solves $\sum_I\lambda_I/(\lambda_I+\mu_N) = N$, and the unlearned variance is $\lambda_\perp = \mathrm{tr}\,\Lambda_\perp\simeq N\mu_N$. Likewise $\sum_I\lambda_I/(\lambda_I+\mu_T) = T$ and $\tilde\lambda_\perp\simeq T\mu_T$, the edge set by the number of samples.
\item $\pi_I = \lambda_I/(\lambda_I+\mu_N)$ is the fraction of mode $I$ learned by the linear model, and $\varpi_k = \sum_I\pi_I^k$, as in Appendix~\ref{sssec:step4}. The finite-size effective exponent is $r_N = \varpi_2/(N-\varpi_2)$ ($=\mathrm{tr}\,K_0$ of Table~\ref{tab:de}), with $r_N\to\alpha$. With $\mu_T$ in place of $\mu_N$ we write $\tilde\pi_I$, $\tilde\varpi_k$ and $r_T = \tilde\varpi_2/(T-\tilde\varpi_2)$.
\item $\tau = T/N$, $\iota = r_N(\tau-1)\to\alpha(\tau-1)$ for $N<T$ and $\tilde\iota = r_T(\tau-1)$ for $N>T$; $\zeta_k = \mathrm{tr}\,\Lambda^k$.
\item The noise enters through $r = M\sigma_\epsilon^2/(\sigma_w^2\lambda_\perp)$, the noise variance in units of the unlearned signal (the $r$ of Section~\ref{ssec:theoretical_results}), through $\tilde r = M\sigma_\epsilon^2/(\sigma_w^2\tilde\lambda_\perp)\simeq r\tau^\alpha$ for $N>T$, and through the noise-to-signal ratio $\bar\eta = M\sigma_\epsilon^2/(\sigma_w^2\,\mathrm{tr}\Lambda)$, so that $r = \bar\eta\,\mathrm{tr}\Lambda/\lambda_\perp$. In main-text units $\bar\eta = \sigma_\epsilon^2/\sigma_w^2$, which is $k\lambda_+$ times the $\eta$ of Appendix~\ref{app:derivation}.
\end{itemize}
 
\subsection{Residual makers}
\label{L2:makers}
 
\paragraph{What the linear model leaves over.} Fitting the linear model splits every object into a part that has been fitted and a residual. Two residuals matter. In sample space, the training residual is the part of the labels that the $N$ features cannot reproduce. In latent space, the unlearned teacher is the part of $w$ outside what the student has learned. The operators that produce them are the \emph{residual makers}: the complementary projection $\Pi_\perp$ of Appendix~\ref{sssec:step1} and the latent residual operator $\mathcal P$ of Appendix~\ref{sssec:step5}, here at finite ridge,
\begin{equation}
\Pi_\perp = I_T - \Phi^\top q\,\Phi,
\qquad
\mathcal P = I_M - u^\top q\,\Phi X^\top .
\end{equation}
Indeed, the linear solution is $\theta_0 = q\,\Phi\,\bar y$, with latent weights $\beta_0 = u^\top\theta_0$, and for the teacher part of the labels
\begin{equation}
\beta_0 = P_\parallel\,w,
\qquad
P_\parallel = u^\top q\,\Phi\,X^\top = I_M - \mathcal P .
\end{equation}
So $P_\parallel w$ is the learned part of the teacher and $\mathcal P w$ the unlearned one. The latent test error and the training residual are
\begin{equation}
v \equiv \beta_0 - w = -\mathcal P w + u^\top q\,\Phi\,\epsilon,
\qquad
r_0 = \Phi^\top\theta_0 - \bar y = -\,\Pi_\perp\,\bar y .
\end{equation}
 
\paragraph{Residual makers are resolvents.} The reason these operators are convenient is that they are themselves MRS resolvents. By the resolvent identity $(\gamma+\Phi^\top\Phi)\,Q = I_T$ and the commutation relation $q\,\Phi = \Phi\,Q$ of MRS, together with its latent-space analogue $X\Phi^\top q\,u = \Sigma_M u^\top u\,Q_M$,
\begin{equation}
\Pi_\perp = \gamma\,Q,
\qquad
\mathcal P^\top = \gamma\,Q_M,
\label{L2:eq:makers}
\end{equation}
and they satisfy the Ward identities
\begin{equation}
q\,\Phi\Phi^\top = I_N - \gamma\,q,
\qquad
\Phi\,\Pi_\perp = \gamma\,q\,\Phi,
\qquad
\mathcal P^\top\,X = X\,\Pi_\perp .
\label{L2:eq:ward}
\end{equation}
In the ridgeless limit with $N<T$ both become projectors; the case $N>T$ is treated in Appendix~\ref{L2:over}.
 
\paragraph{Learned fraction of each mode.} How much of each latent mode does the linear model learn? With infinitely many samples, the student learns the orthogonal projection of the teacher onto the span of its $N$ features. In the coordinates $\Lambda^{1/2}X$ this is the projector $\Pi_u = \Lambda^{1/2}u^\top\Omega^{-1}u\Lambda^{1/2}$, whose diagonal entries $(\Pi_u)_{II}\in[0,1]$ add up to $N$. We obtain it as MRS obtain their resolvents. By the same commutation relation, $\Pi_u$ is the ridgeless limit of a latent-space resolvent,
\begin{equation}
\Pi_u = \lim_{\gamma\to0}\bigl[I_M - \gamma\,\mathcal R(\gamma)\bigr],
\qquad
\mathcal R(\gamma) = \bigl(\gamma\,I_M + \Lambda^{1/2}u^\top u\,\Lambda^{1/2}\bigr)^{-1}.
\end{equation}
Averaging $\mathcal R$ over $u$ is the computation of MRS for the feature resolvent $q$ (their Section~3.2.1), with the roles of $(X,T)$ and $(u,N)$ exchanged. The projection $u$ has propagator $(\sigma_u^2/M)\,\delta_{ij}\delta_{IJ}$, only planar diagrams survive at large $N$, and resumming them gives the Schwinger--Dyson equations
\begin{equation}
\langle\mathcal R\rangle = \Bigl(\gamma\,I_M + \frac{N\sigma_u^2}{M}\,\frac{\Lambda}{1+\Delta}\Bigr)^{-1},
\qquad
\Delta = \frac{\sigma_u^2}{M}\,\mathrm{tr}\bigl[\Lambda\,\langle\mathcal R\rangle\bigr],
\label{L2:eq:SD-latent}
\end{equation}
the analogues of their equations for $\langle q\rangle$ and $\Delta_F$, and of the equation they use for the label term, $\Delta_L$. The self-energy is diagonal in the latent modes, so each mode decouples:
\begin{equation}
(\Pi_u)_{II}\simeq\lim_{\gamma\to0}\frac{N\sigma_u^2\lambda_I/[M(1+\Delta)]}{\gamma + N\sigma_u^2\lambda_I/[M(1+\Delta)]} .
\end{equation}
For $N<M$ the matrix $\Lambda^{1/2}u^\top u\Lambda^{1/2}$ has $M-N$ zero eigenvalues, so $\Delta$ diverges in the ridgeless limit, $\Delta\simeq\Delta_{-1}/\gamma$, as in the ridgeless expansions of MRS. Keeping the leading order in $1/\gamma$ gives
\begin{equation}
(\Pi_u)_{II}\simeq\frac{\lambda_I}{\lambda_I+\mu_N},
\qquad
\sum_I\frac{\lambda_I}{\lambda_I+\mu_N} = N ,
\label{L2:eq:learned-fraction}
\end{equation}
with $\mu_N = M\Delta_{-1}/(N\sigma_u^2)$. The picture is simple: mode $I$ is learned to the fraction $\pi_I = \lambda_I/(\lambda_I+\mu_N)$, nearly fully above the learning edge $\mu_N$ and barely below it, and the fractions add up to the number of features. The second equation is the ridgeless self-consistent equation of MRS for the label term, written mode by mode, and it is Eq.~\eqref{eq:kappa} with $\Delta = N\mu_N$. Since $\mathcal R$ has eigenvalue $1/\gamma$ on the unlearned directions, $\Delta_{-1} = (\sigma_u^2/M)\,\mathrm{tr}\,\Lambda_\perp$, so that $\lambda_\perp = \mathrm{tr}\,\Lambda_\perp = N\mu_N$; in main-text units, $\Delta_{-1}$ is the scale $\Delta$ of Eq.~\eqref{eq:kappa}. For $\lambda_I\propto I^{-(1+\alpha)}$ the edge scales as $\mu_N\propto N^{-(1+\alpha)}$.
 
The latent label kernel sums the weight that is not learned. With finitely many samples it is enhanced by $T/(T-N)$, the familiar double-descent factor of MRS:
\begin{equation}
\mathcal E \equiv \mathrm{tr}[\Lambda \mathcal P\mathcal P^\top] \simeq \frac{T}{T-N}\sum_I\frac{\lambda_I\,\mu_N}{\lambda_I+\mu_N} = \frac{T}{T-N}\,N\mu_N = \lambda_\perp\,\frac{\tau}{\tau-1}
\qquad(N<T,\ \gamma\to0).
\label{L2:eq:E-planar}
\end{equation}
This is $\mathrm{tr}(\mathcal P^\top\Lambda\mathcal P)$ of Appendix~\ref{sssec:step5}.
 
\subsection{Exact expression in terms of residual makers}
\label{L2:exact}
 
\paragraph{How the meta-feature changes the trained weights.} Let $P(a)\in\mathbb R^{N\times T}$, $P(a)_{i\alpha} = (\psi_\alpha a)_i$, as in Appendix~\ref{sssec:step1}, and expand $\theta^* = \theta_0 + \kappa\theta_1 + \dots$ and $\beta = \beta_0 + \kappa\beta_1 + \kappa^2\beta_2 + \dots$. Solving the stationarity conditions of the training loss order by order gives, at every $\gamma$,
\begin{align}
\beta_1 &= \tfrac12\,\mathcal P B(\theta_0,\theta_0) + u^\top q\,P(\theta_0)\,\Pi_\perp \bar y,
\qquad
\theta_1 = -\tfrac12\,q\Phi X^\top B(\theta_0,\theta_0) + q\,P(\theta_0)\,\Pi_\perp \bar y,
\nonumber\\
\beta_2 &= \mathcal P B(\theta_0,\theta_1) - u^\top q\,P(\theta_0)\,X^\top\beta_1 + u^\top q\,P(\theta_1)\,\Pi_\perp \bar y,
\end{align}
and $L_2 = \tfrac12\beta_1^\top\Lambda\beta_1 + v^\top\Lambda\beta_2$. The two terms of $\beta_1$ are the two ways in which the meta-feature acts. The first is its direct contribution to the prediction, $\tfrac12 B(\theta_0,\theta_0)$; the linear weights readjust to absorb what they can, so only its unlearned part $\mathcal P B$ survives. The second is feature learning proper: the features move by $\kappa\,\psi\,\theta_0$, and the moved features fit part of the training residual $\Pi_\perp\bar y$. Both are residual makers acting on something, as anticipated.
 
\paragraph{Meta-feature average.} $L_2$ is quadratic in $U$. Contracting the two meta-feature tensors with the $\mathrm{Id}$-model propagator~\eqref{L2:eq:models} gives thirteen terms:
\begin{align}
\frac{M}{\sigma_U^2}\,\langle L_2\rangle_U
&= \tfrac14\,\mathcal E\,\Theta^2 + \tfrac12\,Q_2\,\Theta_\perp\,\Theta + a\,\Theta\,Y_2 + a\,\Theta_\perp\,Y_3 - R\,\Theta\,Y_3
\nonumber\\[2pt]
&\quad + \Theta \Xi_1 + \tfrac12 \Theta_\perp \Xi_4 - \Theta Y_1 + H_1 Y_2 - \Theta Y_4 - \Xi_2Y_3 - \Xi_3Y_3 + \Theta_\perp Y_5 .
\label{L2:eq:thirteen}
\end{align}
The two lines differ in how the propagator is routed. In the first line the meta-feature closes a trace by itself, either in latent space or in feature space:
\begin{equation}
\mathcal E = \mathrm{tr}[\Lambda \mathcal P\mathcal P^\top],
\qquad
Q_2 = \mathrm{tr}[q^2\Omega],
\qquad
a = \mathrm{tr}\,q,
\qquad
R = \mathrm{tr}[\Pi_\perp\Sigma].
\end{equation}
In the second line it threads through the bilinears instead. This distinction will decide which terms are leading. The bilinears in $\bar y$ and $v$ are listed in Table~\ref{L2:tab:bilinears}; for instance $\Theta = \theta_0^\top\theta_0$ is the squared norm of the linear solution, and $\Theta_\perp = \|X\Pi_\perp\bar y\|^2$ the size of the training residual in latent space.
 
\begin{table}[ht]
\caption{Bilinears appearing in eq.~\eqref{L2:eq:thirteen}.}
\label{L2:tab:bilinears}
\centering
\renewcommand{\arraystretch}{1.2}
\begin{tabular}{ll@{\qquad}ll}
\toprule
$\Theta$ & $\bar y^\top\Phi^\top q^2\Phi\,\bar y$ & $Y_1$ & $\bar y^\top\Phi^\top q^2\Phi\,X^\top\mathcal P^\top\Lambda\,v$\\
$\Theta_\perp$ & $\bar y^\top\Pi_\perp\Sigma\,\Pi_\perp\,\bar y$ & $Y_2$ & $\bar y^\top\Pi_\perp X^\top\mathcal P^\top\Lambda\,v$\\
$\Xi_1$ & $\bar y^\top\Pi_\perp X^\top\mathcal P^\top\Lambda u^\top q^2\Phi\,\bar y$ & $Y_3$ & $v^\top\Lambda u^\top q^2\Phi\,\bar y$\\
$\Xi_4$ & $\bar y^\top\Phi^\top q^2\Omega q^2\Phi\,\bar y$ & $Y_4$ & $\bar y^\top\Pi_\perp\Sigma\,X^\top u^\top q^2u\Lambda\,v$\\
$H_1$ & $\bar y^\top\Phi^\top q^3\Phi\,\bar y$ & $Y_5$ & $v^\top\Lambda u^\top q^3\Phi\,\bar y$\\
$\Xi_2$ & $\bar y^\top\Pi_\perp\Sigma\,X^\top u^\top q^2\Phi\,\bar y$ & $\Xi_3$ & $\bar y^\top\Phi^\top q^2\Phi\,\Sigma\,\Pi_\perp\,\bar y$\\
\bottomrule
\end{tabular}
\end{table}
 
\paragraph{Teacher and noise average.} The remaining randomness is in the labels. The covariances of $\bar y = X^\top w + \epsilon$ and $v$ are
\begin{align}
\langle \bar y\,\bar y^\top\rangle &= \sigma_\epsilon^2\,I_T + \frac{\sigma_w^2}{M}\,\Sigma,
&
\langle v\,\bar y^\top\rangle &= \sigma_\epsilon^2\,u^\top q\,\Phi - \frac{\sigma_w^2}{M}\,\mathcal P X,
\nonumber\\
\langle \bar y\,v^\top\rangle &= \sigma_\epsilon^2\,\Phi^\top q\,u - \frac{\sigma_w^2}{M}\,X^\top\mathcal P^\top,
&
\langle v\,v^\top\rangle &= \sigma_\epsilon^2\,u^\top q\,\Phi\Phi^\top q\,u + \frac{\sigma_w^2}{M}\,\mathcal P\mathcal P^\top .
\end{align}
For two bilinears in centred Gaussian vectors $a,b,c,d$, with $\Gamma_{ab} = \langle a\,b^\top\rangle$, Wick's theorem gives
\begin{equation}
\bigl\langle (a^\top A_1\,b)(c^\top A_2\,d)\bigr\rangle
= \underbrace{\mathrm{tr}[A_1\,\Gamma_{ba}]\,\mathrm{tr}[A_2\,\Gamma_{dc}]}_{\text{factorized}}
+ \underbrace{\mathrm{tr}[A_1^\top \Gamma_{ac}\,A_2\,\Gamma_{db}] + \mathrm{tr}[A_1^\top \Gamma_{ad}\,A_2^\top \Gamma_{cb}]}_{\text{connected}} .
\label{L2:eq:wick}
\end{equation}
Taking two noise pieces, one of each, or two teacher pieces produces the three sectors of eq.~\eqref{L2:eq:sectors}.
 
\paragraph{Result.} After identifying traces that are equal up to cyclicity and transposition, every term is a product of one, two or three traces of matrices built from $q$, $\Pi_\perp$ and $\mathcal P^\top$ (together with $X$, $u$, $\Lambda$). All explicit powers of $\gamma$ cancel, so the expressions are exact at any $N$, $T$, $M$ and $\gamma$. The sectors contain $25$, $43$ and $22$ terms. The next two subsections show that only the three-trace terms, $5$, $9$ and $5$ of them, matter at large $N$.
 
\subsection{Diagrammatic power counting}
\label{L2:diagrams}
 
The question is now the one MRS face for the linear loss: which terms survive at large $N$? The answer comes from the same counting. Each trace is a closed index loop, a sum over $O(N)$ directions, so a term with more traces carries more free sums. We make this precise in two layers, as MRS do. The \emph{outer layer} is the exact average over the meta-feature $U$, the teacher $w$ and the noise $\epsilon$ of Appendix~\ref{L2:exact} (Step~I of Eq.~\eqref{eq:three-steps}). The \emph{inner layer} averages each resulting trace over $X$ and $u$ (Steps~II and~III) by MRS's planar calculation.
 
\paragraph{Outer-layer Feynman rules.} We draw diagrams as in Appendix~\ref{sssec:step2}, with the conventions of MRS: solid, dashed and wavy edges carry feature, sample and latent indices. Fixed matrices ($q$, $\Pi_\perp$, $\mathcal P$, $\Lambda$) are white vertices on an edge, and $\Phi$, $X$, $u$ are small white vertices joining edges of different kinds. The random tensors $U$, $w$, $\epsilon$ are grey vertices, and averaging pairs grey vertices of the same kind, replacing each pair by its propagator:
\begin{itemize}
\item noise, $\sigma_\epsilon^2\,\delta_{\alpha\beta}$: a dashed edge;
\item teacher, $(\sigma_w^2/M)\,\delta_{IJ}$: a wavy edge;
\item meta-feature, $(\sigma_U^2/M)\,\delta^{KK'}(\delta_{ik}\delta_{jl}+\delta_{il}\delta_{jk})$: one wavy and two solid edges, in two \emph{routings}. In the $\Omega$-model each solid edge carries an $\Omega$.
\end{itemize}
The meta-feature vertex $U$, with two solid edges and one wavy edge, is the only new object with respect to MRS. Closed loops are traces, which we call \emph{faces}. A diagram of $L_2$ has one meta-feature and two teacher or noise propagators, so its value is
\begin{equation}
\underbrace{\tfrac{\sigma_U^2}{M}\bigl(\sigma_\epsilon^2\ \text{or}\ \tfrac{\sigma_w^2}{M}\bigr)^2}_{\text{fixes the sector}}\times(\text{combinatorial factor})\times\prod_{\text{faces }f}\mathrm{tr}_f .
\end{equation}
Within a sector, diagrams therefore differ only in their combinatorial factor and in their faces.
 
\paragraph{Counting faces.} Each term of eq.~\eqref{L2:eq:thirteen} becomes a product of traces in two steps, and each step either closes a face or does not.
(i) \emph{Meta-feature.} In the first line the $U$ propagator closes a trace of its own ($\mathcal E$, $Q_2$, $a$ or $R$): one face. In the second line it is threaded into one of the bilinears: no face of its own.
(ii) \emph{Labels.} The two bilinears are averaged with eq.~\eqref{L2:eq:wick}. The factorized pairing closes each bilinear on itself, giving two faces; the connected pairing joins them into one face.
Hence
\begin{center}
\begin{tabular}{lcc}
\toprule
& factorized & connected\\
\midrule
first line of \eqref{L2:eq:thirteen} & $1+2=3$ & $1+1=2$\\
second line of \eqref{L2:eq:thirteen} & $0+2=2$ & $0+1=1$\\
\bottomrule
\end{tabular}
\end{center}
A diagram therefore has at most three faces, and reaches three only for a first-line term with the factorized pairing. Figure~\ref{L2:fig:diagrams} shows the three cases for the noise sector: (a) $\mathcal E\,\Theta^2$ factorized, (b) the same term connected, (c) $\Theta\,\Xi_1$ factorized. Below we show that each lost face costs $1/N$, so the three-trace terms are the leading ones.
 
\begin{figure}[t]
\centering
\resizebox{\linewidth}{!}{%
\begin{tabular}{c@{\hspace{8mm}}c@{\hspace{8mm}}c}
\begin{fd}
  \vertex[fx] (v0) at (90.0:0.75) {$\Lambda$};
  \vertex[fx] (v1) at (-30.0:0.75) {$\mathcal P$};
  \vertex[fx] (v2) at (-150.0:0.75) {$\mathcal P^{\!\top}$};
  \diagram*{ (v0) --[\Ml, bend left=60] (v1), (v1) --[\Ml, bend left=60] (v2), (v2) --[\Ml, bend left=60] (v0) };
\end{fd}
\begin{fd}
  \vertex[fx] (v0) at (90.0:0.70) {$q$};
  \vertex[fx] (v1) at (0.0:0.70) {$q$};
  \vertex[fxs] (v2) at (-90.0:0.70) {};
  \vertex[fxs] (v3) at (-180.0:0.70) {};
  \diagram*{ (v0) --[\Fl, bend left=45] (v1), (v1) --[\Fl, bend left=45] (v2), (v2) --[\Tl, bend left=45] (v3), (v3) --[\Fl, bend left=45] (v0) };
\end{fd}
\begin{fd}
  \vertex[fx] (v0) at (90.0:0.70) {$q$};
  \vertex[fx] (v1) at (0.0:0.70) {$q$};
  \vertex[fxs] (v2) at (-90.0:0.70) {};
  \vertex[fxs] (v3) at (-180.0:0.70) {};
  \diagram*{ (v0) --[\Fl, bend left=45] (v1), (v1) --[\Fl, bend left=45] (v2), (v2) --[\Tl, bend left=45] (v3), (v3) --[\Fl, bend left=45] (v0) };
\end{fd}
&
\begin{fd}
  \vertex[fx] (v0) at (90.0:0.75) {$\Lambda$};
  \vertex[fx] (v1) at (-30.0:0.75) {$\mathcal P$};
  \vertex[fx] (v2) at (-150.0:0.75) {$\mathcal P^{\!\top}$};
  \diagram*{ (v0) --[\Ml, bend left=60] (v1), (v1) --[\Ml, bend left=60] (v2), (v2) --[\Ml, bend left=60] (v0) };
\end{fd}
\begin{fd}
  \vertex[fx] (v0) at (90.0:1.15) {$q$};
  \vertex[fx] (v1) at (45.0:1.15) {$q$};
  \vertex[fxs] (v2) at (0.0:1.15) {};
  \vertex[fxs] (v3) at (-45.0:1.15) {};
  \vertex[fx] (v4) at (-90.0:1.15) {$q$};
  \vertex[fx] (v5) at (-135.0:1.15) {$q$};
  \vertex[fxs] (v6) at (-180.0:1.15) {};
  \vertex[fxs] (v7) at (-225.0:1.15) {};
  \diagram*{ (v0) --[\Fl, bend left=22] (v1), (v1) --[\Fl, bend left=22] (v2), (v2) --[\Tl, bend left=22] (v3), (v3) --[\Fl, bend left=22] (v4), (v4) --[\Fl, bend left=22] (v5), (v5) --[\Fl, bend left=22] (v6), (v6) --[\Tl, bend left=22] (v7), (v7) --[\Fl, bend left=22] (v0) };
\end{fd}
&
\begin{fd}
  \vertex[fx] (v0) at (90.0:0.70) {$q$};
  \vertex[fx] (v1) at (0.0:0.70) {$q$};
  \vertex[fxs] (v2) at (-90.0:0.70) {};
  \vertex[fxs] (v3) at (-180.0:0.70) {};
  \diagram*{ (v0) --[\Fl, bend left=45] (v1), (v1) --[\Fl, bend left=45] (v2), (v2) --[\Tl, bend left=45] (v3), (v3) --[\Fl, bend left=45] (v0) };
\end{fd}
\begin{fd}
  \vertex[fx] (v0) at (90.0:1.25) {$q$};
  \vertex[fx] (v1) at (45.0:1.25) {$q$};
  \vertex[fxs] (v2) at (0.0:1.25) {};
  \vertex[fx] (v3) at (-45.0:1.25) {$\Pi_\perp$};
  \vertex[fxs] (v4) at (-90.0:1.25) {};
  \vertex[fx] (v5) at (-135.0:1.25) {$\mathcal P^{\!\top}$};
  \vertex[fx] (v6) at (-180.0:1.25) {$\Lambda$};
  \vertex[fxs] (v7) at (-225.0:1.25) {};
  \diagram*{ (v0) --[\Fl, bend left=22] (v1), (v1) --[\Fl, bend left=22] (v2), (v2) --[\Tl, bend left=22] (v3), (v3) --[\Tl, bend left=22] (v4), (v4) --[\Ml, bend left=22] (v5), (v5) --[\Ml, bend left=22] (v6), (v6) --[\Ml, bend left=22] (v7), (v7) --[\Fl, bend left=22] (v0) };
\end{fd}
\\[2mm]
(a) $\tfrac14\,\mathcal E\,\mathrm{tr}[q^2\Phi\Phi^\top]^2$, three faces
& (b) $\tfrac12\,\mathcal E\,\mathrm{tr}[(q^2\Phi\Phi^\top)^2]$, two faces
& (c) $\mathrm{tr}\,q\;\mathrm{tr}[\Pi_\perp X^\top\mathcal P^\top\Lambda u^\top q^2\Phi]$
\end{tabular}}
\caption{Outer-layer diagrams of the noise sector, drawn as in Appendix~\ref{sssec:step2}: solid, dashed and wavy edges carry feature, sample and latent indices; white vertices are fixed matrices, and the small ones are $\Phi$, $X$ and $u$, which join edges of different kinds. Each closed loop is a trace (a face). In each noise face the dashed edge is a contracted noise pair, $\sigma_\epsilon^2\delta_{\alpha\beta}$; the latent face $\mathcal E$ is closed by the wavy edge of the meta-feature propagator. (a)~Factorized noise pairing: three faces. (b)~Connected noise pairing: the two noise faces merge, at a cost $1/N$. (c)~A term in which the meta-feature does not close a face of its own (second line of eq.~\eqref{L2:eq:thirteen}). The labels hold at any $\gamma$ and $\tau$; for $N<T$ and $\gamma\to0$, $q\Phi\Phi^\top = I_N$ and the faces of (a) and (b) reduce to $(\mathrm{tr}\,q)^2$ and $\mathrm{tr}\,q^2$.}
\label{L2:fig:diagrams}
\end{figure}
 
\paragraph{Worked example.} Take the noise-sector term $\tfrac18\,B(\theta_0,\theta_0)^\top\mathcal P^\top\Lambda \mathcal P B(\theta_0,\theta_0)\subset\tfrac12\beta_1^\top\Lambda\beta_1$, for $N<T$ and $\gamma\to0$, where $q = (\Phi\Phi^\top)^{-1}$.
\begin{enumerate}
\item \emph{Meta-feature.} The latent strand closes $\mathcal E$, and the two routings give $2\Theta^2$: in total $\tfrac{\sigma_U^2}{M}\,\tfrac14\,\mathcal E\,\Theta^2$.
\item \emph{Noise.} With $\Theta = \epsilon^\top K\epsilon$, $K = \Phi^\top q^2\Phi$, eq.~\eqref{L2:eq:wick} gives $\sigma_\epsilon^4[(\mathrm{tr}K)^2 + 2\mathrm{tr}K^2]$: diagrams (a) and (b). Here $\mathrm{tr}K = \mathrm{tr}[q\,(q\Phi\Phi^\top)]$, and since $q\Phi\Phi^\top = I_N$ for $N<T$ and $\gamma\to0$, this is $\sigma_\epsilon^4[(\mathrm{tr}\,q)^2 + 2\mathrm{tr}\,q^2]$. (At finite $\gamma$, $q\Phi\Phi^\top = I_N-\gamma q$; for $N>T$, $q\Phi\Phi^\top$ tends to the projector onto the range of $\Phi$ and $\mathrm{tr}K\to\mathrm{tr}[(\Phi^\top\Phi)^{-1}]$, Appendix~\ref{L2:over}.)
\item \emph{Size of the faces.} $q$ inverts the spectrum of $\Phi\Phi^\top$, whose $k$-th eigenvalue scales like $\lambda_k$ for $k\lesssim N$. For $\lambda_k\propto k^{-(1+\alpha)}$ the eigenvalues of $q$ grow like $k^{1+\alpha}$, so $\mathrm{tr}\,q\simeq N\|q\|/(2+\alpha)$: the trace is spread over the $O(N)$ modes at the learning edge, and $\mathrm{tr}\,q^2/(\mathrm{tr}\,q)^2 = O(1/N)$.
\end{enumerate}
So $\tfrac14\mathcal E\,\Theta^2 = \tfrac14\,\mathcal E\,(\mathrm{tr}\,q)^2\,[1+O(1/N)]$: merging two faces costs $1/N$.
 
\paragraph{When does losing a face cost $1/N$?} The example generalizes. A diagram with one face fewer contains the same matrices, with two traces merged into one. For positive semi-definite $A$, $B$ we have $\mathrm{tr}[AB]\le\|A\|_{\rm op}\,\mathrm{tr}B$, so
\begin{equation}
\frac{|\mathrm{tr}[AB]|}{\mathrm{tr}A\;\mathrm{tr}B}\;\le\;\frac{1}{r_{\rm eff}(A)},
\qquad
r_{\rm eff}(A) = \frac{\mathrm{tr}A}{\|A\|_{\rm op}} .
\label{L2:eq:reff}
\end{equation}
The \emph{effective rank} $r_{\rm eff}(A)$ counts how many eigenmodes share the trace of $A$: it equals the rank for a projector, and it is $O(1)$ when a few eigenvalues carry most of the trace. We call a face \emph{extensive} when $r_{\rm eff}\propto N$, i.e.\ when its trace is a sum of $O(N)$ comparable contributions and no single mode dominates, as for $\mathrm{tr}\,q$ above. Merging two faces costs $1/N$ if one of them is extensive, and possibly nothing if both are dominated by a few modes. (When the face-preserving term vanishes, as the noise part of $Y_2$ does for $\gamma\to0$, the next order is kept.)
 
\paragraph{Why residual makers are needed.} The counting therefore works only if the faces are extensive, and this is what the residual makers achieve. Raw objects are not extensive: $\Lambda$ has eigenvalues $\lambda_I\propto I^{-(1+\alpha)}$, so $\mathrm{tr}\Lambda\simeq\zeta(1+\alpha)\,\lambda_1$ and $r_{\rm eff}(\Lambda) = O(1)$. Worse, written with raw objects the label kernel is a cancellation,
\begin{equation}
\mathcal E = \mathrm{tr}\,\Lambda - 2\,\mathrm{tr}[\Lambda P_\parallel] + \mathrm{tr}[\Lambda P_\parallel P_\parallel^\top],
\end{equation}
of three pieces of size $\mathrm{tr}\Lambda = O(1)$ into a result of size $\lambda_\perp = N\mu_N\propto N^{-\alpha}$. Each piece has $r_{\rm eff} = O(1)$, so its non-factorized corrections are not suppressed, and the counting tells us nothing. A residual maker removes the learned top modes, so the face keeps only the weight left at the learning edge, which is shared by $O(N)$ modes. Table~\ref{L2:tab:reff} gives the three spaces.
\begin{table}[ht]
\caption{Effective rank of the faces, eq.~\eqref{L2:eq:reff}, for $N<T$ and $\gamma\to0$. Raw faces are dominated by the top modes; each residual maker spreads its face over $O(N)$ modes.}
\label{L2:tab:reff}
\vskip 0.1in
\begin{center}
\renewcommand{\arraystretch}{1.3}
\begin{tabular}{lllll}
\toprule
face & eigenvalues & trace & largest eigenvalue & $r_{\rm eff}$\\
\midrule
raw, $\Lambda$ & $\lambda_I\propto I^{-(1+\alpha)}$ & $\simeq\zeta(1+\alpha)\,\lambda_1$ & $\lambda_1$ & $O(1)$\\
latent, $\mathcal P^\top\Lambda\mathcal P$ & $\lambda_I(1-\pi_I) = \frac{\lambda_I\mu_N}{\lambda_I+\mu_N}\le\mu_N$ & $N\mu_N$ & $\le\mu_N$ & $\ge N$\\
sample, $\Pi_\perp$ & $0$ or $1$ & $T-N$ & $1$ & $T-N$\\
feature, $q$ & $1/s_k\propto k^{1+\alpha}$, $k\le N$ & $\simeq N\|q\|/(2+\alpha)$ & $\|q\|=1/s_N$ & $N/(2+\alpha)$\\
\bottomrule
\end{tabular}
\end{center}
\end{table}
\begin{itemize}
\item \emph{Latent space.} Per mode, $\mathcal P$ keeps the unlearned fraction $1-\pi_I$ of eq.~\eqref{L2:eq:learned-fraction}. A learned mode ($\lambda_I\gg\mu_N$) keeps $\simeq\mu_N$ and an unlearned one keeps $\lambda_I<\mu_N$, so no mode keeps more than $\mu_N$, while the sum rule of eq.~\eqref{L2:eq:learned-fraction} gives the total $\mu_N\sum_I\pi_I = N\mu_N$. (Finite $T$ multiplies the trace by $T/(T-N)$, eq.~\eqref{L2:eq:E-planar}, and does not change the counting.)
\item \emph{Sample space.} $\Pi_\perp$ is the projector onto the $T-N$ directions of the training residual. The faces combine it with $\Sigma = X^\top X$, whose spectrum, like that of $\Lambda$, is dominated by the top modes. Sandwiched between residual makers, however, $\Pi_\perp\Sigma\,\Pi_\perp = (\mathcal P^\top X)^\top(\mathcal P^\top X)$ by eq.~\eqref{L2:eq:ward}: it is the Gram matrix of the \emph{unlearned} part of the inputs, and it inherits the flat spectrum of the latent row.
\item \emph{Feature space.} $q = (\Phi\Phi^\top)^{-1}$ inverts the spectrum $s_k\propto\lambda_k$ of the features, so its largest eigenvalues sit at the learning edge, $k\simeq N$, instead of at the top. The sum $\sum_{k\le N}k^{1+\alpha}\simeq N^{2+\alpha}/(2+\alpha)$ is spread over all $N$ modes.
\end{itemize}
Every face of Appendix~\ref{L2:exact} contains at least one residual maker, so it is spread over the $O(N)$ modes at the learning edge. The three-trace terms are then the leading ones, the two-trace terms are $O(1/N)$ and the one-trace terms $O(1/N^2)$. The $\Omega$-model is the one case where a face without residual makers, $\mathrm{tr}\Lambda$, survives; Appendix~\ref{L2:recipe} shows how the counting is modified.
 
\paragraph{Inner layer.} Inside each face, the average over $X$ and $u$ is MRS's planar expansion. Diagrams that connect two faces through $X$ or $u$ propagators use up one free index sum on each face, so they are suppressed by $1/N^2$: the connected correlator of two traces is $O(1)$, while each trace is $O(N)$. The faces therefore factorize,
\begin{equation}
\Bigl\langle\prod_f\mathrm{tr}_f\Bigr\rangle_{X,u} = \prod_f\bigl\langle\mathrm{tr}_f\bigr\rangle_{X,u}\,\bigl(1+O(N^{-2})\bigr).
\end{equation}
Each $\langle\mathrm{tr}_f\rangle$ is evaluated at the planar level, which for real Gaussian matrices is accurate up to $O(1/N)$; this, together with the two-trace terms, sets the $O(1/N)$ error of eq.~\eqref{L2:eq:final}. The planar value of each face is computed in Appendix~\ref{L2:final}, and Appendix~\ref{L2:recipe} restates the counting as a single rule that also covers faces that are not extensive.
 
\paragraph{Several outputs.} If $n_{\rm out}$ outputs share the meta-feature, every propagator pairs an output with itself and the output line closes once, so $L_2(n_{\rm out}) = n_{\rm out}L_2(1)$. We work per output.
 
\subsection{Comparing terms with the same elements}
\label{L2:same}
 
One caveat remains. Traces of different kinds carry different units, for instance $\mathcal E\propto\mu_N$ while $\mathrm{tr}\,q\propto1/\mu_N$, so counting traces only compares terms built from the \emph{same} matrices. We therefore say that two terms have the same elements if they contain the same numbers of $q$, $\Pi_\perp$, $\mathcal P^\top$, $\Lambda$, $u$ and $X$, counted after expanding $\Phi = u\,X$, $\Omega = u\Lambda u^\top$ and $\Sigma = X^\top X$ and without distinguishing a matrix from its transpose. Within such a group the units cancel, and the same elements appear with different numbers of traces in only two ways:
\begin{itemize}
\item[(W)] \emph{Wick splitting}: the factorized and connected pairings of the same two bilinears, eq.~\eqref{L2:eq:wick};
\item[(R)] \emph{routing}: the two routings of the meta-feature propagator, one of which closes a face and the other not, e.g.\ $Q_2\,\Theta = \mathrm{tr}[q\Omega q]\,\theta_0^\top\theta_0$ versus $\Xi_4 = \theta_0^\top q\Omega q\,\theta_0$.
\end{itemize}
In both cases eq.~\eqref{L2:eq:reff} applies directly, and each lost trace costs $1/N$. The groups are counted in Table~\ref{L2:tab:groups} of Appendix~\ref{L2:lists}.
 
\paragraph{Terms without a three-trace counterpart.} Every group of the label sector, and all but one group in each of the noise and mixed sectors, contains a three-trace term. The two exceptions come from $-\Theta\,Y_1$ in eq.~\eqref{L2:eq:thirteen}. Each consists of one two-trace term and its Wick splitting, a one-trace term a further $1/N$ below. The two-trace term is itself $1/N$ below the leading terms by planar self-averaging of the quadratic form in $Y_1$, $a^\top Ab\simeq(\mathrm{tr}A/n)\,a^\top b$ with $A = \mathcal P^\top\Lambda \mathcal P$ extensive, the same ingredient as in the learned fraction~\eqref{L2:eq:learned-fraction}.
 
\subsection{The leading formula and its derivative-operator form}
\label{L2:final}
 
\paragraph{Leading term.} Keeping the three-trace terms, i.e.\ the factorized pairing of the first line of eq.~\eqref{L2:eq:thirteen}, gives
\begin{equation}
L_2 = \frac{\sigma_U^2}{M}\Bigl[\tfrac14\,\mathcal E\,\langle\Theta\rangle^2 + \tfrac12\,Q_2\,\langle \Theta_\perp\rangle\langle\Theta\rangle + a\,\langle\Theta\rangle\langle Y_2\rangle + \bigl(a\langle \Theta_\perp\rangle - R\langle\Theta\rangle\bigr)\langle Y_3\rangle\Bigr]\bigl[1+O(1/N)\bigr],
\label{L2:eq:final}
\end{equation}
where $\langle\mathcal B\rangle = \sigma_\epsilon^2\mathcal B_\epsilon + (\sigma_w^2/M)\mathcal B_w$ for each block $\mathcal B$. The one-point functions are single traces of residual makers:
\begin{align}
\Theta_\epsilon &= \mathrm{tr}[q^2\Phi\Phi^\top],
&
\Theta_w &= \mathrm{tr}[q^2\Phi\,\Sigma\,\Phi^\top],
&
\Theta_{\perp,\epsilon} &= \mathrm{tr}[\Pi_\perp^2\Sigma],
&
\Theta_{\perp,w} &= \mathrm{tr}[(\Pi_\perp\Sigma)^2],
\nonumber\\[2pt]
Y_{2,\epsilon} &= \mathrm{tr}[q\,\Phi\,\Pi_\perp\,X^\top\mathcal P^\top\Lambda u^\top],
&
Y_{2,w} &= -\mathrm{tr}[\Pi_\perp\,X^\top\mathcal P^\top\Lambda \mathcal P X],
&
Y_{3,\epsilon} &= \mathrm{tr}[q^2\Phi\Phi^\top q\,\Omega],
&
Y_{3,w} &= -\mathrm{tr}[\Lambda u^\top q^2\Phi\,X^\top\mathcal P^\top].
\label{L2:eq:onepoint}
\end{align}
Expanding in $\sigma_\epsilon^2$ and $\sigma_w^2/M$ gives the sectors, e.g.\ $\mathcal L^{(1)} = \tfrac14\mathcal E\,\Theta_\epsilon^2 + \tfrac12Q_2\Theta_{\perp,\epsilon}\Theta_\epsilon + a\,\Theta_\epsilon Y_{2,\epsilon} + (a\Theta_{\perp,\epsilon} - R\,\Theta_\epsilon)Y_{3,\epsilon}$.
 
\paragraph{Derivative operators.} Following MRS, every quantity in eq.~\eqref{L2:eq:final} is a derivative of a few simple traces of the resolvents. Introduce a latent source $z$ through $Q_M(\gamma,z) = (\gamma + \Sigma_M(u^\top u+z))^{-1}$, and the label kernel with source, $\mathcal E(\gamma,z) = \gamma^2\,\mathrm{tr}[\Lambda Q_M^\top Q_M]$, so that $\mathcal E(\gamma,0) = \mathrm{tr}[\Lambda \mathcal P\mathcal P^\top]$ by eq.~\eqref{L2:eq:makers}. Then, exactly at finite $N$, $T$, $M$ and $\gamma$, and at $z=0$,
\begin{gather}
a = \mathrm{tr}\,q,
\qquad
Q_2 = -\partial_\gamma\mathrm{tr}[\Omega q],
\qquad
R = \gamma\,\mathrm{tr}[Q_M\Sigma_M],
\nonumber\\
\Theta_\epsilon = (1+\gamma\partial_\gamma)\,\mathrm{tr}\,q,
\qquad
\Theta_w = (1+\gamma\partial_\gamma)\,\mathrm{tr}[Q_M\Sigma_M],
\qquad
\Theta_{\perp,\epsilon} = -\gamma^2\partial_\gamma\,\mathrm{tr}[Q_M\Sigma_M],
\qquad
\Theta_{\perp,w} = -\gamma^2\partial_z\,\mathrm{tr}[Q_M\Sigma_M],
\nonumber\\
Y_{2,\epsilon} = \tfrac{\gamma}{2}\,\partial_\gamma\mathcal E,
\qquad
Y_{2,w} = \tfrac{\gamma}{2}\,\partial_z\mathcal E,
\qquad
Y_{3,\epsilon} = -\tfrac12\,\partial_\gamma(1+\gamma\partial_\gamma)\,\mathrm{tr}[\Omega q],
\qquad
Y_{3,w} = -\tfrac12\,\partial_\gamma\mathcal E .
\label{L2:eq:operators}
\end{gather}
These follow from $q^2 = -\partial_\gamma q$, $\partial_zQ_M = -Q_M\Sigma_M Q_M$, the push-through identities $q\,u = u\,Q_M$ and $Q_M\Sigma_M u^\top u = I_M-\gamma Q_M$, and $\partial_\gamma\theta_0 = -q\,\theta_0$. Defining $\mathcal O = \sigma_\epsilon^2\,\partial_\gamma + (\sigma_w^2/M)\,\partial_z$, the one-point functions combine into
\begin{equation}
\langle\Theta\rangle = (1+\gamma\partial_\gamma)\Bigl[\sigma_\epsilon^2\,\mathrm{tr}\,q + \tfrac{\sigma_w^2}{M}\,\mathrm{tr}[Q_M\Sigma_M]\Bigr],
\qquad
\langle \Theta_\perp\rangle = -\gamma^2\,\mathcal O\,\mathrm{tr}[Q_M\Sigma_M],
\qquad
\langle Y_2\rangle = \tfrac\gamma2\,\mathcal O\,\mathcal E,
\qquad
\langle Y_3\rangle = -\partial_\gamma L_0 ,
\end{equation}
with $L_0 = \tfrac{\sigma_\epsilon^2}{2}(1+\gamma\partial_\gamma)\mathrm{tr}[\Omega q] + \tfrac{\sigma_w^2}{2M}\mathcal E$ the linear-model loss. The noise enters through $\gamma$-derivatives and the teacher through $z$-derivatives.
 
\paragraph{Average over the training inputs.} At fixed $u$, the planar average over $X$ dresses the resolvents as in MRS:
\begin{equation}
\bar q = (\gamma + c\,\Omega)^{-1},
\qquad
\bar Q_M = \bigl(\gamma + c\,\Lambda(u^\top u+z)\bigr)^{-1},
\qquad
c = \frac{T}{1+\Delta_F},
\end{equation}
with the self-consistent traces $\Delta_F = \mathrm{tr}[\Lambda(u^\top u+z)\bar Q_M]$ and $\Delta_L = \mathrm{tr}[\Lambda\bar Q_M]$. The simple traces become
\begin{gather}
\mathrm{tr}\,q\to\frac{N-c\,\Delta_F}{\gamma},
\qquad
\mathrm{tr}[\Omega q]\to\Delta_F,
\qquad
\mathrm{tr}[Q_M\Sigma_M]\to c\,\Delta_L,
\nonumber\\
\mathcal E\to\Bigl[1+(1+\gamma\partial_\gamma)\Delta_F\Bigr]\,\gamma^2\,\mathrm{tr}\bigl[\Lambda\,\bar Q_M^\top\bar Q_M\bigr],
\label{L2:eq:mrs-rules}
\end{gather}
where the first factor in the last rule is the ladder sum, $1+(1+\gamma\partial_\gamma)\Delta_F = \bigl(1-\tfrac1T\mathrm{tr}[(c\Lambda u^\top u\,\bar Q_M)^2]\bigr)^{-1}$. Inserted into Eq.~\eqref{L2:eq:operators}, every block of eq.~\eqref{L2:eq:final} becomes a derivative operator in $\gamma$ and $z$ acting on $\Delta_F$, $\Delta_L$ and the dressed label kernel.
 
\paragraph{Remark.} The label-kernel rule of MRS (their eq.~(127)) has $-\gamma^2\partial_\gamma\Delta_L$ as second factor; it agrees with eq.~\eqref{L2:eq:mrs-rules} for $N<T$ and $\gamma\to0$, which is all we use.
 
\paragraph{Ridgeless limit for $N<T$.} With the expansions $\Delta_F = \Delta_F^0 + \Delta_F^1\gamma+\dots$ and $\Delta_L = \Delta_L^{-1}/\gamma + \Delta_L^0+\dots$, where $\Delta_F^0 = N/(T-N)$, we have $c\to T-N$, and
\begin{equation}
a = -\frac{(T-N)^2}{T}\,\Delta_F^1,
\qquad
Q_2 = -\Delta_F^1,
\qquad
R = (T-N)\,\Delta_L^{-1},
\qquad
\mathcal E = \frac{T}{T-N}\,\Delta_L^{-1},
\qquad
Y_{3,w} = -\Delta_F^1\,\Delta_L^{-1},
\end{equation}
together with $\Theta_w = (T-N)\Delta_L^0 + a\,\Delta_L^{-1}$, $\Theta_{\perp,w}\to\bar\Theta_{\perp,w}\equiv\lim_{\gamma\to0}[-\gamma^2\partial_z(c\,\Delta_L)]$ and $Y_{2,w}\to-\mathcal J\equiv\lim_{\gamma\to0}[\tfrac\gamma2\partial_z\mathcal E]$ (with $z$-derivatives taken before the limit). Meanwhile $Y_{2,\epsilon}\to0$ and $a\Theta_{\perp,\epsilon} - R\,\Theta_\epsilon\to0$. The sectors reduce to
\begin{gather}
\mathcal L^{(1)} = \frac34\,\frac{(T-N)^3}{T}\,(\Delta_F^1)^2\,\Delta_L^{-1},
\qquad
\mathcal L^{(2)} = a\Bigl(\tfrac32\,Q_2\bar\Theta_{\perp,w} - a\,\mathcal J\Bigr),
\nonumber\\
\mathcal L^{(3)} = \tfrac14\,\mathcal E\,\Theta_w^2 + \tfrac12\,Q_2\bar\Theta_{\perp,w}\Theta_w - a\,\Theta_w\mathcal J + (a\bar\Theta_{\perp,w} - R\,\Theta_w)\,Y_{3,w}.
\end{gather}
\paragraph{Average over the projection $u$.} All traces above are $\gamma$- and $z$-derivatives of traces of one latent resolvent. With $h = \gamma/c$,
\begin{equation}
\mathcal R(h,z) = \bigl(h + z\Lambda + \Lambda^{1/2}u^\top u\,\Lambda^{1/2}\bigr)^{-1}.
\end{equation}
Since $\Lambda(u^\top u+z)$ is similar to $\Lambda^{1/2}u^\top u\Lambda^{1/2}+z\Lambda$, and since $\Lambda\bar Q_M^\top = \bar Q_M\Lambda$, the traces of the previous paragraph are
\begin{equation}
c = T-M+h\,\mathrm{tr}\,\mathcal R,
\qquad
\Delta_F = \frac{M-h\,\mathrm{tr}\,\mathcal R}{c},
\qquad
c\,\Delta_L = \mathrm{tr}[\Lambda\mathcal R],
\qquad
\mathrm{tr}[\Lambda\bar Q_M^\top\bar Q_M] = -\frac{1}{c^2}\,\partial_h\,\mathrm{tr}[\Lambda\mathcal R],
\label{L2:eq:R-reduction}
\end{equation}
where the first equation is $c(1+\Delta_F) = T$. The shift $h+z\Lambda$ is deterministic, so the planar resummation that gave eq.~\eqref{L2:eq:SD-latent} goes through with the same self-energy:
\begin{equation}
\langle\mathcal R(h,z)\rangle = \Bigl(h + z\Lambda + \frac{N\sigma_u^2}{M}\,\frac{\Lambda}{1+\Delta}\Bigr)^{-1},
\qquad
\Delta = \frac{\sigma_u^2}{M}\,\mathrm{tr}\bigl[\Lambda\,\langle\mathcal R\rangle\bigr].
\label{L2:eq:SD-source}
\end{equation}
Derivatives in $\gamma$ and $z$ commute with the planar average.
 
\emph{Ridgeless expansion.} At $z=0$ and $\gamma\to0$, $c\to T-N$, $h\to0$ and $\Delta\simeq\Delta_{-1}/h+\Delta_0$. Expanding eq.~\eqref{L2:eq:SD-source} in $h$ as for eq.~\eqref{L2:eq:learned-fraction},
\begin{equation}
\langle\mathcal R\rangle_{II} = \frac{\mu_N}{h(\lambda_I+\mu_N)}\Bigl[1 + h\,\frac{(1+\Delta_0)\,\lambda_I}{\Delta_{-1}(\lambda_I+\mu_N)}\Bigr] + O(h),
\qquad
\Delta_{-1} = \frac{\sigma_u^2N\mu_N}{M},
\qquad
\Delta_0 = \frac{\varpi_2}{N-\varpi_2} = r_N .
\end{equation}
With $\sum_I\mu_N/(\lambda_I+\mu_N) = M-N$ and $\sum_I\lambda_I\mu_N/(\lambda_I+\mu_N)^2 = N-\varpi_2$, eq.~\eqref{L2:eq:R-reduction} gives $h\,\mathrm{tr}\mathcal R = M-N+hN/\Delta_{-1}+O(h^2)$, hence
\begin{equation}
c = T-N+\frac{\gamma M}{\sigma_u^2\mu_N(T-N)}+O(\gamma^2),
\qquad
\Delta_F = \frac{T}{c}-1,
\qquad
\Delta_L = \frac{M}{\sigma_u^2}\Bigl(\frac{\Delta_{-1}}{\gamma}+\frac{\Delta_0}{c}\Bigr)+O(\gamma).
\end{equation}
The same expansion applied to the $z$-derivatives of eq.~\eqref{L2:eq:SD-source} at $z=0$, taken before the limit $\gamma\to0$, gives $\bar\Theta_{\perp,w}$ and $\mathcal J$.
 
The planar average over $u$ therefore gives $\langle\Delta_L^{-1}\rangle_u = N\mu_N = \lambda_\perp$, $\langle\Delta_F^1\rangle_u = -MT/[\sigma_u^2\mu_N(T-N)^3]$, $\langle(T-N)\Delta_L^0\rangle_u = Mr_N/\sigma_u^2$, $\langle\bar\Theta_{\perp,w}\rangle_u = N^2\mu_N^2(T-N) + N\mu_N^2r_N(T-N)^2$ and $\langle\mathcal J\rangle_u = N\mu_N^2r_NT$, with $r_N\to\alpha$ the effective exponent of Appendix~\ref{L2:setup}.
 
\paragraph{Closed forms for $N<T$.} With $\tau = T/N>1$ and $\iota = r_N(\tau-1)$,
\begin{equation}
\boxed{
L_2^{(1)} = \frac34\,\frac{\sigma_U^2\sigma_\epsilon^4}{\sigma_u^4}\,\frac{M}{\lambda_\perp}\,\frac{\tau}{(\tau-1)^3},
\qquad
L_2^{(2)} = \frac{\sigma_U^2\sigma_\epsilon^2\sigma_w^2}{\sigma_u^4}\,\frac{\tau}{(\tau-1)^3}\,\frac{3+\iota}{2},
\qquad
L_2^{(3)} = \frac{\sigma_U^2\sigma_w^4}{4\,\sigma_u^4}\,\frac{\lambda_\perp}{M}\,\frac{\tau}{(\tau-1)^3}\,(1+\iota)(3-\iota),}
\label{L2:eq:closed-under}
\end{equation}
where $L_2^{(k)}$ denotes the $k$-th term of eq.~\eqref{L2:eq:sectors}. With $\sigma_\epsilon^2 = r\,\sigma_w^2\lambda_\perp/M$ the three sectors sum to
\begin{equation}
L_2 = \frac{\sigma_U^2\sigma_w^4}{4\,\sigma_u^4}\,\frac{\lambda_\perp}{M}\,\frac{\tau}{(\tau-1)^3}\,(3+3r-\iota)(1+r+\iota),
\end{equation}
which is Theorem~\ref{thm:uncorrelated-full} under the identification of variances in Appendix~\ref{L2:setup} (with $\sigma_u=1$ there); the three sectors are the three groups summed in Appendix~\ref{sssec:step5}.
 
\subsection{The overparameterized regime $N>T$}
\label{L2:over}
 
Everything up to eq.~\eqref{L2:eq:operators} holds at finite $\gamma$ for any $N$ and $T$. What changes for $N>T$ is the ridgeless limit: different resolvents stay finite, and the roles of the residual makers are exchanged.
 
\paragraph{Resolvents and residual makers.} For $N>T$, $\Phi^\top\Phi$ is invertible, so the sample-space resolvent stays finite, $Q\to(\Phi^\top\Phi)^{-1}$. From now on $Q$ denotes this limit. The feature resolvent instead has $N-T$ zero modes: the push-through identity $q\Phi = \Phi Q$ gives $\mathrm{tr}\,q = (N-T)/\gamma + \mathrm{tr}\,Q + O(\gamma)$. The sample-space maker vanishes, $\Pi_\perp = \gamma Q\to0$, since with more features than samples the student fits the training labels exactly. Its role is taken over by the feature-space residual maker
\begin{equation}
\Pi_{\ker}\equiv\gamma\,q\;\xrightarrow{\ \gamma\to0\ }\;I_N - \Phi\,Q\,\Phi^\top,
\end{equation}
a projector of rank $N-T$ onto the feature directions that the data do not constrain. The latent maker stays finite, $\mathcal P\to I_M - u^\top\Phi\,Q\,X^\top$, which is the operator $\tilde{\mathcal P}$ of Appendix~\ref{sec:overparam}, and now satisfies $\mathcal P^\top\,X = 0$: it removes every latent direction spanned by the training inputs.
 
\paragraph{Ridgeless leading formula.} In eq.~\eqref{L2:eq:final}, as $\gamma\to0$:
\begin{itemize}
\item $\Theta$ stays finite;
\item $\Theta_\perp = O(\gamma^2)$ and $Y_2 = O(\gamma)$, because each contains $\Pi_\perp = \gamma Q$;
\item $Q_2 = O(\gamma^{-2})$ and $a = O(\gamma^{-1})$;
\item $R = O(\gamma)$ while $Y_3$ stays finite, because $\Phi^\top\Pi_{\ker} = 0$, so the last term of eq.~\eqref{L2:eq:final} vanishes.
\end{itemize}
In terms of the finite blocks
\begin{align}
\Theta_\epsilon &= \mathrm{tr}\,Q,
&
\Theta_w &= \mathrm{tr}[Q\Sigma],
&
\omega_{\ker} &= \mathrm{tr}[\Pi_{\ker}\,\Omega],
&
\mathcal E &= \mathrm{tr}[\Lambda \mathcal P\mathcal P^\top],
\nonumber\\
\tilde\Theta_{\perp,\epsilon} &= \mathrm{tr}[Q^2\Sigma],
&
\tilde\Theta_{\perp,w} &= \mathrm{tr}[(Q\Sigma)^2],
&
\tilde Y_{2,\epsilon} &= \mathrm{tr}[\Phi\,Q^2X^\top\mathcal P^\top\Lambda u^\top],
&
\tilde Y_{2,w} &= -\mathrm{tr}[Q\,X^\top\mathcal P^\top\Lambda \mathcal P X],
\end{align}
we obtain
\begin{equation}
L_2 = \frac{\sigma_U^2}{M}\Bigl[\tfrac14\,\mathcal E\,\langle\Theta\rangle^2 + \tfrac12\,\omega_{\ker}\,\langle\tilde\Theta_\perp\rangle\langle\Theta\rangle + (N-T)\,\langle\Theta\rangle\langle\tilde Y_2\rangle\Bigr]\bigl[1+O(1/N)\bigr]
\qquad(N>T,\ \gamma\to0).
\label{L2:eq:over-final}
\end{equation}
The coefficient $N-T = \lim\gamma a$ counts the unconstrained feature directions. Since eq.~\eqref{L2:eq:operators} is exact at any $\gamma$, the blocks are again derivatives of simple traces: $\langle\tilde\Theta_\perp\rangle = -\lim_{\gamma\to0}\mathcal O\,\mathrm{tr}[Q_M\Sigma_M]$, $\langle\tilde Y_2\rangle = \tfrac12\lim_{\gamma\to0}\mathcal O\,\mathcal E$ and $\omega_{\ker} = \lim_{\gamma\to0}(-\gamma^2\partial_\gamma)\mathrm{tr}[\Omega q]$.
 
The power counting of Appendix~\ref{L2:diagrams} carries over, with faces now built from $Q$, $\Pi_{\ker}$ and $\mathcal P^\top$. Their effective ranks are again proportional to $N$: $Q$ is, up to $\Sigma^{-1/2}$ factors, the inverse of a Wishart matrix (see below) with $T$ comparable eigenvalues, $\Pi_{\ker}$ is a projector of rank $N-T$, and $\mathcal P^\top\Lambda\mathcal P$ keeps the weight $\lambda_I\mu_T/(\lambda_I+\mu_T)\le\mu_T$ on each mode. The corrections to eq.~\eqref{L2:eq:over-final} are therefore $O(1/N)$.

\paragraph{Planar evaluation: the dual order.} For $N<T$ we followed MRS and averaged first over the data at fixed projection, because the data, with $T>N$ columns, are the larger random matrix. For $N>T$ the roles are exchanged: the projection $u$, with $N>T$ rows, is the larger one, and the natural order is the dual one, first over $u$ at fixed $X$ and over $X$ last. This is the $N\leftrightarrow T$ duality of the linear model (Appendix~\ref{sssec:duality}). At fixed $X$ the features $\Phi = uX$ form a Gaussian matrix with $T$ columns, just as $\Phi = \Omega^{1/2}Y$ does at fixed $u$ for $N<T$, with $u$ now playing the role of the data.
 
\emph{Step 1: what $\mathcal P$ removes.} Let $P_X = X\,\Sigma^{-1}X^\top$ be the projector onto the latent directions spanned by the training inputs, $\Pi_X^\perp = I_M - P_X$ its complement (Appendix~\ref{sssec:over-solve}), and
\begin{equation}
\tilde\lambda_\perp = \mathrm{tr}[\Lambda\Pi_X^\perp]
\end{equation}
the label kernel of ridgeless linear regression directly on $X$, as in Appendix~\ref{sssec:duality}. Since $\mathcal P^\top X = 0$, we have $\mathcal P^\top = \mathcal P^\top\Pi_X^\perp$. Split $u = uP_X + u\Pi_X^\perp$, the dual of the decomposition $X = C\Phi + X_\perp$ of Section~\ref{ssec:averages}: the part of the projection that sees the data and the part that does not. For Gaussian $u$ the two pieces are independent. Then $\Phi = (uP_X)X$ and $\Pi_{\ker}(uP_X) = 0$, so $Q$, $\Phi$ and $\Pi_{\ker}$ depend only on $uP_X$, while $X^\top\mathcal P^\top = -\Sigma Q\Phi^\top\,u\Pi_X^\perp$. Averaging over $u\Pi_X^\perp$ with $\langle u\Pi_X^\perp\Lambda\Pi_X^\perp u^\top\rangle = (\sigma_u^2\tilde\lambda_\perp/M)\,I_N$, and using $Q\Phi^\top\Phi = I_T$, gives
\begin{equation}
\mathcal E = \tilde\lambda_\perp\Bigl(1+\frac{\sigma_u^2}{M}\,\Theta_w\Bigr),
\qquad
\omega_{\ker} = \frac{\sigma_u^2}{M}\,\tilde\lambda_\perp\,(N-T),
\qquad
\tilde Y_{2,B} = -\frac{\sigma_u^2}{M}\,\tilde\lambda_\perp\,\tilde\Theta_{\perp,B}
\quad(B=\epsilon,w).
\label{L2:eq:over-step1}
\end{equation}
Hence the last two terms of eq.~\eqref{L2:eq:over-final} combine into $\tfrac12\omega_{\ker}\tilde\Theta_{\perp,B} + (N-T)\tilde Y_{2,B} = -\tfrac12(\sigma_u^2/M)\,\tilde\lambda_\perp\,(N-T)\,\tilde\Theta_{\perp,B}$.
 
\emph{Step 2: the planar average over $u$.} At fixed $X$ we have $\Phi = (\sigma_u/\sqrt M)\,G\,\Sigma^{1/2}$ with $G\in\mathbb R^{N\times T}$ standard Gaussian, so $Q = (M/\sigma_u^2)\,\Sigma^{-1/2}(G^\top G)^{-1}\Sigma^{-1/2}$. The average of $(G^\top G)^{-1}$ is the MRS calculation for the resolvent of a Wishart matrix, here with $N$ rows and $T<N$ columns: resumming the planar diagrams of the $G$-propagator, as for eq.~\eqref{L2:eq:SD-latent}, gives the Marchenko--Pastur values
\begin{equation}
\bigl\langle(G^\top G)^{-1}\bigr\rangle\simeq\frac{I_T}{N-T},
\qquad
\bigl\langle(G^\top G)^{-2}\bigr\rangle\simeq\frac{N\,I_T}{(N-T)^3},
\end{equation}
the duals of the factor $T/(T-N)$ that MRS find for $N<T$ (the exact Wishart moments of Corollary~\ref{cor:moments} agree up to $O(1/N)$). Therefore
\begin{equation}
\Theta_\epsilon\simeq\frac{M\,\mathrm{tr}\,\Sigma^{-1}}{\sigma_u^2(N-T)},
\qquad
\Theta_w\simeq\frac{MT}{\sigma_u^2(N-T)},
\qquad
\tilde\Theta_{\perp,B}\simeq\frac{MN}{\sigma_u^2(N-T)^2}\,\Theta_B,
\qquad
\mathcal E\simeq \tilde\lambda_\perp\,\frac{N}{N-T}.
\end{equation}
Inserting these into Step 1 gives the planar identity
\begin{equation}
\tfrac12\,\omega_{\ker}\,\tilde\Theta_{\perp,B} + (N-T)\,\tilde Y_{2,B}\simeq-\tfrac12\,\mathcal E\,\Theta_B ,
\label{L2:eq:over-identity}
\end{equation}
which collapses eq.~\eqref{L2:eq:over-final} into a perfect square:
\begin{equation}
L_2\simeq-\frac{\sigma_U^2}{4M}\,\mathcal E\,\langle\Theta\rangle^2
\qquad(N>T,\ \gamma\to0).
\label{L2:eq:over-square}
\end{equation}
 
\emph{Step 3: the average over $X$.} The remaining traces are those of ridgeless linear regression on $X$ with $T$ samples:
\begin{equation}
\tilde\lambda_\perp\simeq\sum_I\frac{\lambda_I\,\mu_T}{\lambda_I+\mu_T} = T\mu_T,
\qquad
\mathrm{tr}\,\Sigma^{-1}\simeq\frac{1}{\mu_T},
\qquad
\sum_I\frac{\lambda_I}{\lambda_I+\mu_T} = T,
\end{equation}
which has the structure of eq.~\eqref{L2:eq:learned-fraction} with $N$ replaced by $T$. For $N>T$ the bottleneck is the number of samples, so the learning edge is $\mu_T$. In particular $\mathcal E\simeq\frac{N}{N-T}\,T\mu_T = \frac{\tilde\lambda_\perp}{1-\tau}$, the image of eq.~\eqref{L2:eq:E-planar} under $N\leftrightarrow T$.
 
\paragraph{Closed forms for $N>T$.} With $\tau = T/N<1$,
\begin{equation}
\boxed{
L_2^{(1)} = -\frac{\sigma_U^2\sigma_\epsilon^4}{4\sigma_u^4}\,\frac{M}{\tilde\lambda_\perp}\,\frac{\tau^2}{(1-\tau)^3},
\qquad
L_2^{(2)} = -\frac{\sigma_U^2\sigma_\epsilon^2\sigma_w^2}{2\sigma_u^4}\,\frac{\tau^2}{(1-\tau)^3},
\qquad
L_2^{(3)} = -\frac{\sigma_U^2\sigma_w^4}{4\sigma_u^4}\,\frac{\tilde\lambda_\perp}{M}\,\frac{\tau^2}{(1-\tau)^3}.}
\label{L2:eq:closed-over}
\end{equation}
These satisfy $(L_2^{(2)})^2 = 4L_2^{(1)}L_2^{(3)}$, as required by eq.~\eqref{L2:eq:over-square}, and sum to $L_2 = -\sigma_U^2M\tau^2(\sigma_w^2\tilde\lambda_\perp/M+\sigma_\epsilon^2)^2/(4\sigma_u^4(1-\tau)^3\tilde\lambda_\perp)$, which is the $N>T$ case of Theorem~\ref{thm:uncorrelated-full} under the identification of Appendix~\ref{L2:setup}. Compared with eq.~\eqref{L2:eq:closed-under}:
\begin{itemize}
\item all three sectors are negative for $N>T$, whereas for $N<T$ they are positive (in the label sector, for $\iota<3$);
\item both regimes diverge at the interpolation threshold as $|1-\tau|^{-3}$;
\item the learning edge is set by the smaller of $N$ and $T$;
\item for $N>T$ the anisotropy of $\Lambda$ enters only through $\mu_T$, with no second-moment quantity $r_N$.
\end{itemize}

\paragraph{Remark.} The same result follows in MRS's order, averaging over $X$ first and expanding in $\gamma$ on the $N>T$ branch. There $\Delta_F$, $a$ and $Q_2$ have poles at $\gamma=0$, which cancel against the zeros of $\Theta_\perp$ and $Y_2$, so several orders of each expansion must be kept. The dual order avoids this bookkeeping and makes the perfect square~\eqref{L2:eq:over-square} manifest.
 
\subsection{The relative correction $F = L_2/L_0$}
\label{L2:F}
 
The quantity measured in Section~\ref{sec:experiments} is the relative correction $F$ of Eq.~\eqref{eq:fl-expansion},
\begin{equation}
\langle L\rangle = L_0\,\bigl(1 + \kappa^2 F\bigr) + O(\kappa^4),
\qquad
F = \frac{L_2}{L_0}.
\end{equation}
We therefore need $L_0$ at the same (planar, ridgeless) level as $L_2$. The noise level enters through $r = M\sigma_\epsilon^2/(\sigma_w^2\lambda_\perp)$ for $N<T$ and $\tilde r = M\sigma_\epsilon^2/(\sigma_w^2\tilde\lambda_\perp)$ for $N>T$ (Appendix~\ref{L2:setup}).
 
\paragraph{The linear loss.} With $v$ from Appendix~\ref{L2:makers}, $L_0 = \tfrac12\langle v^\top\Lambda v\rangle$, i.e.
\begin{equation}
L_0 = \frac{\sigma_\epsilon^2}{2}\,\mathrm{tr}[\Omega\,q\,\Phi\Phi^\top q] + \frac{\sigma_w^2}{2M}\,\mathcal E .
\label{L2:eq:L0}
\end{equation}
This is the error on noiseless test labels, as in Eq.~\eqref{generalization_error_linear}. (Noisy test labels would add $\sigma_\epsilon^2/2$ to $L_0$ and leave $L_2$ unchanged.)
 
\emph{Case $N<T$.} The columns of $\Phi$ are independent Gaussian vectors with covariance $\Omega$, so $\mathrm{tr}[\Omega(\Phi\Phi^\top)^{-1}]$ is the trace of an inverse Wishart matrix, $\simeq N/(T-N)$ (Table~\ref{tab:factors}). Together with eq.~\eqref{L2:eq:E-planar},
\begin{equation}
L_0 = \frac{\sigma_\epsilon^2}{2(\tau-1)} + \frac{\sigma_w^2\lambda_\perp}{2M}\,\frac{\tau}{\tau-1} = \frac{\sigma_w^2\lambda_\perp}{2M}\,\frac{\tau+r}{\tau-1}.
\end{equation}
 
\emph{Case $N>T$.} Since $q\Phi = \Phi Q$, the noise term is $\mathrm{tr}[\Omega\,\Phi Q^2\Phi^\top]$. We use the split of Step 1 in Appendix~\ref{L2:over}:
\begin{itemize}
\item the part $u\Pi_X^\perp$ gives $(\sigma_u^2\tilde\lambda_\perp/M)\,\Theta_\epsilon\simeq T/(N-T) = \tau/(1-\tau)$;
\item the part $uP_X = \Phi\Sigma^{-1}X^\top$ gives $\mathrm{tr}[\Lambda\,X\Sigma^{-2}X^\top]$. This is the variance term of ridgeless regression on $X$, $\mathrm{tr}(\Sigma^{-2}X^\top\Lambda X)$, whose planar value is $r_T\to\alpha$ (it is $-\partial_t\mathrm{tr}\,\Sigma(t,0)^{-1}$ in the notation of eq.~\eqref{L2:eq:two-resolvent}).
\end{itemize}
Hence, with $\tilde\iota = r_T(\tau-1)$,
\begin{equation}
L_0 = \frac{\sigma_\epsilon^2}{2}\Bigl[\frac{\tau}{1-\tau} + r_T\Bigr] + \frac{\sigma_w^2\tilde\lambda_\perp}{2M(1-\tau)} = \frac{\sigma_w^2\tilde\lambda_\perp}{2M}\,\frac{1+(\tau-\tilde\iota)\,\tilde r}{1-\tau}.
\end{equation}
Both cases are Proposition~\ref{prop:L0} under the identification of Appendix~\ref{L2:setup}. The term $r_T$ is the noise floor of the interpolating linear model, and is absent for $N<T$.
 
\paragraph{General result.} For $N<T$ we divide the sum of the three sectors of eq.~\eqref{L2:eq:closed-under} by $L_0$. For $N>T$ we use $L_2 = -\tfrac{\sigma_U^2}{4M}\mathcal E\langle\Theta\rangle^2$ with $\mathcal E\simeq\tilde\lambda_\perp/(1-\tau)$ and $\langle\Theta\rangle = \sigma_\epsilon^2\Theta_\epsilon + \tfrac{\sigma_w^2}{M}\Theta_w\simeq\sigma_w^2\tau(1+\tilde r)/[\sigma_u^2(1-\tau)]$. This gives
\begin{equation}
\boxed{
F = \frac{\sigma_U^2\sigma_w^2}{2\sigma_u^4}\times
\begin{cases}
\dfrac{\tau}{(\tau-1)^2}\;\dfrac{(3+3r-\iota)(1+r+\iota)}{\tau+r}, & \tau>1,\\[16pt]
-\,\dfrac{\tau^2}{(1-\tau)^2}\;\dfrac{(1+\tilde r)^2}{1+(\tau-\tilde\iota)\,\tilde r}, & \tau<1,
\end{cases}}
\label{L2:eq:F-general}
\end{equation}
with $\iota = r_N(\tau-1)$ and $\tilde\iota = r_T(\tau-1)$. The prefactor $\sigma_U^2\sigma_w^2/\sigma_u^4$ is invariant under the identification of Appendix~\ref{L2:setup}, so this is directly the ratio of Theorem~\ref{thm:uncorrelated} to Proposition~\ref{prop:L0}. It interpolates between the two limits below.
 
\paragraph{Clean labels.} For $\sigma_\epsilon = 0$ ($r,\tilde r\to0$), the kernel $\mathcal E$ cancels in the ratio, and $F$ tends to a function of $\tau$ alone:
\begin{equation}
\boxed{
F(\tau) = \frac{\sigma_U^2\sigma_w^2}{2\sigma_u^4}\times
\begin{cases}
\dfrac{(3-\iota)(1+\iota)}{(\tau-1)^2}, & \tau>1,\\[12pt]
-\,\dfrac{\tau^2}{(1-\tau)^2}, & \tau<1,
\end{cases}}
\label{L2:eq:F-clean}
\end{equation}
with $\iota = \alpha(\tau-1)$, and $\alpha$ replaced by $r_N$ at finite size. Since $L_2$ and $L_0$ both scale as $\lambda_\perp\propto N^{-\alpha}$, the quadratic term changes the prefactor of the scaling law but not its exponent (Corollary~\ref{cor:uncorrelated}, Q1).
\begin{itemize}
\item The correction diverges as $(\tau-1)^{-2}$ at the interpolation threshold.
\item For $\tau>1$ it is positive close to the threshold and negative beyond $\tau_c = 1+3/\alpha$ (Corollary~\ref{cor:uncorrelated}, Q2). It saturates at $F\to-\sigma_U^2\sigma_w^2\alpha^2/(2\sigma_u^4)$ as $\tau\to\infty$.
\item For $\tau<1$ it does not depend on the spectrum, and $F(\tau)/F(1/\tau) = (\iota-3)(1+\iota)$ (Corollary~\ref{cor:uncorrelated}, Q3).
\end{itemize}
 
\paragraph{Noisy labels.} The noise part dominates as soon as $r\gg1$ (resp.\ $\tilde r\gg1$). At fixed $\bar\eta$, $r = \bar\eta\,\mathrm{tr}\Lambda/\lambda_\perp\propto N^{\alpha}$, so this always holds at large size, and
\begin{equation}
\boxed{
F\simeq\frac{\sigma_U^2\sigma_w^2}{2\sigma_u^4}\times
\begin{cases}
\dfrac{3\,r\,\tau}{(\tau-1)^2}, & \tau>1,\\[12pt]
-\,\dfrac{\tilde r\,\tau^2}{(1-\tau)^2\,(\tau-\tilde\iota)}, & \tau<1.
\end{cases}}
\label{L2:eq:F-noisy}
\end{equation}
Here $L_0$ sits on the noise floor, while $|F|\propto r\propto N^{\alpha}$ grows with the size (Corollary~\ref{cor:uncorrelated}, Q1). Without ridge, the $\kappa^2$ term therefore describes the noisy problem only for $\kappa^2 r\ll1$.
 
\paragraph{Remarks.} In both regimes and at any noise level, $F$ changes sign across the interpolation threshold, and $|F|$ diverges as $(1-\tau)^{-2}$. This is one power less than $L_2$, because $L_0$ itself diverges as $|1-\tau|^{-1}$.

\subsection{The $\Omega$-model}
\label{L2:aniso}
 
We now repeat the analysis for the $\Omega$-model of Eqs.~\eqref{eq:U-cov}--\eqref{eq:U-Omega}, whose meta-feature tensor is built from the same projection as the features and weighted by the latent spectrum:
\begin{equation}
U^K = u\,\mathcal U^Ku^\top,
\qquad
\bigl\langle\mathcal U^K_{IJ}\,\mathcal U^{K'}_{I'J'}\bigr\rangle = \frac{\sigma_U^2}{M}\,\delta^{KK'}\bigl(\Lambda_{II'}\Lambda_{JJ'}+\Lambda_{IJ'}\Lambda_{JI'}\bigr).
\end{equation}
Its covariance is the second line of \eqref{L2:eq:models},
\begin{equation}
\bigl\langle U^K_{ij}\,U^{K'}_{kl}\bigr\rangle = \frac{\sigma_U^2}{M}\,\delta^{KK'}\bigl(\Omega_{ik}\Omega_{jl}+\Omega_{il}\Omega_{jk}\bigr).
\label{L2:eq:aniso-cov}
\end{equation}
Each feature delta of the meta-feature propagator is replaced by $\Omega$, and everything in Appendices~\ref{L2:makers}--\ref{L2:exact} carries over. The result does not depend on $\sigma_u$: under $u\to cu$ we have $U\to c^2U$ and $\theta_0\to\theta_0/c$, so $B(\theta_0,\theta_0)$ and $\beta_1$ are invariant (in the $\mathrm{Id}$-model $U$ does not scale, hence $L_2\propto\sigma_U^2/\sigma_u^4$). We set $\sigma_u=1$.
 
\paragraph{What the meta-feature measures.} With $\theta_0 = q\Phi \bar y$ and $\beta_0 = u^\top\theta_0$,
\begin{equation}
\Theta = \theta_0^\top\Omega\,\theta_0 = \beta_0^\top\Lambda\,\beta_0,
\qquad
\Theta_\epsilon = \mathrm{tr}[\Omega\,q\Phi\Phi^\top q] = \frac{2}{\sigma_\epsilon^2}L_0\big|_{\rm noise},
\qquad
\Theta_w = \mathrm{tr}[\Lambda P_\parallel P_\parallel^\top].
\end{equation}
So $\Theta_w$ is the power of the \emph{learned} teacher, carried by the top latent modes. It is not a residual, and this is the origin of every difference from the $\mathrm{Id}$-model case.
 
\subsubsection{Exact sectors in residual-maker form}
\label{L2:aniso-exact}
 
Replacing the feature deltas of the propagator by $\Omega$ in the thirteen-term formula \eqref{L2:eq:thirteen} amounts to the following replacements:
\begin{itemize}
\item every $q^2$ between two $\theta_0$'s becomes $q\Omega q$, e.g.\ $\Theta = \bar y^\top\Phi^\top q\Omega q\Phi\,\bar y$, $Y_3 = v^\top\Lambda u^\top q\Omega q\Phi\,\bar y$ and $H_1 = \bar y^\top\Phi^\top q\Omega q\Omega q\Phi\,\bar y$;
\item the traces closed by the meta-feature propagator become $a_U = \mathrm{tr}[q\Omega]$ and $Q_2^U = \mathrm{tr}[(q\Omega)^2]$;
\item $\mathcal E$ and $R$ are unchanged.
\end{itemize}
Expanding the Wick contractions \eqref{L2:eq:wick} and writing $\Pi_\perp = \gamma Q$, $\mathcal P^\top = \gamma Q_M$ again removes every explicit power of $\gamma$. The sectors contain
\begin{equation*}
\mathcal L^{(1)}_\Omega:\ 22\ \text{terms }(5,11,6),
\qquad
\mathcal L^{(2)}_\Omega:\ 41\ \text{terms }(9,20,12),
\qquad
\mathcal L^{(3)}_\Omega:\ 22\ \text{terms }(5,11,6),
\end{equation*}
where the numbers in brackets count the terms with three, two and one traces. The three-trace terms are listed in Appendix~\ref{L2:lists-an}. As in the $\mathrm{Id}$-model, every group contains a three-trace term except one group in each of the noise and mixed sectors, coming from $-\Theta\,Y_1$. For example, the five three-trace terms of the noise sector are
\begin{align}
\mathcal L^{(1)}_\Omega\big|_{\text{3-tr}}
&= \tfrac14\,\mathrm{tr}[\mathcal P^\top\Lambda \mathcal P]\,\mathrm{tr}[q\Omega q\Phi\Phi^\top]^2
+ \tfrac12\,\mathrm{tr}[(q\Omega)^2]\,\mathrm{tr}[q\Omega q\Phi\Phi^\top]\,\mathrm{tr}[\Pi_\perp^2\Sigma]
+ \mathrm{tr}[q\Omega]\,\mathrm{tr}[q\Omega q\Phi\Phi^\top]\,\mathrm{tr}[q\Phi\Pi_\perp X^\top\mathcal P^\top\Lambda u^\top]
\nonumber\\
&\quad + \mathrm{tr}[q\Omega]\,\mathrm{tr}[q\Omega q\Omega q\Phi\Phi^\top]\,\mathrm{tr}[\Pi_\perp^2\Sigma]
- \mathrm{tr}[q\Omega q\Omega q\Phi\Phi^\top]\,\mathrm{tr}[q\Omega q\Phi\Phi^\top]\,\mathrm{tr}[\Pi_\perp\Sigma],
\end{align}
which is the $\Omega$-model version of the first line of \eqref{L2:eq:thirteen} with the factorized pairing.
 
\subsubsection{Leading terms}
 
\paragraph{Faces.} The outer Feynman rules are unchanged, except that $U$ carries $\Omega$ on its feature strands.
\begin{itemize}
\item \emph{Faces built from residual makers} are extensive. For $N<T$ and $\gamma\to0$, write $\Phi = \Omega^{1/2}Y$ at fixed $u$ (Section~\ref{ssec:diagrams}); then $q\Omega = \Omega^{-1/2}W^{-1}\Omega^{1/2}$, with $W = YY^\top$, is similar to an inverse Wishart matrix, whose $N$ eigenvalues are comparable. For instance, $\mathrm{tr}[q\Omega]\simeq1/(\tau-1)$ is a sum of $N$ terms of size $1/[N(\tau-1)]$. $\Pi_\perp$ and $\mathcal P^\top$ are as before, and a lost trace costs $1/N$.
\item \emph{The one exception.} The face $\mathrm{tr}[\mathcal K\Sigma]$, with $\mathcal K = \Phi^\top q\Omega q\Phi$, contains the raw Gram matrix $\Sigma$ and no residual maker. It equals the learned signal power, $\mathcal K\Sigma\simeq P_\parallel^\top\Lambda P_\parallel$, which has the effective rank of $\Lambda$, i.e.\ $O(1)$.
\end{itemize}
 
\paragraph{The connected teacher pairing.} The exception matters only where two such faces are merged, which happens in the connected teacher pairing of $\tfrac14\mathcal E\,\Theta\Theta$:
\begin{equation}
\bigl\langle(w^\top X\mathcal K X^\top w)^2\bigr\rangle_w = \frac{\sigma_w^4}{M^2}\Bigl[(\mathrm{tr}\,\mathcal K\Sigma)^2 + 2\,\mathrm{tr}\bigl[(\mathcal K\Sigma)^2\bigr]\Bigr].
\end{equation}
Since $\mathrm{tr}[(\mathcal K\Sigma)^2]/(\mathrm{tr}\,\mathcal K\Sigma)^2\simeq\zeta_2/\zeta_1^2 = \bar\zeta_2 = O(1)$, this two-trace term,
\begin{equation}
\Gamma_{ww}\text{-term} = \tfrac12\,\mathrm{tr}[\mathcal P^\top\Lambda \mathcal P]\,\mathrm{tr}\bigl[(q\Omega q\Phi \Sigma\Phi^\top)^2\bigr]\subset\mathcal L^{(3)}_\Omega,
\end{equation}
is as large as the three-trace terms. In words: the learned signal power is a sum over a few top modes, so it does not self-average over the teacher. Every other term carries a residual maker on each of its faces, and the counting of Appendix~\ref{L2:diagrams} applies.
 
\paragraph{Subleading terms.} The same counting gives, sector by sector:
\begin{itemize}
\item \emph{Noise sector.} It behaves exactly as in the $\mathrm{Id}$-model: the two-trace part is $O(1/N)$ and the one-trace part $O(1/N^2)$ relative to the three-trace part.
\item \emph{Label sector.} The $\Gamma_{ww}$-term is of relative size $2\bar\zeta_2$, while all other two- and one-trace terms vanish at large $N$.
\item \emph{Mixed sector.} The two-trace part decays more slowly. The $\Theta_w$-proportional parts of its three-trace terms cancel exactly at the planar level (Appendix~\ref{L2:aniso}, closed forms), so the three-trace sum is $O(\lambda_\perp^2)$ while the individual terms are $O(\lambda_\perp\mathrm{tr}\Lambda)$. Measured against this reduced sum, the $1/N$-suppressed two-trace terms are of relative size $\mathrm{tr}\Lambda/(N\lambda_\perp)\propto N^{\alpha-1}$. This includes the connected noise--teacher pairing of $\tfrac14\mathcal E\Theta\Theta$, which decays like the other two-trace terms.
\end{itemize}
For $\alpha<1$ the three-trace terms of the mixed sector therefore dominate. For $\alpha>1$ its two-trace terms take over, but the mixed sector is then even smaller relative to the noise sector (Appendix~\ref{L2:aniso-hier}). Appendix~\ref{L2:recipe} explains these statements diagrammatically.

\paragraph{Leading formula.} For $N<T$, \eqref{L2:eq:final} becomes
\begin{equation}
L_2 = \frac{\sigma_U^2}{M}\Bigl[\tfrac14\mathcal E\langle\Theta\rangle^2 + \frac{\sigma_w^4}{2M^2}\,\mathcal E\,\Gamma_{ww} + \tfrac12 Q_2^U\langle \Theta_\perp\rangle\langle\Theta\rangle + a_U\langle\Theta\rangle\langle Y_2\rangle + \bigl(a_U\langle \Theta_\perp\rangle - R\langle\Theta\rangle\bigr)\langle Y_3^U\rangle\Bigr],
\label{L2:eq:aniso-lead}
\end{equation}
with $\Gamma_{ww} = \mathrm{tr}[(\mathcal K\Sigma)^2]$, $a_U = \mathrm{tr}[q\Omega]$, $Q_2^U = \mathrm{tr}[(q\Omega)^2]$, $Y^U_{3,\epsilon} = \mathrm{tr}[\Lambda u^\top q\Omega q\Phi\Phi^\top qu]$, $Y^U_{3,w} = -\mathrm{tr}[\Lambda u^\top q\Omega q\Phi X^\top\mathcal P^\top]$, and $\Theta_\perp$, $Y_2$, $R$, $\mathcal E$ as in \eqref{L2:eq:onepoint}.
 
For $N>T$, take $\gamma\to0$ using $q = (I_N-\Phi Q\Phi^\top)/\gamma$, with $Q$ at finite $\gamma$. Now $Y_3^U$ has a pole, because $\Pi_{\ker}\Omega\Phi\neq0$, and its product with $a_U\langle \Theta_\perp\rangle - R\langle\Theta\rangle = O(\gamma)$ stays finite:
\begin{equation}
L_2 = \frac{\sigma_U^2}{M}\Bigl[\tfrac14\mathcal E\langle\Theta\rangle^2 + \frac{\sigma_w^4}{2M^2}\mathcal E \Gamma_{ww} + \tfrac12\tilde Q_2\langle\tilde\Theta_\perp\rangle\langle\Theta\rangle + \omega_{\ker}\langle\Theta\rangle\langle\tilde Y_2\rangle + \bigl(\omega_{\ker}\langle\tilde\Theta_\perp\rangle - g_0\langle\Theta\rangle\bigr)\langle\tilde Y_3\rangle\Bigr],
\label{L2:eq:aniso-lead-over}
\end{equation}
with $\tilde Q_2 = \mathrm{tr}[(\Pi_{\ker}\Omega)^2]$, $g_0 = \mathrm{tr}[Q\Sigma]$, $\tilde Y_{3,\epsilon} = \mathrm{tr}[\Pi_{\ker}\Omega\Phi Q^2\Phi^\top\Omega]$ and $\tilde Y_{3,w} = -\mathrm{tr}[\mathcal P^\top\Lambda u^\top\Pi_{\ker}\Omega\Phi QX^\top]$. The other blocks are those of Appendix~\ref{L2:over}. Compared with the $\mathrm{Id}$-model case, $\omega_{\ker}$ replaces $N-T$ in front of $\tilde Y_2$, and the last term is new. Without $\Gamma_{ww}$ the label sector would miss a contribution of relative size $2\bar\zeta_2$ at every $N$; with it, the remaining terms are suppressed by powers of $1/N$.

\subsubsection{Large-$N$ values and closed forms}
 
\paragraph{Method.} We average by first splitting off the part of the data that the features cannot see.
\begin{itemize}
\item For $N<T$, at fixed $u$, use the decomposition $X = C\Phi + X_\perp$ of Section~\ref{ssec:averages}, with $C = \Lambda u^\top\Omega^{-1}$, $\Phi = \Omega^{1/2}Y$ and $X_\perp$ independent of $\Phi$, $uX_\perp = 0$. Then $q = \Omega^{-1/2}W^{-1}\Omega^{-1/2}$ with $W = YY^\top\sim W_N(I_N,T)$, and exactly $\mathcal P^\top\Lambda \mathcal P = \Lambda_\perp + X_\perp\mathcal K X_\perp^\top$, where $\Lambda_\perp = \Lambda - \Lambda u^\top\Omega^{-1}u\Lambda$ is the unlearned part of $\Lambda$.
\item For $N>T$, at fixed $X$, split $u = uP_X + u\Pi_X^\perp$, as in Appendix~\ref{L2:over}.
\end{itemize}
We use $\lambda_\perp\simeq N\mu_N$, $\tilde\lambda_\perp\simeq T\mu_T$, $r_N$, $r_T$, $\iota = r_N(\tau-1)$ and $\zeta_k$ as in Appendix~\ref{L2:setup}, together with $\tilde\varpi_3$ and $\hat\tau = \tau/(1-\tau)$. The unlearned spectrum enters through $\mathrm{tr}\Lambda_\perp = \lambda_\perp$ and $\mathrm{tr}\Lambda_\perp^2 = -\lim_{h\to0}h^2\,\partial_z\mathrm{tr}[\Lambda\mathcal R(h,z)]_{z=0} = \mu_N\lambda_\perp r_N$, from eq.~\eqref{L2:eq:SD-source} and $\Lambda_\perp = \lim_{h\to0}h\,\Lambda^{1/2}\mathcal R\Lambda^{1/2}$. One trace for $N>T$ involves two different Gram matrices,
\begin{equation}
\mathrm{tr}\bigl[\Pi_X^\perp\Lambda X\Sigma^{-2}X^\top\Lambda\bigr]\simeq\frac{\tilde\lambda_\perp}{T}\Bigl[(1+r_T)^3\tilde\varpi_3/T - r_T^2(1+r_T)\Bigr].
\label{L2:eq:two-resolvent}
\end{equation}
It follows by differentiating a single-resolvent trace with respect to the spectrum. Write $X = \Lambda^{1/2}Z$ and $\Sigma(t,s) = Z^\top(\Lambda + t\Lambda^2 + s\Lambda^3)Z$, so that $\partial_t\Sigma = X^\top\Lambda X$ and $\partial_s\Sigma = X^\top\Lambda^2X$. Expanding $\Pi_X^\perp = I_M - X\Sigma^{-1}X^\top$,
\begin{equation}
\mathrm{tr}\bigl[\Pi_X^\perp\Lambda X\Sigma^{-2}X^\top\Lambda\bigr] = -\Bigl(\partial_s + \tfrac12\,\partial_t^2\Bigr) \mathrm{tr}\,\Sigma(t,s)^{-1}\Big|_{t=s=0}.
\end{equation}
The planar resummation of eq.~\eqref{L2:eq:SD-source}, with $(u,N)\to(Z^\top,T)$, gives in the ridgeless limit $\mathrm{tr}\,\Sigma(t,s)^{-1}\simeq1/\mu(t,s)$ with $\sum_IA_I/(A_I+\mu) = T$, $A = \Lambda + t\Lambda^2 + s\Lambda^3$. Implicit differentiation at $t=s=0$ gives $\partial_t\mu = \mu_T^2r_T$ and, after simplification with $\sum_I\lambda_I/(\lambda_I+\mu_T) = T$, the right-hand side of \eqref{L2:eq:two-resolvent}.
 
\paragraph{Blocks.} Table~\ref{L2:tab:aniso-blocks} lists the large-$N$ values. In addition, $\Gamma_{ww}\to\zeta_2$ in both regimes, up to corrections that are $1/N$ below the terms kept.
 
\begin{table}[ht]
\caption{Large-$N$ values of the blocks of \eqref{L2:eq:aniso-lead} ($N<T$) and \eqref{L2:eq:aniso-lead-over} ($N>T$), at $\sigma_u=1$, with $y_3 = r_T + \hat\tau ^{-1}\bigl[(1+r_T)^3\tilde\varpi_3/T - r_T^2(1+r_T)\bigr]$. The symbol $\lambda_\star$ stands for $\lambda_\perp$ ($N<T$) or $\tilde\lambda_\perp$ ($N>T$).}
\label{L2:tab:aniso-blocks}
\centering
\renewcommand{\arraystretch}{1.35}
\begin{tabular}{lll}
\toprule
& $N<T$ ($\lambda_\star = \lambda_\perp$) & $N>T$ ($\lambda_\star = \tilde\lambda_\perp$, $r = r_T$)\\
\midrule
$\Theta_\epsilon$ & $\frac{1}{\tau-1}$ & $r + \hat\tau $\\
$\Theta_w$ & $\zeta_1 - \lambda_\star + \frac{\lambda_\star}{\tau-1}$ & $\zeta_1 - \lambda_\star + \lambda_\star \hat\tau $\\
$\mathcal E$ & $\frac{\lambda_\star\tau}{\tau-1}$ & $\frac{\lambda_\star}{1-\tau}$\\
$a_U$, $Q_2^U$ \;/\; $\omega_{\ker}$, $\tilde Q_2$ & $\frac{1}{\tau-1}$, $\frac{\tau}{N(\tau-1)^3}$ & $\frac{\lambda_\star N(1-\tau)}{M}$, $\frac{\lambda_\star^2N(1-\tau)(1+r/\hat\tau )}{M^2}$\\
$R$ \;/\; $g_0$ & $\lambda_\star N(\tau-1)$ & $\frac{M\tau}{1-\tau}$\\
$\Theta_{\perp,\epsilon}$, $\Theta_{\perp,w}$ \;/\; $\tilde\Theta_{\perp,\epsilon}$, $\tilde\Theta_{\perp,w}$ & $\lambda_\star N(\tau-1)$, $N\lambda_\star^2(\tau-1)(1+\iota)$ & $\frac{M^2\tau}{\lambda_\star N(1-\tau)^3}$, $\frac{M^2\tau}{N(1-\tau)^3}$\\
$Y_{2,\epsilon}$, $Y_{2,w}$ & $0$, $-\tau r_N\lambda_\star^2$ & $-\frac{\lambda_\star}{M}\tilde\Theta_{\perp,\epsilon}$, $-\frac{\lambda_\star}{M}\tilde\Theta_{\perp,w}$\\
$Y_{3,\epsilon}$, $Y_{3,w}$ & $Q_2^U$, $\lambda_\star Q_2^U$ & $\frac{\lambda_\star}{M}y_3$, $\frac{\lambda_\star^2r}{M}$\\
\bottomrule
\end{tabular}
\end{table}
 
\paragraph{Closed forms.} For $N<T$,
\begin{align}
\mathcal L^{(1)} &= \tfrac34\,\lambda_\perp\,\frac{\tau}{(\tau-1)^3},
\qquad
\mathcal L^{(2)} = \lambda_\perp^2\,\frac{\tau}{(\tau-1)^3}\,\frac{3+\iota}{2},
\nonumber\\
\mathcal L^{(3)} &= \frac{\lambda_\perp\tau}{\tau-1}\Bigl[\tfrac14\bigl(\Theta_w^2+2\zeta_2\bigr) - \frac{\lambda_\perp(1+\iota)}{2(\tau-1)}\Theta_w + \frac{\lambda_\perp^2(1+\iota)}{(\tau-1)^2}\Bigr].
\label{L2:eq:aniso-under}
\end{align}
In the mixed sector all $\Theta_w$ terms cancel. The noise and mixed sectors have exactly the $\tau$-dependence of the $\mathrm{Id}$-model, multiplied by $(\lambda_\perp/M)^2$ (at $\sigma_u=1$). At leading order in $\lambda_\perp$, the label and noise sectors reduce, under the identification of Appendix~\ref{L2:setup}, to the coefficients $A$ and $B_\epsilon$ of Theorem~\ref{thm:correlated-full} for $\tau>1$. For $N>T$, with $r = r_T$,
\begin{align}
\mathcal L^{(1)} &= \frac{\tilde\lambda_\perp}{1-\tau}\Bigl[\tfrac14\bigl(3r^2+2r\hat\tau-\hat\tau ^2\bigr) + \tau(1-r)\,y_3\Bigr],
\nonumber\\
\mathcal L^{(2)} &= \frac{\tilde\lambda_\perp}{1-\tau}\Bigl[\Theta_w(r-\tau y_3) + \tilde\lambda_\perp\bigl(\tfrac12(r^2-\hat\tau ^2) + \tau r(1-r) + \hat\tau \,y_3\bigr)\Bigr],
\nonumber\\
\mathcal L^{(3)} &= \frac{\tilde\lambda_\perp}{1-\tau}\Bigl[\tfrac14\bigl(\Theta_w^2+2\zeta_2\bigr) + \tilde\lambda_\perp\Theta_w\bigl(\tfrac12(r-\hat\tau )-r\tau\bigr) + \tilde\lambda_\perp^2\,r\,\hat\tau \Bigr].
\label{L2:eq:aniso-over}
\end{align}
For a pure power law ($r_T\to\alpha$, $\tilde\varpi_3/T\to\tfrac12(1-\nu)(2-\nu)$ with $\nu = 1/(1+\alpha)$ as in Appendix~\ref{sssec:step4}), the noise sector equals $-\tilde\lambda_\perp p(\tau)/[4(1-\tau)^3]$ and the $\zeta_1$-part of the mixed sector equals $-\tfrac12\alpha(\alpha-1)\,\zeta_1\tilde\lambda_\perp$, which give, under the same identification, the two terms of $B_\epsilon$ in Theorem~\ref{thm:correlated-full} for $\tau<1$; the leading part of $\mathcal L^{(3)}$ is $A$. Unlike the $\mathrm{Id}$-model case, $L_2$ is no longer a perfect square for $N>T$: the last term of \eqref{L2:eq:aniso-lead-over} and $\Gamma_{ww}$ spoil it.
 
\paragraph{The relative correction.} With $L_0 = \frac{\sigma_\epsilon^2}{2}\Theta_\epsilon + \frac{\sigma_w^2}{2M}\mathcal E$, which is the same $L_0$ as in Appendix~\ref{L2:F},
\begin{equation}
F = \sigma_U^2\;
\frac{\sigma_\epsilon^4\mathcal L^{(1)}/M + \sigma_\epsilon^2\sigma_w^2\mathcal L^{(2)}/M^2 + \sigma_w^4\mathcal L^{(3)}/M^3}{\frac{\sigma_\epsilon^2}{2}\Theta_\epsilon + \frac{\sigma_w^2}{2M}\mathcal E}.
\end{equation}
For clean labels,
\begin{equation}
F = \frac{\sigma_U^2\sigma_w^2}{M^2}\times
\begin{cases}
\tfrac12\bigl(\Theta_w^2+2\zeta_2\bigr) - \frac{\lambda_\perp(1+\iota)}{\tau-1}\Theta_w + \frac{2\lambda_\perp^2(1+\iota)}{(\tau-1)^2}, & \tau>1,\\[8pt]
\tfrac12\bigl(\Theta_w^2+2\zeta_2\bigr) + \tilde\lambda_\perp\Theta_w(r_T-\hat\tau -2r_T\tau) + 2\tilde\lambda_\perp^2r_T\hat\tau, & \tau<1,
\end{cases}
\label{L2:eq:aniso-F}
\end{equation}
which tends, in both regimes, to
\begin{equation}
F_\infty = \frac{\sigma_U^2\sigma_w^2}{2}\,\frac{\zeta_1^2 + 2\,\zeta_2}{M^2} = \frac{\sigma_U^2\sigma_w^2}{2M^2}\,\zeta_1^2\,(1+2\bar\zeta_2),
\label{L2:eq:aniso-Finf}
\end{equation}
which is Corollary~\ref{cor:correlated} under the identification of Appendix~\ref{L2:setup} and $\zeta_1 = \mathrm{tr}\Lambda = 1$. Here $2\zeta_2$ is the non-self-averaging teacher fluctuation. For noisy labels ($\bar\eta\gg1$),
\begin{equation}
F\simeq\frac{\sigma_U^2\sigma_\epsilon^2}{M}\times
\begin{cases}
\dfrac32\,\lambda_\perp\,\dfrac{\tau}{(\tau-1)^2}, & \tau>1,\\[10pt]
\dfrac{2\tilde\lambda_\perp}{1-\tau}\;\dfrac{\tfrac14(3r_T^2+2r_T\hat\tau-\hat\tau ^2) + \tau(1-r_T)\,y_3}{r_T+\hat\tau }, & \tau<1.
\end{cases}
\label{L2:eq:aniso-noisy}
\end{equation}
 
\subsubsection{Which sector is leading}
\label{L2:aniso-hier}
 
The explicit powers $1/M^k$ in \eqref{L2:eq:sectors} do not by themselves order the sectors, because the traces in $\mathcal L^{(k)}$ carry their own powers of $M$. The right comparison is between the weighted sectors
\begin{equation}
\mathcal S_1 = \frac{\sigma_U^2\sigma_\epsilon^4}{M}\mathcal L^{(1)},
\qquad
\mathcal S_2 = \frac{\sigma_U^2\sigma_\epsilon^2\sigma_w^2}{M^2}\mathcal L^{(2)},
\qquad
\mathcal S_3 = \frac{\sigma_U^2\sigma_w^4}{M^3}\mathcal L^{(3)},
\end{equation}
at fixed noise-to-signal ratio $\bar\eta = \sigma_\epsilon^2M/(\sigma_w^2\mathrm{tr}\Lambda)$. Then $\sigma_w^2/(M\sigma_\epsilon^2) = 1/(\bar\eta\,\mathrm{tr}\Lambda)$.
 
\paragraph{Faces closed by the propagators.} The diagrammatic reason for the hierarchy is the size of the faces that the teacher and noise propagators close. A noise propagator, $\sigma_\epsilon^2\delta_{\alpha\beta}$, closes a face such as $\Theta_\epsilon$. A teacher propagator, $(\sigma_w^2/M)\delta_{IJ}$, closes a latent face. Replacing a pair of noise legs by a pair of teacher legs therefore multiplies a diagram by
\begin{equation}
\frac{\sigma_w^2}{M\sigma_\epsilon^2}\times\frac{\text{latent face}}{\text{noise face}} = \frac{1}{\bar\eta\,\mathrm{tr}\Lambda}\times\frac{\text{latent face}}{\text{noise face}}.
\end{equation}
The two models differ in which latent face appears.
\begin{itemize}
\item \emph{$\mathrm{Id}$-model.} In the leading diagrams the teacher legs close a face dressed by residual makers, which removes the learned top modes. Its size is set by $\lambda_\perp\simeq N\mu_N$; for example $\mathcal E\propto\lambda_\perp$ and $\Theta_w\propto\lambda_\perp\,\mathrm{tr}\,q$, compared with $\Theta_\epsilon\propto\mathrm{tr}\,q$. Each teacher pair thus costs $\lambda_\perp/(\bar\eta\,\mathrm{tr}\Lambda) = 1/r\propto N^{-\alpha}$.
\item \emph{$\Omega$-model.} The teacher legs of $\Theta_w$ close the face of the \emph{learned} signal, $\mathrm{tr}[\Lambda P_\parallel P_\parallel^\top]\simeq\mathrm{tr}\Lambda$, which is not suppressed, while $\Theta_\epsilon = O(1)$. Each teacher pair in $\Theta$ thus costs only $1/\bar\eta$, independently of $N$.
\end{itemize}
 
\paragraph{Result.} From the closed forms \eqref{L2:eq:closed-under}, \eqref{L2:eq:aniso-under} and \eqref{L2:eq:aniso-over}:
\begin{align}
\mathrm{Id}\text{-model, }N<T:&\qquad
\frac{\mathcal S_2}{\mathcal S_1} = \frac{2\,(3+\iota)}{3\,r},
\qquad
\frac{\mathcal S_3}{\mathcal S_1} = \frac{(1+\iota)(3-\iota)}{3\,r^2},
\nonumber\\
\Omega\text{-model, }N<T:&\qquad
\frac{\mathcal S_2}{\mathcal S_1} = \frac{2\,(3+\iota)}{3\,r},
\qquad
\frac{\mathcal S_3}{\mathcal S_1}\simeq\frac{(\tau-1)^2}{3\bar\eta^2}\bigl(1+2\bar\zeta_2\bigr),
\nonumber\\
\Omega\text{-model, }N>T:&\qquad
\frac{\mathcal S_2}{\mathcal S_1}\simeq\frac{r_T-\tau y_3}{\bar\eta\,c_1(\tau)},
\qquad
\frac{\mathcal S_3}{\mathcal S_1}\simeq\frac{1}{4\bar\eta^2\,c_1(\tau)}\bigl(1+2\bar\zeta_2\bigr),
\nonumber\\
&\qquad c_1(\tau) = \tfrac14\bigl(3r_T^2+2r_T\hat\tau-\hat\tau ^2\bigr) + \tau(1-r_T)\,y_3,
\label{L2:eq:hier}
\end{align}
where $\iota = r_N(\tau-1)$, $r = \bar\eta\,\mathrm{tr}\Lambda/\lambda_\perp$, $\bar\zeta_2 = \zeta_2/\zeta_1^2$ as in Theorem~\ref{thm:correlated}, and $\simeq$ drops corrections of relative order $\lambda_\perp$. For $N<T$, the $\Omega$-model mixed sector was evaluated with the three-trace result, valid for $\alpha<1$. For $\alpha>1$ it is set by its two-trace terms and is even smaller, $\mathcal S_2/\mathcal S_1 = O(1/(\bar\eta N))$. For $N>T$, the $\mathrm{tr}\Lambda$-proportional part of the mixed sector does not cancel. So $\mathcal S_2/\mathcal S_1$ tends to a constant over $\bar\eta$, about $0.14/\bar\eta$ at $\tau = 1/2$, rather than vanishing with $N$.
 
\paragraph{Conclusions.}
\begin{itemize}
\item \emph{$\mathrm{Id}$-model.} Both $\mathcal S_2/\mathcal S_1$ and $\mathcal S_3/\mathcal S_1$ vanish as powers of $1/r\propto N^{-\alpha}$. The noise sector is therefore the leading one at large $N$ for any fixed amount of label noise, $\bar\eta>0$. Only for strictly clean labels is $L_2$ given by the label sector.
\item \emph{$\Omega$-model.} The sectors are ordered by powers of $1/\bar\eta$, not of $N$: $\mathcal S_3/\mathcal S_1 = O(1/\bar\eta^2)$ in both regimes, and $\mathcal S_2/\mathcal S_1 = O(1/\bar\eta)$ for $N>T$. For $N<T$ the mixed sector is further suppressed, by $1/r$, because its $\mathrm{tr}\Lambda$-proportional part cancels at the planar level. None of these ratios decreases with $N$. The noise sector is leading only when
\begin{equation}
\bar\eta\gg|\tau-1|\sqrt{\tfrac13\bigl(1+2\bar\zeta_2\bigr)}\qquad(N<T),
\end{equation}
i.e.\ for genuinely noisy labels, or close to the interpolation threshold, where the noise sector diverges faster. For $\bar\eta = O(1)$ the noise and label sectors are comparable at all sizes, and for $\bar\eta\ll1$ the label sector dominates. For $N>T$ the same holds with $c_1(\tau)$. Near $\tau^*$, where $c_1$ vanishes, the label sector takes over.
\end{itemize}

\subsection{A single rule for the leading terms}
\label{L2:recipe}
 
The power counting of both models is one extra Feynman rule on top of those of Appendix~\ref{L2:diagrams}: \emph{faces come in two kinds.} Write every learned combination as the identity minus a residual maker, $P_\parallel = I_M-\mathcal P$, $\Phi^\top q\Phi = I_T-\Pi_\perp$, $q\Phi\Phi^\top = I_N-\gamma q$. A \emph{residual face} (unshaded) passes through at least one of $q$, $\Pi_\perp$, $\mathcal P^\top$. It is spread over the $O(N)$ modes at the learning edge and carries a weight $N\times(\text{planar unit})$, as before. A \emph{raw face} (shaded) passes only through $\Lambda$. It is dominated by the few learned top modes, carries a weight $\mathrm{tr}\Lambda^k = O(1)$, and behaves like a condensate. Since $\mathrm{tr}[AB]\le\min(\|A\|\,\mathrm{tr}B,\ \|B\|\,\mathrm{tr}A)$, merging two faces costs $1/\max(r_{\rm eff})$: $1/N$ if at least one of them is residual, nothing if both are raw. The leading diagrams therefore maximize the number of residual faces, while raw faces are summed over all their connections (they do not self-average). Finally, trading a pair of noise legs for a pair of teacher legs multiplies a diagram by $(\sigma_w^2/M\sigma_\epsilon^2)\times(\text{teacher face})/(\text{noise face})$. This is $1/r\propto N^{-\alpha}$ if the teacher closes a residual face, of weight $\lambda_\perp\simeq N\mu_N$, and $1/\bar\eta$ if it closes a raw face, of weight $\mathrm{tr}\Lambda$.

\begin{figure}[t]
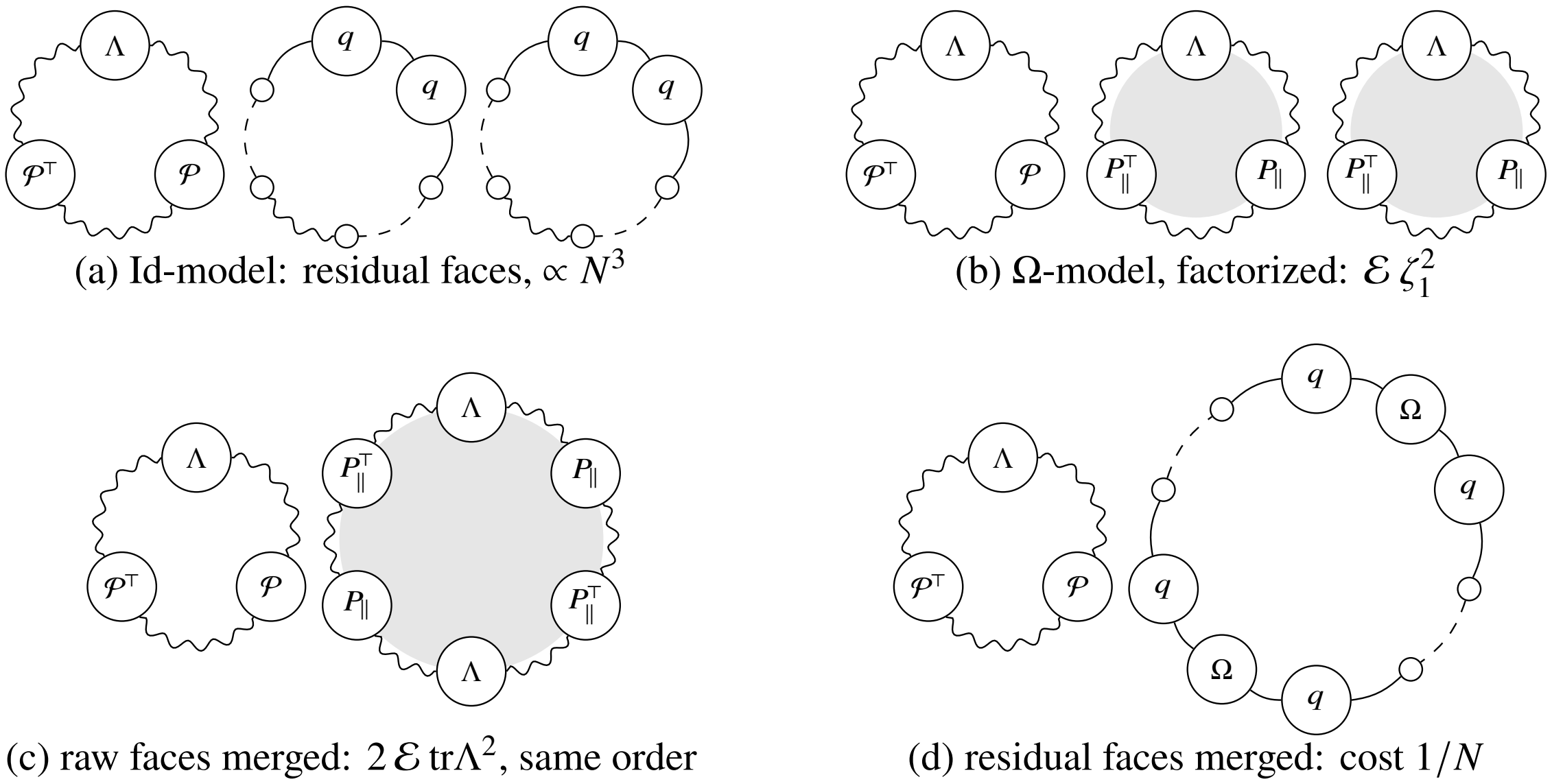

\centering
\resizebox{0.9\linewidth}{!}{%
\begin{tabular}{c@{\hspace{12mm}}c}
\begin{fd}
  \vertex[fx] (v0) at (90.0:0.75) {$\Lambda$};
  \vertex[fx] (v1) at (-30.0:0.75) {$\mathcal P$};
  \vertex[fx] (v2) at (-150.0:0.75) {$\mathcal P^{\!\top}$};
  \diagram*{ (v0) --[\Ml, bend left=60] (v1), (v1) --[\Ml, bend left=60] (v2), (v2) --[\Ml, bend left=60] (v0) };
\end{fd}
\begin{fd}
  \vertex[fx] (v0) at (90.0:0.85) {$q$};
  \vertex[fx] (v1) at (30.0:0.85) {$q$};
  \vertex[fxs] (v2) at (-30.0:0.85) {};
  \vertex[fxs] (v3) at (-90.0:0.85) {};
  \vertex[fxs] (v4) at (-150.0:0.85) {};
  \vertex[fxs] (v5) at (-210.0:0.85) {};
  \diagram*{ (v0) --[\Fl, bend left=30] (v1), (v1) --[\Fl, bend left=30] (v2), (v2) --[\Tl, bend left=30] (v3), (v3) --[\Ml, bend left=30] (v4), (v4) --[\Tl, bend left=30] (v5), (v5) --[\Fl, bend left=30] (v0) };
\end{fd}
\begin{fd}
  \vertex[fx] (v0) at (90.0:0.85) {$q$};
  \vertex[fx] (v1) at (30.0:0.85) {$q$};
  \vertex[fxs] (v2) at (-30.0:0.85) {};
  \vertex[fxs] (v3) at (-90.0:0.85) {};
  \vertex[fxs] (v4) at (-150.0:0.85) {};
  \vertex[fxs] (v5) at (-210.0:0.85) {};
  \diagram*{ (v0) --[\Fl, bend left=30] (v1), (v1) --[\Fl, bend left=30] (v2), (v2) --[\Tl, bend left=30] (v3), (v3) --[\Ml, bend left=30] (v4), (v4) --[\Tl, bend left=30] (v5), (v5) --[\Fl, bend left=30] (v0) };
\end{fd}
&
\begin{fd}
  \vertex[fx] (v0) at (90.0:0.75) {$\Lambda$};
  \vertex[fx] (v1) at (-30.0:0.75) {$\mathcal P$};
  \vertex[fx] (v2) at (-150.0:0.75) {$\mathcal P^{\!\top}$};
  \diagram*{ (v0) --[\Ml, bend left=60] (v1), (v1) --[\Ml, bend left=60] (v2), (v2) --[\Ml, bend left=60] (v0) };
\end{fd}
\begin{fd}
  \fill[gray!20] (0,0) circle (0.75);
  \vertex[fx] (v0) at (90.0:0.75) {$\Lambda$};
  \vertex[fx] (v1) at (-30.0:0.75) {$P_{\!\parallel}$};
  \vertex[fx] (v2) at (-150.0:0.75) {$P_{\!\parallel}^{\!\top}$};
  \diagram*{ (v0) --[\Ml, bend left=60] (v1), (v1) --[\Ml, bend left=60] (v2), (v2) --[\Ml, bend left=60] (v0) };
\end{fd}
\begin{fd}
  \fill[gray!20] (0,0) circle (0.75);
  \vertex[fx] (v0) at (90.0:0.75) {$\Lambda$};
  \vertex[fx] (v1) at (-30.0:0.75) {$P_{\!\parallel}$};
  \vertex[fx] (v2) at (-150.0:0.75) {$P_{\!\parallel}^{\!\top}$};
  \diagram*{ (v0) --[\Ml, bend left=60] (v1), (v1) --[\Ml, bend left=60] (v2), (v2) --[\Ml, bend left=60] (v0) };
\end{fd}
\\[1mm]
(a) $\mathrm{Id}$-model: residual faces, $\propto N^3$
& (b) $\Omega$-model, factorized: $\mathcal E\,\zeta_1^2$
\\[4mm]
\begin{fd}
  \vertex[fx] (v0) at (90.0:0.75) {$\Lambda$};
  \vertex[fx] (v1) at (-30.0:0.75) {$\mathcal P$};
  \vertex[fx] (v2) at (-150.0:0.75) {$\mathcal P^{\!\top}$};
  \diagram*{ (v0) --[\Ml, bend left=60] (v1), (v1) --[\Ml, bend left=60] (v2), (v2) --[\Ml, bend left=60] (v0) };
\end{fd}
\begin{fd}
  \fill[gray!20] (0,0) circle (1.15);
  \vertex[fx] (v0) at (90.0:1.15) {$\Lambda$};
  \vertex[fx] (v1) at (30.0:1.15) {$P_{\!\parallel}$};
  \vertex[fx] (v2) at (-30.0:1.15) {$P_{\!\parallel}^{\!\top}$};
  \vertex[fx] (v3) at (-90.0:1.15) {$\Lambda$};
  \vertex[fx] (v4) at (-150.0:1.15) {$P_{\!\parallel}$};
  \vertex[fx] (v5) at (-210.0:1.15) {$P_{\!\parallel}^{\!\top}$};
  \diagram*{ (v0) --[\Ml, bend left=30] (v1), (v1) --[\Ml, bend left=30] (v2), (v2) --[\Ml, bend left=30] (v3), (v3) --[\Ml, bend left=30] (v4), (v4) --[\Ml, bend left=30] (v5), (v5) --[\Ml, bend left=30] (v0) };
\end{fd}
&
\begin{fd}
  \vertex[fx] (v0) at (90.0:0.75) {$\Lambda$};
  \vertex[fx] (v1) at (-30.0:0.75) {$\mathcal P$};
  \vertex[fx] (v2) at (-150.0:0.75) {$\mathcal P^{\!\top}$};
  \diagram*{ (v0) --[\Ml, bend left=60] (v1), (v1) --[\Ml, bend left=60] (v2), (v2) --[\Ml, bend left=60] (v0) };
\end{fd}
\begin{fd}
  \vertex[fx] (v0) at (90.0:1.40) {$q$};
  \vertex[fx] (v1) at (54.0:1.40) {$\Omega$};
  \vertex[fx] (v2) at (18.0:1.40) {$q$};
  \vertex[fxs] (v3) at (-18.0:1.40) {};
  \vertex[fxs] (v4) at (-54.0:1.40) {};
  \vertex[fx] (v5) at (-90.0:1.40) {$q$};
  \vertex[fx] (v6) at (-126.0:1.40) {$\Omega$};
  \vertex[fx] (v7) at (-162.0:1.40) {$q$};
  \vertex[fxs] (v8) at (-198.0:1.40) {};
  \vertex[fxs] (v9) at (-234.0:1.40) {};
  \diagram*{ (v0) --[\Fl, bend left=18] (v1), (v1) --[\Fl, bend left=18] (v2), (v2) --[\Fl, bend left=18] (v3), (v3) --[\Tl, bend left=18] (v4), (v4) --[\Fl, bend left=18] (v5), (v5) --[\Fl, bend left=18] (v6), (v6) --[\Fl, bend left=18] (v7), (v7) --[\Fl, bend left=18] (v8), (v8) --[\Tl, bend left=18] (v9), (v9) --[\Fl, bend left=18] (v0) };
\end{fd}
\\[1mm]
(c) raw faces merged: $2\,\mathcal E\,\mathrm{tr}\Lambda^2$, same order
& (d) residual faces merged: cost $1/N$
\end{tabular}}
\caption{Faces of the term $\tfrac14\mathcal E\,\Theta\Theta$, drawn as in Figure~\ref{L2:fig:diagrams}. In (a) the wavy edge between the two $X$ vertices is a contracted teacher pair, $(\sigma_w^2/M)\delta_{IJ}$. Unshaded faces are residual (extensive); shaded faces are raw (intensive, the learned top modes). (a)~In the $\mathrm{Id}$-model the teacher legs close residual faces. (b)~In the $\Omega$-model they close the raw face $\mathrm{tr}[P_\parallel^\top\Lambda P_\parallel] = \mathrm{tr}\Lambda - 2\,\mathrm{tr}[\Lambda \mathcal P^\top] + \mathcal E$. (c)~Merging two raw faces costs nothing, so the connected pairing $\Gamma_{ww}$ is leading. (d)~Merging residual faces, here the connected noise pairing of the same term (with $\Omega$ from the meta-feature propagator), costs $1/N$, as in the $\mathrm{Id}$-model.}
\label{L2:fig:recipe}
\end{figure}
 
In the $\mathrm{Id}$-model there are no raw faces; even the face closed by the teacher in $\Theta$, $q^2\Phi\Sigma\Phi^\top$, carries the inverse spectrum of $\Phi\Phi^\top$ (Figure~\ref{L2:fig:recipe}a). The rule reduces to counting traces, and the sectors are ordered by powers of $N$, as in \eqref{L2:eq:hier}. In the $\Omega$-model the metric $\Omega = u\Lambda u^\top$ reassembles the learned projector, $\Theta_w = \mathrm{tr}[P_\parallel^\top\Lambda P_\parallel] = \mathrm{tr}\Lambda - 2\,\mathrm{tr}[\Lambda\mathcal P^\top] + \mathrm{tr}[\Lambda\mathcal P\mathcal P^\top]$, so the teacher closes the raw face $\mathrm{tr}\Lambda$ (Figure~\ref{L2:fig:recipe}b). The connected pairing $\Gamma_{ww}\supset\mathrm{tr}\Lambda^2$ then merges two raw faces at no cost and is leading (Figure~\ref{L2:fig:recipe}c), and the sectors are ordered by powers of $1/\bar\eta$. The one exception is the mixed sector for $N<T$, where the coefficient of $\mathrm{tr}\Lambda$ vanishes at the planar level and the residual estimate $1/r$ applies. This reproduces every statement of Appendices~\ref{L2:aniso} and~\ref{L2:aniso-hier}. In short: \emph{a metric that only probes the unlearned directions orders the sectors by $N$; a metric that reconstructs the learned weights orders them by the noise level.}
 
\subsection{Comparison of the $\mathrm{Id}$- and $\Omega$-models}
\label{L2:compare}
 
Table~\ref{L2:tab:compare} collects the answers to questions Q1--Q3 of Section~\ref{sec:qnns}, which are stated in Corollaries~\ref{cor:uncorrelated} and~\ref{cor:correlated} and tested numerically in Section~\ref{sec:experiments} (Table~\ref{tab:cases}). The contrast has one origin. In the $\mathrm{Id}$-model the quadratic metric probes the residual directions uniformly, so the correction is a function of $\tau$ that breaks the $N\leftrightarrow T$ symmetry, and the noise is fitted along directions that grow in number with $N$, so $|F|\propto r\propto\bar\eta N^\alpha$. In the $\Omega$-model the metric is small exactly along the poorly learned directions: the clean correction is the constant $F_\infty$, symmetric under $N\leftrightarrow T$ up to a window $\sim N^{-\alpha}$ around the threshold, and the noisy one decreases as $\lambda_\perp\propto N^{-\alpha}$.

\begin{table}[ht]
\caption{Summary of the two models. ``Hurts'' means $F>0$ (the quadratic term raises the test loss) and ``helps'' means $F<0$.}
\label{L2:tab:compare}
\centering
\renewcommand{\arraystretch}{1.25}
\begin{tabular}{p{2.4cm}p{6.1cm}p{6.6cm}}
\toprule
& $\mathrm{Id}$-model & $\Omega$-model\\
\midrule
clean, $N\leftrightarrow T$ & broken at leading order & symmetric at leading order ($F_\infty$ independent of $\tau$); broken within a window $\sim N^{-\alpha}$ around $\tau=1$\\
clean, sign & $N>T$: helps; $N<T$: hurts near the threshold, helps beyond $\tau_c = 1+3/\alpha$ & hurts away from the threshold in both regimes; helps only just below the threshold ($N>T$ side)\\
clean, size & $O(1)$ function of $\tau$ & $F_\infty\propto(\zeta_1^2+2\zeta_2)/M^2$\\
noisy, $N\leftrightarrow T$ & broken & broken\\
noisy, sign & $N<T$: hurts; $N>T$: helps & $N<T$: hurts; $N>T$: helps for $\tau>\tau^*\approx0.6$--$0.8$, hurts below\\
noisy, size & grows as $r\propto\bar\eta N^\alpha$ & decreases as $\lambda_\perp\propto N^{-\alpha}$\\
leading sector & noise for any $\bar\eta>0$ at large $N$ (others $\propto N^{-\alpha}$) & ordered by $1/\bar\eta$: noise only for $\bar\eta\gg1$ (or near the threshold); for $\bar\eta=O(1)$ all are comparable for $N>T$, and noise and label are comparable for $N<T$; label dominates for $\bar\eta\ll1$\\
\bottomrule
\end{tabular}
\end{table}
 
\subsection{Leading terms}
\label{L2:lists}
 
We list the three-trace terms of each sector in residual-maker form (Appendix~\ref{L2:exact}), which are the only ones that survive at large $N$ (Appendix~\ref{L2:same}). Table~\ref{L2:tab:groups} counts all terms of the $\mathrm{Id}$-model, grouped by their elements. Every group contains a three-trace term, except one group in each of the noise and mixed sectors, listed at the end of each model. The two- and one-trace terms follow from the same expansion and are suppressed by $1/N$ per lost trace, eq.~\eqref{L2:eq:reff}.
 
\subsubsection{$\mathrm{Id}$-model}
 
\begin{table}[!t]
\caption{Terms of each sector grouped by their elements. The columns give the number of terms with three, two and one traces. Exponents count factors after expanding $\Phi$, $\Omega$ and $\Sigma$.}
\label{L2:tab:groups}
\centering
 
\renewcommand{\arraystretch}{1.25}
\begin{tabular}{llccc}
\midrule
sector & elements of the group & three traces & two traces & one trace\\
\midrule
$\mathcal L^{(1)}$ (noise) & $q^{4}\,\Pi_\perp\,\mathcal P\,\Lambda\,u^{4}\,X^{4}$ & 1 & 3 & 2\\
 & $q^{4}\,\mathcal P^{2}\,\Lambda\,u^{4}\,X^{4}$ & 1 & 1 & 0\\
 & $q^{5}\,\Pi_\perp\,\Lambda\,u^{6}\,X^{6}$ & 1 & 3 & 3\\
 & $q^{4}\,\Pi_\perp^{2}\,\Lambda\,u^{4}\,X^{4}$ & 2 & 4 & 2\\
 & $q^{5}\,\mathcal P\,\Lambda\,u^{6}\,X^{6}$ \ (no splitting) & 0 & 1 & 1\\
\midrule
$\mathcal L^{(2)}$ (mixed) & $q^{4}\,\Pi_\perp\,\mathcal P\,\Lambda\,u^{4}\,X^{6}$ & 2 & 6 & 5\\
 & $q^{3}\,\Pi_\perp^{2}\,\mathcal P\,\Lambda\,u^{2}\,X^{4}$ & 1 & 2 & 1\\
 & $q^{3}\,\Pi_\perp\,\mathcal P^{2}\,\Lambda\,u^{2}\,X^{4}$ & 1 & 2 & 1\\
 & $q^{4}\,\mathcal P^{2}\,\Lambda\,u^{4}\,X^{6}$ & 1 & 2 & 1\\
 & $q^{5}\,\Pi_\perp\,\Lambda\,u^{6}\,X^{8}$ & 1 & 3 & 2\\
 & $q^{4}\,\Pi_\perp^{2}\,\Lambda\,u^{4}\,X^{6}$ & 3 & 5 & 2\\
 & $q^{5}\,\mathcal P\,\Lambda\,u^{6}\,X^{8}$ \ (no splitting) & 0 & 1 & 1\\
\midrule
$\mathcal L^{(3)}$ (label) & $q^{4}\,\Pi_\perp\,\mathcal P\,\Lambda\,u^{4}\,X^{8}$ & 1 & 3 & 2\\
 & $q^{3}\,\Pi_\perp^{2}\,\mathcal P\,\Lambda\,u^{2}\,X^{6}$ & 1 & 2 & 1\\
 & $q^{3}\,\Pi_\perp\,\mathcal P^{2}\,\Lambda\,u^{2}\,X^{6}$ & 1 & 2 & 1\\
 & $q^{4}\,\mathcal P^{2}\,\Lambda\,u^{4}\,X^{8}$ & 1 & 2 & 1\\
 & $q^{4}\,\Pi_\perp^{2}\,\Lambda\,u^{4}\,X^{8}$ & 1 & 2 & 1\\
\midrule
\end{tabular}
 
\end{table}
 
{\small
\allowdisplaybreaks
\paragraph{Noise sector $\mathcal L^{(1)}$.} \textit{Three traces (5 terms).}
\begin{align*}
\mathcal L^{(1)}\big|_{\text{3-tr}} &= \mathrm{tr}[q]\,\mathrm{tr}[q^{2}\,\Omega\,q\,\Phi\,\Phi^\top]\,\mathrm{tr}[\Pi_\perp^{2}\,\Sigma] \\
&\quad +\mathrm{tr}[q]\,\mathrm{tr}[q^{2}\,\Phi\,\Phi^\top]\,\mathrm{tr}[q\,\Phi\,\Pi_\perp\,X^\top\,\mathcal P^\top\,\Lambda\,u^\top] \\
&\quad +\tfrac{1}{2}\,\mathrm{tr}[q^{2}\,\Omega]\,\mathrm{tr}[q^{2}\,\Phi\,\Phi^\top]\,\mathrm{tr}[\Pi_\perp^{2}\,\Sigma] \\
&\quad -\,\mathrm{tr}[q^{2}\,\Omega\,q\,\Phi\,\Phi^\top]\,\mathrm{tr}[q^{2}\,\Phi\,\Phi^\top]\,\mathrm{tr}[\Pi_\perp\,\Sigma] \\
&\quad +\tfrac{1}{4}\,\mathrm{tr}[q^{2}\,\Phi\,\Phi^\top]\,\mathrm{tr}[q^{2}\,\Phi\,\Phi^\top]\,\mathrm{tr}[\mathcal P^\top\,\Lambda\,\mathcal P]
\end{align*}
 
\paragraph{Mixed sector $\mathcal L^{(2)}$.} \textit{Three traces (9 terms).}
\begin{align*}
\mathcal L^{(2)}\big|_{\text{3-tr}} &= \mathrm{tr}[q]\,\mathrm{tr}[q^{2}\,\Omega\,q\,\Phi\,\Phi^\top]\,\mathrm{tr}[\Pi_\perp\,\Sigma\,\Pi_\perp\,\Sigma] \\
&\quad +\mathrm{tr}[q]\,\mathrm{tr}[q^{2}\,\Phi\,\Sigma\,\Phi^\top]\,\mathrm{tr}[q\,\Phi\,\Pi_\perp\,X^\top\,\mathcal P^\top\,\Lambda\,u^\top] \\
&\quad -\,\mathrm{tr}[q]\,\mathrm{tr}[q^{2}\,\Phi\,\Phi^\top]\,\mathrm{tr}[\Pi_\perp\,X^\top\,\mathcal P^\top\,\Lambda\,\mathcal P\,X] \\
&\quad -\,\mathrm{tr}[q]\,\mathrm{tr}[q^{2}\,\Phi\,X^\top\,\mathcal P^\top\,\Lambda\,u^\top]\,\mathrm{tr}[\Pi_\perp^{2}\,\Sigma] \\
&\quad +\tfrac{1}{2}\,\mathrm{tr}[q^{2}\,\Omega]\,\mathrm{tr}[q^{2}\,\Phi\,\Sigma\,\Phi^\top]\,\mathrm{tr}[\Pi_\perp^{2}\,\Sigma] \\
&\quad +\tfrac{1}{2}\,\mathrm{tr}[q^{2}\,\Omega]\,\mathrm{tr}[q^{2}\,\Phi\,\Phi^\top]\,\mathrm{tr}[\Pi_\perp\,\Sigma\,\Pi_\perp\,\Sigma] \\
&\quad -\,\mathrm{tr}[q^{2}\,\Omega\,q\,\Phi\,\Phi^\top]\,\mathrm{tr}[q^{2}\,\Phi\,\Sigma\,\Phi^\top]\,\mathrm{tr}[\Pi_\perp\,\Sigma] \\
&\quad +\tfrac{1}{2}\,\mathrm{tr}[q^{2}\,\Phi\,\Sigma\,\Phi^\top]\,\mathrm{tr}[q^{2}\,\Phi\,\Phi^\top]\,\mathrm{tr}[\mathcal P^\top\,\Lambda\,\mathcal P] \\
&\quad +\mathrm{tr}[q^{2}\,\Phi\,\Phi^\top]\,\mathrm{tr}[q^{2}\,\Phi\,X^\top\,\mathcal P^\top\,\Lambda\,u^\top]\,\mathrm{tr}[\Pi_\perp\,\Sigma]
\end{align*}
 
\paragraph{Label sector $\mathcal L^{(3)}$.} \textit{Three traces (5 terms).}
\begin{align*}
\mathcal L^{(3)}\big|_{\text{3-tr}} &= -\,\mathrm{tr}[q]\,\mathrm{tr}[q^{2}\,\Phi\,\Sigma\,\Phi^\top]\,\mathrm{tr}[\Pi_\perp\,X^\top\,\mathcal P^\top\,\Lambda\,\mathcal P\,X] \\
&\quad -\,\mathrm{tr}[q]\,\mathrm{tr}[q^{2}\,\Phi\,X^\top\,\mathcal P^\top\,\Lambda\,u^\top]\,\mathrm{tr}[\Pi_\perp\,\Sigma\,\Pi_\perp\,\Sigma] \\
&\quad +\tfrac{1}{2}\,\mathrm{tr}[q^{2}\,\Omega]\,\mathrm{tr}[q^{2}\,\Phi\,\Sigma\,\Phi^\top]\,\mathrm{tr}[\Pi_\perp\,\Sigma\,\Pi_\perp\,\Sigma] \\
&\quad +\tfrac{1}{4}\,\mathrm{tr}[q^{2}\,\Phi\,\Sigma\,\Phi^\top]\,\mathrm{tr}[q^{2}\,\Phi\,\Sigma\,\Phi^\top]\,\mathrm{tr}[\mathcal P^\top\,\Lambda\,\mathcal P] \\
&\quad +\mathrm{tr}[q^{2}\,\Phi\,\Sigma\,\Phi^\top]\,\mathrm{tr}[q^{2}\,\Phi\,X^\top\,\mathcal P^\top\,\Lambda\,u^\top]\,\mathrm{tr}[\Pi_\perp\,\Sigma]
\end{align*}
 
}
 
The groups of the $\mathrm{Id}$-model without a three-trace member are listed in Table~\ref{L2:tab:nothree-id}.
{\footnotesize
\begin{longtable}{p{2.1cm}p{14.0cm}}
\caption{$\mathrm{Id}$-model: the groups without a three-trace member. Their leading terms have two traces and are suppressed by $1/N$.}\label{L2:tab:nothree-id}\\
\hline
\multicolumn{2}{l}{Sector $\mathcal L^{(1)}$ (noise), \emph{elements:} $q^{5}\,\mathcal P\,\Lambda\,u^{6}\,X^{6}$}\\[2pt]
two traces & $-\mathrm{tr}[q^{2}\,\Phi\,\Phi^\top]\,\mathrm{tr}[q^{2}\,\Phi\,\Phi^\top\,q\,u\,\Lambda\,\mathcal P\,X\,\Phi^\top]$\\[2pt]
one trace & $-2\,\mathrm{tr}[q^{2}\,\Phi\,\Phi^\top\,q^{2}\,\Phi\,\Phi^\top\,q\,u\,\Lambda\,\mathcal P\,X\,\Phi^\top]$\\[2pt]
\hline
\multicolumn{2}{l}{Sector $\mathcal L^{(2)}$ (mixed), \emph{elements:} $q^{5}\,\mathcal P\,\Lambda\,u^{6}\,X^{8}$}\\[2pt]
two traces & $-\mathrm{tr}[q^{2}\,\Phi\,\Sigma\,\Phi^\top]\,\mathrm{tr}[q^{2}\,\Phi\,\Phi^\top\,q\,u\,\Lambda\,\mathcal P\,X\,\Phi^\top]$\\[2pt]
one trace & $-2\,\mathrm{tr}[q^{2}\,\Phi\,\Sigma\,\Phi^\top\,q^{2}\,\Phi\,\Phi^\top\,q\,u\,\Lambda\,\mathcal P\,X\,\Phi^\top]$\\[2pt]
\hline
\multicolumn{2}{l}{Sector $\mathcal L^{(3)}$ (label): none, every term has a three-trace counterpart}\\[2pt]
\hline
\end{longtable}
}
 
\subsubsection{$\Omega$-model}
\label{L2:lists-an}
\label{L2:lists-an-groups}
{\small
\allowdisplaybreaks
\paragraph{Noise sector $\mathcal L^{(1)}_\Omega$.} \textit{Three traces (5 terms).}
\begin{align*}
\mathcal L^{(1)}_\Omega\big|_{\text{3-tr}} &= \mathrm{tr}[q\,\Omega]\,\mathrm{tr}[q\,\Omega\,q\,\Omega\,q\,\Phi\,\Phi^\top]\,\mathrm{tr}[\Pi_\perp^{2}\,\Sigma] \\
&\quad +\mathrm{tr}[q\,\Omega]\,\mathrm{tr}[q\,\Omega\,q\,\Phi\,\Phi^\top]\,\mathrm{tr}[q\,\Phi\,\Pi_\perp\,X^\top\,\mathcal P^\top\,\Lambda\,u^\top] \\
&\quad +\tfrac{1}{2}\,\mathrm{tr}[q\,\Omega\,q\,\Omega]\,\mathrm{tr}[q\,\Omega\,q\,\Phi\,\Phi^\top]\,\mathrm{tr}[\Pi_\perp^{2}\,\Sigma] \\
&\quad -\,\mathrm{tr}[q\,\Omega\,q\,\Omega\,q\,\Phi\,\Phi^\top]\,\mathrm{tr}[q\,\Omega\,q\,\Phi\,\Phi^\top]\,\mathrm{tr}[\Pi_\perp\,\Sigma] \\
&\quad +\tfrac{1}{4}\,\mathrm{tr}[q\,\Omega\,q\,\Phi\,\Phi^\top]\,\mathrm{tr}[q\,\Omega\,q\,\Phi\,\Phi^\top]\,\mathrm{tr}[\mathcal P^\top\,\Lambda\,\mathcal P]
\end{align*}
 
\paragraph{Mixed sector $\mathcal L^{(2)}_\Omega$.} \textit{Three traces (9 terms).}
\begin{align*}
\mathcal L^{(2)}_\Omega\big|_{\text{3-tr}} &= \mathrm{tr}[q\,\Omega]\,\mathrm{tr}[q\,\Omega\,q\,\Omega\,q\,\Phi\,\Phi^\top]\,\mathrm{tr}[\Pi_\perp\,\Sigma\,\Pi_\perp\,\Sigma] \\
&\quad +\mathrm{tr}[q\,\Omega]\,\mathrm{tr}[q\,\Omega\,q\,\Phi\,\Sigma\,\Phi^\top]\,\mathrm{tr}[q\,\Phi\,\Pi_\perp\,X^\top\,\mathcal P^\top\,\Lambda\,u^\top] \\
&\quad -\,\mathrm{tr}[q\,\Omega]\,\mathrm{tr}[q\,\Omega\,q\,\Phi\,\Phi^\top]\,\mathrm{tr}[\Pi_\perp\,X^\top\,\mathcal P^\top\,\Lambda\,\mathcal P\,X] \\
&\quad -\,\mathrm{tr}[q\,\Omega]\,\mathrm{tr}[q\,\Omega\,q\,\Phi\,X^\top\,\mathcal P^\top\,\Lambda\,u^\top]\,\mathrm{tr}[\Pi_\perp^{2}\,\Sigma] \\
&\quad +\tfrac{1}{2}\,\mathrm{tr}[q\,\Omega\,q\,\Omega]\,\mathrm{tr}[q\,\Omega\,q\,\Phi\,\Sigma\,\Phi^\top]\,\mathrm{tr}[\Pi_\perp^{2}\,\Sigma] \\
&\quad +\tfrac{1}{2}\,\mathrm{tr}[q\,\Omega\,q\,\Omega]\,\mathrm{tr}[q\,\Omega\,q\,\Phi\,\Phi^\top]\,\mathrm{tr}[\Pi_\perp\,\Sigma\,\Pi_\perp\,\Sigma] \\
&\quad -\,\mathrm{tr}[q\,\Omega\,q\,\Omega\,q\,\Phi\,\Phi^\top]\,\mathrm{tr}[q\,\Omega\,q\,\Phi\,\Sigma\,\Phi^\top]\,\mathrm{tr}[\Pi_\perp\,\Sigma] \\
&\quad +\tfrac{1}{2}\,\mathrm{tr}[q\,\Omega\,q\,\Phi\,\Sigma\,\Phi^\top]\,\mathrm{tr}[q\,\Omega\,q\,\Phi\,\Phi^\top]\,\mathrm{tr}[\mathcal P^\top\,\Lambda\,\mathcal P] \\
&\quad +\mathrm{tr}[q\,\Omega\,q\,\Phi\,\Phi^\top]\,\mathrm{tr}[q\,\Omega\,q\,\Phi\,X^\top\,\mathcal P^\top\,\Lambda\,u^\top]\,\mathrm{tr}[\Pi_\perp\,\Sigma]
\end{align*}
 
\paragraph{Label sector $\mathcal L^{(3)}_\Omega$.} \textit{Three traces (5 terms).}
\begin{align*}
\mathcal L^{(3)}_\Omega\big|_{\text{3-tr}} &= -\,\mathrm{tr}[q\,\Omega]\,\mathrm{tr}[q\,\Omega\,q\,\Phi\,\Sigma\,\Phi^\top]\,\mathrm{tr}[\Pi_\perp\,X^\top\,\mathcal P^\top\,\Lambda\,\mathcal P\,X] \\
&\quad -\,\mathrm{tr}[q\,\Omega]\,\mathrm{tr}[q\,\Omega\,q\,\Phi\,X^\top\,\mathcal P^\top\,\Lambda\,u^\top]\,\mathrm{tr}[\Pi_\perp\,\Sigma\,\Pi_\perp\,\Sigma] \\
&\quad +\tfrac{1}{2}\,\mathrm{tr}[q\,\Omega\,q\,\Omega]\,\mathrm{tr}[q\,\Omega\,q\,\Phi\,\Sigma\,\Phi^\top]\,\mathrm{tr}[\Pi_\perp\,\Sigma\,\Pi_\perp\,\Sigma] \\
&\quad +\tfrac{1}{4}\,\mathrm{tr}[q\,\Omega\,q\,\Phi\,\Sigma\,\Phi^\top]\,\mathrm{tr}[q\,\Omega\,q\,\Phi\,\Sigma\,\Phi^\top]\,\mathrm{tr}[\mathcal P^\top\,\Lambda\,\mathcal P] \\
&\quad +\mathrm{tr}[q\,\Omega\,q\,\Phi\,\Sigma\,\Phi^\top]\,\mathrm{tr}[q\,\Omega\,q\,\Phi\,X^\top\,\mathcal P^\top\,\Lambda\,u^\top]\,\mathrm{tr}[\Pi_\perp\,\Sigma]
\end{align*}
 
}
 
The groups of the $\Omega$-model without a three-trace member are listed in Table~\ref{L2:tab:nothree-an}.
{\footnotesize
\begin{longtable}{p{2.1cm}p{14.0cm}}
\caption{$\Omega$-model: the groups without a three-trace member. Their leading terms have two traces and are suppressed by $1/N$.}\label{L2:tab:nothree-an}\\
\hline
\multicolumn{2}{l}{Sector $\mathcal L^{(1)}_\Omega$ (noise), \emph{elements:} $q^{5}\,\mathcal P\,\Lambda^{3}\,u^{10}\,X^{6}$}\\[2pt]
two traces & $-\mathrm{tr}[q\,\Omega\,q\,\Phi\,\Phi^\top]\,\mathrm{tr}[q\,\Omega\,q\,\Phi\,\Phi^\top\,q\,u\,\Lambda\,\mathcal P\,X\,\Phi^\top]$\\[2pt]
one trace & $-2\,\mathrm{tr}[q\,\Omega\,q\,\Phi\,\Phi^\top\,q\,\Omega\,q\,\Phi\,\Phi^\top\,q\,u\,\Lambda\,\mathcal P\,X\,\Phi^\top]$\\[2pt]
\hline
\multicolumn{2}{l}{Sector $\mathcal L^{(2)}_\Omega$ (mixed), \emph{elements:} $q^{5}\,\mathcal P\,\Lambda^{3}\,u^{10}\,X^{8}$}\\[2pt]
two traces & $-\mathrm{tr}[q\,\Omega\,q\,\Phi\,\Sigma\,\Phi^\top]\,\mathrm{tr}[q\,\Omega\,q\,\Phi\,\Phi^\top\,q\,u\,\Lambda\,\mathcal P\,X\,\Phi^\top]$\\[2pt]
one trace & $-2\,\mathrm{tr}[q\,\Omega\,q\,\Phi\,\Sigma\,\Phi^\top\,q\,\Omega\,q\,\Phi\,\Phi^\top\,q\,u\,\Lambda\,\mathcal P\,X\,\Phi^\top]$\\[2pt]
\hline
\multicolumn{2}{l}{Sector $\mathcal L^{(3)}_\Omega$ (label): none, every term has a three-trace counterpart}\\[2pt]
\hline
\end{longtable}
}
\FloatBarrier

\section{Teachers with meta-features}\label{app:teacher-metafeature}

\paragraph{Motivation.}
So far the teacher was linear, so the student's meta-feature could only perturb a linear fit. In practice the target is itself nonlinear in the latent features, and the question is whether feature learning can \emph{capture} that nonlinearity. We model this by giving the teacher a meta-feature of the same form as the $\Omega$-model's:
\begin{equation}\label{eq:teacher-mf}
    y_\alpha=x_\alpha^\top w+\frac{\bar\kappa}{2}\,w^\top\bar{\mathcal U}(x_\alpha)\,w,\qquad
    \bar{\mathcal U}(x)=\sum_K x_K\,\mathcal U^K ,
\end{equation}
with $\mathcal U^K$ the latent tensor of the $\Omega$-model~\eqref{eq:U-Omega}. The coupling $\bar\kappa$ measures how far the target is from linear: it is a property of the task, while $\kappa$ is a property of the learner.

In the $\Omega$-model the student's meta-feature is the teacher's, restricted to the student's slice of latent space. With $s=u^\top\theta$,
\begin{equation*}
    z_\alpha=s^\top x_\alpha+\frac{\kappa}{2}\,s^\top\bar{\mathcal U}(x_\alpha)\,s ,
\end{equation*}
so student and teacher are the same quadratic model: the teacher evaluated at $w$, the student restricted to the $N$-dimensional subspace selected by $u$. In the $\operatorname{Id}$-model, by contrast, the student's meta-feature is unrelated to the teacher's.

\paragraph{Second-order loss.}
Assuming $\kappa$ and $\bar\kappa$ have the same order, the test loss now expands in both couplings,
\begin{equation}
    \langle\mathcal L_{\rm test}(\kappa,\bar\kappa)\rangle=\langle L_0\rangle+\Delta L_2(\kappa,\bar\kappa)+\dots,\qquad
    \Delta L_2=\kappa^2\langle L_{20}\rangle+\kappa\bar\kappa\,\langle L_{11}\rangle+\bar\kappa^2\langle L_{02}\rangle + O(\kappa^4) ,
\end{equation}
where $\langle L_0\rangle=\langle\mathcal L_{\rm test}(0,0)\rangle$ is the linear test loss in Section~\ref{sec:teacher_student_setup}. The first-order terms vanish because the meta-features are centred.

The quantity of interest is the relative change of the test loss caused by the student's meta-feature, at a fixed teacher. We define $\bar F$ by
\begin{equation}\label{eq:Fbar-def}
   \langle \mathcal L_{\rm test}(\kappa,\bar\kappa)\rangle = \langle\mathcal L_{\rm test}(0,\bar\kappa)\rangle\,\bigl(1+\kappa^2\,\bar F\bigr),
\end{equation}
so that feature learning helps if and only if $\bar F<0$. For a linear teacher, $\bar\kappa=0$, $\bar F$ reduces to the relative correction $F=\langle L_2\rangle/\langle L_0\rangle$ of Section~\ref{ssec:theoretical_results}. We solve the coefficients $\langle L_{20}\rangle$, $\langle L_{11}\rangle$ and $\langle L_{02}\rangle$ with Algorithm~\ref{alg:main}, identifying the teacher's meta-feature as one more Gaussian vertex in Step~I.
\begin{theorem}\label{thm:teacher-mf}
For the $\Omega$-model and the teacher~\eqref{eq:teacher-mf}, at leading order we have
\begin{itemize}
    \item $\langle L_{20}\rangle=\langle L_2^{(\Omega)}\rangle=A+B_\epsilon$ is the coefficient of Theorem~\ref{thm:correlated};
    \item $\langle L_{02}\rangle=A$ is the cost of fitting a teacher with a meta-feature using a linear student;
    \item $\langle L_{11}\rangle=-2A$ is the gain from a student meta-feature aligned with the teacher's.
\end{itemize}
Consequently,
\begin{equation}\label{eq:perfect-square}
    \Delta L_2(\kappa,\bar\kappa)=A\,(\kappa-\bar\kappa)^2+\kappa^2B_\epsilon,
\end{equation}
and
\begin{equation}\label{eq:Fbar}
    \bar F = F-2F_A\,\frac{\bar\kappa}{\kappa},\qquad
    F=\frac{A+B_\epsilon}{\langle L_0\rangle},\qquad
    F_A=\frac{A}{\langle L_0\rangle},
\end{equation}
where $F$ is the relative correction of the $\Omega$-model (Corollary~\ref{cor:correlated}). In particular, $\bar F\to F$ as $\bar\kappa\to0$.
\end{theorem}
The coefficient $A$ has a simple origin. The teacher's meta-feature enters $\langle L_{02}\rangle$ as an extra target $\frac{\bar\kappa}{2}\bar{\mathcal U}(\cdot)(w,w)$, which the linear student fits exactly as well as it fits $w$. Hence $\langle L_{02}\rangle$ is proportional to the linear loss, with a factor $1+2\bar\zeta_2$ from the second moment of $w^\top\Lambda w$. The same factor appears in $\langle L_{11}\rangle$, because the student's meta-feature acts at the fitted slice $s\approx w$ and reproduces the teacher's term.

\paragraph{Consequences.}
Write $c=\kappa/\bar\kappa$. If $F>0$, then $\bar F<0$, i.e.\ feature learning helps, if and only if $0<c<2F_A/F$. The relative change $\kappa^2\bar F$ is a parabola in $\kappa$, minimized at
\begin{equation}\label{eq:G-opt}
    c^\star=\frac{F_A}{F}=\frac{A}{A+B_\epsilon},\qquad
    \min_\kappa\,\kappa^2\bar F=-\bar\kappa^2\,G,\qquad
    G:=\frac{F_A^2}{F}.
\end{equation}
Thus $G$ is the optimal relative gain per unit $\bar\kappa^2$: $\min_\kappa\langle\mathcal L_{\rm test}(\kappa,\bar\kappa)\rangle=\langle\mathcal L_{\rm test}(0,\bar\kappa)\rangle\,(1-\bar\kappa^2G)$.
\begin{itemize}
    \item \emph{Noiseless labels.} $B_\epsilon=0$, so $F=F_A=\tfrac12\sigma_U^2\sigma_w^2(1+2\bar\zeta_2)$ and $\bar F=F\,(1-2\bar\kappa/\kappa)$. The optimal student matches the teacher, $\kappa^\star=\bar\kappa$, with $G=F$, and any coupling $0<\kappa<2\bar\kappa$ helps. Since $\bar F$ depends on $N$ and $T$ only through $F$, which is constant, the gain is a fixed fraction of the loss: it changes only the prefactor of the scaling law and preserves the $N\leftrightarrow T$ symmetry.
    \item \emph{Noisy labels, $N<T$.} Here $B_\epsilon>0$, so $c^\star<1$: label noise makes it optimal to under-fit the teacher's meta-feature, as noise favours shrinkage in linear regression. At fixed $\sigma_\epsilon>0$, $G=O(N^{-\alpha})$, so the gain vanishes at large $N$, as $F$ does in Corollary~\ref{cor:correlated}.
    \item \emph{Noisy labels, $N>T$.} $B_\epsilon$ can be negative (Theorem~\ref{thm:correlated-full}), and then $c^\star>1$. If $F\le0$, $\kappa^2\bar F$ is unbounded below at this order, and the optimum is set by higher orders in $\kappa$.
\end{itemize}

\paragraph{Partially aligned students.}
We now interpolate between the two models,
\begin{equation*}
    \psi_\alpha=\sqrt{1-\rho^2}\,\psi^{(\mathrm{Id})}_\alpha+\rho\,\psi^{(\Omega)}_\alpha,\qquad \rho\in[0,1],
\end{equation*}
with $\psi^{(\mathrm{Id})}$ and $\psi^{(\Omega)}$ independent. $\rho$ is the correlation between the student's meta-feature and the teacher's. Since the two parts are independent and centred, three reductions hold in expectation:
\begin{itemize}
    \item $\langle L_{02}\rangle$ does not involve the student's meta-feature and is independent of $\rho$;
    \item $\langle L_{11}\rangle$ is linear in $\psi$ and pairs only with $\psi^{(\Omega)}$, so it scales as $\rho$;
    \item $\langle L_{20}\rangle$ is quadratic in $\psi$, its cross term vanishes, and it is the weighted sum of the two pure models.
\end{itemize}
Hence
\begin{equation}\label{eq:rho-mixture}
    \Delta L_2=\kappa^2\bigl[\rho^2\langle L_2^{(\Omega)}\rangle+(1-\rho^2)\langle L_2^{(\mathrm{Id})}\rangle\bigr]-2\rho\,\kappa\bar\kappa\,A+\bar\kappa^2A ,
\end{equation}
and
\begin{equation}\label{eq:Fbar-rho}
    \bar F_\rho=F_\rho-2\rho\,F_A\,\frac{\bar\kappa}{\kappa},\qquad
    F_\rho:=\rho^2F^{(\Omega)}+(1-\rho^2)F^{(\mathrm{Id})},
\end{equation}
where $F^{(\mathrm{Id})}$ and $F^{(\Omega)}$ are the relative corrections of Corollaries~\ref{cor:uncorrelated} and~\ref{cor:correlated}; again $\bar F_\rho\to F_\rho$ as $\bar\kappa\to0$.
\begin{itemize}
    \item If $F_\rho>0$, the optimum is
    \begin{equation*}
        c^\star=\frac{\rho F_A}{F_\rho},\qquad
        G_\rho=\frac{\rho^2F_A^2}{F_\rho}.
    \end{equation*}
    The gain vanishes for the $\mathrm{Id}$-model ($\rho=0$), whose meta-feature cannot fit the teacher's, and is maximal for the $\Omega$-model ($\rho=1$), which recovers~\eqref{eq:G-opt}.
    \item If $F_\rho\le0$, $\kappa^2\bar F_\rho$ is unbounded below at this order. This requires $F^{(\mathrm{Id})}<0$, i.e.\ $N>T$ or $\tau>1+3(1+r)/\alpha$ (Corollary~\ref{cor:uncorrelated}). The $\mathrm{Id}$-component then lowers the loss on its own, and the optimum is set by higher orders in $\kappa$.
\end{itemize}
Thus $\bar F_\rho$ separates two mechanisms. The term $-2\rho F_A\bar\kappa/\kappa$ is alignment with the teacher's meta-feature: it is carried by the $\Omega$-component and, for clean labels, preserves both the scaling exponent and the $N\leftrightarrow T$ symmetry. The term $F_\rho$ contains the intrinsic meta-feature of the $\mathrm{Id}$-component, which can change the scaling and breaks the symmetry.


\FloatBarrier
\section{Numerical methods}
\label{app:exp2-methods}

\paragraph{Conventions.} Label noise is given as the noise-to-signal ratio $\sigma_\epsilon^2/\langle(w\cdot x)^2\rangle=\sigma_\epsilon^2/\sigma_w^2$; it is held fixed as $M$ grows. In all figures the colour gives the case, as in Section~\ref{sec:experiments}: purple and blue for the $\mathrm{Id}$-model at the optimal ridge and without ridge, amber and rose for the $\Omega$-model; filled markers for the optimal ridge, open markers without ridge.

\paragraph{The $\mathrm{Id}$-model: exact $\kappa^2$ coefficient.} For each draw of the training inputs $X$ and features $u$ we evaluate the $\kappa^2$ coefficient of the test loss exactly at finite $N$, $T$ and $M$, averaged analytically over the meta-features, the teacher, the label noise and the test point. The average over the meta-features is exact because the $\kappa^2$ coefficient is a quadratic form in them, and the average over the teacher and the noise is a Gaussian average of a quartic form. Evaluated term by term on random instances with $N<T$ and $N>T$, the expressions agree to machine precision with second-order perturbation theory of the training problem of Section~\ref{sec:qnns}. Products through the latent space are formed once per draw and the remaining traces are evaluated in the eigenbasis of the feature Gram matrix, which reproduces the term-by-term evaluation to a relative $10^{-11}$. A point with $N=T=1024$ takes about $7$\,s and one with $N=T=2048$ about $50$\,s on two CPU cores.

\paragraph{Ridge.} The optimal ridge $\gamma^\star$ minimizes $\langle L_0\rangle$ for each draw of $(X,u)$; we search $\log_{10}\gamma\in[-9,2]$ with a bounded scalar minimizer (tolerance $10^{-4}$ in $\log_{10}\gamma$). The feature learning student uses the same $\gamma^\star$ as the linear one. Without ridge, $\gamma=0$ for $N<T$. For $N>T$, where the feature Gram matrix has $N-T$ zero eigenvalues, the limit $\gamma\to0^+$ is the mean over the circle $|\gamma|=0.1\,s_{\min}$, with $s_{\min}$ the smallest nonzero eigenvalue; this is exact because the only singularity inside the circle is the removable one at $\gamma=0$.

\paragraph{Precision.} The expressions are sums of terms that cancel. The sum of the absolute values of the terms exceeds the absolute value of the total by a factor that grows by 3 to 10 per doubling of the size: at $\max(N,T)=2048$ it reaches $3\cdot10^{7}$ for $\alpha=0.5$ and $6\cdot10^{10}$ for $\alpha=1$, and $7\cdot10^{11}$ for $\alpha=1.5$ at $\max(N,T)=512$. At $\alpha=1.5$ and $\max(N,T)=1024$ it reaches $10^{13}$, so we keep $\alpha=1.5$ to $\max(N,T)\le512$.

\paragraph{Finite $M$.} Theorems~\ref{thm:uncorrelated} and~\ref{thm:correlated} hold for $M\to\infty$. The convergence in $M$ is slow for small $\alpha$: at $\tau=1$, $F$ at $M=8\max(N,T)$ exceeds its value at $M=128\max(N,T)$ by a factor $1.50$, $1.14$ and $1.03$ for $\alpha=0.5$, $1$ and $1.5$. We therefore use nested latent spaces (the instance at $M$ consists of the first $M$ latent directions of the same draw), compute each point at $M=32$, $64$ and $128\max(N,T)$, and extrapolate with
\begin{equation}
  F(M)=F(\infty)+c\,\Big[\frac{\max(N,T)}{M}\Big]^{\eta},
  \label{eq:exp2-extrap}
\end{equation}
with one $\eta$ per $\alpha$ fitted jointly to all points: $\eta=0.71$ for $\alpha=0.5$ and $1.24$ for $\alpha=1$. The extrapolation changes $F$ by a median $4.8\%$ (at most $24\%$) at $\alpha=0.5$ and by at most $2.2\%$ at $\alpha=1$. At $\alpha=1.5$ the change between $M=32$ and $128\max(N,T)$ is a median $0.3\%$ ($90$th percentile $0.9\%$), below the precision of the expressions, and we use $M=128\max(N,T)$. At fixed $M/\max(N,T)$ the relative change of $F$ with $M$ is the same at different sizes, so the size dependence is not an artifact of finite $M$.

\paragraph{Draws and error bars.} For each $\alpha$ we use $8$ independent draws of $(X,u)$. Within a draw the sizes are nested (the first $N$ features and the first $T$ samples). $F$ is computed per draw and then averaged; error bars and numbers in parentheses are standard errors over draws, in units of the last digits, e.g.\ $-0.454(7)=-0.454\pm0.007$. Because sizes are correlated within a draw, differences between sizes are more precise than the error bars suggest.

\paragraph{Variances.} The numerics use unit variances. Rescaling the student's parameters and the coupling maps the problem with general variances onto this one at fixed noise-to-signal ratio, so the variances change $F$ only by the overall factor $\sigma_U^2\sigma_w^2$ of Theorems~\ref{thm:uncorrelated} and~\ref{thm:correlated}.

\paragraph{The $\Omega$-model.} For the $\Omega$-model, Eq.~\eqref{eq:U-Omega}, we solve the training problem order by order in $\kappa$ and average the second-order coefficients over the latent tensor $\mathcal U^K$ analytically: they are quadratic in it, and its covariance needs only $\Lambda$ and products of $N\times N$ and $T\times N$ matrices, so the average runs at the full size of CIFAR-10. The recursion agrees with central finite differences of the exact nonlinear least-squares loss to $O(h^2)$ ($7\cdot10^{-6}$ at $h=10^{-3}$, also with ridge and for $N>T$), and the analytic average agrees with an exact sum over the Gaussian vector behind the tensor to $10^{-14}$, with and without label noise. The ridge enters only through the operator of the recursion, $u G u^{\mathsf T}\to uGu^{\mathsf T}+\gamma I$. Here the limit $\gamma\to0^+$ for $N>T$ is taken at $\gamma=10^{-8}s_{\min}$, which agrees with $\gamma=10^{-6}s_{\min}$ to $2\cdot10^{-4}$, and $\gamma^\star$ is searched in $\log_{10}(\gamma/\bar s)\in[-10,3]$, with $\bar s$ the mean eigenvalue. 

For the $\Omega$-model, we do not average over the teacher's weights $w$ and the noise $\epsilon$ analytically, as we do for the $\mathrm{Id}$-model, but estimate these averages by Monte Carlo sampling. The reason is the teacher with a meta-feature of Appendix~\ref{app:teacher-metafeature}, whose labels contain $w^\top\bar{\mathcal U}(x)\,w$ with the same tensor $\mathcal U$ as the student; an analytic average over $w$ would therefore have to be taken jointly with the average over $\mathcal U$. We avoid this by fixing $w$ and $\epsilon$ in each run of the recursion, which then acts on a given label vector $y$. The second-order coefficients remain quadratic in $\mathcal U$, so their average over $\mathcal U$ is still exact. We use this implementation both for the linear teacher, $\bar\kappa=0$, and for the teacher with a meta-feature, $\bar\kappa\neq0$; both are reported in Appendix~\ref{app:exp2-correlated}, and the error bars there include the sampling of $w$ and $\epsilon$.

We draw $(X,u)$ 8 to 16 times with 256 teachers each, and use $L_{02}$ and the linear loss $L_{00}$, whose means over the teacher are known in closed form, as control variates for $L_{20}$. For clean labels, averaged over the teacher and the tensor,
\begin{equation}
  \langle L_{02}\rangle=F_0\,\langle L_{00}\rangle\quad\text{for every }(X,u)\text{ and every }\gamma,
  \label{eq:exp2-F0}
\end{equation}
with $F_0=\tfrac12\sigma_U^2\sigma_w^2(1+2\bar\zeta_2)$ the value of Corollary~\ref{cor:correlated}; $\bar\kappa^2F_0$ is the power of the quadratic term of the teacher relative to its linear term. The latent dimension is $M=8\max(N,T)$; $M=16\max(N,T)$ gives the same values within errors.

\paragraph{Real inputs.} The distributions of the features, the teacher and the meta-features are rotation invariant, so the latent basis can be the principal-component basis of the data, where $\Lambda=\operatorname{diag}(\lambda)$. The expressions do not assume Gaussian training inputs, so images enter directly and the results stay exact. Images are scaled to $[0,1]$, centered and rotated to this basis, and $\Lambda$ is normalized to unit trace; $M$ is the rank of the data covariance, $711$ for MNIST and $3072$ for CIFAR-10. Each draw of images is paired with a draw of Gaussian inputs with covariance $\operatorname{diag}(\lambda)$ that shares the features, the teacher and the noise, so that the ratio of the two is taken per draw.

\paragraph{Real labels.} MNIST 7 vs 9 (12\,214 training and 2\,037 test images, labels $\pm1$, centered) is the task of Fig.~14 of \citet{maloney2022solvable}, regressed with the square loss; the test loss is the average over the real test set. For the $\mathrm{Id}$-model the inputs are rotated to the eigenbasis of the training covariance ($M=583$) and the $\kappa^2$ coefficient is computed from the order-by-order solution, averaged over 16 draws of the meta-features per seed. For the $\Omega$-model we rotate the data to the eigenbasis of the test covariance, $\Lambda=\operatorname{diag}(\mu)$, which also sets the covariance of the latent tensor $\mathcal U^K$. With $b=\Lambda^{-1}\langle xy\rangle_{\rm test}$ the test loss of any linear predictor $\beta$ is exactly $\tfrac12(\beta-b)^{\mathsf T}\Lambda(\beta-b)+c_{\rm test}$, so the training labels are a linear teacher $b$ plus a fixed residual $y-Xb$, and the analytic average over the tensor applies unchanged. Directions with $\mu=0$ do not enter the test loss and have $b=0$. In both cases $\gamma^\star$ is the ridge of the linear student with the lowest test loss, the oracle choice of \citet{maloney2022solvable}, searched over $\log_{10}(\gamma/s_{\max})\in[-8,4]$; 18 of 1152 points have $\gamma^\star$ at the edge of this range, all with $N$ or $T=16$.

\paragraph{Code.} The scripts reproduce every number and figure on a CPU, except the trained networks of Appendix~\ref{app:exp2-validation}, which need a GPU.
\FloatBarrier
\section{Validation: closed forms, exact numerics and trained networks}
\label{app:exp2-validation}

This appendix concerns the $\mathrm{Id}$-model. It compares the ridgeless closed form of Theorem~\ref{thm:uncorrelated} with the exact $\kappa^2$ coefficient of Appendix~\ref{app:exp2-methods} (at $M=32\max(N,T)$, 8 draws), and the $\kappa^2$ coefficient with trained networks.

\subsection{Clean labels without ridge}
\label{app:exp2-clean}

Table~\ref{tab:exp2-clean} gives $F$ at the largest size of each $\tau$ against the closed form $\langle L_2\rangle/\langle L_0\rangle$ of Eqs.~\eqref{eq:L2-unc} and~\eqref{eq:Linear_Minf}, evaluated with the spectrum of the runs: $k\lambda_+N^{-\alpha}$ is replaced by $N\mu_N$, with $\sum_I\lambda_I/(\lambda_I+\mu_N)=N$, and $\alpha$ by the effective exponent $r_N=\nu_N/(1-\nu_N)$, $\nu_N=N^{-1}\sum_I\lambda_I^2/(\lambda_I+\mu_N)^2$ (for $N>T$, by $T\mu_T$ and $r_T$). At the largest sizes the ratio is $0.98$--$1.07$ for $\tau=1/8$--$16$ at all three values of $\alpha$. Next to the threshold it is larger, up to $1.15$ at $\tau=4/5$, and it decreases with size (Table~\ref{tab:exp2-size}). At $\tau=32$ we computed only $N\le64$; there the ratio, $1.29$ and $1.19$ at $N=32$ and $64$, equals that at $\tau=16$ for the same $N$, which falls to $1.07$ at $N=128$. The spectrum enters only through the effective exponent: at $\tau=1/2$ the ratio is $1.02$, $1.00$ and $1.02$ for $\alpha=0.5$, $1$ and $1.5$, and $F$ changes sign where Corollary~\ref{cor:uncorrelated}~(Q2) puts it, $\tau_c=1+3/\alpha$: between $\tau=6$ and $7$ at $\alpha=0.5$ and close to $\tau=3$ at $\alpha=1.5$. Two more spectra give the same picture: the ratio is $1.00$--$1.03$ at every $\tau$ for $\alpha=0.75$ ($N\le1024$), and $0.99$--$1.11$ for $\alpha=1.25$ ($N\le512$).

\begin{table}[h]
\caption{Clean labels, no ridge, $\mathrm{Id}$-model: $F$ against the closed form of Eqs.~\eqref{eq:L2-unc} and~\eqref{eq:Linear_Minf}, evaluated with the effective exponent of the runs, at the largest size of each $\tau$ ($M=32\max(N,T)$, 8 draws; $N\le512$ at $\alpha=1.5$). Ratio: data over formula. Relative statistical errors are at most $0.03$, $0.05$ and $0.06$ at $\alpha=0.5$, $1$ and $1.5$. $^\dagger$At the sign change $\tau_c=4$, where a ratio says little. Near the other sign changes the data and the formula are $-0.004(19)$ and $+0.0035$ ($\alpha=1.5$, $\tau=3$), $+0.0253(15)$ and $+0.0261$ ($\alpha=0.5$, $\tau=6$), $-0.0087(11)$ and $-0.0089$ ($\alpha=0.5$, $\tau=7$).}
\label{tab:exp2-clean}
\centering\small
\begin{tabular}{@{}lccccccc@{}}
\toprule
 & \multicolumn{4}{c}{$\alpha=1$} & $\alpha=0.5$ & $\alpha=1.5$ \\
\cmidrule(lr){2-5}\cmidrule(lr){6-6}\cmidrule(l){7-7}
$\tau$ & $N$ & $F$ & closed form & ratio & ratio & ratio \\
\midrule
$1/8$ & $1024$ & $-0.01071(24)$ & $-0.0102$ & 1.05 & 1.02 & 1.03 \\
$1/4$ & $1024$ & $-0.0584(9)$ & $-0.0556$ & 1.05 & 1.02 & 1.07 \\
$1/2$ & $1024$ & $-0.502(6)$ & $-0.500$ & 1.00 & 1.02 & 1.02 \\
$2/3$ & $768$ & $-2.11(4)$ & $-2.00$ & 1.06 &  &  \\
$3/4$ & $683$ & $-4.82(12)$ & $-4.48$ & 1.07 &  &  \\
$4/5$ & $640$ & $-9.19(18)$ & $-8.00$ & 1.15 &  &  \\
$9/10$ & $569$ & $-45.9(25)$ & $-40.3$ & 1.14 &  &  \\
$2$ & $1024$ & $+2.028(10)$ & $+2.00$ & 1.01 & 1.00 & 1.06 \\
$4$ & $512$ & $-0.0053(33)$ & $-0.00297$ & $\dagger$ & 1.01 & 0.98 \\
$8$ & $256$ & $-0.338(9)$ & $-0.326$ & 1.04 & 1.00 & 1.05 \\
$16$ & $128$ & $-0.452(11)$ & $-0.421$ & 1.07 & 1.03 & 1.02 \\
$32$ & $64$ & $-0.540(26)$ & $-0.452$ & 1.19 &  &  \\
\bottomrule
\end{tabular}
\end{table}

\subsection{Label noise without ridge}
\label{app:exp2-noisy}

With label noise the weight norm of the interpolating student grows with the size, and with it $|F|\propto N^{\alpha}$ (Section~\ref{sec:experiments} and Table~\ref{tab:exp2-trained0}). Table~\ref{tab:exp2-noisy} compares the exact values with the same closed form at $\sigma_\epsilon>0$. For $N<T$ the ratio is $0.98$--$1.03$ for $\tau=2$--$16$ at both noise levels, with one point at $1.07$. For $N>T$ it is $1.00$--$1.07$ at $\alpha=0.5$ and $1$ ($N=1024$) and $1.04$--$1.05$ at $\alpha=1.5$ ($N=512$), except $1.27$ at $\tau=1/8$, where $T=64$; closer to the threshold, at $\tau=4/5$ and $9/10$, it is $1.14$--$1.16$, as for clean labels. The ratios approach one with size (Table~\ref{tab:exp2-size}). For $N>T$ the noise part of $\langle L_0\rangle$ is, in units of $\sigma_\epsilon^2/2$, $r_T+T/(N-T)$ with $r_T=\nu_T/(1-\nu_T)$ and $\nu_T=T^{-1}\sum_I\lambda_I^2/(\lambda_I+\mu_T)^2$, within $0.2$--$1.6\%$ at the larger sizes.

\begin{table}[h]
\caption{Label noise, no ridge, $\mathrm{Id}$-model: exact $F$ over the closed form of Eqs.~\eqref{eq:L2-unc} and~\eqref{eq:Linear_Minf} with label noise, at the largest size of each $\tau$ ($N\le1024$, $N\le512$ at $\alpha=1.5$ and $N=64$ at $\tau=32$; $M=32\max(N,T)$, 8 draws), with the spectrum of the runs. Relative statistical errors are at most $0.07$, and at most $0.03$ for $\tau=2$--$16$. With $\alpha=0.75$ the ratios are $0.99$--$1.04$ at both noise levels and every $\tau$; with $\alpha=1.25$ they are $1.01$--$1.02$ for $\tau>1$ and $1.10$--$1.17$ for $\tau<1$, where $T\le256$.}
\label{tab:exp2-noisy}
\centering\small
\begin{tabular}{@{}lcccccc@{}}
\toprule
 & \multicolumn{2}{c}{$\alpha=0.5$} & \multicolumn{2}{c}{$\alpha=1$} & \multicolumn{2}{c}{$\alpha=1.5$} \\
\cmidrule(lr){2-3}\cmidrule(lr){4-5}\cmidrule(l){6-7}
$\tau$ & $\sigma_\epsilon^2/\sigma_w^2=1$ & $0.1$ & $1$ & $0.1$ & $1$ & $0.1$ \\
\midrule
$1/8$ & 1.05 & 1.04 & 1.04 & 1.04 & 1.27 & 1.27 \\
$1/4$ & 1.04 & 1.03 & 1.06 & 1.05 & 1.05 & 1.05 \\
$1/2$ & 1.02 & 1.02 & 1.00 & 1.00 & 1.04 & 1.04 \\
$2/3$ &  &  & 1.05 & 1.05 &  &  \\
$3/4$ &  &  & 1.07 & 1.07 &  &  \\
$4/5$ &  &  & 1.16 & 1.16 &  &  \\
$9/10$ &  &  & 1.14 & 1.14 &  &  \\
$2$ & 1.00 & 1.00 & 1.00 & 1.00 & 1.01 & 1.01 \\
$3$ &  &  &  &  & 1.01 & 1.01 \\
$4$ & 1.00 & 1.00 & 1.01 & 1.01 & 1.01 & 1.01 \\
$6$ & 1.00 & 1.00 &  &  &  &  \\
$7$ & 1.01 & 1.01 &  &  &  &  \\
$8$ & 1.00 & 1.01 & 1.01 & 1.01 & 1.01 & 1.01 \\
$16$ & 1.00 & 1.07 & 1.01 & 0.98 & 1.03 & 1.02 \\
$32$ &  &  & 1.04 & 1.28 &  &  \\
\bottomrule
\end{tabular}
\end{table}

\begin{table}[h]
\caption{No ridge, $\mathrm{Id}$-model: ratio of the exact $F$ to the closed form against size at fixed $\tau$, with the statistical error in the last digits. Noise: $\sigma_\epsilon^2/\sigma_w^2$. $\min(N,T)$ is $N$ for $\tau>1$ and $T$ for $\tau<1$; the last entry of each row has $N=1024$, except $N=683$ at $\tau=3/4$.}
\label{tab:exp2-size}
\centering\small
\begin{tabular}{@{}lll@{\hspace{8pt}}cccccc@{}}
\toprule
noise & $\alpha$ & $\tau$ & \multicolumn{6}{c}{$\min(N,T)$} \\
\cmidrule(l){4-9}
 & & & $32$ & $64$ & $128$ & $256$ & $512$ & $1024$ \\
\midrule
clean & $1$ & $1/2$ & 1.56(45) & 1.25(19) & 1.09(5) & 1.03(2) & 1.00(1) &  \\
clean & $1$ & $3/4$ & 2.55(59) & 1.68(22) & 1.26(10) & 1.15(4) & 1.07(3) &  \\
clean & $0.5$ & $1/2$ & 1.86(48) & 1.15(12) & 1.05(5) & 1.06(2) & 1.02(1) &  \\
$0.1$ & $0.5$ & $2$ & 1.21(8) & 1.10(6) & 1.05(2) & 1.03(1) & 1.006(5) & 0.999(3) \\
$1$ & $1$ & $2$ & 1.38(17) & 1.07(5) & 1.05(1) & 1.027(8) & 1.002(5) & 1.005(2) \\
$1$ & $1$ & $1/2$ & 1.67(55) & 1.26(18) & 1.08(5) & 1.03(2) & 1.00(1) &  \\
$1$ & $0.5$ & $1/2$ & 1.88(48) & 1.23(13) & 1.06(5) & 1.07(3) & 1.025(9) &  \\
$1$ & $1$ & $1/8$ & 1.16(24) & 1.04(9) & 1.04(5) &  &  &  \\
\bottomrule
\end{tabular}
\end{table}

\subsection{Trained networks at the sizes of the experiments}
\label{app:exp2-gpu}

At $\alpha=1$, $\tau=1/4$, $1$ and $4$, $\min(N,T)$ up to $256$, $1024$ and $256$, $M=32\max(N,T)$, clean labels and $\gamma^\star$, we draw $(X,u)$ 8 times per size and evaluate the exact coefficient on each draw. For each of these draws we draw the teacher and the meta-features 400 times (250 at $N=T=1024$), train the student to convergence at $\pm\kappa/2$ and then at $\pm\kappa$, continuing from the solution at $\kappa/2$, and compute the exact population loss. Training minimizes $\mathcal L_{\rm train}$ (Section~\ref{sec:qnns}) with a damped Newton method in double precision, using the Gauss--Newton matrix where the Hessian is not positive definite. With $D(\kappa)=[L(\kappa)+L(-\kappa)-2L_0]/(2\kappa^2)$, the combination $[4D(\kappa/2)-D(\kappa)]/3$ removes the $\kappa^4$ term; $\kappa$ is set per draw so that $\kappa^2|F|=10^{-3}$ ($\kappa=0.05$--$0.25$). At $N=T=1024$ the meta-feature tensor has $MN^2=3.4\cdot10^{10}$ entries; it is generated in pieces from seeded generators and never stored.

At every size the trained networks agree with the exact coefficient on the same draws to within $4\%$; over all 80 draws the ratio is $1.003\pm0.006$, and the ten sizes give $\chi^2=10.3$ (Table~\ref{tab:exp2-gpu} and Figure~\ref{fig:exp2-gpu}a). The coefficient also captures how $F$ varies between draws of $(X,u)$, by up to $16\%$ of its mean at the smallest sizes: compared draw by draw the 80 trained values give $\chi^2=56$, and compared with the mean over their size $\chi^2=162$ (Figure~\ref{fig:exp2-gpu}). At $\kappa=0$ the trained loss agrees with $\langle L_0\rangle$ to within $0.3\%$. No Newton solve failed. The $30\,800$ draws, four trainings each, took $3.9$ hours on one GPU.

\begin{table}[h]
\caption{Trained networks against the exact $\kappa^2$ coefficient ($\mathrm{Id}$-model, $\alpha=1$, clean labels, $\gamma^\star$), on the same 8 draws of $(X,u)$ per size. $F$ is the mean over these draws; for the trained networks it is $[4D(\kappa/2)-D(\kappa)]/(3\,\langle L_0\rangle)$, with the standard error over the draws of the teacher and the meta-features. $\kappa$: mean over the draws.}
\label{tab:exp2-gpu}
\centering\small
\begin{tabular}{crrrccc}
\toprule
$\tau$ & $N$ & $T$ & $M$ & $\kappa$ & $F$, exact & $F$, trained \\
\midrule
$1/4$ & $256$ & $64$ & $8192$ & $0.216$ & $-0.0219$ & $-0.0215(10)$ \\
$1/4$ & $512$ & $128$ & $16384$ & $0.221$ & $-0.0206$ & $-0.0213(7)$ \\
$1/4$ & $1024$ & $256$ & $32768$ & $0.225$ & $-0.0198$ & $-0.0202(4)$ \\
$1$ & $128$ & $128$ & $4096$ & $0.086$ & $-0.1361$ & $-0.132(4)$ \\
$1$ & $256$ & $256$ & $8192$ & $0.089$ & $-0.1276$ & $-0.129(3)$ \\
$1$ & $512$ & $512$ & $16384$ & $0.088$ & $-0.1301$ & $-0.1340(18)$ \\
$1$ & $1024$ & $1024$ & $32768$ & $0.088$ & $-0.1292$ & $-0.1291(15)$ \\
$4$ & $64$ & $256$ & $8192$ & $0.054$ & $-0.3452$ & $-0.349(10)$ \\
$4$ & $128$ & $512$ & $16384$ & $0.055$ & $-0.3341$ & $-0.332(6)$ \\
$4$ & $256$ & $1024$ & $32768$ & $0.055$ & $-0.3292$ & $-0.326(4)$ \\
\bottomrule
\end{tabular}
\end{table}

\begin{figure}[h]
\centering
\includegraphics[width=\textwidth]{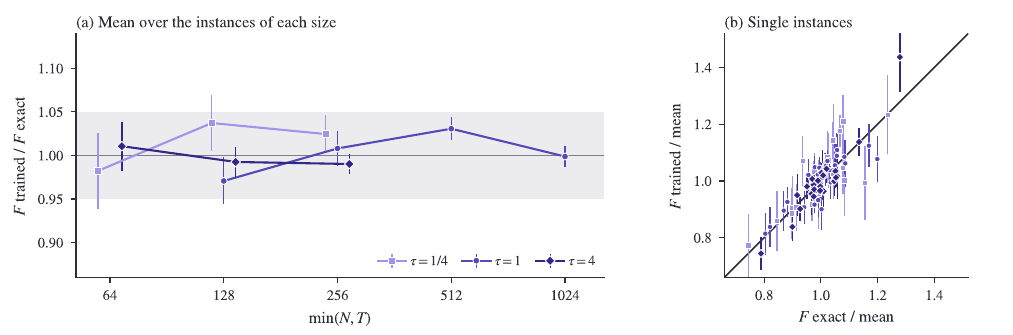}
\caption{Trained networks against the exact $\kappa^2$ coefficient, the runs of Table~\ref{tab:exp2-gpu}. (a)~Ratio of trained to exact, averaged over the 8 draws of each size, for $\tau=1/4$, $1$ and $4$ (squares, circles and diamonds, light to dark; shifted horizontally); band: $\pm5\%$. (b)~The 80 draws one by one, both divided by the mean of the exact values at the same size; line: the diagonal.}
\label{fig:exp2-gpu}
\end{figure}

\subsection{Range of \texorpdfstring{$\kappa$}{kappa}}
\label{app:exp2-range}

On one draw of $(X,u)$ ($\alpha=1$, $N=32$--$256$, $T=2N$ and $T=N/2$) we train the student at $\pm\kappa$ for 200 draws of the teacher, the noise and the meta-features, and compare $D(\kappa)$ draw by draw with the $\kappa^2$ coefficient $c_2$ of the same training problem. The mean of $c_2$ agrees with the closed form within $2\%$ wherever its Monte Carlo error is below $1.5\%$, and within $2.2$ standard errors everywhere, also for $N>T$ without ridge (Tables~\ref{tab:exp2-trained0} and~\ref{tab:exp2-trainedstar}).

Without ridge the trained network departs from its $\kappa^2$ term by $5\%$ once $\kappa^2|F|\approx0.005$--$0.03$, at every size and on both sides of $N=T$: the $\kappa^4$ coefficient is of order $F^2L_0$, so the expansion parameter is $\kappa^2F$, not $\kappa^2$. With label noise and no ridge $F$ grows like $N$ at $\alpha=1$, and the $5\%$ point is at $\kappa=0.021$, $0.012$, $0.008$ and $0.007$ for $N=32$, $64$, $128$ and $256$. At the optimal ridge the $\kappa^4$ term reduces the gain by a relative $(0.4$--$2.6)\,\kappa^2$, and the $5\%$ point is at $\kappa\approx0.14$--$0.31$, whatever $F$ (Figure~\ref{fig:exp2-trained}). Continued to larger $\kappa$ at $N=256$, $128$, $64$ and $\tau=1/4$, $1$, $4$ ($M=1024$, clean labels, $\gamma^\star$), the trained $[L(\kappa)+L(-\kappa)-2L_0]/(2\kappa^2L_0)$ is $0.90$--$1.01$ times $F$ at $\kappa=0.3$ and $0.49$--$0.77$ times at $\kappa=1$.

\begin{table}[h]
\caption{Trained networks without ridge ($\mathrm{Id}$-model, $\alpha=1$; $\gamma=10^{-3}s_{\min}$ for $N>T$, within $2\%$ of the limit $\gamma\to0$), one draw of $(X,u)$, 200 draws of the teacher, the noise and the meta-features. $C_2$: mean $\kappa^2$ coefficient of the training problem over the closed form. $\kappa^2|F|$ and $\kappa$: where the trained network departs from its $\kappa^2$ term by $5\%$.}
\label{tab:exp2-trained0}
\centering\small\setlength{\tabcolsep}{4pt}
\begin{tabular}{@{}rrr@{\hspace{8pt}}ccc@{\hspace{8pt}}cccc@{}}
\toprule
 & & & \multicolumn{3}{c}{clean} & \multicolumn{4}{c}{$\sigma_\epsilon=\sigma_w$} \\
\cmidrule(lr){4-6}\cmidrule(l){7-10}
$N$ & $T$ & $M$ & $F$ & $C_2$ & $\kappa^2|F|$ & $F$ & $C_2$ & $\kappa^2|F|$ & $\kappa$ \\
\midrule
$32$ & $64$ & $2048$ & $+2.53$ & $0.997(15)$ & 0.022 & $+57.2$ & $1.008(11)$ & 0.025 & 0.021 \\
$64$ & $128$ & $4096$ & $+2.21$ & $0.995(11)$ & 0.0045 & $+137$ & $1.005(7)$ & 0.019 & 0.012 \\
$128$ & $256$ & $2048$ & $+1.88$ & $1.001(8)$ & 0.0070 & $+274$ & $0.997(4)$ & 0.019 & 0.0082 \\
$256$ & $512$ & $4096$ & $+1.74$ & $0.993(6)$ & 0.010 & $+535$ & $0.9941(27)$ & 0.025 & 0.0069 \\
\addlinespace
$64$ & $32$ & $2048$ & $-0.880$ & $1.009(20)$ & 0.0070 & $-25.5$ & $1.023(21)$ & 0.0084 & 0.018 \\
$128$ & $64$ & $1024$ & $-0.532$ & $0.996(13)$ & 0.0050 & $-28.9$ & $0.991(13)$ & 0.0086 & 0.017 \\
$256$ & $128$ & $2048$ & $-0.580$ & $1.005(9)$ & 0.0096 & $-54.2$ & $0.984(10)$ & 0.0074 & 0.012 \\
\bottomrule
\end{tabular}
\end{table}

\begin{table}[h]
\caption{As Table~\ref{tab:exp2-trained0}, at the optimal ridge of each noise level. $\kappa$: where the trained network departs from its $\kappa^2$ term by $5\%$.}
\label{tab:exp2-trainedstar}
\centering\small
\begin{tabular}{@{}rr@{\hspace{8pt}}ccc@{\hspace{8pt}}ccc@{}}
\toprule
 & & \multicolumn{3}{c}{clean} & \multicolumn{3}{c}{$\sigma_\epsilon=\sigma_w$} \\
\cmidrule(lr){3-5}\cmidrule(l){6-8}
$N$ & $T$ & $F$ & $C_2$ & $\kappa$ & $F$ & $C_2$ & $\kappa$ \\
\midrule
$32$ & $64$ & $-0.094$ & $0.961(22)$ & 0.16 & $-0.0085$ & $0.90(9)$ & 0.15 \\
$64$ & $128$ & $-0.25$ & $1.005(12)$ & 0.15 & $-0.0087$ & $1.00(7)$ & 0.17 \\
$128$ & $256$ & $-0.19$ & $1.005(8)$ & 0.20 & $-0.0033$ & $0.94(9)$ & 0.16 \\
$256$ & $512$ & $-0.27$ & $1.000(5)$ & 0.28 & $-0.0036$ & $1.06(7)$ & 0.18 \\
\addlinespace
$64$ & $32$ & $-0.029$ & $1.000(31)$ & 0.26 & $-0.0014$ & $1.15(24)$ & 0.19 \\
$128$ & $64$ & $-0.042$ & $1.003(16)$ & 0.31 & $-0.00071$ & $0.95(34)$ & 0.14 \\
$256$ & $128$ & $-0.057$ & $1.008(9)$ & 0.26 & $-0.00058$ & $0.84(26)$ & 0.16 \\
\bottomrule
\end{tabular}
\end{table}

\begin{figure}[h]
\centering
\includegraphics[width=\textwidth]{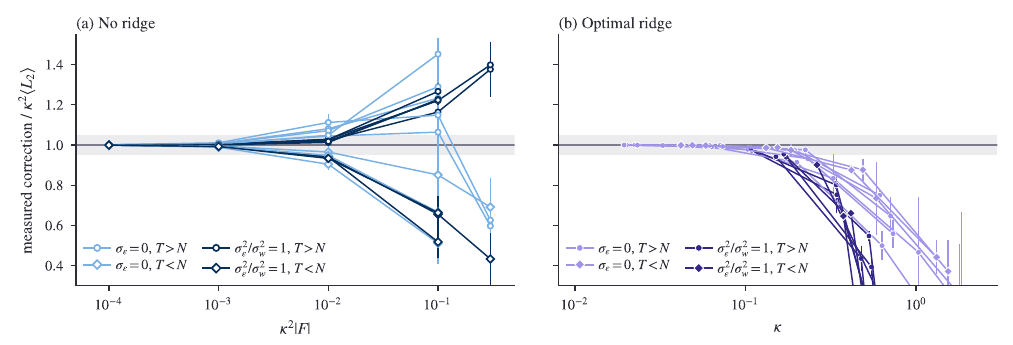}
\caption{Trained networks over their $\kappa^2$ term, for the runs of Tables~\ref{tab:exp2-trained0} and~\ref{tab:exp2-trainedstar}, with $T=2N$ (circles) and $T=N/2$ (diamonds), clean labels (light) and $\sigma_\epsilon^2/\sigma_w^2=1$ (dark); band: $\pm5\%$. (a)~Without ridge, against $\kappa^2|F|$. (b)~At the optimal ridge, against $\kappa$.}
\label{fig:exp2-trained}
\end{figure}

\subsection{Dependence on the ridge}
\label{app:exp2-ridgedep}

$F$ depends strongly on the ridge. At $N=64$, $T=256$ ($\alpha=1$, clean labels) the exact coefficient gives $F=-0.273$, $-0.128$ and $-0.066$ at $\gamma=\gamma^\star$, $\gamma^\star/10$ and $\gamma^\star/100$, and trained networks give $-0.275\pm0.018$, $-0.152\pm0.029$ and $-0.092\pm0.035$. Without ridge the interpolation peak dominates: $F\approx+200$ at $\gamma=10^{-3}\gamma^\star$ for $N=T=128$. With label noise at a fixed ridge (here $\gamma^\star$ of $\sigma_\epsilon=\sigma_w$, $N=64$, $T=256$, 2000 draws), the $\kappa^2$ coefficient changes sign at $\sigma_\epsilon^2/\sigma_w^2\approx1.1$: once the noise variance exceeds about the signal variance, feature learning raises the loss; trained networks agree with the exact coefficient along the whole sweep ($\chi^2=0.1$ for 9 points), and along sweeps in $T$ at $N=64$ and in $N$ at $T=128$ at $\gamma^\star$ ($\chi^2=7.7$ and $4.9$ for 11 and 8 points; Figure~\ref{fig:exp2-validation}). At $\kappa=0$ the loss of the linear student is symmetric, $L_0(N,T)/L_0(T,N)=0.993$--$1.003$ for $N=64$--$512$ and $T/N=2$--$8$, each point at its own $\gamma^\star$.

\begin{figure}[h]
\centering
\includegraphics[width=\textwidth]{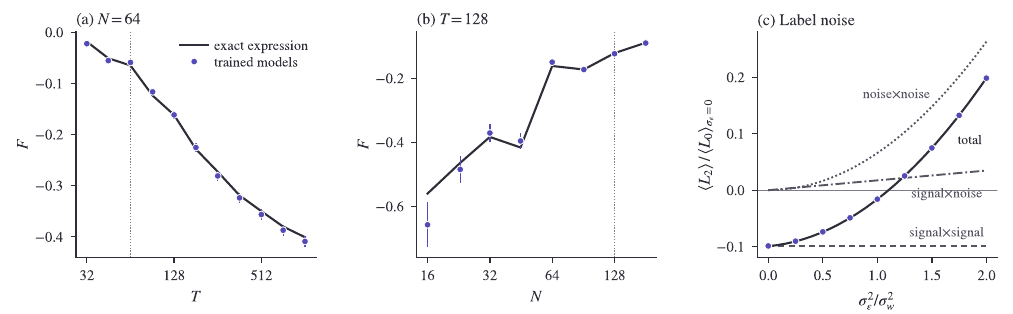}
\caption{The exact $\kappa^2$ coefficient (lines) against trained networks (points), $\mathrm{Id}$-model, one draw of $(X,u)$, $M=1024$, $\alpha=1$; error bars: one standard error over the draws of the teacher and the meta-features. (a)~Sweep in $T$ at $N=64$ and (b)~in $N$ at $T=128$, at $\gamma^\star$. (c)~Sweep in the noise-to-signal ratio $\sigma_\epsilon^2/\sigma_w^2$ at $N=64$, $T=256$ and fixed $\gamma$, with the signal$\times$signal, signal$\times$noise and noise$\times$noise parts; $L_2$ is normalized by the noiseless $L_0$.}
\label{fig:exp2-validation}
\end{figure}

\FloatBarrier
\section{The $\mathrm{Id}$-model at the optimal ridge}
\label{app:exp2-ridge}

This appendix collects the exact numerics for the $\mathrm{Id}$-model at the optimal ridge $\gamma^\star$ (clean labels unless stated, $M\to\infty$ by Eq.~\eqref{eq:exp2-extrap}, 8 draws).

\paragraph{$F(\tau)$ and the exponents.} Table~\ref{tab:exp2-F} lists $F$ at the largest size computed; it is negative at every $\tau$ and every $\alpha$. At fixed $\tau$, a joint fit of $F\propto\min(N,T)^{\delta}$ over $\min(N,T)\ge128$ gives $\delta=0.013\pm0.008$, $0.009\pm0.015$ and $0.045\pm0.053$ for $\alpha=0.5$, $1$ and $1.5$ (Figure~\ref{fig:exp2-size}): $F$ tends to a function of $\tau$, and feature learning does not change the exponents of the loss.

\begin{table}[h]
\caption{Clean labels, $\mathrm{Id}$-model, optimal ridge: $F$ at the largest size computed, $M\to\infty$ ($M=128\max(N,T)$ at $\alpha=1.5$), with the standard error over 8 draws. The last two columns give that size, $\min(N,T)$, for $\alpha=0.5$ and $1$, and for $\alpha=1.5$.}
\label{tab:exp2-F}
\centering\small
\begin{tabular}{ccccrr}
\toprule
$\tau$ & $\alpha=0.5$ & $\alpha=1$ & $\alpha=1.5$ & \multicolumn{2}{c}{$\min(N,T)$} \\
\midrule
$1/16$ & $-0.00134(4)$ & $-0.00186(7)$ & -- & 64 & -- \\
$1/8$ & $-0.00370(5)$ & $-0.00641(9)$ & $-0.0076(4)$ & 128 & 64 \\
$1/4$ & $-0.00906(8)$ & $-0.0204(3)$ & $-0.0283(5)$ & 256 & 128 \\
$1/2$ & $-0.01823(7)$ & $-0.0556(3)$ & $-0.1012(18)$ & 1024 & 256 \\
$1$ & $-0.03227(11)$ & $-0.1260(4)$ & $-0.287(3)$ & 2048 & 512 \\
$2$ & $-0.05056(15)$ & $-0.2248(8)$ & $-0.590(11)$ & 1024 & 256 \\
$4$ & $-0.0713(4)$ & $-0.3249(18)$ & $-0.90(5)$ & 512 & 128 \\
$8$ & $-0.0906(9)$ & $-0.401(7)$ & $-0.93(3)$ & 256 & 64 \\
$16$ & $-0.105(2)$ & $-0.454(9)$ & -- & 128 & -- \\
\bottomrule
\end{tabular}
\end{table}

\begin{figure}[h]
\centering
\includegraphics[width=\textwidth]{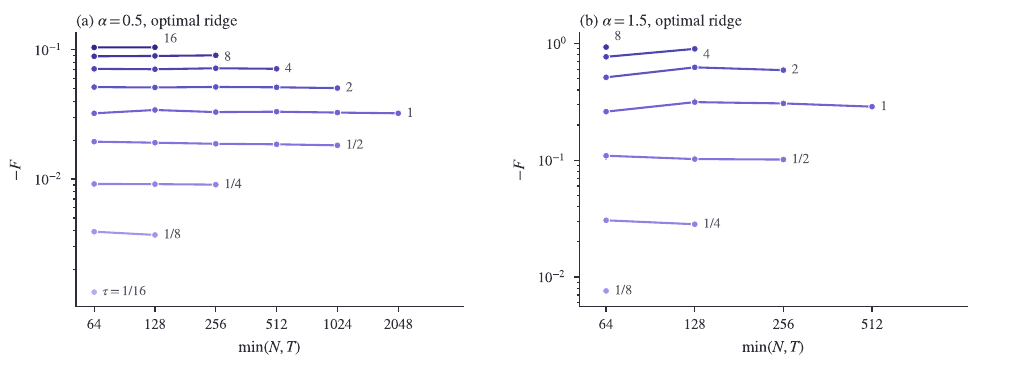}
\caption{Clean labels, $\mathrm{Id}$-model, optimal ridge: $-F$ against size at fixed $\tau$ (light to dark: $\tau=1/16$ to $16$), for (a)~$\alpha=0.5$ and (b)~$\alpha=1.5$. For $\alpha=1.5$ the sizes stop at $\max(N,T)=512$, the limit of double precision for the expressions.}
\label{fig:exp2-size}
\end{figure}

\paragraph{$N\leftrightarrow T$.} The linear student is symmetric under $N\leftrightarrow T$ at $\gamma^\star$, while $F$ is not. We write the asymmetry as
\begin{equation}
  \frac{F(\tau)}{F(1/\tau)}=\tau^{p(\tau)}.
  \label{eq:exp2-swap}
\end{equation}
Table~\ref{tab:exp2-p} gives $p$ for five spectra. For $\tau=2$--$16$ and $\alpha=0.5$--$1.25$, $p$ stays within $0.1$ of $1+\alpha$; at $\alpha=1.5$ it falls to $2.32$ at $\tau=8$. Without ridge it grows instead as $\tau^2$ (Corollary~\ref{cor:uncorrelated},~Q3). Away from $\alpha=1$ it drifts with $\tau$, upwards for $\alpha<1$ ($1.47$ at $\tau=2$ to $1.73$ at $\tau=64$ for $\alpha=0.5$) and downwards for $\alpha>1$ ($2.54$ to $2.27$ for $\alpha=1.5$), while at $\alpha=1$ it is $2.00$ within $0.03$ from $\tau=2$ to $64$.

\begin{table}[h]
\caption{Clean labels, $\mathrm{Id}$-model, optimal ridge: the exponent $p(\tau)$ of Eq.~\eqref{eq:exp2-swap}, $M\to\infty$ ($M=128\max(N,T)$ at $\alpha=1.25$ and $1.5$), with the standard error over 8 draws. At $\tau=32$ and $64$, $\min(N,T)=64$ and $32$.}
\label{tab:exp2-p}
\centering\small
\begin{tabular}{@{}lcccccc@{\hspace{10pt}}c@{}}
\toprule
$\alpha$ & $\tau=2$ & $\tau=4$ & $\tau=8$ & $\tau=16$ & $\tau=32$ & $\tau=64$ & $1+\alpha$ \\
\midrule
$0.5$ & $1.4714(25)$ & $1.488(7)$ & $1.538(8)$ & $1.573(13)$ & $1.660(17)$ & $1.732(25)$ & $1.5$ \\
$0.75$ & $1.762(9)$ & $1.774(11)$ & $1.810(8)$ & $1.806(12)$ &  &  & $1.75$ \\
$1$ & $2.016(8)$ & $1.996(7)$ & $1.989(13)$ & $1.984(14)$ & $2.030(14)$ & $2.004(30)$ & $2$ \\
$1.25$ & $2.249(19)$ & $2.181(13)$ & $2.155(16)$ & $2.157(24)$ &  &  & $2.25$ \\
$1.5$ & $2.544(31)$ & $2.49(4)$ & $2.315(35)$ &  & $2.27(5)$ &  & $2.5$ \\
\bottomrule
\end{tabular}
\end{table}

\paragraph{Optimal split of a budget.} Along $NT=C$ write $u=\ln(T/N)$ and $f(u)=\ln L_0$. Since $L_0$ is symmetric, the linear student is optimal at $u=0$. With $L=L_0(1+\kappa^2F)$ the optimum moves to
\begin{equation}
  u^\star=-\kappa^2\,\frac{F'(0)}{f''(0)},\qquad F'(0)=\frac{dF}{du}\Big|_{u=0}=\frac{p\,F(1)}{2},
  \label{eq:exp2-split}
\end{equation}
where the last equality follows from Eq.~\eqref{eq:exp2-swap}. Table~\ref{tab:exp2-split} gives $u^\star=0.25\,\kappa^2$, $0.52\,\kappa^2$ and $0.84\,\kappa^2$ for $\alpha=0.5$, $1$ and $1.5$: at $\kappa=0.3$ the optimal number of samples per feature is $2$--$8\%$ larger than for the linear student. Since $u^\star$ does not depend on $C$, the compute-optimal exponents, $N^\star,T^\star\propto C^{1/2}$, are unchanged at order $\kappa^2$; only the prefactors move, towards more data.

\begin{table}[h]
\caption{Optimal split of a budget $NT=C$ at order $\kappa^2$ (clean labels, $\mathrm{Id}$-model, optimal ridge). $f''(0)$ from budgets up to $2^{16}$; $\alpha^2/4$ is its value for $L_0\propto N^{-\alpha}+T^{-\alpha}$. $F'(0)$ from Table~\ref{tab:exp2-F}, compared with $pF(1)/2$ from Eq.~\eqref{eq:exp2-swap}.}
\label{tab:exp2-split}
\centering\small
\begin{tabular}{@{}lccccccc@{}}
\toprule
$\alpha$ & $f''(0)$ & $\alpha^2/4$ & $F'(0)$ & $pF(1)/2$ & $u^\star/\kappa^2$ & $T^\star/N^\star$, $\kappa=0.3$ & $\kappa=0.5$ \\
\midrule
$0.5$ & 0.095 & 0.062 & $-0.0236$ & $-0.0245$ & 0.25 & 1.023 & 1.064 \\
$1$ & 0.241 & 0.250 & $-0.1261$ & $-0.1257$ & 0.52 & 1.048 & 1.140 \\
$1.5$ & 0.437 & 0.562 & $-0.3659$ & $-0.3519$ & 0.84 & 1.078 & 1.233 \\
\bottomrule
\end{tabular}
\end{table}

\paragraph{Large $\tau$.} Without ridge, the closed form of Theorem~\ref{thm:uncorrelated} saturates as $\tau\to\infty$, at $F\to-\alpha^2/2$ for unit variances, so a growth like $\ln\tau$ is excluded. At the optimal ridge $F$ approaches the ridgeless value as $\tau$ grows. Runs up to $\max(N,T)=4096$ give $F=-0.454(7)$, $-0.502(16)$ and $-0.559(25)$ at $\alpha=1$ and $\tau=16$, $32$ and $64$, where $\min(N,T)=256$, $128$ and $64$. At fixed $\tau$, $|F|$ decreases with size towards the ridgeless value (from $0.510$ to $0.454$ at $\tau=16$ between $\min(N,T)=64$ and $256$), and at a common size, $\min(N,T)=64$, the steps between $\tau=16$, $32$ and $64$ shrink ($-0.510$, $-0.542$, $-0.559$). Both point to a limit near $-\alpha^2/2=-0.5$ (Figure~\ref{fig:exp2-large-tau}).

\begin{figure}[h]
\centering
\includegraphics[width=\textwidth]{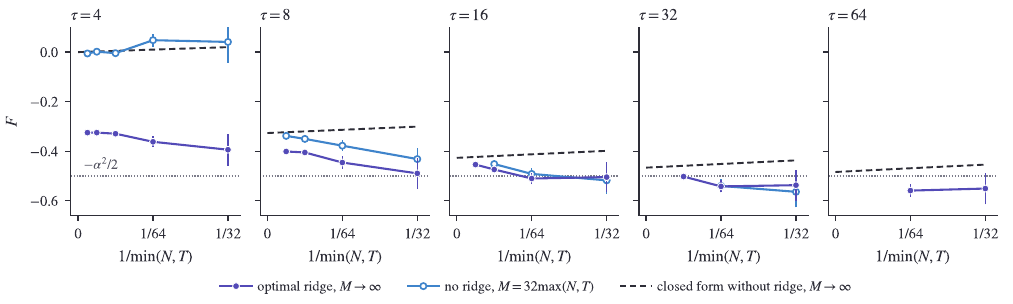}
\caption{Clean labels, $\mathrm{Id}$-model, $\alpha=1$: $F$ at the optimal ridge and $M\to\infty$ (filled) and without ridge at $M=32\max(N,T)$ (open), against $1/\min(N,T)$ at $\tau=4$--$64$. Dashed: Theorem~\ref{thm:uncorrelated} with the effective exponent at $M\to\infty$; dotted: its limit $\tau\to\infty$, $-\alpha^2/2$.}
\label{fig:exp2-large-tau}
\end{figure}

\paragraph{Label noise at the optimal ridge.} With label noise the gain at $\gamma^\star$ is negative and decays with size. Table~\ref{tab:exp2-noise} gives the slope of $\ln|F|$ against $\ln\min(N,T)$ over the three largest sizes. At $\alpha=1$ and $\sigma_\epsilon=\sigma_w$ it is between $-0.95$ and $-1.02$ for $\tau=1/4$--$8$, so $F\propto\min(N,T)^{-1}$. The exponent is not universal: at $\sigma_\epsilon=\sigma_w$ it is close to $-\alpha$ for $\alpha\le1$ ($-0.44$ to $-0.54$ at $\alpha=0.5$ for $\tau\le2$, unchanged with $N$ up to $2048$), and $-1.1$ to $-1.4$ at $\alpha=1.25$ and $1.5$. With weaker noise, $\sigma_\epsilon^2=0.1\,\sigma_w^2$, it is smaller in magnitude and still steepens with size, as expected if the noisy regime sets in at larger sizes. The exponent is not derived.

\begin{table}[h]
\caption{Label noise, $\mathrm{Id}$-model, optimal ridge of each noise level: slope of $\ln|F|$ against $\ln\min(N,T)$ over the three largest sizes at each $\tau$ ($M=32\max(N,T)$, 8 draws). Largest $\min(N,T)$ for $\alpha\le1$: 1024 at $\tau=1,2$, 512 at $\tau=1/2,4$, 256 at $\tau=1/4,8$, 128 at $\tau=1/8$; half of these at $\alpha=1.25$ and $1.5$. $F<0$ throughout.}
\label{tab:exp2-noise}
\centering\small
\begin{tabular}{@{}llccccccc@{}}
\toprule
$\alpha$ & $\sigma_\epsilon^2/\sigma_w^2$ & $\tau=1/8$ & $1/4$ & $1/2$ & $1$ & $2$ & $4$ & $8$ \\
\midrule
$0.5$ & $1$ & $-0.54$ & $-0.54$ & $-0.51$ & $-0.47$ & $-0.44$ & $-0.36$ & $-0.31$ \\
$0.5$ & $0.1$ & $-0.23$ & $-0.26$ & $-0.26$ & $-0.25$ & $-0.23$ & $-0.16$ & $-0.11$ \\
\addlinespace
$0.75$ & $1$ & $-1.02$ & $-0.93$ & $-0.82$ & $-0.75$ & $-0.73$ & $-0.66$ & $-0.69$ \\
$0.75$ & $0.1$ & $-0.59$ & $-0.58$ & $-0.58$ & $-0.58$ & $-0.55$ & $-0.43$ & $-0.35$ \\
\addlinespace
$1$ & $1$ & $-1.20$ & $-1.02$ & $-0.99$ & $-1.01$ & $-1.02$ & $-0.95$ & $-0.99$ \\
$1$ & $0.1$ & $-0.84$ & $-0.91$ & $-0.92$ & $-0.93$ & $-0.91$ & $-0.83$ & $-0.74$ \\
\addlinespace
$1.25$ & $1$ &  & $-1.43$ & $-1.39$ & $-1.29$ & $-1.21$ & $-1.26$ & $-1.22$ \\
$1.25$ & $0.1$ &  & $-1.10$ & $-1.12$ & $-1.13$ & $-1.17$ & $-1.18$ & $-0.86$ \\
\addlinespace
$1.5$ & $1$ &  & $-1.30$ & $-1.20$ & $-1.26$ & $-1.38$ & $-1.22$ & $-1.14$ \\
$1.5$ & $0.1$ &  & $-1.22$ & $-1.40$ & $-1.42$ & $-1.39$ & $-1.35$ & $-1.19$ \\
\bottomrule
\end{tabular}
\end{table}

\FloatBarrier
\section{The $\Omega$-model}
\label{app:exp2-correlated}

For the linear teacher and clean labels, Eq.~\eqref{eq:exp2-F0} reduces the check of $F=F_0$ (Corollary~\ref{cor:correlated}) to $\langle L_{20}\rangle=\langle L_{02}\rangle$, which Theorem~\ref{thm:correlated} states at leading order and without ridge. Table~\ref{tab:exp2-rho1} gives $F/F_0$ from the exact computation of Appendix~\ref{app:exp2-methods}.

\begin{table}[h]
\caption{$\Omega$-model, linear teacher, clean labels: $F/F_0$, with Corollary~\ref{cor:correlated} giving 1 at every $\tau$; standard errors over draws in parentheses (8 draws of $(X,u)$ with 256 teachers each, 16 draws at $\alpha=1$, $\min(N,T)=64$; $M=8\max(N,T)$, and $16\max(N,T)$ gives the same within errors). $^\ast\min(N,T)=64$. At $N=T$ only the optimal ridge is defined.}
\label{tab:exp2-rho1}
\centering\small
\begin{tabular}{@{}lc@{\hspace{10pt}}cc@{\hspace{10pt}}cc@{\hspace{10pt}}cc@{}}
\toprule
 & & \multicolumn{2}{c}{$\alpha=1$, $\min(N,T)=128$} & \multicolumn{2}{c}{$\alpha=0.5$, $64$} & \multicolumn{2}{c}{$\alpha=1.5$, $64$} \\
\cmidrule(lr){3-4}\cmidrule(lr){5-6}\cmidrule(l){7-8}
$\tau$ & & no ridge & $\gamma^\star$ & no ridge & $\gamma^\star$ & no ridge & $\gamma^\star$ \\
\midrule
$1/16$ & & $1.003(2)^\ast$ & $1.003(3)^\ast$ & 0.874(2) & 0.855(3) & 1.005(1) & 1.005(1) \\
$1/8$ & & 1.002(2) & 1.002(2) &  &  &  &  \\
$1/4$ & & 1.001(1) & 1.002(1) & 0.885(6) & 0.825(4) & 1.015(2) & 1.016(3) \\
$1/2$ & & 1.003(2) & 1.004(2) &  &  &  &  \\
$1$ & & -- & 1.005(3) & -- & 0.739(7) & -- & 1.060(6) \\
$2$ & & 1.010(1) & 1.008(2) &  &  &  &  \\
$4$ & & 1.003(1) & 1.004(1) & 0.714(2) & 0.702(2) & 1.047(5) & 1.046(5) \\
$8$ & & 1.004(2) & 1.004(2) &  &  &  &  \\
$16$ & & 1.001(1) & 1.001(1) & 0.695(3) & 0.694(3) & 1.055(7) & 1.055(7) \\
\bottomrule
\end{tabular}
\end{table}

\paragraph{Closed form.} At $\alpha=1$ the exact values agree with the closed form to within $1\%$ at every $\tau$ from $1/16$ to $16$, without ridge and at $\gamma^\star$; the two ridges differ by less than $0.002$. At $\alpha=0.5$ and $1.5$ the deviations are larger at these sizes and shrink with size: at $\alpha=0.5$ and $\tau=4$ without ridge, $F/F_0=0.63$, $0.71$, $0.79$ and $0.84$ for $\min(N,T)=32$, $64$, $128$ and $256$, and at $\tau=1/4$, $0.82$, $0.88$, $0.91$ and $0.93$. The deviation is of the order of $L_{00}$, a correction of relative order $N^{-\alpha}$ to the perfect square. $F>0$ at every point.

\paragraph{Label noise.} At $\alpha=1$, $\sigma_\epsilon=\sigma_w$ and $\min(N,T)=64$, $F/F_0=0.07$--$0.12$ without ridge, because $L_0$ grows with the noise, and $0.57$--$0.61$ at $\gamma^\star$ ($\tau=1/4$--$4$); at $\min(N,T)=128$ and $\gamma^\star$, $F/F_0=0.56$--$0.58$ and $F(\tau)/F(1/\tau)=1.00$--$1.04$ (Fig.~\ref{fig:noise}b). $F$ stays positive at these points, so there the $\Omega$-model raises the loss of the linear teacher; next to the threshold on the $N>T$ side a large noise makes $F$ negative (Appendix~\ref{app:exp2-kkbar}). At $\sigma_\epsilon=0.1\,\sigma_w$, as in Fig.~\ref{fig:heatmap}d, Theorem~\ref{thm:correlated-full} puts $B_\epsilon<-A$ only at $0.99<\tau<1$ for every $\alpha$ of the figure, between the threshold and the nearest point of the grid, $\tau=1/\sqrt2$.

\subsection{Teacher with a meta-feature}
\label{app:exp2-kkbar}

For the teacher of Eq.~\eqref{eq:teacher-mf}, the computation of Appendix~\ref{app:exp2-methods} gives $\langle L_{11}\rangle$ and $\langle L_{02}\rangle$ together with $\langle L_{20}\rangle$, on the draws used for the linear teacher: the $(\tau,\alpha)$ plane of Fig.~\ref{fig:heatmap} ($NT=2^{14}$, $M=2048$, 4 draws per cell), sizes $\min(N,T)=32$--$256$ at $\alpha=1$ (8 draws), and the scans of Table~\ref{tab:exp2-rho1}. Eq.~\eqref{eq:exp2-F0} makes $\langle L_{02}\rangle=F_0\,\langle L_{00}\rangle$ exact; against $A$ of Theorem~\ref{thm:correlated}, $\langle L_{02}\rangle/A=1.038$, $1.016$, $1.007$ and $1.004$ for $N=32$, $64$, $128$ and $256$ at $\alpha=1$ and $\tau=2$ ($M=1024$, 200 draws). Compared with a linear student of the same teacher, the $\Omega$-model student changes the test loss by $\Delta L=\kappa^2\,\langle L_{20}\rangle+\kappa\bar\kappa\,\langle L_{11}\rangle$, so the relative correction $\bar F$ of Eq.~\eqref{eq:Fbar-def} is
\begin{equation}
  \bar F(\kappa,\bar\kappa)=\frac{\Delta L}{\kappa^2\,L(0,\bar\kappa)}=\frac{\langle L_{20}\rangle+(\bar\kappa/\kappa)\,\langle L_{11}\rangle}{\langle L_{00}\rangle+\bar\kappa^2\,\langle L_{02}\rangle},
  \label{eq:exp2-Fbar}
\end{equation}
which equals $F$ at $\bar\kappa=0$. When $\langle L_{20}\rangle>0$, $\bar F<0$ if and only if $0<\kappa/\bar\kappa<2\kappa^\star/\bar\kappa$, and the loss is smallest at $\kappa^\star$, where $\Delta L=-G\bar\kappa^2\,\langle L_{00}\rangle$, with
\begin{equation}
  \frac{\kappa^\star}{\bar\kappa}=-\frac{\langle L_{11}\rangle}{2\,\langle L_{20}\rangle},\qquad
  G=\frac{\langle L_{11}\rangle^2}{4\,\langle L_{20}\rangle\,\langle L_{00}\rangle}=F\left(\frac{\kappa^\star}{\bar\kappa}\right)^{2}.
  \label{eq:exp2-kkbar}
\end{equation}
Theorem~\ref{thm:teacher-mf} gives $\kappa^\star/\bar\kappa=A/(A+B_\epsilon)$ and $G=F_A^2/F$ (Eq.~\eqref{eq:G-opt}); for clean labels, $\kappa^\star=\bar\kappa$ and $G=F_0$. At the optimum $\bar F(\kappa^\star,\bar\kappa)=-\langle L_{20}\rangle/L(0,\bar\kappa)$, which is $-F$ up to higher orders in $\bar\kappa$, so the teacher's meta-feature enters only through $\kappa^\star/\bar\kappa$ and $G$. Figure~\ref{fig:exp2-kkbar} answers the three questions of Section~\ref{sec:qnns} for these two numbers, and Figure~\ref{fig:exp2-fbar} shows $\bar F$ against $\kappa/\bar\kappa$.

\paragraph{Order (Q1).} For clean labels $G$ does not depend on the size. At $\alpha=1$, $G/F_0=1.000$--$1.002$ for $\min(N,T)=64$--$256$ and $\tau=1/4$--$4$, with and without ridge, and within $1\%$ at $\min(N,T)=32$; at $\alpha=1.5$ and $\min(N,T)=64$, $G/F_0=1.001$--$1.004$. At $\alpha=0.5$ it approaches one slowly, $0.83$, $0.88$, $0.93$ and $0.95$ for $\min(N,T)=32$, $64$, $128$ and $256$ at $\tau=1/4$ without ridge. With label noise $\sigma_\epsilon=\sigma_w$ and no ridge the gain vanishes with size, close to $G\propto\min(N,T)^{-1}$ at $\alpha=1$ ($G/F_0=0.13$, $0.069$, $0.037$ and $0.019$ at $\tau=4$; Figure~\ref{fig:exp2-kkbar}a), because $A\propto N^{-\alpha}$ while $L_0$ stays on the noise floor. At $\gamma^\star$ it remains of order one, $G/F_0=0.54$--$0.65$, slowly decreasing with size like $F$ for the linear teacher (Fig.~\ref{fig:noise}b).

\paragraph{Sign (Q2).} For clean labels $\kappa^\star/\bar\kappa=0.98$--$1.01$ at $\alpha=1$ for $\tau=1/16$--$16$, without ridge and at $\gamma^\star$ (Figure~\ref{fig:exp2-kkbar}b), and $0.95$--$1.01$ over the plane for $\alpha\ge1$ (Figure~\ref{fig:exp2-kkbar}d): the student lowers the loss for $0<\kappa/\bar\kappa<2$. For $\alpha<1$ the finite-size corrections at $NT=2^{14}$ are large, as for $F$ itself: $\kappa^\star/\bar\kappa=0.87$--$1.21$ for $\alpha=0.5$--$0.875$, and between $0.1$ and $2$ for $\alpha<0.5$. Without ridge, at $\sigma_\epsilon=\sigma_w$ and $\alpha=1$, the numerics follow $A/(A+B_\epsilon)$ at every $\tau$, e.g.\ $0.67$, $0.84$ and $0.92$ against $0.67$, $0.84$ and $0.93$ at $\tau=2\sqrt2$, $4$ and $4\sqrt2$, and $0.29$--$0.36$ against $0.31$--$0.37$ for $\tau\le1/2$. Where $B_\epsilon>A$, $\kappa^\star<\bar\kappa/2$ and a student with $\kappa=\bar\kappa$ is worse than the linear one (solid lines in Figure~\ref{fig:exp2-kkbar}e: $B_\epsilon=A$). Table~\ref{tab:exp2-kkbar} compares $B_\epsilon$ itself with Theorem~\ref{thm:correlated-full}, including the term $-2\alpha(\alpha-1)\sigma_w^2\sigma_\epsilon^2$ of the $N>T$ branch, which vanishes at $\alpha=1$: at $\alpha=1.5$ the numerics agree with the theory and not with the theory without this term; at $\alpha=0.5$ they are still $10$--$70\%$ above it at $\min(N,T)=512$, and decreasing with size. Where $B_\epsilon<-A$, the noise makes $\langle L_{20}\rangle$ negative, the $\kappa^2$ term alone lowers the loss and the optimum is set by higher orders in $\kappa$. The theory puts this next to the threshold on the $N>T$ side and, for $\alpha\approx2$, at $N\gg T$ (dashed lines in Figure~\ref{fig:exp2-kkbar}e); the numerics find $\langle L_{20}\rangle<0$ at $\tau=0.71$ for $\alpha\le0.625$ and at $\tau\le1/8$ for $\alpha\ge1.75$ (dots). At $\gamma^\star$ the noise hardly moves the optimum, $\kappa^\star/\bar\kappa=0.96$--$1.02$ at $\alpha=1$ and $0.89$--$1.10$ over the plane for $\alpha\ge1$ (Figure~\ref{fig:exp2-kkbar}f).

\paragraph{Symmetry (Q3).} For clean labels the gain is symmetric: $G(\tau)/G(1/\tau)=0.998$--$1.004$ at $\alpha=1$ for $\tau=\sqrt2$--$16$, with and without ridge (Figure~\ref{fig:exp2-kkbar}c), $0.98$--$1.01$ for every $\alpha\ge0.75$, and $0.96$--$1.04$ at $\alpha=0.5$ except $0.80$ at $\tau=\sqrt2$ without ridge. Label noise without ridge breaks it: $G(\tau)/G(1/\tau)$ rises to $10$--$43$ at $\tau=16$ for $\alpha=0.5$--$1.5$, because $B_\epsilon(N,T)\neq B_\epsilon(T,N)$ and the noise floor of $L_0$ is not symmetric either. At $\gamma^\star$ the asymmetry stays moderate, $1.00$--$1.20$ at $\alpha=1$ and $0.79$--$1.40$ for $\alpha=0.5$--$2$.

\paragraph{Partial alignment.} For the partially aligned student of Eq.~\eqref{eq:rho-mixture} the gain follows from the numbers above and those of Appendix~\ref{app:exp2-ridge}. For clean labels the gain at $\kappa^\star$ is $\rho^2F_0^2/[\rho^2F_0+(1-\rho^2)F_I]$ in units of $\bar\kappa^2\langle L_0\rangle$, with $F_I$ the $F$ of the $\mathrm{Id}$-model; it increases with $\rho$ only where $F_I>0$. At the optimal ridge $F_I<0$ for every $\tau$, and the second-order gain grows as $\rho$ decreases, up to $\rho^2=-F_I/(F_0-F_I)$, where the denominator vanishes and higher orders take over: at $\alpha=1$ this is $\rho=0.15$, $0.52$ and $0.58$ for $\tau=1/4$, $4$ and $16$, and at $\tau=4$ and $\rho=0.8$ the gain is $1.25F_0$.

\begin{figure}[h]
\centering
\includegraphics[width=\textwidth]{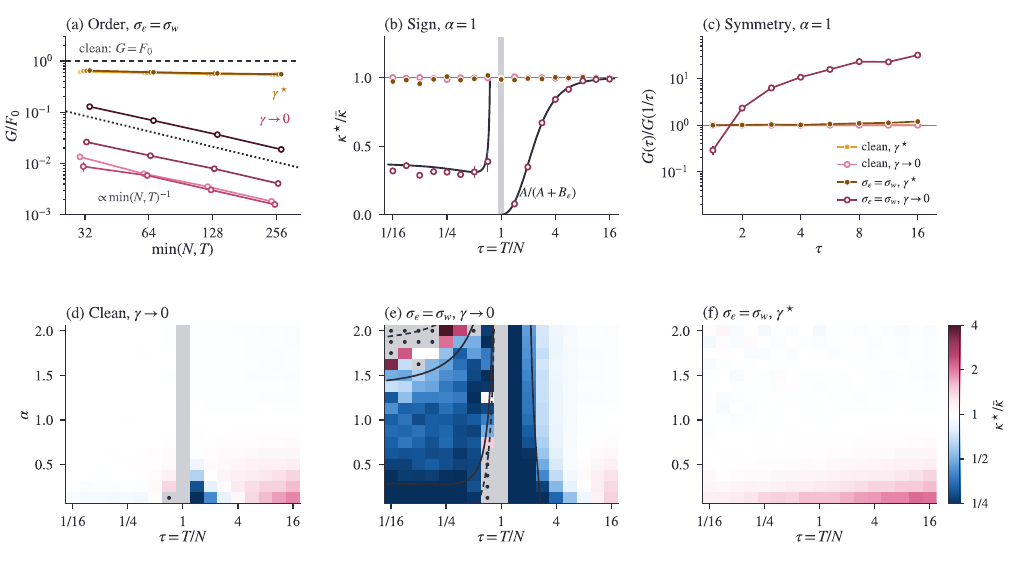}
\caption{$\Omega$-model student and a teacher with a meta-feature, Eq.~\eqref{eq:teacher-mf}: the gain over the linear student, Eq.~\eqref{eq:exp2-kkbar}. (a) Order: $G/F_0$ against $\min(N,T)$ at $\alpha=1$ with $\sigma_\epsilon=\sigma_w$, at the optimal ridge (filled) and without ridge (open), for $\tau=1/4$, $1/2$, $2$ and $4$ (light to dark; 8 draws); for clean labels $G=F_0$ at every size (dashed). (b) Sign: $\kappa^\star/\bar\kappa$ against $\tau$ at $\alpha=1$ and $NT=2^{14}$, for clean labels (light) and $\sigma_\epsilon=\sigma_w$ (dark); line: $A/(A+B_\epsilon)$ of Theorem~\ref{thm:correlated-full}. (c) Symmetry: $G(\tau)/G(1/\tau)$ at $\alpha=1$ and $NT=2^{14}$. (d)--(f) $\kappa^\star/\bar\kappa$ over the $(\tau,\alpha)$ plane at $NT=2^{14}$ and $M=2048$, 4 draws of the inputs and features with 256 teachers each: (d) clean labels, no ridge; (e) $\sigma_\epsilon=\sigma_w$, no ridge, with $B_\epsilon=A$ (solid) and $B_\epsilon=-A$ (dashed) from the theory; (f) $\sigma_\epsilon=\sigma_w$, optimal ridge. Dots: $\langle L_{20}\rangle<0$; gray: $N=T$ without ridge.}
\label{fig:exp2-kkbar}
\end{figure}

\begin{figure}[h]
\centering
\includegraphics[width=\textwidth]{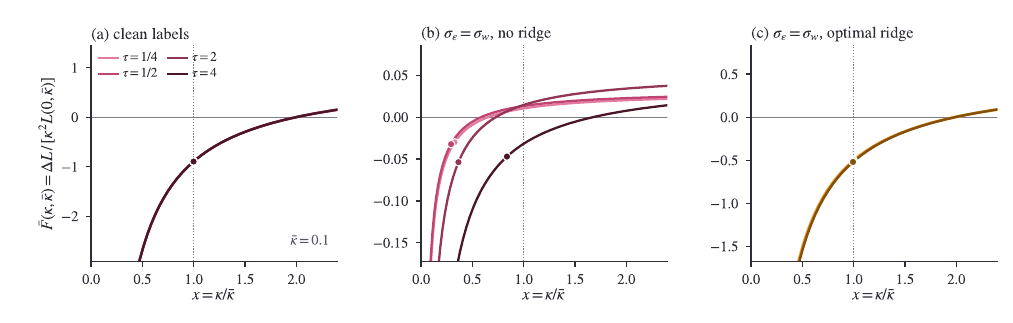}
\caption{$\bar F$ of Eq.~\eqref{eq:exp2-Fbar} against $\kappa/\bar\kappa$ at $\bar\kappa=0.1$, $\alpha=1$ and $\min(N,T)=128$, for $\tau=1/4$, $1/2$, $2$ and $4$ (light to dark; 8 draws). (a) Clean labels, no ridge; (b) $\sigma_\epsilon=\sigma_w$, no ridge; (c) $\sigma_\epsilon=\sigma_w$, optimal ridge. The student beats the linear one where $\bar F<0$, for $0<\kappa/\bar\kappa<2\kappa^\star/\bar\kappa$; dots: $\kappa^\star$, where $\bar F=-\langle L_{20}\rangle/L(0,\bar\kappa)$.}
\label{fig:exp2-fbar}
\end{figure}

\begin{table}[h]
\caption{The noise term against Theorem~\ref{thm:correlated-full}, without ridge: $B_\epsilon/A$ measured as $[\langle L_{20}\rangle(\sigma_\epsilon)-\langle L_{20}\rangle(0)]/\langle L_{02}\rangle$ on the same draws, with the standard error over 8 draws in parentheses, and the theory in brackets; for $N>T$ the second number in brackets leaves out the term $-2\alpha(\alpha-1)\sigma_w^2\sigma_\epsilon^2$, which vanishes at $\alpha=1$. $\min(N,T)=256$, and $512$ at $\alpha=0.5$ except at $\tau=1/4$; $M=8\max(N,T)$, 256 teachers per draw. At every entry $\langle L_{11}\rangle/\langle L_{02}\rangle$ is $-1.99$ to $-2.03$ for $\alpha=1$ and $1.5$, and $-1.85$ to $-1.90$ for $\alpha=0.5$.}
\label{tab:exp2-kkbar}
\centering\small
\begin{tabular}{@{}ll@{\hspace{12pt}}llll@{}}
\toprule
$\alpha$ & $\sigma_\epsilon^2/\sigma_w^2$ & $\tau=1/4$ & $\tau=1/2$ & $\tau=2$ & $\tau=4$ \\
\midrule
$1$ & $0.25$ & $0.112(5)$ [$0.123$] & $0.143(11)$ [$0.139$] & $0.106(7)$ [$0.104$] & $0.014(1)$ [$0.012$] \\
 & $1$ & $1.93(3)$ [$1.97$] & $2.36(11)$ [$2.22$] & $1.71(3)$ [$1.67$] & $0.190(4)$ [$0.185$] \\
$1.5$ & $0.25$ & $-0.037(16)$ [$-0.012$; $0.118$] & $0.074(17)$ [$0.069$; $0.156$] & $0.086(9)$ [$0.087$] & $0.018(2)$ [$0.010$] \\
 & $1$ & $1.24(7)$ [$1.37$; $1.89$] & $2.30(14)$ [$2.15$; $2.50$] & $1.40(3)$ [$1.39$] & $0.170(7)$ [$0.155$] \\
$0.5$ & $0.25$ & $0.216(5)$ [$0.151$; $0.082$] & $0.196(2)$ [$0.121$; $0.075$] & $0.199(2)$ [$0.138$] & $0.025(1)$ [$0.015$] \\
 & $1$ & $2.05(3)$ [$1.59$; $1.31$] & $2.05(2)$ [$1.38$; $1.20$] & $2.46(1)$ [$2.21$] & $0.287(3)$ [$0.246$] \\
\bottomrule
\end{tabular}
\end{table}

\FloatBarrier
\section{Real data}
\label{app:exp2-realdata}

\paragraph{Spectra.} Neither image spectrum is a clean power law. MNIST has a local exponent from about $0$ for $I<20$ to $1.2$ at $I\approx300$; a fit over $10\le I\le355$ gives $\alpha=0.69$. CIFAR-10 is close to $I^{-1.39}$ ($\alpha\approx0.39$) up to $I\approx500$ and steepens after that. The effective exponent of the closed forms (dotted lines in Figure~\ref{fig:real-data2}c,~d) therefore runs with size: $0.36$, $0.81$ and $1.92$ at $N=16$, $64$ and $256$ for MNIST, and $0.38$, $0.56$ and $0.95$ for CIFAR-10.

\paragraph{Real inputs, $\mathrm{Id}$-model.} We use $\tau=1/4$, $1/2$, $2$ and $4$ and 16 draws, with $\min(N,T)$ up to $128$ (MNIST) and $256$ (CIFAR-10), and compare per draw with Gaussian inputs with the same spectrum, the same features and the same teacher. The ratios are averaged over the draws. With clean labels and $\min(N,T)\ge32$, as in Figure~\ref{fig:real-data2}a, images over Gaussian inputs is $0.92$--$1.15$ at the optimal ridge, with $\langle L_0\rangle$ within $3\%$, and $0.89$--$1.64$ without ridge (leaving out MNIST at $\tau=4$, where $F$ changes sign). Without ridge the median over these points is $1.02$ for MNIST and $1.12$ for CIFAR-10. At the optimal ridge and $\min(N,T)\ge64$, $F$ agrees to about $5\%$: images over Gaussian inputs is $0.95$--$1.07$ for MNIST, and $0.95$--$0.99$ for CIFAR-10 with label noise and with clean labels at $\tau>1$; with clean labels at $\tau<1$, CIFAR-10 images give a $5$--$13\%$ larger $F$, $12$--$13\%$ at the largest sizes. Without ridge the agreement is worse: at the largest sizes, with label noise ($\sigma_\epsilon^2/\sigma_w^2=0.1$ and $1$) the images give a correction $9$--$42\%$ larger ($\langle L_0\rangle$ itself differs by up to $33\%$), and with clean labels at $\tau>1$ up to $43\%$ larger, because the ridgeless limit depends on the smallest eigenvalues of the empirical Gram matrix. At the largest sizes the closed forms evaluated with the data spectrum are as accurate as for power laws ($0.99$--$1.19$ for CIFAR-10 and $1.05$--$1.30$ for MNIST with $\sigma_\epsilon=\sigma_w$, $1.03$--$1.14$ for clean labels at $\tau>1$), and follow the sign change of $F$ for Gaussian inputs at $\tau=4$, $N=128$ for MNIST, which the fitted power law does not have. With the fitted power law, the closed forms differ from the exact Gaussian values by a factor of $2.2$--$4.2$ for MNIST with $\sigma_\epsilon=\sigma_w$ ($\min(N,T)\ge32$), and of $0.75$--$1.16$ for CIFAR-10, whose spectrum is closer to a power law. The largest effect is the spectrum, not the inputs: at the optimal ridge $F$ with the data spectrum is $1.2$--$3.7$ times $F$ with the fitted power law at the largest sizes, because the local exponent at $I\approx N,T$ differs from the fitted one.

\paragraph{Real inputs, $\Omega$-model.} The same comparison for the $\Omega$-model (Figure~\ref{fig:exp2-real-rho1}; $\min(N,T)$ up to $128$ for MNIST and $256$ for CIFAR-10, 16 draws, 8 at $\min(N,T)=256$) gives images over Gaussian inputs of $0.95$--$1.04$ at the optimal ridge, with clean labels and with $\sigma_\epsilon=\sigma_w$, and $0.97$--$1.18$ without ridge for clean labels. Without ridge and with label noise the images give up to $1.43$ times the Gaussian value (MNIST $0.98$--$1.36$, CIFAR-10 $1.04$--$1.43$). For MNIST with noise and no ridge at $\tau=4$, $(A+B_\epsilon)/L_0$ of Theorem~\ref{thm:correlated} with the data spectrum is $1.2$--$1.4$ times the exact Gaussian value, and $0.6$--$1.0$ times with the fitted power law.

\begin{figure}[h]
\centering
\includegraphics[width=\textwidth]{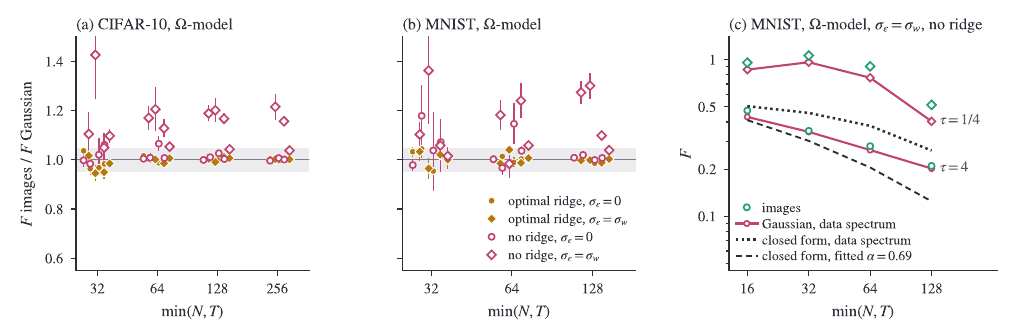}
\caption{Real data, $\Omega$-model, synthetic linear teacher. (a), (b) $F$ of CIFAR-10 and MNIST images over $F$ of Gaussian inputs with the same covariance, per draw (16 draws; 8 at $\min(N,T)=256$), at the optimal ridge (amber, filled) and without ridge (rose, open), with clean labels (circles) and $\sigma_\epsilon=\sigma_w$ (diamonds); band: $\pm5\%$. (c) MNIST, label noise $\sigma_\epsilon=\sigma_w$, no ridge, $\tau=4$ (circles) and $1/4$ (diamonds): $F$ of the images (teal) and of Gaussian inputs with the data spectrum (rose); for $\tau=4$ also Theorem~\ref{thm:correlated}, $(A+B_\epsilon)/L_0$, with the data spectrum (dotted) and with a fitted $\alpha$ (dashed).}
\label{fig:exp2-real-rho1}
\end{figure}

\paragraph{Real labels.} On MNIST 7 vs 9 (Appendix~\ref{app:exp2-methods}; $N$, $T=16$--$256$, 32 seeds, $\gamma^\star$ of the linear student) the linear loss is nearly symmetric, $L_0(N,rN)/L_0(rN,N)=0.92$--$1.12$. For the $\mathrm{Id}$-model, $F(N,rN)/F(rN,N)$ is $4$--$42$ for most pairs and $2$--$140$ overall: the correction is much larger on the data-rich side, as for Gaussian inputs at $\gamma^\star$. Written as $F(N,rN)/F(rN,N)=r^{p}$, as in Eq.~\eqref{eq:exp2-swap}, the ten pairs give $p=2.1\pm0.3$ (mean and standard error; median $1.9$), against $1+\alpha=1.69$ for Gaussian inputs with the fitted exponent of MNIST. For the $\Omega$-model the same ratio is $0.12$--$0.85$, below one at every pair. At fixed $r$ it rises with size, for $r=2$ from $0.36$ ($N=16$) to $0.79$--$0.85$ ($N\ge64$), and for $r=4$ from $0.21$ to $0.71$; at $r=8$ and $16$ it reaches $0.63$ and $0.46$ at the largest sizes available. For the $\mathrm{Id}$-model the trained student follows its $\kappa^2$ term to within $3$--$6\%$ up to $\kappa=0.3$ and $7$--$16\%$ at $\kappa=0.5$ ($N\le128$, $T=12\,214$); at $\kappa=1$ the gain is $0.57$--$0.74$ of the $\kappa^2$ term. At the largest $T$, $F=-0.111$, $-0.078$, $-0.045$, $-0.026$ and $-0.009$ for $N=16$, $32$, $64$, $128$ and $256$.

\paragraph{Random ReLU features.} The Gaussian data model of Fig.~\ref{fig:relu} has a power-law spectrum, a linear teacher and label noise matched to MNIST, with $\alpha=0.59$ fitted to the MNIST loss of the linear student. The $\mathrm{Id}$-model student is trained at $\kappa=0.1$, $0.2$ and $0.3$ by damped Newton steps continued in $\kappa$ from the linear solution, at $\pm\kappa$, for $N=16$, $64$ and $256$, all $T$, 16 seeds and 4 draws of the meta-features ($5$ of $4224$ trainings did not end at a minimum and are left out). At $T=12\,214$ and $\kappa=0.3$ the test loss falls by $7.4$, $6.0$ and $1.9\%$ on MNIST and by $4.3$, $3.2$ and $1.5\%$ on the data model ($N=16$, $64$, $256$), which is $71$--$80\%$ and $74$--$88\%$ of $\kappa^2F$; for every $T\ge1024$ the fall on MNIST is $1.3$--$1.9$ times that on the data model. The $\Omega$-model student of Fig.~\ref{fig:relu}b has meta-features built from the same $u$ by Eq.~\eqref{eq:U-Omega}, with $\Lambda$ the input covariance of each data set and $\Omega$ normalized to unit mean diagonal. It is trained in the same way at $\kappa=0.1$ and $0.2$ for $N=256$, $T=32$--$12\,214$, 16 seeds and 4 draws of the meta-features ($4$ of $1280$ trainings, all at $T=32$, did not end at a minimum and are left out), and at $\kappa=0.1$, $0.2$ and $0.3$ for $T=1024$ and $12\,214$ with 9 seeds. At $\kappa=0.1$ and $T=12\,214$ it raises the test loss by $1.8\%$ on MNIST and by $0.7\%$ on the data model. The data model reproduces the sign and the slow decrease with $T$ but gives a $2.3$--$2.7$ times smaller change than MNIST for $T\ge128$; the gap comes from $F$ itself, which is $2.6$ times larger on MNIST at $T=12\,214$, not from the size of $\kappa$. At $T=12\,214$ and $\kappa=0.1$ the trained networks realize $93$--$99\%$ of $\kappa^2F$ for both models; at $\kappa=0.3$ the $\Omega$-model realizes only $31$--$38\%$, because the leading-order correction is already large ($\kappa^2F\approx0.18$ on MNIST) and higher orders in $\kappa$ reduce it.

\begin{figure}[h]
\centering
\includegraphics[width=\textwidth]{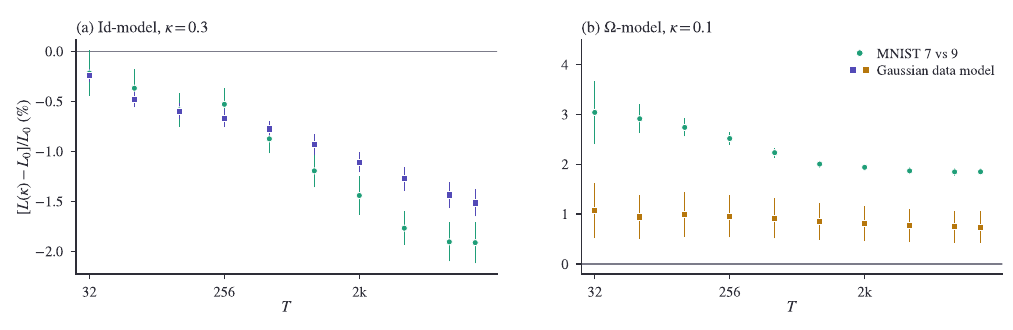}
\caption{Random ReLU features, $\phi=\operatorname{ReLU}(ux)$, on MNIST 7 vs 9 and on the Gaussian data model with $\alpha=0.59$ fitted to the MNIST loss \citep[Fig.~14]{maloney2022solvable}: relative change of the test loss of the trained quadratic student against $T$, $N=256$, 16 seeds. (a) $\mathrm{Id}$-model, $\kappa=0.3$; (b) $\Omega$-model, built from the same pre-activation weights $u$, $\kappa=0.1$ (at $\kappa=0.3$ the change on MNIST is only $38\%$ of its $\kappa^2$ term).}
\label{fig:relu}
\end{figure}

}


\end{document}